\pdfoutput=1
\documentclass{fairmeta}

\usepackage{amsmath,amssymb}
\usepackage{booktabs}
\usepackage{listings}
\usepackage{lipsum} %
\newcommand{\E}{\mathbb{E}}

\usepackage{tcolorbox} 
\tcbuselibrary{skins,listings,raster,breakable}
\newtcblisting{prompt}[2][]{enhanced, listing only, title={#2},
  colback=black!2, colframe=black!30, colbacktitle=black!8, coltitle=black,
  fonttitle=\small\bfseries, boxrule=0.4pt, arc=2pt, left=4pt, right=4pt, top=2pt, bottom=2pt,
  listing options={basicstyle=\ttfamily\footnotesize, columns=fullflexible, keepspaces=true,
    breaklines=true, breakatwhitespace=true, breakindent=0pt, showstringspaces=false, upquote=true,
    aboveskip=0pt, belowskip=0pt, escapeinside={(*}{*)}}, #1}

\usepackage[dvipsnames]{xcolor}
\newcommand{\headtab}{\hspace{2\fontdimen2\font}\ignorespaces}

\title{On the science of autonomous research and discovery  
\scalebox{0.88} { \fontfamily{ptm}\selectfont I}}

\author[1,2,*]{Tianze Jiang}
\author[1]{Dayal Kalra}
\author[1]{Dhruva Karkada}
\author[1]{Ethan Lake}
\author[1]{Noam Levi}
\author[1]{Boris Shigida}
\author[1]{Sanae Lotfi}
\author[1]{Andrey Gromov}

\affiliation[1]{Meta Superintelligence Labs}
\affiliation[2]{Princeton University}

\contribution[*]{Work done during an internship at Meta}

\abstract{
We present a framework designed to evaluate Multiagent Autonomous Research Systems (MARS), where an agent or a system of many agents hill-climb code optimization tasks. 
We break down the performance of MARS into measurable quantities: (i) continual learning, (ii) idea diversity, and (iii) multiagent speedup. 
In the first installment of this series, we focus on both synthetic physics-style theoretical models and realistic experiments (frontier LLMs hill-climbing real optimization tasks in a simple harness loop). 
Our theoretical model allows us to measure the dependence of performance on details of the task and agent, monitor the idea diversity of solutions, and tune the task structure from fully sequential to fully parallelizable.
We (empirically and theoretically) find that continual learning monotonically increases up to a certain time and compute scale, after which it saturates and switches to an extremal value behavior, where growth is driven by generation of novel ideas. 
Looking into where fresh ideas are generated, we define core diversity metrics that allow us to measure diversity collapse and cluster ideas into identifiable families. 
Finally, we characterize multiagent acceleration by a tradeoff between computational cost and time and show that compute efficiency and acceleration exhibit a power law scaling with the agent count.
In our synthetic model, we find that a tuned single agent is almost always more compute efficient than a multiagent team, while the computational cost of acceleration from parallelization depends on the communication pattern, agent strategy, {and} the task. }

\date{\today}
\correspondence{\email{gromovand@meta.com}}

\newcommand{\paperplot}[1]{\includegraphics[width=\linewidth,height=0.43\textheight,keepaspectratio]{#1}}

\Crefname{promptbox}{Prompt}{Prompts}
\begin{document}
\maketitle

\newpage

\tableofcontents

\newpage
\begin{figure}[p]
    \centering
    \includegraphics[width=\linewidth,height=0.77\textheight,keepaspectratio]{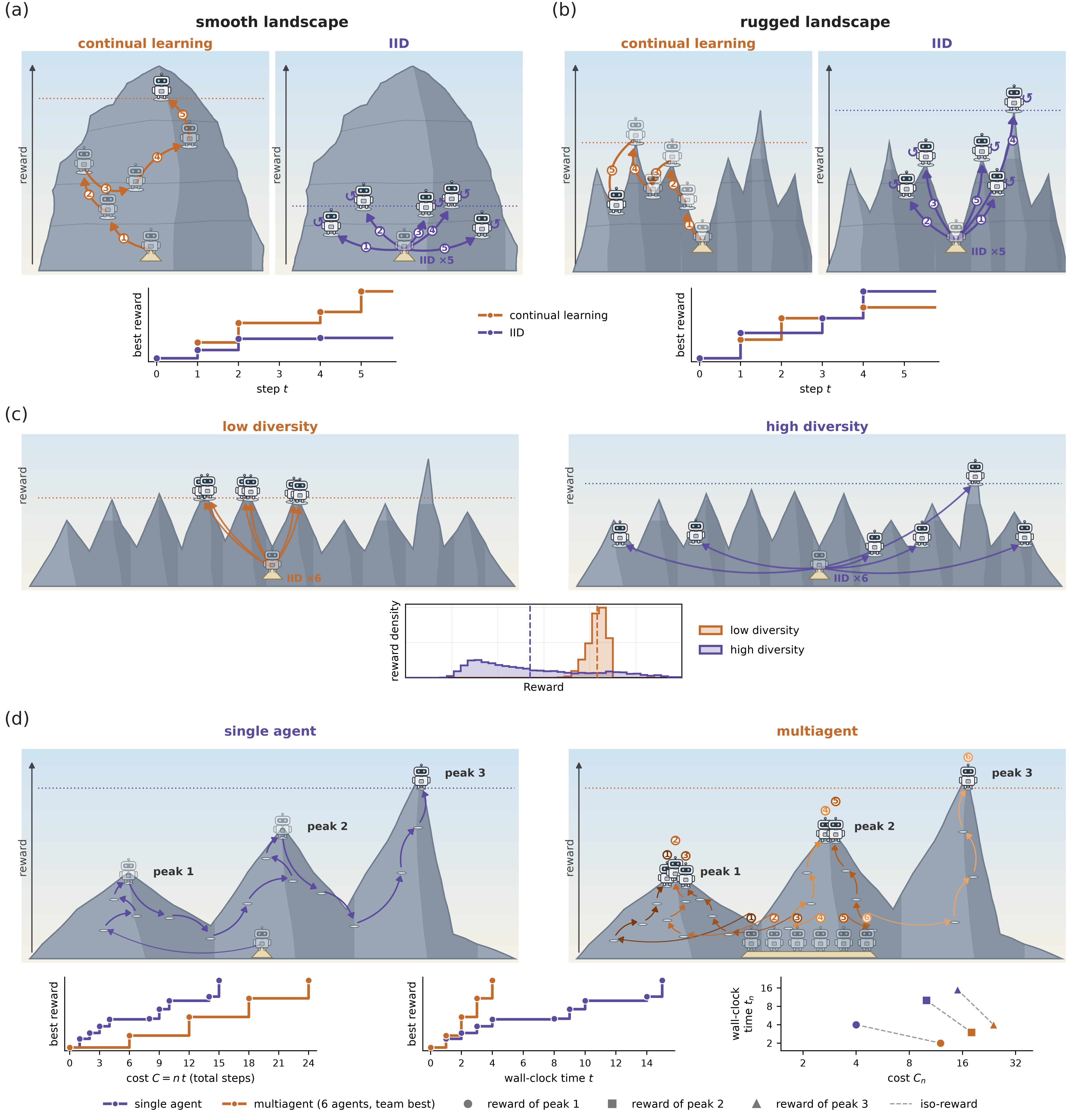}
    \caption{\emph{Schematic of the three effects studied in this paper.} An agent climbs a reward landscape: altitude is reward, and dotted lines mark the best reward reached. (a, b) Continual learning versus IID sampling. Continual learning means that the agent conditions the next step on the previous one, while IID sampling starts every attempt anew. Continual learning is \emph{not} guaranteed to be better than IID at every computational budget. (a) On a smooth landscape continual learning is very likely to win; (b) on a rugged landscape it can stall on a low peak while IID sampling can win by exploration. Bottom: best reward $\hat R$ versus step $t$ on each landscape. (c) Diversity under IID sampling. The model often recalls memorized solutions and lands on pretty good rewards, but fails to explore; with prompt steering, those solutions can be excluded, distribution of rewards widens and there is a good chance to find a high-scoring solution. Bottom: reward densities with their means (dashed). (d) A single agent versus an ensemble of six independent agents. The single agent can explore the landscape sequentially and eventually finds the highest reward; the ensemble climbs in parallel, with some agents following the same idea (and, thus, doing redundant work). Despite this redundancy, the highest hill is found much faster. Bottom: cohort-best reward versus computational cost $C=nt$ and versus wall-clock time $t$, and the wall-clock time $t_n$ needed to reach each peak's reward versus the computational cost $C_n$ spent (iso-reward lines).
    }
    \label{fig:overview-schematic}
\end{figure}

\section{Introduction}
\label{sec:intro}

Autonomous research and discovery lie on the intersection of post-training, inference-time compute scaling, continual learning, long-horizon memory and many other ideas.
In the last few months, we have witnessed a flurry of AI-driven discoveries in math \citep{openai2026navierstokes,openai2026mathrelease,openai2026tenadvances,openai2026academic,openai2026localsmoothing,openai2026eth,anthropic2026threesat}, theoretical physics \citep{cohen-addad2026physics,anthropic2026nineloops,openai2026academic} and code optimization \citep{romera-paredes2024funsearch,novikov2025alphaevolve,anthropic2026selfimprovement,toledo2025aira}, following earlier case studies of frontier models contributing to ongoing research \citep{bubeck2025earlyscience}.
These results indicate that we are on the brink of automating scientific research and discovery at scale.

To build an autonomous research system, one has to decide on many aspects such as (i) foundation model(s) with effort levels, (ii) harness and context management rules (fixed scaffolding loop or agent-driven), (iii) computational and time budgets and (iv) properly guard-railed research progress measure to prevent cheating and reward hacking.
This setting raises a host of concrete questions:
Are there any fundamental principles that can help guide this selection?
What quantitative properties (e.g. performance, compute efficiency) are predictable functions of compute or time?
What are the ingredients that make an autoresearch system more likely to succeed?
Should we use many independent agents working in parallel, a communicating group of agents, a single agent working for a long time, or all of the above combined?
Today these questions remain largely unanswered.

A systematic framework to think about these questions is crucial as autoresearch runs with large computational budgets have \emph{already} arrived \citep{openai2026navierstokes}.
Such frameworks are non-trivial to design and evaluate because baselines and quantities we measure can change what we conclude about performance and efficiency.
In this work, we aim for the tools introduced in this series to provide \textbf{a standardized framework} for comparing multiagent research systems, so that claims about learning, exploration and communication can be tested under unified experimental protocols.
In the first installment of this series, we consider the simplest autoresearch system setup possible: a loop of LLM API calls with fixed rules on the prompt generation. We combine theoretical analysis and controlled experiments with empirical rigor to develop a quantitative science of scaling autonomous research and discovery.

\subsection{Our autoresearch framework}
\label{sec:intro.Framework}

From the perspective of this work, the main challenges of autonomous research are the following:
\begin{itemize}
    \item Learning from trial-and-error (continual learning). The ability to do so is crucial for solving complex problems that cannot be solved single-shot.
    \item Exploration of new directions and ideas once those currently being explored stop producing improvements.
    \item Communication of promising ideas/breakthroughs between agents.
\end{itemize}
One of the aims of this work is to introduce a set of experimentally accessible quantities that isolate and quantify how a given autoresearch setup navigates these challenges. These quantities are defined for any model on any problem landscape, and allow us  to compare theory and experiment directly. Let us first go through key definitions, concepts, and terminologies.

\textbf{IID sampling harness.}\headtab Our baseline throughout is the simplest way to use an LLM: send the same prompt to a memoryless API asking for a one-shot solution repeatedly. Each call is then an independent draw from one fixed distribution over programs, and we call this \emph{IID sampling} (from that prompt). It is the analogue of best-of-$n$, or pass$@t$, in benchmark evaluation. Different prompts give different IID samplers, and we use two of them, a plain ``Direct'' prompt and a ``Diversity'' prompt that promotes solution diversity by actively steering the model away from its dominant strategy (see Appendix~\ref{sec:ar tasks} for prompt details).

\textbf{Continual learning.}\headtab We define continual learning as improvement within a task from accumulated in-context feedback. An agent that hill-climbs a task for $t$ steps will, in expectation, always beat a single attempt by the same agent, but for two confounded reasons. First, $t$ steps cost $C=tc$ compute (assuming that each solution-generating step costs $c$ units of  compute on average), so through inference-time, best-of-$t$ scaling, the hill-climbing agent wins, \emph{even in the absence of continual learning}. Second, the agent can improve its attempts using feedback stored in its context\footnote{Thus continual learning is roughly equivalent to in-context reinforcement learning.}. To isolate the second effect, we compare against the same LLM making IID calls at equal compute, by defining the {\it performance gap} $\delta(C)$ and the {\it compute efficiency} $l(C)$:
\begin{equation}
\label{eq:continual_learning}
\delta(C) = \hat R(C) - \hat R_{\textrm{IID}}(C) \,, \qquad l(C) = \frac{C_{\textrm{IID}}(\hat R)}{C(\hat R)}\,,
\end{equation}
where $\hat R(C)$ ($\hat R_{\rm IID}(C)$) is the average best reward reached at compute $C$ under hill-climbing (under the IID sampling harness), and $C(\hat R)$ is the compute needed to reach the reward $\hat R$ (and likewise for $C_{\rm IID}(\hat R)$).
Continual learning contributes positively when $\delta(C)>0$ or $l(C)>1$.

\textbf{The Metropolis harness.}\headtab In order to quantitatively study continual learning in autoresearch coding tasks, we introduce a particularly simple harness, called the {\it Metropolis harness}, inspired by the Metropolis--Hastings sampling algorithm \citep{metropolis1953equation}. Its context holds the current program $x_t$ and its reward $R(x_t)$.
At every step $t\to t+1$, an agent proposes a new program $x'$ building on top of the previous $x_t$, which the harness accepts as the new current program $x_{t+1}=x'$ with probability $p_{\rm acc}=\min\!\left(1,\,e^{[R(x')-R(x_t)]/T}\right)$,
and otherwise keeps $x_{t+1}=x_t$.
This update rule was introduced in physics to sample the equilibrium states of a physical system at temperature $T$, and in our context, $T$ is a hyperparameter that tunes the degree to which the agent strives to greedily increase reward (at $T=0$, the agent only builds on its best program so far, while at large $T$ the agent accepts almost any new proposal).
At intermediate temperatures the agent accepts setbacks of size up to about $T$, which lets it cross reward barriers of that size while still drifting uphill.

\textbf{Speed versus compute for agent teams.}\headtab Since a team of agents spends compute faster than a single agent at fixed wall-clock time, it must always be carefully compared with a single agent both at fixed compute and at fixed time. For a target reward $R$ we measure the expected latency $t_n(R)$ and computational cost $C_n(R)$ for a team of $n$ agents to first reach it, and we find it particularly illuminating to plot the latency against the compute at fixed reward, which directly characterizes the time--compute tradeoff (\Cref{sec:multi.nk}). To clearly see the power (or computational cost) of multiagent systems, it is always essential to let cohorts of independent agents serve as the baseline for any communicating system.

\textbf{Distances between ideas.}\headtab Many of the questions we ask require developing a notion of distance between ideas. Examples include how far an agent moves in any given step, whether two agents explore the same ideas, or how quickly reward changes from one approach to the next.
There is, however, no canonical metric which measures distance within generic autoresearch tasks.
We therefore develop two complementary distance metrics. The \emph{semantic distance} compares embeddings of several natural-language descriptions of how each solution works (\Cref{eq:semantic_d,eq:behavioral_d}); it applies to any task and is not determined by the reward, but suffers from imprecision introduced by the natural-language descriptions \emph{and} the embedding model. The \emph{behavioral distance} is the fraction of fixed probe inputs on which two programs act differently (\Cref{eq:behavioral-distance-binpacking}); it is sharp, but it has to be designed for each task and is partly informed by the reward. These complementary distance metrics underlie the measurements of diversity, memory and roughness below.

\textbf{Exploration, diversity, and memory.}\headtab Agents show strong preferences for which strategies to try and subsequently anchor on them (\Cref{fig:cluster-maps-main}), so how an autoresearch system explores the landscape of programs cannot be read off from its reward trajectory alone. Using the distance metrics discussed above, we study how an agent explores by measuring the distance between its successive programs and its drift away from earlier programs ({\Cref{fig:binpacking-semantic-drift,fig:binpacking-behavioral-drift}}). Successively generated programs drift in program space over time, and we quantify this by measuring the correlations between the programs generated at time $t+\tau$ and those generated at time $t$. In a system with a smooth reward landscape, where agents are able to rapidly explore all of the relevant ideas needed to solve a given problem (see \Cref{fig:overview-schematic} (a)), these correlations rapidly decay. In this case, continual learning is generally effective. By contrast, in a system with a rugged reward landscape, where different agents get stuck on different ideas, these correlations extend to long times, and the diversity afforded by a multiagent team is essential (see \Cref{fig:overview-schematic} (b)). By measuring the characteristic decay time of these correlations we are able to thus quantify which systems benefit most from continual learning.

\textbf{Roughness of the reward landscape.}\headtab Whether a task rewards exploitation or exploration depends on how \textit{rough} its reward landscape is, and our distance metrics between programs provide another way of quantifying this. We measure the reward correlation between pairs of programs, which decays with their distance over a \textit{correlation length} $\ell$ (\Cref{sec:roughness}). Comparing $\ell$ with the step size $s$ that a single agent takes tells us how much reward information a single proposal destroys, and comparing it with the random-pair distance $\langle d\rangle$ tells us how many effectively independent regions the sampled part of program space contains. A landscape that stays smooth over many steps rewards sequential refinement, while one that decorrelates within a step, or contains many independent regions, rewards exploration and parallel search.
Roughness from reward correlations thus provides an alternate experimental lens on the preference for sequential or parallelized approaches for any given task and model.

\subsection{Main findings}
\label{sec:intro.findings}
In this section we summarize our main findings, and point to the locations in the paper where each is discussed in detail.

\textbf{A minimal theoretical model.}\headtab
 Our starting point is that most interesting autoresearch problems can be viewed as optimization problems on reward landscapes of varying roughness. The design of agents that hill-climb them well thus naturally draws on work in the statistical mechanics of disordered systems. Following the work of Kauffman \citep{kauffman1987adaptive}, we model autoresearch problems as reward landscapes in the ``NK model'' (\Cref{sec:theory.nk}), whose landscape ruggedness is set by a single integer $K$: small $K$ gives a smooth landscape on which improvements build on each other (a ``sequential'' task), large $K$ a rugged one whose optima must be found by parallel search (a ``parallelizable'' task). We theoretically study how these landscapes are climbed by $n$ Metropolis agents at temperature $T$; in this setting every quantity of \Cref{sec:intro.Framework} can be computed analytically or simulated cheaply. After an initial phase of rapid growth, the best reward rises only slowly, with time $t$ and compute $C = nt$, in particular as $\hat R(C) \propto \sqrt{\ln C}$. The larger $K$ is, the more quick the onset of this slow-improvement regime.

\textbf{A single agent at its optimal temperature always beats multiagent teams.}\headtab One of our most surprising theoretical findings concerns teams of agents. In the NK model, a single agent at its optimal temperature\footnote{At large compute this temperature lies close to the so-called ``glass temperature'', below which agents get stuck for long times near local optima.} is at least as compute efficient as a cohort of non-communicating agents, each at its own optimal temperature, and for all values of $K$ (\Cref{sec:multi.nk}). In our theoretical model, parallel search thus buys speed but never saves compute, regardless of the roughness of the landscape: all of the compute benefits of the diversity of a cohort can be captured by tuning the temperature of a single agent. We further find that communication can accelerate the multiagent teams, but does not beat the single agent in compute efficiency (\Cref{sec:appendix-communications}). As discussed below, this conclusion largely transfers to our autoresearch experiments.

\textbf{A set of representative autoresearch tasks.}\headtab To test these ideas we identify a small set of autoresearch problems suited to our purposes: each has an automatic verifier that is hidden from the agent and a reward that LLMs can improve over many steps without quickly saturating, and together they range from tasks on which iterative refinement helps significantly to tasks on which it barely does (\Cref{sec:theory.binpack,sec:ar tasks}). They are:
\begin{enumerate}
    \item \emph{bin packing}, writing an online heuristic that packs a stream of items into as few bins as possible \citep{romera-paredes2024funsearch};
    \item \emph{circle packing}, placing $n$ non-overlapping circles in the unit square so as to maximize the sum of their radii, scored over a range of $n$ \citep{novikov2025alphaevolve};
    \item \emph{matrix multiplication}, writing a fast and accurate GPU kernel for a large single-precision matrix product;
    \item \emph{function minimization}, writing a black-box optimizer that locates the minimum of a hidden function from a small number of queries;
    \item \emph{loop lines}, a combinatorial problem from AtCoder Heuristic Contest 010: writing a time-limited C++ program that rotates the track tiles of a $30\times30$ grid so that the product of the lengths of its two longest closed loops is as large as possible (\Cref{sec:appendix-ahc010});
\item \emph{competitive programming}, writing an exact C++ solution to a hard Codeforces problem that runs as fast as possible on a fixed set of hidden tests (\Cref{sec:appendix-codeforces});
    \item \emph{network pruning}, defining a weight-importance function that prunes half of the weights of a frozen DINOv3~\citep{simeoni2025dinov3} vision backbone with the smallest loss in downstream performance. This is the task on which iterative refinement helps most; the Metropolis harness reaches rewards that take $\sim 160$ times as many IID calls (\Cref{fig:autoresearch-continual-learning-direct}); and
    \item \emph{protein design}, writing a program whose output sequence is likely under a frozen protein language model. This is the task on which iterative refinement helps least; the Metropolis harness does not improve over IID sampling in most settings (\Cref{sec:appendix-protein}).
\end{enumerate}

\textbf{The benefits of continual learning are non-monotonic in compute.}\headtab In the NK model, IID sampling beats a greedy Metropolis agent at the smallest compute, because a few independent draws reach higher rewards than a few small improvements. Beyond this crossover the Metropolis agent pulls ahead, and its compute efficiency $l(C)$ grows as a power of compute. The gap $\delta(C)$ peaks at intermediate compute and then shrinks as both samplers enter the slow-growth regime, and the advantage is smaller on rugged landscapes (\Cref{sec:single}). Our numerical experiments on real autoresearch problems show the same shape (\Cref{sec:single_agent_ar}): across a wide array of settings, IID calls lead early on, after which $l(C)$ grows with $C$. Whether continual learning pays off is therefore a question about a range of compute, and comparisons of harnesses at a single computational budget can point in either direction.

\textbf{More agents buy speed, not reward, at fixed compute.}\headtab In the NK model, a cohort of optimally tuned agents reaches a given reward sooner in wall-clock time than a single agent, but never with less compute (\Cref{fig:overview-schematic}(d)). How much speed it buys depends on the task: on smooth landscapes extra agents give strongly diminishing returns, while on rugged ones they give nearly perfect speedup. Cohorts beat a single agent at equal compute only when that agent is poorly tuned: an agent that is too greedy gets stuck near a local optimum, and a cohort started from different states supplies the missing exploration, over an intermediate range of compute (\Cref{sec:multi.nk}). Experiments on real autoresearch tasks reproduce this picture (\Cref{sec:multi}): at a fixed total number of steps, larger cohorts lag during the initial rise and then nearly collapse onto the single-agent curve, while at fixed wall-clock time they consistently raise the reward frontier.

\textbf{Memory in autoresearch.}\headtab The tools we use for measuring distances between programs show directly when agents get stuck. We measure how much an agent remembers its earlier programs by comparing its distance from its own past with the distance between different agents (\Cref{sec:multi.nk}). In the NK model, agents at low temperature keep this memory essentially indefinitely, and the longer they have been running, the more slowly they forget; agents at high temperature forget within a few steps, and the optimal temperature lies near the boundary between the two. Metropolis agents in code optimization behave in the same way: at low temperature they remember their earlier programs for hundreds of steps, while at high temperature they forget them rapidly (\Cref{sec:multi}). An agent that never forgets where it started is exactly the kind of agent that a cohort of independent agents (with a diverse enough distribution of initially sampled programs) can most strongly compete with.

\textbf{Roughness of the reward landscape.}
Correlating rewards with the distance between programs places real task landscapes on the NK axis (\Cref{sec:roughness}). We choose the bin packing task as a canonical example.
With the behavioral distance, about two correlation lengths separate unrelated programs, which corresponds to a small $K$ in the theoretical model: a moderately smooth landscape with a large plateau of \textit{Best-fit}-like programs favored by the model's prior. LLM proposals, however, are about one correlation length long, so a single proposal scrambles more than half of the reward information, and the landscape looks much rougher to the agent than its correlation length alone suggests. Temperature then controls how often such a step is accepted rather than how large it is. The semantic distance resolves the landscape only coarsely: two independent sets of descriptions of the same program are already a third of the random-pair distance apart.

\textbf{Where the theory falls short.}\headtab We have analyzed dynamics in the NK model using a uniform sampler that makes small moves, and real LLMs satisfy neither assumption. LLMs strongly prefer a few solutions, and this makes prompt steering a form of exploration that our present model of dynamics cannot capture: prohibiting the dominant strategy in the prompt moves the sampler to other ideas the model already knows (\Cref{fig:overview-schematic}(c)), and in matrix multiplication and circle packing this alone is as compute efficient as the Metropolis harness. In addition, our measurements of the reward landscape indicate that for many problems it has large plateaus, which the NK reward landscape does not possess.

\subsection{Takeaways for practitioners}
\label{sec:intro.takeaways}

Our experience building and analyzing autoresearch systems, together with the specific findings summarized in the previous section, suggests the following practical takeaways for those working on experimental autoresearch problems or building harnesses for autoresearch agents. We also include a more thorough literature review in Appendix~\ref{sec:related}.

\begin{itemize}
\item \textbf{Start with IID calls and inspect the proposals.}\headtab A few dozen proposals with a plain prompt, grouped by behavior, usually reveal one dominant strategy, and the same samples give the baseline $\hat R_{\rm IID}(C)$ against which any harness should be measured.

\item \textbf{Try prompt steering before building a harness.}\headtab Ask the model to explore beyond its dominant strategy, and name that strategy explicitly: generic instructions such as ``be creative'' or ``try many approaches'' do not significantly alter the agent's behavior. Constraints breed creativity, and in several of our experiments this prompt alone was as compute efficient as the Metropolis harness.

\item \textbf{Measure continual learning against the stronger IID baseline, across compute.}\headtab A single agent working continuously should beat best-of-$n$ IID sampling at the same computational cost, and it should beat the prompt-steered IID sampler as well as the plain one. Both our theoretical model and our experiments suggest that this condition can be difficult to satisfy; when it fails, the agent anchors too much on its initial idea or its exploration has collapsed. Since the advantage of continual learning is non-monotonic in compute, report $l(C)$ as a curve rather than at a single computational budget.

\item \textbf{Use continual learning when better ideas are refinements of good ones.}\headtab In function minimization and fixed-stream bin packing the Metropolis harness was far more compute efficient than both IID samplers. Its advantage appears only after the first $4$--$16$ requests and can keep growing up to the largest budgets we ran, so the computational budget should be large enough, and the temperature should be tuned, since at low temperatures agents get stuck near their first good idea.

\item \textbf{Track diversity over time.}\headtab Measure (appropriately defined) idea and behavioral diversity during hill-climbing to make sure it is not collapsing. MARS is a system that consumes compute and idea entropy; if it runs out of either, progress stops. Unrestricted communication tends to collapse diversity \citep{lazer2007network,bernstein2018intermittent,chen2026diversity}.

\item \textbf{Use teams of agents to reduce wall-clock time, but don't expect them to reduce compute.}\headtab Multiagency is a very general parallelization method that, in most circumstances, trades computational cost for speed. To quantify this tradeoff, plot the time and computational cost at equal rewards and for different numbers of agents $n$, and optimize these curves. If a team beats a single agent at fixed compute, the single agent is probably stuck near a local optimum, and raising its temperature or restarting it may recover the difference.

\item \textbf{Compare against independent agents.}\headtab If a multiagent system does not have well-defined individual agents, make sure it beats a simple system of $n$ well-defined, non-communicating agents at fixed computational cost.

\end{itemize}

\section{Autonomous research --- formalism and setup}
\label{sec:theory}
In this section, we will focus on formulating code optimization tasks and formulate the minimal theoretical model that abstracts the key elements allowing us to analyze it in great detail and make predictions. In the next section we will solve and simulate the model, and compare our findings to autoresearch on a few selected tasks.

\subsection{General formulation}
\label{sec:theory.general}
We consider a class of tasks where an agent $A$ (model $+$ harness) is asked to generate a valid program $x$ with the goal of maximizing a reward $R(x)$ that is evaluated by an algorithmic verifier\footnote{We can think in terms of valid programs $x$ or in terms of diffs $x-x^\prime$.}. The space of programs $\mathcal X$ is very complex and we do not attempt to describe it in general terms. After submitting the program $x$, the agent receives the feedback from the verifier such as value of the reward (or the error trace) and attempts to solve the task again by generating a new piece of code $x^\prime$. This is a very general formulation that covers many interesting tasks analyzed by prior literature such as FunSearch and AlphaEvolve \citep{romera-paredes2024funsearch, novikov2025alphaevolve} tasks. As more attempts are made, agent's context $\Gamma(t)$ evolves. This evolution is driven by the harness that manages the context.

There are three main ingredients in autoresearch. First, the valid program space $\mathcal X$. Second, the abstract landscape over the space of valid programs $R(\mathcal X)$. This landscape is highly non-convex and extremely high-dimensional, and one of the goals of our work is to quantitatively understand how agents controlled by different harnesses explore it. 
We can view any program $x$ as a finite series of tokens $x = x_0,x_1,\ldots, x_N$. Obviously, the series of tokens needs to be valid: it doesn't cause errors and actually solves the task. Thus, $R(x)$ is a landscape over sequences. 
The third ingredient and perhaps most important one is the agent (the LLM model plus a harness), which we view as a sampling algorithm over $x$.  Namely, to get a new program at step $t$ we sample the agent
\begin{equation}
    x(t) \sim \pi_A(\,\cdot\,|\,\Gamma(t-1)\,)\,.
\end{equation}
Once feedback $R(x)$ is received the harness updates the context 
\begin{equation}
    \Gamma(t) = \mathcal H(\Gamma(t-1))\,.
\end{equation} 
Thus at step $t+1$ we sample a new distribution $\pi_A(\,\cdot\,|\,\Gamma(t)\,)$.

If $\Gamma$ is time-independent (for instance IID sampling, \Cref{sec:intro.Framework}) we sample the same distribution over $\pi_A(\,\cdot\,|\,\Gamma\,)$ at every step. This will induce a static (but strongly $\Gamma$-dependent) reward distribution with mean, variance and extremal values that are easy to measure and characterize. Continual learning is the statement about time-dependence of $\Gamma(t)$\footnote{This can be readily generalized to including harness meta-learning by saying that $\mathcal H = \mathcal H(t)$. We will not consider meta-learning in this work.}. Provided the harness is chosen appropriately, as $\Gamma(t)$ evolves with time the distribution $\pi_A(\,\cdot\,|\,\Gamma(t)\,)$ yields better rewards. Time-dependence of $\Gamma(t)$ is also the main source of glassy dynamics. Beyond just the time step $t$, it is often more natural to use compute $C$ as the primary measure of computational cost: if  the sample at step $t$ costs compute $c(t)$, then $C = \sum_{t'=0}^t c(t')$. The main optimization objective is all-time best reward $\hat R(C) = \textrm{max}_{C^\prime \leq C} R(C^\prime)$, where $R(C)$ is the reward at compute $C$. Everything we discuss in this work is a particular case of this formalization.

\textbf{Metropolis harness.}\headtab To reason about autoresearch dynamics (and to compare with the NK model) we introduce the simplest harness that allows for continual learning. This harness is a direct generalization of the Metropolis algorithm to the code optimization task as described in the previous section. For clarity, we repeat the definition and specialize it to code optimization. Consider autoresearch dynamics at time step $t$. At that step the context contains a current \emph{reference} program $x_t$ with reward $R_t = R(x_t)$. This is the analogue of the current bit string in traditional Monte Carlo. Then the LLM generates a new program $x_{t+1}$ with reward $R(x_{t+1})$. The new program $x_{t+1}$ replaces $x_t$ with the probability given by Metropolis rule
\begin{equation}
p_t = \textrm{min}\left(1, \exp\left\{\frac{R(x_{t+1}) - R(x_t)}{T}\right\}\right)\,.
\label{eq:metropolis}
\end{equation} 
If replacement takes place the new reward is given by $R_{t+1} = R(x_{t+1})$ otherwise it remains $R_{t+1} = R_t$. The Metropolis temperature $T$ controls the amount of exploration the agent is going to exhibit. When $T=\infty$, every new program becomes the new reference and reward fluctuations are high; when $T=0$, only programs with higher reward than the incumbent become the new reference (leading to very low reward fluctuations).

\subsection{NK theory of autoresearch}
\label{sec:theory.nk}
To formulate a theoretical model of autoresearch we need three ingredients: (i) program space $\mathcal X$, (ii) landscape over that space defined by the reward function $R(x)$ for $x \in \mathcal X$, (iii) sampler over the program space $\pi_A(\,\cdot\,|\,\Gamma(t)\,)$. In this section, we will introduce a very simple model with these three ingredients, which captures some of the universal behaviors of real autoresearch problems. Understanding which aspects of autoresearch this model accurately captures---and equally importantly, which aspects it doesn't---is one of the main goals of this work. 

\textbf{Program space.}\headtab We start with an observation that a program $x$ is a discrete string of (strongly correlated) tokens. Following \citet{kauffman1989nk}, we consider the simplest possible case where each token $x_i$ takes either value $0$ or $1$\footnote{Kauffman applied similar logic to DNA. This was the original motivation for the NK model as a model of genetic biology, mutations and fitness.}. We will allow arbitrary strings $x$ of fixed length $N$ (this is the ``$N$'' part of the NK). Our program space $\mathcal X$ is thus exponentially large in $N$, $|\mathcal X| = 2^N$.

\textbf{Landscape.}\headtab Next, we need to define a reward function over each bit string, $R(x)$. Ideally, we would like to have a parameter that controls the structure of the task, tuning between a ``sequential'' regime, where the reward landscape $R(\mathcal X)$ is mostly smooth, with broad and easy-to-find extrema, and a ``parallelizable'' regime, where $R(\mathcal X)$ is rough, and global extrema are found by parallel search. Interpolating between these extremes is where the ``$K$'' comes in: to each index $i$ we assign, sampled uniformly at random without replacement, $K < N$ different neighbor indices $ {i_1}, \ldots, {i_{K}}$, in other words a $K$-regular graph with $N$ nodes each representing a variate bit. Then we construct a local reward function of $x_i$ and $K$ other bits, $R_i(x_i; x_{i_1}, \ldots, x_{i_{K}})$. Here each $R_i$ for $i=0,1,\dots, N-1$ is a random function over these $K+1$ bits, where the output for each bit stream is sampled from the uniform distribution $U[0,1]$. The full reward is a sum over bits 
\begin{equation}
    \label{eq:NK-model}
    R(x) = \frac{1}{N}\sum_{i=0}^{N-1} R_i(x_i; x_{i_1}, \ldots, x_{i_{K}})\,. 
\end{equation}
The parameter $K$ tunes how rugged the landscape is. When $K=0$ there is a single (global) maximum and the problem is separable. When $K \ll N$ the landscape is very smooth and rewards between nearby (in Hamming distance sense) states are strongly correlated (the ``sequential'' regime). When $K$ gets large the landscape becomes rugged with a large number of local optima, and the reward between nearby states decorrelates rapidly with the Hamming distance (the ``parallelizable'' regime). In all cases, the reward of a typical (random) bit string is $1/2$ on average.

\textbf{Sampler.}\headtab We will primarily consider two samplers over $\mathcal X$. The first sampler is intended to model LLMs without a harness, operating in traditional benchmark mode. We generate random bit strings where the next bit string is not conditioned on the previous one in any way. Then we track all-time best reward $\hat R_{\textrm{IID}}(C)$. This is essentially pass$@t$ benchmark mode. The random bit strings can be sampled uniformly or with some prior (that models the LLM prior); for simplicity we will sample uniformly. 

The simplest nontrivial sampler that generalizes to LLM agents with a harness, and which is quite natural from the perspective of statistical physics, is the Metropolis single-bit sampler. String $x^\prime$ is constructed from string $x$ by flipping a single (or, possibly, several) bit(s) picked at random. The context $\Gamma(t)$ is the state $x(t)$ at time $t$, while the context update follows the Metropolis rule \eqref{eq:metropolis},
with the temperature $T$ a parameter of the sampler. To achieve optimal results, temperature has to be tuned depending on compute $C$ (which is just the number of samples) and the landscape complexity $K$. In the code tasks a sample is one valid program. Invalid attempts leave the current program unchanged and, for most tasks, are not counted (\Cref{sec:ar tasks} gives the convention for each task). The amount by which Metropolis beats IID sampling characterizes continual learning via $\delta(C)$ and $l(C)$ defined in \eqref{eq:continual_learning}.

In the simplest possible setting the model is fully described by $N, K$ and $T$. State space, landscape and sampling methods can be made arbitrarily more complex to match phenomena that we see in code optimization autoresearch. Multiagent generalization is also trivial -- we consider $n$ samplers/agents that periodically communicate their rewards and states. Nevertheless, it is still worth characterizing to what extent this simple model (with only the three parameters $N,K,T$) captures the kinds of dynamics observed in autoresearch setting. Intuitively, one may expect the parameter $K/N$ to characterize the nature of the extent to which iterative refinement is a good problem-solving strategy for the task at hand, with $T$ then characterizing how much the model is willing to explore new solutions. In what follows, we will determine to what extent this expectation holds.

\subsubsection{Some facts about NK theory}
\label{sec:theory.facts}
In the next Section we will analyze the NK theory in detail and compare it to experimental results for several code optimization problems. In the present Section, we will set the stage by recalling some facts about the NK model. 

\textbf{Reward distribution.}\headtab The reward distribution on the NK landscape is Gaussian and is independent of $K$:
\begin{equation}
\label{eq:reward_dits_nk}
    P(R) = \mathcal N\left(\frac{1}{2}, \frac{1}{12N}\right)\,.
\end{equation} 
The role of $K$ is to encode the correlation between reward at nearby states. Specifically, the correlation between reward at $x$ and $x^\prime$ is
\begin{equation}
\left\langle R(x) R(x^\prime\right)\rangle \approx e^{- \frac{d}{\ell}}\,, \qquad \ell = \frac{N}{K+1}\,.
\end{equation}
where $d$ is the Hamming distance between $x$ and $x^\prime$, and $\ell$ is the correlation length \citep{weinberger1991local,fontana1993rna}. When $K\sim N$ the reward decorrelates very rapidly with distance. However, when $K\ll N$ the reward correlation remains large even between states that are far apart. Another way to think about it is that at distance $d \sim \ell$, the reward landscape remains smooth and becomes rugged on larger distances.
The reward correlation can be measured by performing unbiased ($T = \infty$) random walks on the landscape \citep{weinberger1990correlated}. It is possible to use similar ideas to characterize the reward landscape over programs, as we will see below.

\textbf{Solvable limits.}\headtab NK theory is analytically tractable in two limits: $K=0$ and $K=N-1$ \citep{kauffman1987adaptive,kauffman1989nk}. In the $K=0$ limit it reduces to a separable problem with a single global maximum. During optimization  $\hat R(C)$ rapidly rises until it reaches the global optimum. This is the sequential case: each increase in reward is additive with the previous increases because bits are decoupled\footnote{This structure can be generalized by a cluster NK model where bits only interact within certain clusters \citep{perelson1995protein}.}. In the $K=N-1$ limit the NK model is known as Random Energy Model (REM) \citep{derrida1980random,derrida1981random}, in this limit every new state is completely uncorrelated with the previous state. This is the fully parallelizable case because reward depends only on the number of observed states, and on no other quantity. Consequently, Metropolis (as well as any other nontrivial sampler) reduces to IID sampling of the reward distribution, which itself is Gaussian in the limit of large $N$\footnote{And requires Edgeworth corrections for small $N$ \citep{feller1971introduction}.}. Thus best reward $\hat R(C)$ is given by extremal value statistics applied to the Gaussian distribution, which (at least at large $N$) yields the large $C$ scaling advertised in \Cref{sec:intro}: 
\begin{equation}
    \hat R(C) \propto \sqrt{\log C}\,. 
\end{equation}
The same extreme-value reasoning has been used to model and predict the test-time scaling of LLMs \citep{li2026predicting,wang2026parallel}.

\textbf{Glass transition.}\headtab When NK landscape is explored with  Metropolis sampling there is a dynamical glass transition at a certain value $T_g$ of $T$ \citep{bouchaud1992weak,bouchaud1997out}. When $T\ll T_g$, the sampler eventually gets stuck in a sufficiently isolated local optimum (or cluster of optima) for extremely long times (exponential in $N$). For any realistic time scales the agent will not explore much outside of its local neighborhood. When $T\gg T_g$ this problem does not arise, but agent cannot easily reach the top of most local maxima because it gets derailed by exploration. We find that after a certain compute scale $C>C^\star$, optimal temperature $T^\star$ which maximizes $\hat R(C)$ is right above the glass transition $T_g$. 

It is usually convenient to fix the units in which we measure temperature because \emph{a priori} (without knowing the value of $T_g$) it is not clear what is high and what is low. The natural scale for the temperature is the typical reward fluctuation under a randomly proposed update, the value of which can be determined exactly for all $K,N$. In the case of single bit Metropolis we therefore introduce the dimensionless temperature $\theta$ as follows 
\begin{equation}
    \theta = \frac{T}{\delta R}\,, \qquad \delta R = \frac{\sqrt{K+1}}{\sqrt{6}N}\,.
\end{equation}
In the code optimization tasks $\delta R$ is not computable a priori and we will often have to measure the reward fluctuation empirically first in order to fix the units of temperature.

\subsection{Autoresearch tasks: algorithmic search and code optimization}
Our main class of tasks is \textit{algorithmic search} and \emph{code optimization} problems. Abstractly speaking, there exists a deterministic evaluator $\cal E$ that takes input $S$, which is a single file of code, and returns a reward value $R(S)$. The evaluator may be fully specified in language or code to the agent, or it may contain hidden data features that are not known a priori by the autoresearch agents. In our experiments agent does \emph{not} have access to the evaluator code.

\subsubsection{An exemplary task: bin packing}
\label{sec:theory.binpack}
Here we describe a typical setup of autoresearch tasks using the well-known bin packing problem. Detailed description of other tasks is deferred to Appendix~\ref{sec:ar tasks}. To specify the task we need (as before) to define the following three ingredients: (i) the program space $\mathcal X$, (ii) the landscape over that space defined by the reward function $R(x)$ for $x \in \mathcal X$, and (iii) the sampler over the program space $\pi_A(\,\cdot\,|\,\Gamma(t-1)\,)$.

At the high level the task looks as follows. We have $S$ streams of items with integer sizes that are sampled from an unknown distribution. For each stream $s$, we would like to pack these items into a collection of bins with capacity $\Xi$. Once we see a new item we can either pack it in one of the existing bins or we can summon a new bin. Items cannot be sliced between two different bins. The reward is higher if the packing leaves less empty space. We follow implementation of this task presented in \cite{romera-paredes2024funsearch}. 

\textbf{Program space.}\headtab Each program $x$ is a valid block of Python code. More concretely, it is a priority function with the fixed interface shown in the box below, it returns a prescription on where to place the next item. The verifier supplies the bins and applies the highest-scoring action. The program $x$ controls the decision between reusing existing capacity and opening a new bin.

\begin{tcblisting}{
  enhanced,
  listing only,
  listing engine=listings,
  colback=metabg,
  colframe=metablue!35,
  colbacktitle=metablue,
  coltitle=white,
  title={Bin packing: the priority-function interface each program $x$ implements},
  fonttitle=\sffamily\bfseries\small,
  boxrule=0.6pt,
  arc=6pt,
  left=2mm,
  right=2mm,
  top=1mm,
  bottom=1mm,
  listing options={
    language=Python,
    basicstyle=\ttfamily\footnotesize,
    keywordstyle=\color{metablue}\bfseries,
    commentstyle=\color{metafg!65},
    stringstyle=\color{metafg},
    breaklines=true,
    showstringspaces=false,
    columns=fullflexible,
    keepspaces=true,
    tabsize=4
  }
}
def priority(item, bins):
    """
    item: float, size of the arriving item.
    bins: 1D numpy array of the remaining capacities of every bin that currently
        has room for this item.
    Return: 1D numpy array of the same length as bins with one score per bin. The
        item is placed in the bin with the highest score. 
    """
\end{tcblisting}

\textbf{Landscape.}\headtab
We need to convert efficiency of packing into a numerical reward value. Say stream $s$ contains integers $a_{s,1},\ldots,a_{s,T}$. Then $B_s(x)$ is the number of bins used by program $x$. Finally we define $L_s$ to be the total volume of the items measured in units of the bin capacity
\begin{equation}
    L_s = \left\lceil \frac{1}{\Xi}\sum_{t=1}^{T} a_{s,t} \right\rceil\,.
\end{equation}
For a bank of $S$ streams, the reward is the negative percentage excess of the total number of bins over the total lower bound:
\begin{equation}
    \label{eq:binpack-reward}
    R(x) = -100\left(\frac{\sum_{s=1}^{S} B_s(x)}{\sum_{s=1}^{S} L_s}-1\right)\,.
\end{equation}
Higher reward is better and $R(x)\leq 0$. The ideal value $R(x)=0$ is attained exactly when the priority function reaches the lower bound on every stream, which may not be achievable in practice. Most experiments use a single fixed stream ($S=1$, so $R=-100\,(B_1/L_1-1)$); the random-64 variant draws $S=64$ fresh streams for every evaluation.

We also need to specify the distribution. To have a grounded example, we use OR3-style streams following \citet{romera-paredes2024funsearch}: each stream contains $500$ integer items drawn uniformly from $\{20,\ldots,100\}$, with bin capacity $\Xi=150$. We follow \cite{romera-paredes2024funsearch} in fixing the seed used to compute the reward for each $x$. This means that each $x$ sees the exact same stream every time. This creates a fixed, deterministic landscape $R(x)$, but it also is prone to overfitting. We find that our best solutions (as well as solutions from \cite{romera-paredes2024funsearch}) overfit to the seeds. A deeper dive into overfitting and a regularized variant of the bin packing problem is discussed in \Cref{sec:appendix-binpacking-overfit}.

For each stream, the verifier initializes $B$ bins at full capacity and processes items online and irreversibly. On each arrival it filters to bins with sufficient remaining capacity, passes those capacities to \texttt{priority}, places the item in the highest-scoring bin, and finally counts every bin whose capacity changed. The evolving capacity vector is the environment state. Program $x$ is reused throughout one stream and may therefore retain internal state, thus it in principle admits stateful solutions where program $x$ learns the distribution from early examples and then optimizes the later items. Priority function is executed anew for every stream, preventing state information from leaking across streams.

\textbf{Sampler.}\headtab For most experiments we focus on the Metropolis harness at temperature $T$ described in \Cref{sec:theory.general}. The context $\Gamma$ consists of two parts assembled by the harness $\Gamma (t) = \Gamma_0 +\Gamma_{\textrm{feedback}}(t)$. The constant $\Gamma_0$ part of the context specifies the task and also contains instructions for the agent to optimize the reward, including encouragement to either improve in the current program or explore a new one. The time-dependent $\Gamma_{\textrm{feedback}}(t)$ contains the most recent accepted attempt. The acceptance rule is driven by the Metropolis algorithm (\Cref{eq:metropolis}). When $T=0$ it is equivalent to keeping the all-time best attempt, while for $T\rightarrow \infty$ it is equivalent to keeping the most recent attempt. General $T$ interpolates between these behaviors and balances exploitation ($T=0$) and exploration ($T\gg0$).

\textbf{Tradeoffs.}\headtab There is no a priori correct way of setting up each problem. However, it is very important to be aware of the tradeoffs due to the choices made in the design. We list a few examples:
\begin{itemize}
    \item Deterministic vs. noisy landscape. Using the fixed seeds during evaluation leads to overfitting and generalization gap (\Cref{fig:binpacking-overfit-fixed-vs-fresh} (a)-(b)). Using random seeds leads to noisy reward and implicit (SGD-like) regularization on hill-climbing. This choice does affect the type of solutions models generate (\Cref{fig:binpacking-overfit-fixed-vs-fresh} (c)-(d)). 
    \item Allowing stateful solutions. Models can and will exploit any ability to gain information about the task during the evaluation. Consequently we have to decide if stateful solutions (where candidate functions log past stream information that is not part of the inputs via default latent variables) are allowed, which, in turn, affects the design of the evaluator. If stateful solutions are allowed, the model will lean away from simple heuristics and focus on complex ML-driven solutions as it sees more data that are implicitly provided by the evaluator environment.
    \item Prompting and anchoring. Models are sensitive to the information they have in their context. If we give away the information about the distribution from which items are sampled agents will use this information. If we give an example of a solution the agents will anchor on it. If we only ask to improve on the current solution the agents will explore less. 
\end{itemize}

\section{Single agent autoresearch}
\label{sec:single.rewards}
In this section we dig deeper into analyzing autoresearch with a (sequential) single agent. We formalize a single agent, as in \Cref{sec:theory}, to be generically an iterative process where in each iteration it processes a solution given some context about the problem and past solutions. Whenever we are not directly tracking token counts, we use ``compute'' $C$ to represent the number of iterations, which we hypothesize to be roughly proportional to the actual total token cost, and that our goal is to analyze the maximum reward value seen in iterations $1,2,\dots, C$. The computational cost of each iteration can itself change with time.

\subsection{Single-agent NK theory}
\label{sec:single}
To produce a theoretical expectation against which to compare results from experiment, we start by analyzing the single-process Metropolis dynamics in the NK model (\Cref{sec:theory.nk}).

\subsubsection{Memoryless dynamics}
\label{sec:single.iid}
The simplest way to sample the program space of NK model is to generate random bit strings of length $N$. In this case the behavior of reward $\hat R(C)$ can be understood completely. Indeed, sampling a random bit string is equivalent to drawing IID samples from the reward distribution (\Cref{eq:reward_dits_nk}).

Let $F(R)$ be the CDF of the reward distribution. Then the general result is $\hat R(C) = \int_0^1dR\left[ 1 - F(R)^C\right]$. Since we know that the distribution is Gaussian we can evaluate the integral at large $C$ to get
\begin{equation}
    \label{eq:extremal-iid}
    \hat R(C) \approx  R_1 + \frac{1}{\sqrt{6N}} \sqrt{\log C}\,.
\end{equation}
Observe that the reward is independent of $K$. This is because the reward distribution (\Cref{eq:reward_dits_nk}) is independent of $K$. The reward growth is very slow: exponential computational cost buys sub-linear gain.

\subsubsection{Solvable cases of the NK theory and general two-phase dynamics}
\label{sec:single.solvable}
Here we present analytic solution and simulations of NK theory. 

\begin{figure}[t]
    \centering
    \includegraphics[width=.8\linewidth]{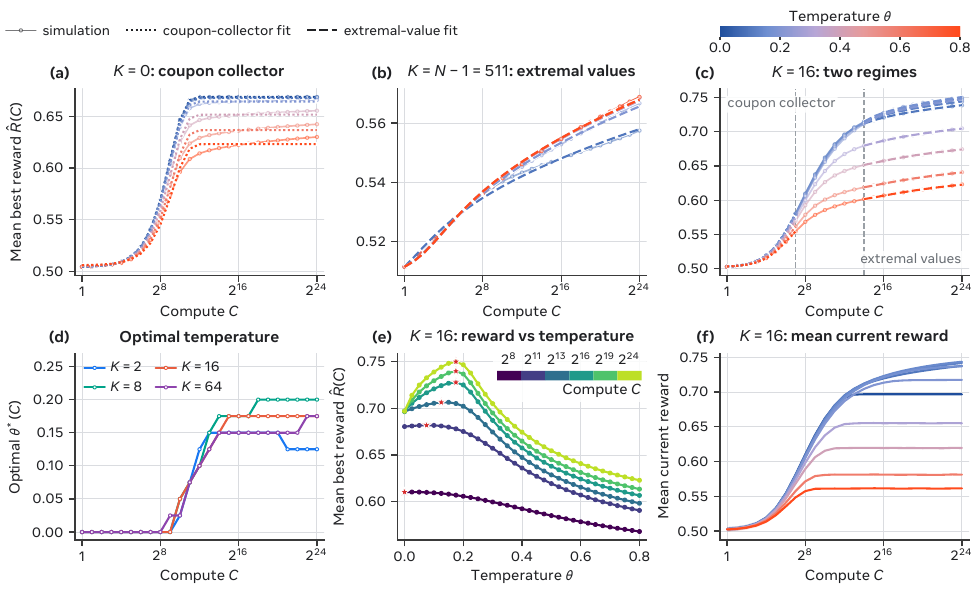}
    \caption{\emph{Single-agent reward dynamics on $N=512$ random-partner NK landscapes.} (a--c) Mean best reward $\hat R(C)$ versus compute $C$ for $K=0$, $511$ and $16$ for different temperatures $\theta$. The dotted and dashed curves are fits, and vertical lines in (c) separate the coupon-collector and extremal-value regimes. (d) Reward-optimal temperature versus compute for different $K$. (e) $\hat R(C)$ versus $\theta$ at fixed compute for $K=16$, colored by compute. The stars mark the optimum. (f) Mean current reward versus compute for $K=16$.}
    \label{fig:nk-single-agent-overview}
\end{figure}

\textbf{Coupon collector.}\headtab The simplest limit is $K=0$, where the landscape has a single optimum and progress from each next successful step trivially stacks with the previous steps. In this case the reward is given by a sum of independent contributions from each bit. The best strategy is the $T=0$ greedy ascent and the all-time best reward behaves as 
\begin{equation}
    \label{eq:coupon}
    \hat R(C) = R_1 + \Delta \left( 1 - e^{-\frac{C}{\tau}} \right)\,, \qquad R_1 = \frac{1}{2},\qquad \Delta = \frac{1}{6}\,, \qquad \tau = N\,.
\end{equation}
The parameters $\Delta$ and $\tau$ have simple meanings: $\Delta$ tells us how much gain we have to get from the greedy ascent, while $\tau$ tells us how quickly we get this gain.
When $C/\tau$ is a small constant, we only have a single parameter and approximately \emph{linear} growth with compute
\begin{equation}
    \label{eq:balistic}
    \hat R(C) \approx R_1 + vC\,, \qquad v= \frac{\Delta}{\tau}\,.
\end{equation}
Increasing exploration (by increasing Metropolis temperature $T$) leads to changes in the reward format but does not yield a better strategy for reward optimization. We find the agentic autoresearch does not have this phase because in many cases agents know a pretty good starting point that is substantially better than the analog of a random state in the NK model. 

\textbf{Random reward model.}\headtab The other simple limit is when $K=N-1$, so that making a minimal change (flipping a single bit) is equivalent to drawing a fresh IID sample from the reward distribution. 
Thus reward follows the extremal value distribution of $C$ samples from a Gaussian (\Cref{eq:reward_dits_nk}), and at large $C$ this produces
\begin{equation}
    \label{eq:extremal}
    \hat R(C) \approx  R_1 + \frac{1}{\sqrt{6N}} \sqrt{\log C}\,.
\end{equation}
This is a general result that assumes low correlation between nearby proposals as well as lack of proposal repetition. 
We emphasize that it also assumes that reward distribution over the landscape is Gaussian. Changing the reward distribution, while keeping other assumptions fixed, changes the slow growth according to the upper tail of the distribution,
\begin{equation}
\label{eq:slow}
\hat R(C) \approx R_1+\sigma\sqrt{2\ln C}\,, \qquad \hat R(C) \approx R_1+a\,(\ln C)^{1/\beta}\,, \qquad R_{\max}-\hat R(C)\propto C^{-1/\alpha}\,,
\end{equation}
for a Gaussian tail, a stretched-exponential tail $\propto e^{-(R/a)^\beta}$, and a reward bounded by $R_{\max}$ whose density vanishes as $(R_{\max}-R)^{\alpha-1}$, respectively. Growth as a power of compute would require a power-law upper tail, which bounded rewards cannot have. These forms refer to a given parameterization of the reward: under a monotone reparameterization $F$ the best of $C$ IID samples becomes $F(\hat R(C))$, so only rank-based statements, such as the quantile of the reward distribution that is reached or the compute efficiency $l(C)$, do not depend on it (see below).

The logarithmic behavior (\Cref{eq:extremal}) also assumes that the Metropolis temperature $T$ is sufficiently high $T>T_{\textrm{glass}}$. When $T<T_{\textrm{glass}}$ the Metropolis dynamics under-explores and the agent is trapped in a small region. This is the glassy behavior mentioned before, and continued improvements in the reward happen slowly due to rare events when agents happen to climb out of their local basins (this happens as long as $T>0$). At $T=0$ the expected reward is no different from the typical random state reward $R_1$.

\textbf{General case $0< K <N-1$.}\headtab For general $K$ we find a smooth, correlated multimodal landscape with a large number of local maxima. In this case, we can use $K=0$ and $K=N-1$ solutions as approximations. At small times we still have the rapid reward growth at $T=0$ and at late times (and assuming temperature is sufficiently high) we can use the extremal value expression. 

\begin{figure}[t]
    \centering
    \includegraphics[width=.75\linewidth]{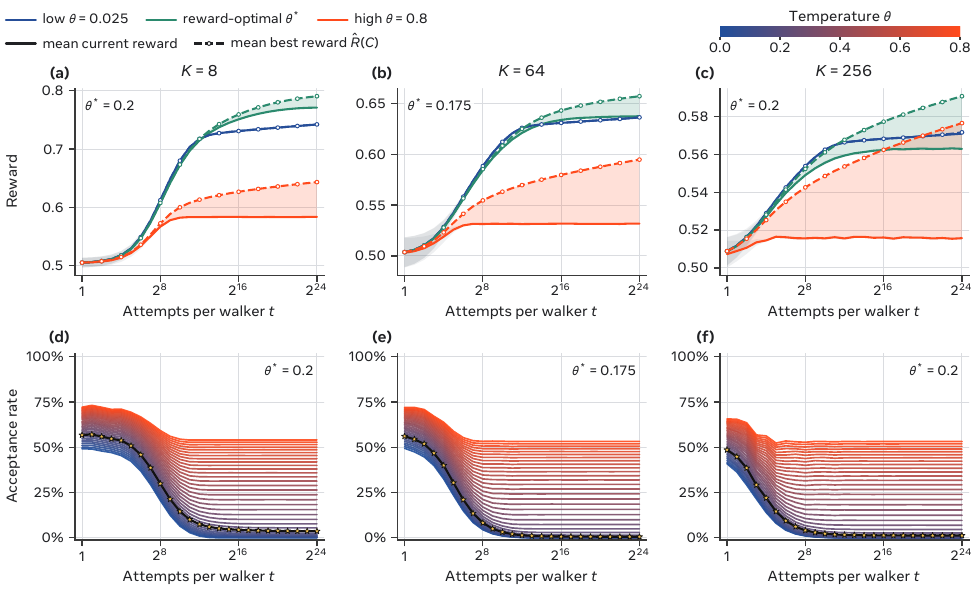}
    \caption{\emph{Incumbent dynamics in the $N=512$ random-partner NK model.} The columns show $K=8,64,256$. (a--c) Mean current reward (solid) and mean best reward $\hat R(C)$ (dashed) at low ($\theta=0.025$), reward-optimal ($\theta^*$) and high ($\theta=0.8$) temperature. The colored regions show their difference and gray bands one standard deviation across landscapes. (d--f) Acceptance rate for all 33 temperatures, colored by $\theta$. The black starred curves use the reward-optimal temperature of the top row.}
    \label{fig:nk-incumbent-dynamics}
\end{figure}

These regimes are described in \Cref{fig:nk-single-agent-overview}. We find that the temperature $T$ is a compute-dependent hyperparameter. The complementary incumbent view in \Cref{fig:nk-incumbent-dynamics} shows how current reward, personal-best reward, and acceptance rate change with temperature.

\begin{figure*}[t]
    \centering
    \includegraphics[width=.8\linewidth]{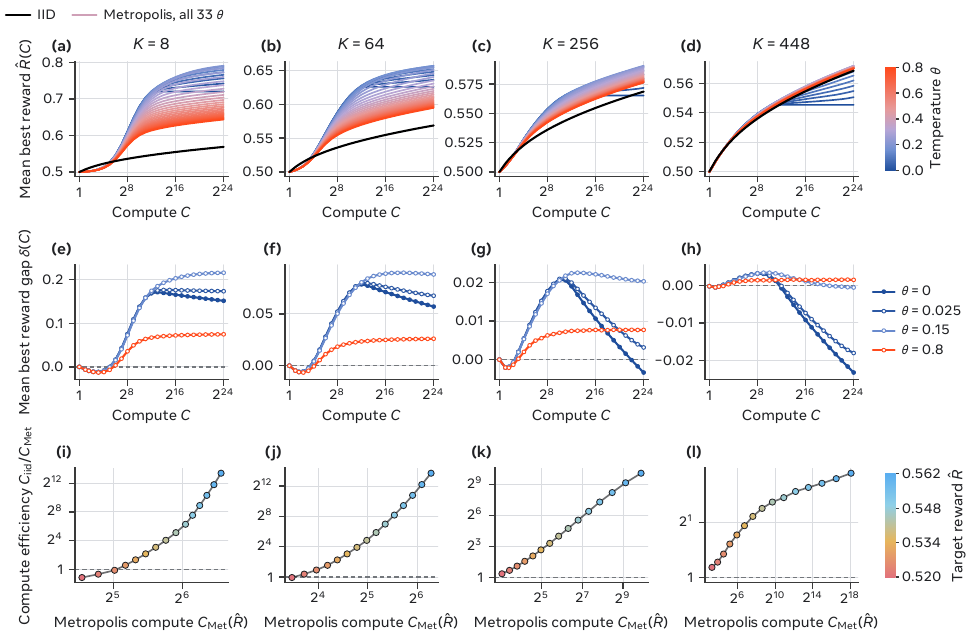}
    \caption{\emph{Continual-learning advantage on $N=512$ random-partner NK landscapes.} {Columns represent different $K$s in the model.} (a--d) Mean best reward $\hat R(C)$ of Metropolis at all temperatures $\theta\in[0,0.8]$ (color) and of IID sampling (black). (e--h) Mean best reward gap $\delta(C)=\hat R_{\rm Met}(C,\theta)-\hat R_{\rm IID}(C)$ at four fixed temperatures $\theta$. (i--l) Iso-reward compute efficiency $C_{\rm IID}/C_{\rm Met}$ versus Metropolis compute, using the compute-wise envelope over temperatures. Color denotes the target reward $\hat R$. 
    See \Cref{fig:autoresearch-continual-learning-direct} plot for real autoresearch tasks.}
    \label{fig:nk-continual-learning-gap-acceleration}
\end{figure*}

\textbf{Continual learning.}\headtab
Now we are ready to characterize the continual learning in the NK model. We find that effectiveness of continual learning depends on both temperature $\theta$ and landscape structure $K$ as well as compute scale $C$.

At very small compute scale, counterintuitively, IID exploration wins against greedy ascent. We can reason about this analytically. Average increase in reward due to a bit flip is about $\delta R\sim\sqrt{\frac{K+1}{12\pi N^2}}$, so after $C$ steps we have $\hat R(C) \approx (C-1)\delta R$. The IID reward is governed by the extremal value so $\hat R_{\textrm{IID}}(C) \approx \sqrt{\frac{1}{12N}}\sqrt{\log C}$. Equating these two we find that accumulation of advances from the Metropolis harness beats IID when $C$ reaches the value $C^\star$ satisfying 
\begin{equation}
    \sqrt{\log C^\star} = (C^\star-1)\sqrt{\frac{K+1}{\pi N}}\,.
\end{equation}
For $N=512$ and $K=2,4,8,64$, we find $C^\star\approx 46,35,25,8$, which is a good estimate of the measured crossovers (greedy ascent, $T=0$) $C^\star\approx 55,43,34,11$. Since this reasoning relies on the details of optimization algorithm, this conclusion is not universal. In the opposite limit, where $C \rightarrow \infty$ (and assuming the temperature is sufficiently large) we expect that global maximum is ultimately found and that the gap $\delta(C) \longrightarrow 0$.

What's more interesting is that the continual learning advantage $\delta(C)$ is non-monotonic. For smaller $K$ there is a lot of benefit from early greedy start. Indeed, we know that at later (but not infinite) compute scales the Metropolis starts behaving as extremal value with the same $\sqrt{\log C}$ scaling. So, at some point $\delta(C)$ should slow down, and slowly decrease. So there must be a maximum. This maximum indeed occurs at some intermediate compute scale.

An alternative characterization of continual learning is done via \Cref{eq:continual_learning}: we perform a measurement similar to compute efficiency (CE) measurement in pre-training science\footnote{During pre-training it is customary to compare compute needed to achieve a certain loss scale when doing A/B testing.}. This way of comparing two agents (and measuring continual learning) is independent of reward reparameterization discussed below. We plot extra compute needed to achieve the same performance as a function of scale (that is, inference-time compute or number of steps in NK model). 
To get some intuition about task-dependence, we tune $K$ (\Cref{fig:nk-continual-learning-gap-acceleration}). For small $K$ the compute efficiency $l(C)$ is large. This happens because landscape favors consecutive improvements. As $K$ gets larger the landscape favors parallel agents and $l(C)$ is smaller (for $\theta$ above glass transition).

\textbf{Reward reparameterization.}\headtab
So far we focused on a single definition of reward function in the NK model. Reward function of the \textit{same} optimization problem can be prescribed completely \textit{differently}. The simplest way to visualize this is by applying a monotone function $F:\mathbb{R}\to\mathbb{R}$ to the reward. For any program $x$ we can define an alternative reward
$$\tilde R(x) = F(R(x)).$$
Applying $F$ does not change the structure of local maxima because of monotonicity (which preserves reward ranking, but not the values). However, hill-climbing dynamics and continual learning effect can be quite different if they depend on the reward values. 

In fact, reward reparameterization renders all properties based on numerical value of reward (such as mean reward across distribution, difference in rewards from one harness to another, etc.) non-universal, whereas only rank-based properties survive (properties of the median solution, properties of the number of iterations required for iso-reward level). While it is natural to analyze the reward function of NK models via the canonical parameterization, such canonical reward function does not exist in code optimization tasks. In principle, this observation is true for pre-training. However, at pre-training stage there is a natural averaging over tasks because every task contributes to the same observable -- the cross-entropy loss on next-token prediction. For the autoresearch we cannot simply average over tasks, which makes a ``canonical'' choice of reward function unclear.

\subsection{Single-agent code optimization}
\label{sec:single_agent_ar}

In this section we will investigate the details of single agent autoresearch dynamics focusing on best reward and continual learning. We will also emphasize dependence of this dynamics on the (i) task, (ii) LLM, (iii) effort level and (iv) harness (including the prompt).

\textbf{Memoryless dynamics.}\headtab Following the previous section we start our investigation with the memoryless case. In the NK model we generated random programs without feedback. Here we make IID calls to the LLM, which we can think of as an identity harness, $\mathcal H(\Gamma) = \Gamma$.  This is the regime for most benchmarks.

\begin{figure*}[t]
    \centering
    \includegraphics[width=0.9\linewidth]{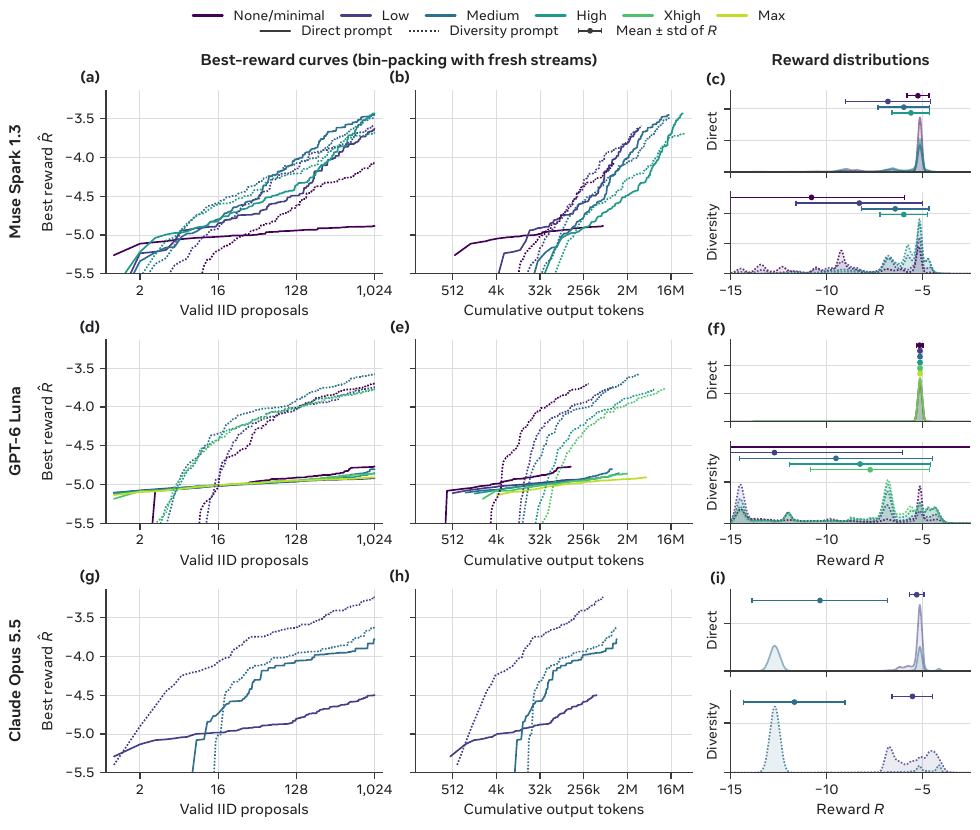}
    \caption{\emph{Reasoning and prompt effects in memoryless bin packing with fresh evaluation streams.} Rows show Muse Spark 1.3, GPT-6 Luna and Claude Opus 5.5. (a, d, g) Mean best reward $\hat R(C)$ versus IID proposals $C$ and (b, e, h) versus mean cumulative output tokens. (c, f, i) Reward histograms for the Direct and Diversity prompts, with means and standard deviations shown per effort level as dispersion bars. Color denotes reasoning effort. The IID Direct prompt uses solid curves, the IID Diversity prompt uses dotted curves.}
    \label{fig:binpacking-iid-random64-direct-diversity}
\end{figure*}

The best-reward $\hat R_{\textrm{IID}}(C)$ tracks the best attempts and, clearly, follows the extreme value distribution of the \emph{empirical} reward distribution. However we do not know the reward distribution for real problems.
Furthermore, the empirically measured reward distribution depends on the LLM, reasoning effort and the exact details of the prompt. See \Cref{fig:binpacking-iid-random64-direct-diversity} for details.

While details differ from one setup to another, there is one effect that is quite robust across various tasks, models and effort levels. We observe that the main contributor to better performance is the diversity of the generated solutions. One simple measure of solution diversity (we will discuss better measures in the next section) is the reward variance (and, more generally, full reward distribution). Larger diversity usually leads to better performance as measured by all-time-best rewards $\hat R(C)$. The variance can be controlled by modifying the prompt, although simply asking the agent to generate diverse solutions does not work. In practice, agents strongly prefer one (or a few) memorized solutions/approaches over others. Explicitly prohibiting these solutions in the prompt usually increases diversity and (consequently) performance as illustrated in \Cref{fig:binpacking-iid-random64-direct-diversity}. We call the plain task prompt the \emph{Direct} prompt, and the prompt that additionally forbids the model's dominant strategy the \emph{Diversity} prompt. The prompt texts, and the strategy that each Diversity prompt forbids for each task, model and effort, are given in \Cref{sec:ar tasks} (\Cref{prompt:binpacking-direct,prompt:binpacking-diversity} for bin packing). This effect is particularly stark in small models such as Sonnet and Luna (for Sonnet, on a single fixed evaluation stream; \Cref{fig:binpacking-iid-reasoning-prompt-effects} in the appendix). These models appear to be diversity-``collapsed'' generating the exact same solution in $90\%+$ of the attempts. Prohibiting this solution leads to a much more diverse behavior.

Effort level also affects diversity, but its relationship with reward variance depends on both the LLM and the prompt, as the Muse Spark 1.3, GPT-6 Luna, and Claude Sonnet/Opus 5.5 comparisons show. All of the discussed effects can be read from \Cref{fig:binpacking-iid-random64-direct-diversity}; the Claude Sonnet 5.5 and Claude Opus 5.5 medium-effort comparisons use a single fixed evaluation stream (\Cref{fig:binpacking-iid-reasoning-prompt-effects} in the appendix). Similar plots for other tasks can be found in \Cref{sec:ar tasks}.

\FloatBarrier

\textbf{Continual learning.}\headtab To quantify continual learning we adopt a strategy discussed in \Cref{sec:single.solvable}. We use the compute efficiency relative to IID calls (\Cref{eq:continual_learning}). We find that the amount of continual learning depends on the task as well as degree of exploration as anticipated from the NK model.

\begin{figure*}[t]
    \centering
    \includegraphics[width=\linewidth]{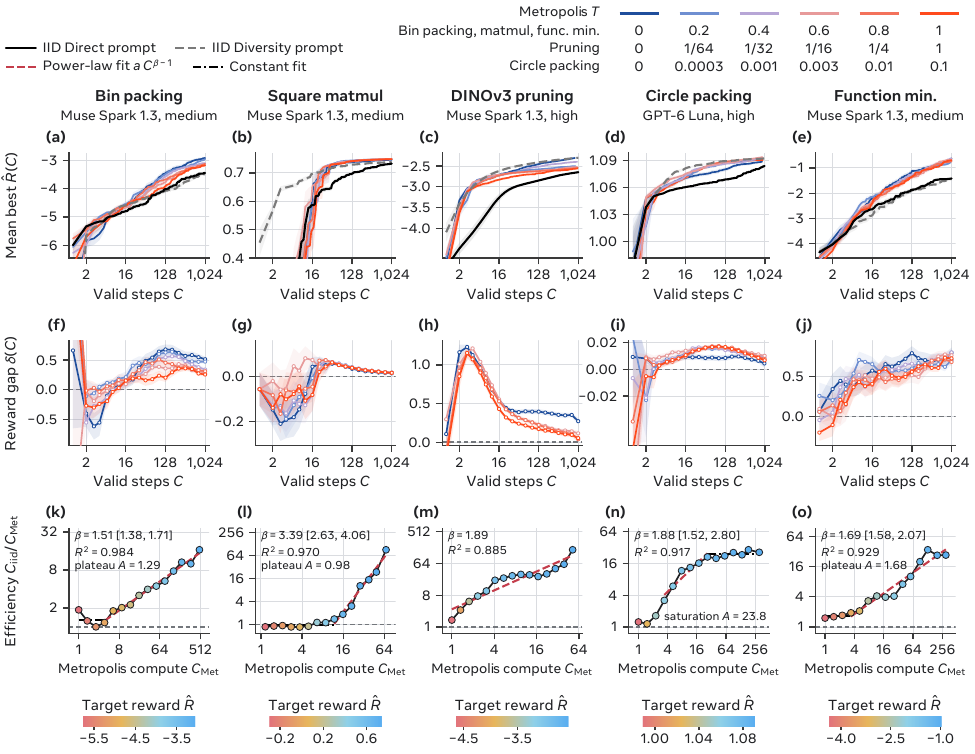}
    \caption{\emph{Continual learning on code tasks with the Metropolis harness compared to IID sampling.} Columns show five code tasks, with different models and reasoning efforts. (a--e) Mean best reward $\hat R(C)$ for Metropolis at each temperature $T$ (color) and of IID sampling with the Direct prompt (black) and the Diversity prompt (gray dashed). The IID Diversity prompt excludes the dominant strategy in each problem: (a) best fit for bin packing, (b) compensated TF32 for square matmul, (c) Wanda for pruning, (d) lattice packings for circle packing, and (e) differential evolution for function minimization. (f--j) Mean best reward gap $\delta(C)=\hat R_{\rm Met}(C)-\hat R_{\rm IID}(C)$ between Metropolis and the IID Direct prompt. Bands in (a--j) show the $\pm1$ standard error across runs. (k--o) Iso-reward compute efficiency $C_{\rm IID}(\hat R)/C_{\rm Met}(\hat R)$ versus $C_{\rm Met}(\hat R)$, where $C_{\rm IID}(\hat R)$ and $C_{\rm Met}(\hat R)$ are the compute that IID sampling with the Direct prompt and Metropolis need to reach the target reward $\hat R$. For Metropolis, each $\hat R$ uses the temperature that reaches it first. Red dashed lines show the power-law fits $a\,C_{\rm Met}^{\beta-1}$ to the rising part, with the 90\% interval of $\beta$ in brackets, and black dash-dotted lines are constant fits $A$ to the plateau (k, l, o) or saturation (n).
    }
    \label{fig:autoresearch-continual-learning-direct}
\end{figure*}

We find that continual learning depends on the underlying LLM, reasoning effort as well as the task. \Cref{fig:autoresearch-continual-learning-direct} shows continual learning of Muse models on four tasks and of GPT-6 Luna on circle packing.  

\subsubsection{Defining distances between programs.}  We can go further and observe continual learning directly at the level of averaged agent trajectories. We measure how much the next solution ``differs'' from the previous one. To make this quantitative, we need to define a notion of distance between programs $x$. For bit strings there is already a natural notion of distance -- the Hamming distance. However for code optimization tasks we have to define the distance more carefully. Upon reflection it should become clear that there are several notions of distance that are \emph{a priori} uncorrelated. Motivated by this reflection we define two notions of the distance. 

{\bf The semantic distance.} First we define the \emph{semantic} distance, which attempts to quantify how different the ideas underlying two programs are. In the case of NK model, we take it to simply be the (normalized) Hamming distance $d(x,y)$. 
For code optimization tasks, a direct comparison of source code between two programs can be dominated by implementation details that do not reflect meaningful differences in how programs solve the task. 
We therefore represent each program using embeddings of natural-language descriptions of its source code. A full description of the technique we used to do this is provided in \Cref{sec:appendix-semantic}; below we give only a summary. 

To reduce sensitivity to any single description, we use $n_{\rm des}$ descriptions per program and denote the embedding of the $m^{\mathrm{th}}$ description of program $x$ by $e_m(x)$.
To emphasize differences among programs solving the same task, we center each description embedding by subtracting the mean embedding $\mu$ of diverse programs for the task:
\begin{align}
\widetilde{e}_m(x) &= e_m(x)-\mu .
\end{align}
We define semantic similarity as the mean pairwise cosine similarity between the centered description embeddings:
\begin{align}
s_{\mathrm{sem}}(x,y)
&=
\frac{1}{n_{\rm des}^2}
\sum_{m=1}^{n_{\rm des}}\sum_{n=1}^{n_{\rm des}}
\frac{\widetilde{e}_m(x)^\top\widetilde{e}_n(y)}
{\lVert\widetilde{e}_m(x)\rVert_2\lVert\widetilde{e}_n(y)\rVert_2}.
\label{eq:semantic_d}
\end{align}

As the $n_{\rm des}$ descriptions of a program differ, $s_{\mathrm{sem}}(x,x)<1$ in general, so we define the semantic distance as
\begin{align}
d_{\mathrm{sem}}(x,y) &= 1-\frac{s_{\mathrm{sem}}(x,y)}{\sqrt{s_{\mathrm{sem}}(x,x)\,s_{\mathrm{sem}}(y,y)}},
\label{eq:behavioral_d}
\end{align}
which vanishes for identical programs described in identical ways (\Cref{sec:appendix-semantic}).

Because every description is a separate stochastic generation, $d_{\rm sem}$ vanishes only when a program is compared with itself through the same descriptions: two independent sets of $n_{\rm des}$ descriptions of the same program, which we denote $x$ and $x'$, generically lie at a nonzero distance. We quantify this \emph{fuzziness} of the semantic distance by the mean distance of a program from itself,
\begin{equation}
d_{\rm fuzz}=\E_x\big[d_{\rm sem}(x,x')\big]\,,
\label{eq:dfuzz}
\end{equation}
which sets the resolution of $d_{\rm sem}$: programs closer than about $d_{\rm fuzz}$ cannot be told apart. 

\begin{figure*}[t]
    \centering
    \includegraphics[width=\linewidth]{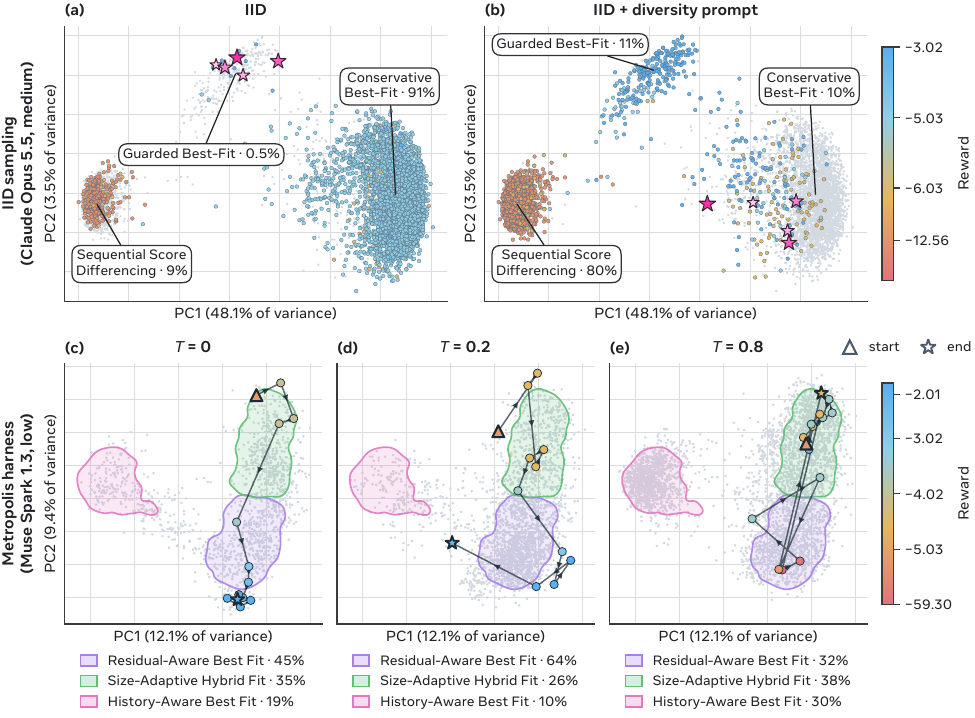}
    \caption{\emph{Bin-packing programs in the semantic space.} (a, b) Projection of the semantic embeddings onto the first two principal components (PCA maps) of the programs generated by Claude Opus 5.5 at medium effort with (a) IID Direct prompt and (b) IID Diversity prompt. The colors show the reward value and the light gray dots show the programs of the other setting. Stars mark the five highest-reward programs. The labels name the three clusters identified using $k$-means, with names generated by GPT-6.1 Sol. The Diversity prompt moves most programs from the Conservative Best-Fit cluster to the Sequential Score Differencing cluster. (c--e) PCA maps of the programs generated by Metropolis walkers of Muse Spark 1.3 at low effort, at different temperatures. As in the top row, marker colors denote the reward value and the light gray dots show the programs of all walkers at that temperature. The line (from triangle to star marker) shows the trajectory of the walker with the highest final reward. The colored shaded regions mark the clusters identified by $k$-means. Walkers at $T=0$ rarely move across clusters, whereas walkers at higher temperature keep moving between clusters.}
    \label{fig:cluster-maps-main}
\end{figure*}

The centered description embeddings place every program in a \emph{semantic space}. \Cref{fig:cluster-maps-main} shows this space for bin packing, projected onto its first two principal components. Programs fall into a few clusters of related strategies, which we identify with $k$-means (\Cref{sec:appendix-semantic-clustering}). The Diversity prompt moves most IID programs into a different cluster (a, b), and Metropolis walkers at $T=0$ stay in one cluster while warmer walkers move between clusters (c--e).

{\bf The behavioral distance.} We now define the \emph{behavioral} distance $d_{\rm beh}$, which is complementary to $d_{\rm sem}$. It quantifies how differently two programs $x$ and $y$ behave when evaluated on the same set of inputs. Evaluation of this distance treats each program as a black box, the internals of which do not influence the distance. Unlike $d_{\rm sem}$, the behavioral distance has to be defined case-by-case. Not all of the autoresearch tasks we study admit a natural definition of $d_{\rm beh}$. For those that do, we define $d_{\rm beh}$ as follows: 
\begin{itemize}
    \item \textbf{NK model.}\headtab There is no obvious notion of input and output in the NK model, but we can compare how the two states score bit by bit. With $R_i(x)$ the local reward of bit $i$ in \Cref{eq:NK-model}, we let 
    \begin{equation}
        d_{\rm beh}(x,y) = \sqrt{\frac{1}{N}\sum_{i=0}^{N-1}\left(R_i(x) - R_i(y)\right)^2}\,.
        \label{eq:behavioral-distance-nk}
    \end{equation}
    \item \textbf{Bin packing.}\headtab A program $x$ is a priority function: given the next item and the remaining capacities of the bins it fits in, it returns one score per bin, and the item goes to the highest-scoring bin. We take $8$ verifier streams of $L=500$ items with bin capacity $C=150$ (the fixed stream and seven held-out ones) and pack each with four reference policies (Best Fit, First Fit, Worst Fit and random placement), which gives $32$ reference packings and $P=32L=16{,}000$ reference states $(w_l,b_l)$, where $w_l$ is the item size and $b_l$ are the remaining capacities of the feasible bins. Each program is called on all $L$ states of each packing in order, with a fresh namespace for every packing, so that stateful or random programs see the same history, and its signature is the chosen bin $\sigma_x(l)=\arg\max_j x(w_l,b_l)_j$ at every state $l=1,\dots,P$. We then define the behavioral distance as the fraction of states at which two programs place the item in different bins:
    \begin{equation}
        d_{\rm beh}(x,y) = \frac{1}{P}\sum_{l=1}^{P}\mathbf{1}\!\left[\sigma_x(l)\neq\sigma_y(l)\right]\,.
        \label{eq:behavioral-distance-binpacking}
    \end{equation}
    All bin-packing results with $d_{\rm beh}$ use this definition; \Cref{app:roughness.bp} compares it with smaller probe sets.\footnote{The reference states are visited by four simple heuristics rather than by the programs being compared. We therefore also tested on-policy alternatives, in which each program packs a stream itself: distances between the resulting packings that ignore bin labels (the transfer distance, i.e.\ the smallest number of items that must be moved between bins, and the variation of information), and a cross-play distance, the fraction of decisions on which $y$ disagrees with $x$ on the states visited by $x$, symmetrized in $x$ and $y$. For 600 IID Direct and 600 Metropolis ($T=0.2$) programs at medium effort, the cross-play distance correlates with \Cref{eq:behavioral-distance-binpacking} at $r\approx0.9$ and gives a similar reward correlation function, with correlation lengths of $0.42$ and $0.54$ of the mean pair distance against $0.62$ and $0.51$. It places more IID Direct programs near Best Fit ($36\%$ against $21\%$) and about as many proposals ($16\%$ against $19\%$), and although it is not strictly a metric, only $0.2$--$3\%$ of triples violate the triangle inequality. The packing distances are less useful: a single different decision changes the rest of the packing, so nearly all pairs of distinct programs end up at $0.7$--$1.3$ times the mean distance.}
    \item \textbf{DINOv3 pruning.}\headtab A program $x$ assigns an importance score to each of the $W$ prunable weights, and the evaluator keeps the highest-scoring half, which defines a binary mask $m_x\in\{0,1\}^W$. Since the reward is a deterministic function of the mask, a natural choice is the normalized Hamming distance between masks:
    \begin{equation}
        d_{\rm beh}(x,y) = \frac{1}{W}\sum_{w=1}^{W}\mathbf{1}\!\left[m_x(w)\neq m_y(w)\right]\,.
        \label{eq:behavioral-distance-pruning}
    \end{equation}
\end{itemize}

Unlike the semantic distance, the behavioral distance is partly informed by the reward. The programs that are sampled at long times by harnesses that produce good programs thus inevitably concentrate in $d_{\rm beh}$ (since they all achieve similar rewards, even if by different methods), while the same is not true for $d_{\rm sem}$ (since very different methods will yield large distances, even with identical reward).

\begin{figure*}[t]
    \centering
    \includegraphics[width=\linewidth]{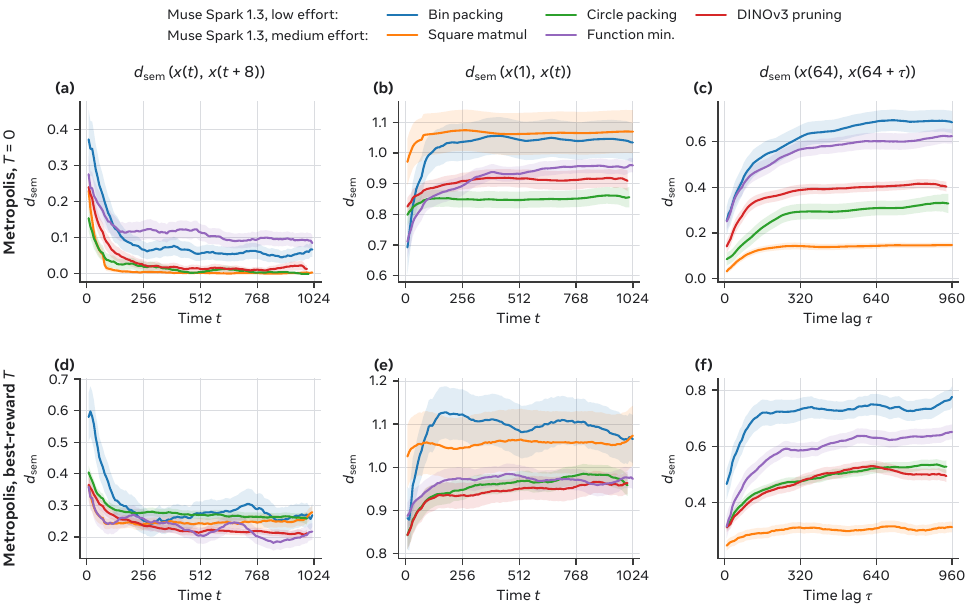}
    \caption{\emph{Semantic distance along single-agent trajectories in five code tasks.} The rows show the Metropolis harness at $T=0$ (a--c) and at the best-reward temperature of each task (d--f). The columns show the semantic distance $d_{\rm sem}$ (\Cref{eq:semantic-distance-normalized}) between programs (a, d) that are $8$ steps apart versus $t$, (b, e) relative to the first program versus $t$, (c, f) that are time lag $\tau$ steps apart but observed at $t = 64$. For IID sampling, $d_{\rm sem}\approx1$ (\Cref{fig:semantic-distance-iid-metropolis}). Lines show the mean over runs, and bands show $\pm1$ standard error.}
    \label{fig:binpacking-semantic-drift}
\end{figure*}

\begin{figure*}[t]
    \centering
    \includegraphics[width=\linewidth]{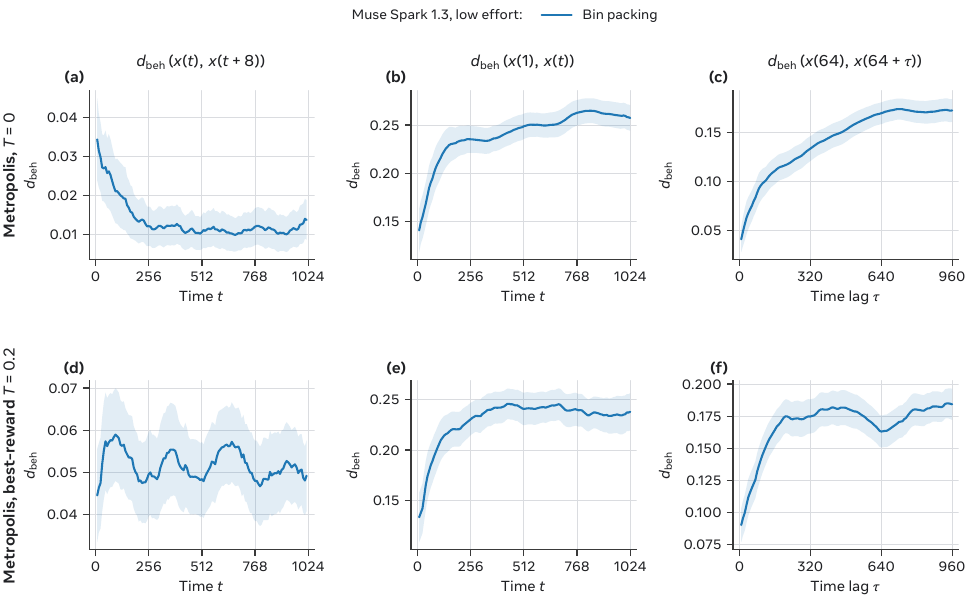}
    \caption{\emph{Behavioral distance along single-agent trajectories in bin packing.} The rows show the Metropolis harness at $T=0$ (a--c) and at the best-reward temperature $T=0.2$ (d--f). The columns show the behavioral distance $d_{\rm beh}$ (\Cref{eq:behavioral-distance-binpacking}) between programs (a, d) that are $8$ steps apart versus $t$, (b, e) relative to the first program versus $t$, (c, f) that are time lag $\tau$ steps apart but observed at $t = 64$. Lines show the mean over runs, and bands show $\pm1$ standard error.}
    \label{fig:binpacking-behavioral-drift}
\end{figure*}

In \Cref{fig:binpacking-semantic-drift,fig:binpacking-behavioral-drift} we show how the semantic distance for five code tasks and the behavioral distance for bin packing behave as a function of hill-climbing time for the Metropolis harness. Programs from IID calls, with and without the Diversity prompt, are unrelated to each other, so their semantic distance stays at $d_{\rm sem}\approx1$ at all times (\Cref{fig:semantic-distance-iid-metropolis}). 
By comparison, in Metropolis harness, we find that programs change slowly and keep a memory of where the walker has been, and temperature sets how fast they change. The semantic distance between nearby programs is well below 1 and shrinks over time: at $T=0$ it decays almost to zero at late times, as the walker rarely accepts a proposal, whereas at the best-reward temperature it levels off at about $0.2$--$0.3$. The distance from an earlier program grows with the time lag $\tau$ but saturates below 1, so even after hundreds of steps a walker stays closer to its own past programs than unrelated programs are to each other. The behavioral distance in bin packing shows the same ordering with temperature and the same growth with lag. These distances show that Metropolis proposals build on the program in the agent's context, and that the memory of an approach can persist for hundreds of steps.

\subsubsection{Measuring the roughness of the reward landscape}
\label{sec:roughness}

The single agent autoresearch harnesses we have investigated so far can be combined with the distance metrics defined above to empirically characterize the roughness of the reward landscape. Doing so is important because it lets us connect autoresearch experiments more directly with NK theory, helps us decide how to navigate the exploration / exploitation tradeoff, and leaves us better-informed about which types of autoresearch harnesses will have the best performance. In this section we will briefly summarize some of our results in this direction, with the complete discussion deferred to \Cref{app:roughness}. 

\begin{figure}[t]
    \centering
    \includegraphics[width=\linewidth]{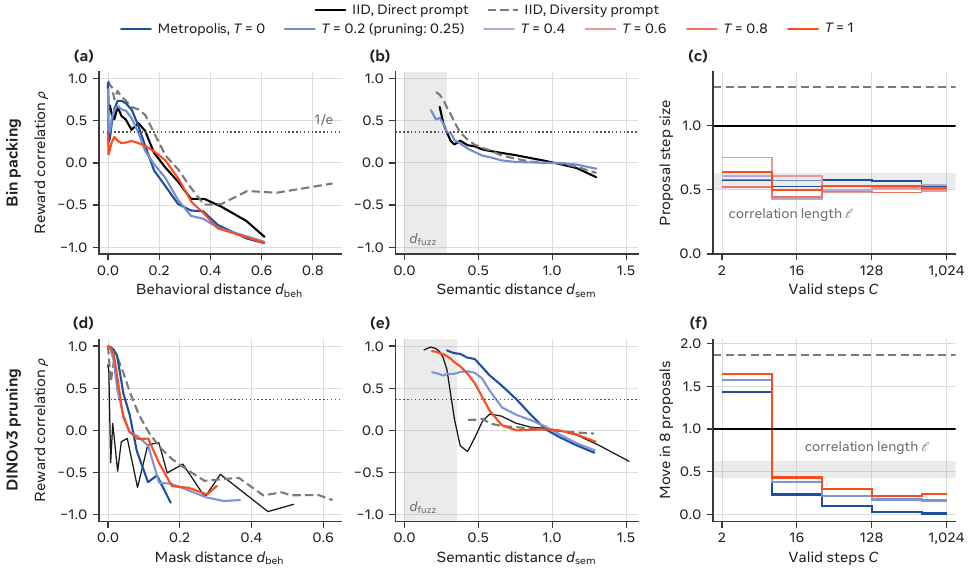}
    \caption{\textit{Roughness of the reward landscape}: bin packing (a--c) and DINOv3 pruning (d--f). (a, d): Reward correlation (\Cref{eq:rough-main-rho}) versus behavioral distance.
    (b, e): Reward correlation versus semantic distance (shaded part denotes semantic fuzziness $d_{\rm fuzz}$ in \Cref{sec:appendix-semantic-embedding}). 
    (c): Behavioral step size between each proposed program and the current parent program. (f): Distance moved by the current program over proposals. 
    }
    \label{fig:roughness-main}
\end{figure}

\textbf{Three length scales.}\headtab Given a distance measure $d(x,y)$ between programs, we characterize the roughness of the reward landscape in terms of three length scales. The \emph{correlation length} $\ell$, a property of the task, is the distance over which reward stays predictable, defined through the reward correlation between programs at distance $d$,
\begin{equation}
\rho(d)=\mathrm{Corr}\big(R(x),R(y)\,\big|\,d(x,y)=d\big)\,,\qquad \ell  = \min\{ r \, : \, \rho(r) \leq e^{-1}\}.
\label{eq:rough-main-rho}
\end{equation}
The \emph{step size} $s_t=d(x'_t,x_{t-1})$, a property of the sampler (LLM, effort and harness), is the distance between a proposal $x'_t$ and the current program $x_{t-1}$ it was made from. Finally, the \emph{random-pair distance} $\langle d\rangle$, the mean distance between two programs drawn independently from the same experiment, sets the size of the region of program space that the model actually samples. Only their ratios are metric-independent. The per-step decorrelation 
\begin{equation}
r=1-\E[\rho(s)],
\end{equation} 
which grows with $s/\ell$, measures how rough the landscape looks to the walker step by step, and the number of correlation lengths between unrelated programs, $n_\ell=\langle d\rangle/\ell$, measures the roughness of the task on the scale of everything the model samples. For single-bit Metropolis sampling of the NK landscape, $\ell=N/(K+1)$ (\Cref{sec:theory.facts}), $s=1$ and $\langle d\rangle=N/2$, so
\begin{equation}
r=\frac{K+1}{N}\,,\qquad n_\ell=\frac{K+1}{2}\,.
\label{eq:rough-main-nk}
\end{equation}
The two ratios answer different questions: $r$ ($K/N$ in the NK model) sets how fast reward information is lost per step, while $n_\ell$ ($K$ in the NK model) sets how many effectively independent regions the landscape contains and how good its local optima are. Landscapes with equal $r$ but different $n_\ell$ look equally smooth to a walker with a fixed step size, but the one with larger $K$ has more worse local optima. In autoresearch the step size (and hence the analogue of $N$) is set by the LLM and the prompt, so the same task can present a different effective $r$ to different models ($n_\ell$ is also model-dependent, insofar as different models give different distributions used when computing the correlation function in \eqref{eq:rough-main-rho}).

\textbf{Results for bin packing and pruning.}\headtab We measure these ratios for bin packing and DINOv3 pruning.\footnote{Bin packing: Muse Spark 1.3 at medium effort, IID sampling with the Direct and Diversity prompts, and Metropolis proposals at $T=0,0.2,\dots,1$. Pruning: Muse Spark 1.3 at high effort, the same IID prompts, and the current programs of Metropolis walkers at $T=0$, $0.25$ and $1$, recorded every eight steps.} 
Within each experiment, we replace raw rewards  with their ranks mapped onto a standard normal distribution, which makes correlations invariant under monotone reparameterizations of the reward and matches the Gaussian rewards of the NK model (\Cref{eq:reward_dits_nk}). 

\emph{Correlation lengths.} With the behavioral distance both landscapes are moderately smooth: about two correlation lengths separate unrelated programs, $n_\ell=1.6$--$1.8$ in bin packing and $1.4$--$2.5$ in pruning, or $K+1\approx3$--$5$ by \Cref{eq:rough-main-nk} (\Cref{fig:roughness-main}a,d). The correlation falls below $1/e$ once two programs differ on $12$--$15\%$ of their bin-packing decisions or $3$--$7\%$ of their mask bits. At large distance $\rho$ is strongly negative because the behavioral distance is informed by the reward: programs that behave very differently are mostly one good and one bad program. 

With the semantic distance the landscapes look somewhat rougher: unrelated programs are separated by $n_\ell=2.7$--$3.5$ correlation lengths in bin packing ($K+1\approx5$--$7$) and $1.3$--$1.9$ for pruning Metropolis walkers ($K+1\approx3$--$4$) (\Cref{fig:roughness-main}b,e).
One note of caution is that the correlation falls below $1/e$ only at $d_{\rm sem}\approx0.3$ in bin packing, close to the fuzziness $d_{\rm fuzz}$ of the distance itself, and at $d_{\rm sem}\approx0.5$--$0.75$ in pruning. Since the semantic distance is blind to the reward, $\rho$ decays to about zero at large distance and is only weakly negative, rather than strongly negative as with the behavioral distance.

\emph{Resolution.} Unlike in the NK model, $\rho$ need not tend to 1 at zero distance. In pruning the mask fixes the reward, so identical masks have identical rewards and the behavioral distance has no fuzziness. In bin packing, distinct programs with identical choices on all $16{,}000$ states correlate $0.88$--$0.97$; the residual comes from a neutral plateau of Best-Fit-like programs whose expected rewards are so close that evaluation noise sets their ranks (\Cref{app:roughness.bp}). Pruning has a similar plateau: IID Direct programs collapse onto $385$ distinct masks, and nearly identical masks correlate only $0.43$. The semantic distance is fuzzier. In bin packing its correlation length ($0.29$--$0.38$) is about equal to $d_{\rm fuzz}=0.27$--$0.31$, so its $n_\ell=2.7$--$3.5$ is resolution-limited (\Cref{fig:roughness-main}b). In pruning it recovers the Metropolis length scale ($n_\ell=1.3$--$1.9$) but misses the structure of IID Diversity programs, which correlate only $\approx0.1$ even at the smallest semantic distance while being smooth in mask space (\Cref{fig:roughness-main}e).

\emph{Step sizes.} The two tasks differ most in typical distances between proposed programs. A typical bin-packing proposal changes $12$--$13\%$ of the decisions, about one correlation length ($\langle s\rangle/\ell\approx1.0$) in behavioral distance at every temperature and time (\Cref{fig:roughness-main}c), and the measured per-step decorrelation is $r=0.56$--$0.66$, compared with $(K+1)/N\ll1$ for a bit flip. Temperature then acts through acceptance rather than step size (\Cref{fig:binpacking-metropolis-reward-gap-acceptance}), and warm walkers keep returning to the Best-Fit plateau, which holds 45--47\% of their current programs at $T\geq0.6$. Pruning proposals, in contrast, are small edits: at $T\geq0.25$, where $92$--$97\%$ of proposals are accepted, the current program moves only about half a correlation length in eight steps (\Cref{fig:roughness-main}f), and at $T=0$ a single accepted step changes a median $0.5\%$ of the mask ($0.1\,\ell$). Accordingly, $r=0.03$--$0.15$, an order of magnitude below bin packing and closer to the single-bit-flip regime of the NK model. Semantic results for the other tasks are in \Cref{app:roughness.other}.

\textbf{Interpretation and limitations.}\headtab In behavior space both tasks are moderately smooth, like NK landscapes with $K+1\approx3$--$5$, with neutral plateaus populated by the model's prior. What differs is the sampler. Bin-packing proposals are about one correlation length long, so the effective $K/N$ is of order one: a single proposal scrambles more than half of the reward information, the opposite regime from the single-bit NK sampler. Pruning proposals are local edits, so a similar landscape looks smoother to the walker step by step. The code landscape also departs from the NK model in shape, with a shoulder rather than an exponential decay of $\rho$ and neutral plateaus, and it has no metric-free definition: the landscape that matters for search is the one defined by the model's own moves. The behavioral distances are partly informed by the reward, which shortens $\ell$ by construction, and must be designed task by task; the semantic distance is task-agnostic and independent of the reward, but description noise and blindness to implementation details limit it to idea-level structure.

\section{Multiagent autoresearch}
\label{sec:multi}
In this section we will focus on \textit{agent cohorts}: systems of many agents that work on the same task in parallel and do \emph{not} communicate with one another.
The final solution is simply the best solution out of the agent population.
This is the baseline case for all other multiagent autonomous research systems, including cooperating teams.
Surprisingly, these non-communicating cohorts already exhibit many effects that will be useful to understand and evaluate teams of communicating agents. 

Following our formalization of autoresearch, we fix the task and consider a collection of agents $A_1, \ldots, A_n$ climbing the landscape in parallel. In the absence of communication, each agent proposes solutions at each iteration with context generated from its own prior solution trajectory. For a general communicating system (which we do not consider in this section), the context of each agent at any iteration may depend on prior traces of all agents.

The system performance is obtained by evaluating all-time best reward $\hat R(C)$ over all agents. The main difference from the single-agent case is that spent compute is growing much faster with time $C = c_n t$, where $c_n = nc$: system of $n$ identical agents running in parallel spends compute $n$ times faster. While (averaged) performance per compute may or may not rival that with a single agent, we expect performance per unit of time in a well-tuned system to be better than a single agent.

\subsection{Multiagent NK theory}
\label{sec:multi.nk}
The definition of the NK landscape and sampler remains the same as in the single agent case. The main difference is that we have $n$ independent climbers, each following its own single-bit-flip  Monte Carlo sampling. The main quantities of interest are the best reward as a function of wall-clock time $t$ and compute $C=nct$.

\begin{figure}[t]
    \centering
    \includegraphics[width=\linewidth]{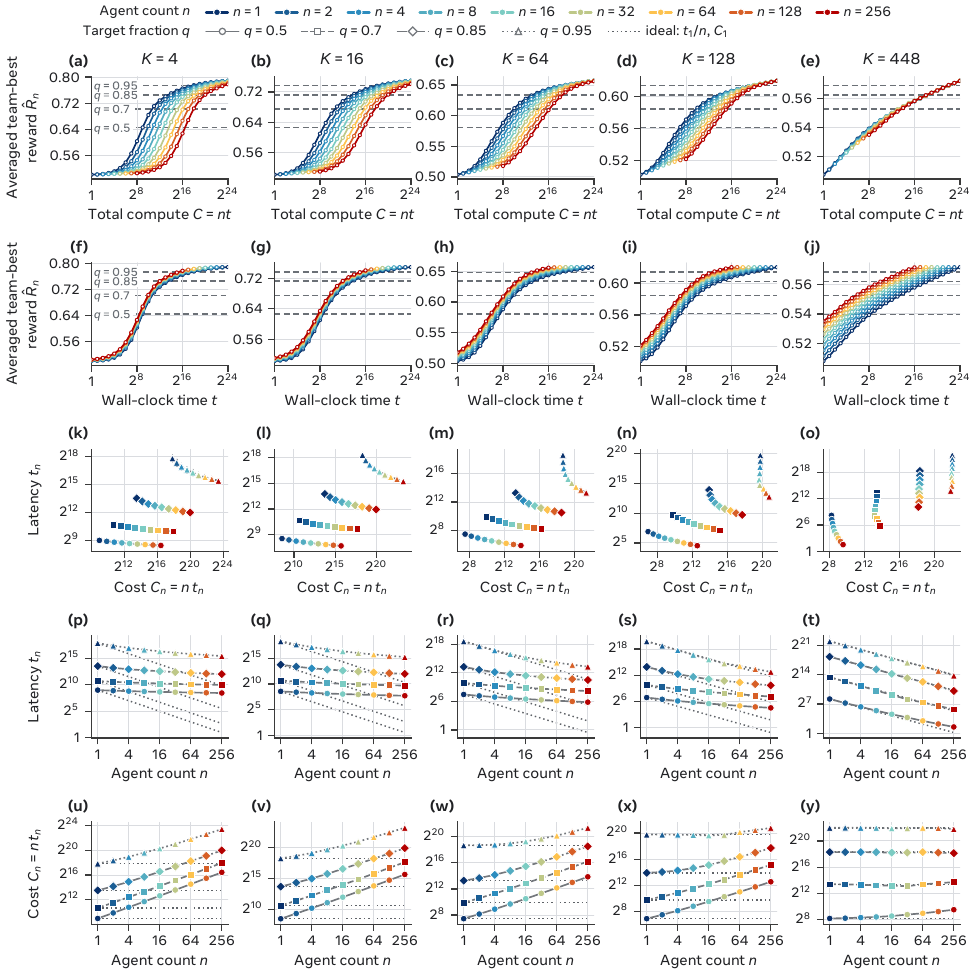}
    \caption{\textit{Multiagent scaling on $N=512$ random-partner NK landscapes}. Columns show different $K$ values. (a--e): Averaged cohort-best reward $\hat R_n$ versus total compute $C=nt$ and (f--j) versus wall-clock time $t$. Dashed lines mark the target rewards $R_q=R_1(1)+q\,[R_1(2^{24})-R_1(1)]$, where $R_1$ is the single-agent curve. (k--o): Latency $t_n$ (expected wall-clock time at which an $n$-agent cohort first reaches $R_q$) versus computational cost $C_n=n t_n$. (p--t): Latency, and (u--y): computational cost versus cohort size $n$. Temperature is optimized at each $(K,n,t)$.
    Error bars (95\% bootstrapped over landscapes) are mostly smaller than the markers.}
    \label{fig:nk-multiagent-overview}
\end{figure}

\textbf{The compute-latency tradeoff.}\headtab A cohort of $n$ agents spends compute $n$ times faster than a single agent, so it must be compared with a single agent both at equal compute and at equal wall-clock time. \Cref{fig:nk-multiagent-overview} does both: it shows the cohort-best reward $\hat R_n$ against total compute $C=nt$ (a--e) and against wall-clock time $t$ (f--j). For a target reward $R_q$ we then record the \emph{latency} $t_n$, the expected wall-clock time at which an $n$-agent cohort first reaches $R_q$, and the \emph{computational cost} $C_n=n\,t_n$ it spends until then. Plotting $t_n$ against $C_n$ (k--o) shows directly how much additional compute must be spent to buy a given reduction in latency. This latency--compute tradeoff is the central quantity we use to characterize a multiagent system, both here and for the autoresearch tasks of \Cref{sec:multi.code}.

We find that, {\it provided $T$ is fixed to the optimal temperature}, a single agent is at least as compute-efficient as a cohort of non-communicating agents for all values of $K$: the cohort curves in (a--e) never rise above the single-agent curve, and the computational cost $C_n$ in (u--y) stays at or above $C_1$ to within about $10\%$. What a cohort buys is speed (f--j), and how much speed a unit of compute buys depends on the roughness of the landscape. On smooth landscapes the returns diminish strongly: at the highest target ($q=0.95$), $256$ agents reduce the latency only $5.4$-fold at $K=4$ ($t_n\propto n^{-0.3}$), while spending $48$ times the compute of a single agent. At $K=64$ the same cohort reduces the latency $40$-fold for $6.3$ times the compute, and at $K=448$ the latency falls as $t_1/n$, a perfect speedup at essentially unchanged computational cost. Lower targets parallelize less: at $K=4$ and $q=0.5$, $256$ agents reduce the latency only $1.5$-fold. Sequential and parallelizable tasks are therefore distinguished by the slope of the latency--compute curve, which is steep on smooth landscapes, where each unit of speedup is expensive, and flat on rugged ones, where speed is nearly free. In \Cref{sec:multi.scaling} we explain the approximate power laws $t_n\propto n^{-\beta}$ and $C_n\propto n^{\alpha}$ from the distribution of the time at which a single agent first reaches the target.

\textbf{Signatures of ergodicity and glass.}\headtab Multiagent NK theory exhibits different behavior depending on the degree of exploration of individual agents. The qualitative picture is as follows. At low temperatures, each agent under-explores and performance (as a function of computational cost) of the multiagent system is improved (compared to a single agent) because additional decoupled agents supply the missing exploration. At larger temperatures the system explores too much and multiagency has little to no effect. The optimal temperature $T^\star(C)$ is right on the boundary between these two regimes. Given how much impact diversity and exploration have on the performance, it is important to introduce observables that diagnose glassy behavior, especially the ones that generalize to code optimization.

Glass and ergodicity are strictly defined in the limit of infinite size and time. In glass physics the glass transition is characterized in terms of replica symmetry breaking \citep{bouchaud1997out}. So what we discuss here are more finite-size and finite-time numerical signatures. Nonetheless, we will find them useful later and they do characterize the spirit of glass physics, yet generalize to code optimization. We emphasize that these observables are inherently multiagent properties.

The ergodic theorem states that all observables are equal to each other in expectation for large values of $n$ and at long times. Best reward is one such observable. So, in the ergodic phase we have at large times
\begin{equation}
    \left\langle \hat R_n(t) \right \rangle \approx \left\langle \hat R(n\cdot t) \right \rangle\quad \text{ for large }t.
\end{equation}
That is, performance of the $n$-agent system coincides with performance of the single agent system at equal (and large) values of compute $C=nt$. In a glassy system this equality is never achieved (or achieved after exponentially long times).

\begin{figure}[t]
    \centering
    \includegraphics[width=\linewidth]{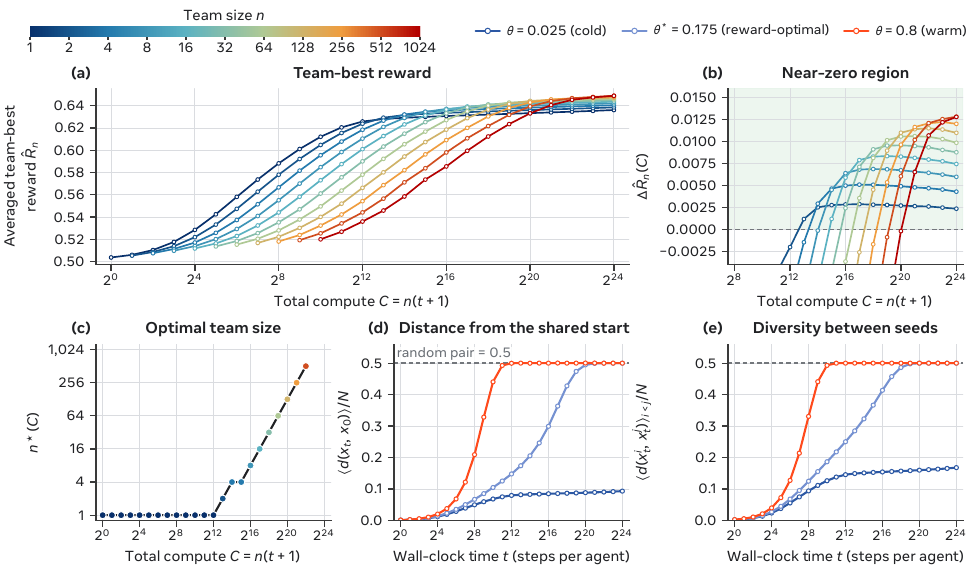}
    \caption{Multiagent dynamics in the $N=512$, $K=64$ NK model at low temperature, $\theta=0.025$. In (a--c) colors denote cohort size $n$. (a) Averaged cohort-best reward $\hat R_n$ versus total compute $C=n(t+1)$. (b) Near-zero region of the equal-compute gap $\Delta\hat R_n(C)=\hat R_n(C)-\hat R_1(C)$. (c) Cohort size $n^\star(C)$ that maximizes mean reward at each compute. (d) Mean Hamming distance from the shared start state, $d(x_t,x_0)/N$, and (e) mean pairwise Hamming distance between walkers at the same time, versus wall-clock time $t$, at $\theta=0.025$ (cold), the reward-optimal $\theta^*=0.175$ and $\theta=0.8$ (warm), colored by temperature as in \Cref{fig:nk-single-agent-overview}; the dashed line marks $0.5$, the distance between unrelated random states. Panels (d, e) average 1024 walkers in each of 16 landscapes; bands (one standard error across landscapes) are thinner than the lines.}
    \label{fig:nk-glassy-multiagent}
\end{figure}

We emphasize that ergodicity of autoresearch is an extremely strong property. If we have a reason to believe that autoresearch dynamics is ergodic then we \emph{do not} expect multiagent system to do better than a single agent after sufficiently long times. If this is indeed the generic situation (and \Cref{fig:nk-multiagent-overview,fig:autoresearch-multiagent-scaling} support that in our limited setting and in NK model) then the main role of multiagency is to \emph{accelerate} the autoresearch, rather than to find solutions that are unavailable to a single agent system. \Cref{fig:nk-glassy-multiagent} shows a concrete low-temperature example where at late times multiagent system outperforms the single agent system precisely because of ergodicity breaking.

\begin{figure*}[t]
    \centering
    \includegraphics[width=\linewidth]{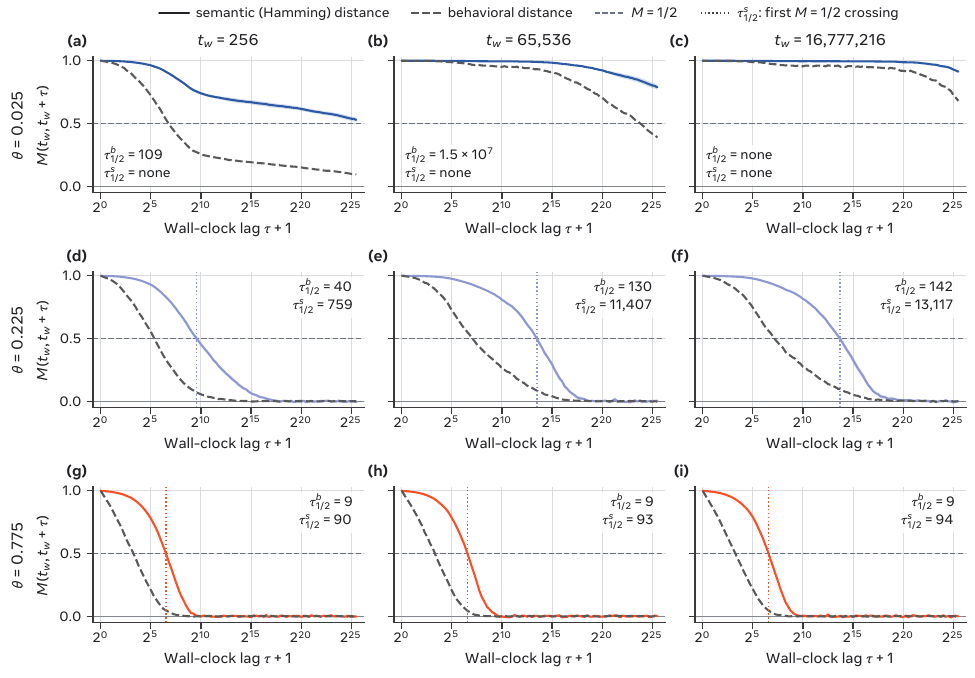}
    \caption{Two-time incumbent memory $M(t_w,t_w+\tau)$ (\Cref{eq:aim}) of the $N=128$, $K=8$ NK model; rows: temperature $\theta$, columns: waiting time $t_w$. Solid: semantic (Hamming) distance, 95\% band over 9 landscapes; dashed gray: behavioral distance (\Cref{eq:behavioral-distance-nk}). Dotted lines and labels: first $M=1/2$ crossing, $\tau^s_{1/2}$ (semantic) and $\tau^b_{1/2}$ (behavioral).}
    \label{fig:nk-incumbent-hamming-aging}
\end{figure*}

\textbf{Aging and memory.}\headtab The main signature of glass is trajectory dependence of the current state. It manifests in two different effects -- \emph{aging} and emergent \emph{memory}. 

Armed with the notion of distance we can compare individual agents to themselves and to each other at different times. In the glass phase agents retain their identity for a long time (memory) and their dynamics slows down with time (aging). To characterize these effects we introduce the following observables standard in the glass physics (but slightly adjusted for autoresearch). First, we define the distance between past and future versions of the same agent
\begin{equation}
    D_{\textrm{self}}(t_w, t_w+t) = \frac{1}{n} \sum_{i=1}^n d\left(x_i(t_w), x_i(t_w + t)\right)\,.
\end{equation}
The quantity $D_{\textrm{self}}(t_w, t_w+t)$ tells us how much each agent's solutions (on average) differ after a time lag $t$ after waiting time $t_w$. We plotted this quantity already, see \Cref{fig:binpacking-semantic-drift}. When $t_w=0$ we measure the distance from the initial solution (that is a random state in NK model case). Furthermore we can use \emph{any} notion of distance.
This alone is not sufficient to define glass, because we need to compare this quantity to how different agents differ from each other. Thus we define
\begin{equation}
    D_{\textrm{cross}}(t_w, t_w+t) = \frac{1}{n(n-1)} \sum_{i\neq j}^n d\left(x_i(t_w), x_j(t_w + t)\right)\,.
\end{equation}
With these two quantities at hand we define the agent-identity memory (AIM)
\begin{equation}
    M(t_w, t_w + t) = \frac{D_{\textrm{cross}}(t_w, t_w+t) - D_{\textrm{self}}(t_w, t_w+t)}{D_{\textrm{cross}}(t_w, t_w+t)}\,.
    \label{eq:aim}
\end{equation}
Since $D_{\textrm{self}}(t_w, t_w)=0$, we have $M(t_w, t_w)=1$ for every $t_w$, and $M\to 0$ when agents forget their identities, i.e., when an agent is no closer to its own past than to the past of other agents. This is a normalized ``program'' autocorrelation function.
Conventionally we define relaxation time $\tau_r$ as the smallest value of $\tau_r$ such that 
\begin{equation}
    M(t_w, t_w + \tau_r) = 2^{-1}\,,
\end{equation}
In ergodic systems, AIM $M(t_w, t_w + t)$ rapidly reaches $0$ and the shape of the curve does not depend on $t_w$ (because the system forgets its past rapidly). Consequently, the relaxation time is independent of $t_w$. In a glassy system we have one of two possibilities. First, if dynamics is really slow $M(t_w, t_w + t)$ never reaches $0$. In this case relaxation time is not defined (or exponentially large). This is \emph{freezing} -- agents have permanent (or exponentially long) memory. If $M(t_w, t_w + t)$ reaches $0$, we check whether relaxation time $\tau_r$ depends on $t_w$. At short waiting times, when agents that started from a shared state are still spreading apart, $D_{\textrm{cross}}(t_w, t_w+t)$ itself grows with $t$ and lowers $M$ in addition to genuine forgetting; in the NK model this makes $\tau_r$ only about twice $t_w$ for $t_w\le16$ at every temperature and shortens it by about a quarter at $t_w=256$, $\theta=0.225$ (see \Cref{fig:nk-incumbent-hamming-aging}).
We find that (at least in the NK model) these behaviors do not depend qualitatively on whether we use semantic or behavioral distance.

\subsection{Multiagent code optimization}
\label{sec:multi.code}

\begin{figure*}[t]
    \centering
    \includegraphics[width=\linewidth,height=0.75\textheight,keepaspectratio]{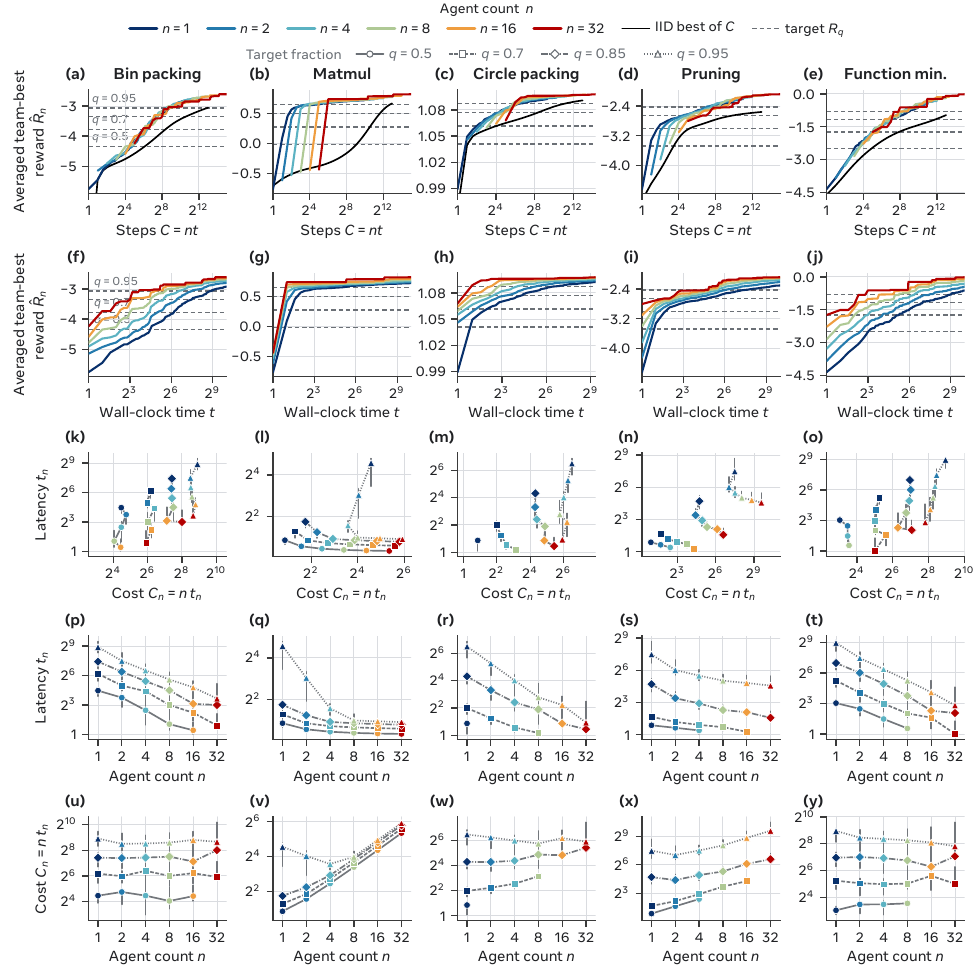}
    \caption{\textit{Multiagent scaling of independent Metropolis agents on autoresearch tasks.} In the format of \Cref{fig:nk-multiagent-overview}: bin packing and function minimization with Muse Spark 1.3 (medium effort), square matrix multiplication and circle packing with GPT-6 Luna (high), and DINOv3 pruning with Muse Spark 1.3 (high). (a--e) Averaged cohort-best reward $\hat R_n$ versus total steps $C=nt$; the solid black curve is the expected best of $C$ Direct IID responses. (f--j) The same reward versus wall-clock time $t$. Dashed lines mark the target rewards $R_q=R_1(1)+q\,[R_1(H)-R_1(1)]$, with $H$ the common horizon. (k--o) Latency $t_n$ versus computational cost $C_n=n\,t_n$, (p--t) latency versus cohort size $n$ and (u--y) computational cost versus $n$. Colors denote $n$ and marker shapes the target fraction $q$. Each curve is maximized over temperature at each $(n,t)$, and error bars in (k--y) are 95\% bootstrap intervals over walkers.}
    \label{fig:autoresearch-multiagent-scaling}
\end{figure*}

We now apply the same analysis to cohorts of independent Metropolis agents on five of the autoresearch tasks of \Cref{sec:ar tasks}, with time measured in steps and the cohort reward again the best reward found by any of its agents.

\textbf{The compute-latency tradeoff.}\headtab \Cref{fig:autoresearch-multiagent-scaling} is the autoresearch analogue of \Cref{fig:nk-multiagent-overview}. At a fixed number of total steps (a--e), larger cohorts lag during the initial rise and their curves then nearly collapse onto the single-agent curve, whereas at fixed wall-clock time (f--j) independent agents consistently raise the reward frontier. The latency--compute plots (k--o) quantify this tradeoff. At the highest target ($q=0.95$), $32$ agents reduce the latency from $480$ to $13$ steps in bin packing ($38$-fold), from $91$ to $2$ in circle packing ($48$-fold) and from $497$ to $7$ in function minimization ($70$-fold), while spending no more total compute than a single agent ($0.84$, $0.67$ and $0.45$ times $C_1$, respectively). Pruning parallelizes much less well: $32$ agents reduce the latency only $7.5$-fold ($179$ to $24$ steps) at $4.3$ times the compute. In matrix multiplication, cohorts of eight or more agents reach even the highest target within about two steps, so the latency is set by the minimum time of a single proposal, and further agents only add computational cost ($2.6$ times $C_1$ at $n=32$).

\begin{figure}[t]
    \centering
    \includegraphics[width=.7\linewidth]{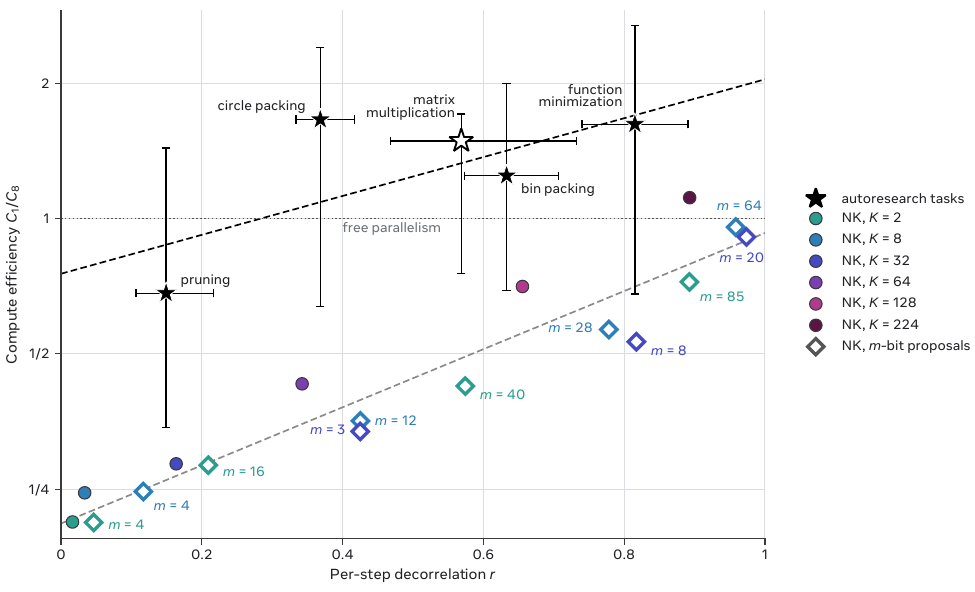}
    \caption{Cohort compute efficiency of eight independent agents, $C_1/C_8$, at the highest target reward of \Cref{fig:autoresearch-multiagent-scaling} ($q=0.95$), against the per-step decorrelation $r$ (\Cref{sec:roughness}). Stars: the autoresearch arms of \Cref{fig:autoresearch-multiagent-scaling}, with $r$ measured over the same horizon at the temperatures selected there, and 95\% bootstrap intervals over walkers. Matrix multiplication's eight-agent cohort reaches the target within two proposals, so it is excluded from the fit. Colored: NK landscapes (\Cref{eq:NK-model}) with temperature optimized at each $(n,t)$ as in \Cref{fig:nk-multiagent-overview} and the $m$-bit flip variant ($m\geq 2$). Dashed lines: least-squares fits of $\log C_1/C_8$ linear in $r$ to the tasks (black) and to the NK points (gray). Dotted: $C_1/C_8=1$.}
    \label{fig:multiagent-efficiency-vs-r}
\end{figure}

In the NK model, extra agents buy latency at little extra compute only when each step discards most of the reward information, that is, when the per-step decorrelation $r$ of \Cref{sec:roughness} is close to one. With single-bit moves this requires $K$ close to $N$ (\Cref{fig:nk-multiagent-overview}). Proposals that flip many bits at once reach the same regime on smooth landscapes: the compute efficiency of NK cohorts follows a single curve in $r$, whatever the combination of $K$ and step size (\Cref{fig:multiagent-efficiency-vs-r}). For the autoresearch tasks we measure $r$ directly from rewards, as one minus the rank correlation between the current program and the proposal made from it (\Cref{app:roughness.estimators}), so no distance between programs is needed. The tasks follow the same trend. To reach the highest target of \Cref{fig:autoresearch-multiagent-scaling}, eight pruning agents ($r\approx0.15$) need $1.5$ times the compute of a single agent, while eight function-minimization agents ($r\approx0.82$) need only $0.6$ times. The dependence on $r$ is similar for the tasks and for NK, but the tasks lie about a factor $3$ higher, and three of the four exceed $C_1/C_8=1$ (within wide intervals\footnote{Error bars in \Cref{fig:multiagent-efficiency-vs-r} are 95\% bootstrap intervals over walkers: we resample the $32$ walkers at each temperature with replacement (walkers rather than steps, since steps within a walker are correlated), recompute the quantity, and take the $2.5$th and $97.5$th percentiles over replicates. For $C_1/C_8$ ($1{,}000$ replicates, as in \Cref{fig:autoresearch-multiagent-scaling}), each replicate re-optimizes the temperature and evaluates $C_1$ and $C_8$ on the same resampled walkers, with the target held fixed. For $r$ ($300$ replicates), the average over temperatures uses fixed weights, the frequencies with which \Cref{fig:autoresearch-multiagent-scaling} selects each temperature for $n\le16$. The intervals therefore reflect only the finite number of walkers, not the choice of model, horizon or target. NK points average $3$ landscapes and $1{,}024$ walkers per temperature and are shown without error bars.}), which NK cohorts reach only near $r\approx0.9$. An efficiency above one requires single runs that differ widely in how long they take, so that the fastest of several agents saves more compute than the extra agents spend (the case $k<1$ of \Cref{sec:multi.scaling}). In bin packing and function minimization about a fifth of single walkers never reach the $q=0.95$ target within the horizon, whereas NK walkers on landscapes with $N=256$ sites progress at similar rates. The per-step decorrelation therefore orders the tasks by how cheaply they parallelize, while the spread of single-run times sets the overall gain. Matrix multiplication (white star) is excluded from this comparison: its eight-agent cohorts reach even the highest target within two proposals, so their computational cost is set by the minimum latency of one proposal rather than by the landscape.

\textbf{Signatures of ergodicity and glass.}\headtab The ergodicity test of \Cref{sec:multi.nk} compares the cohort with a single agent at equal and large compute. In all five tasks the cohort curves in \Cref{fig:autoresearch-multiagent-scaling}(a--e) approach the single-agent curve at large $C$, as expected for ergodic dynamics at the temperatures selected there. Within our horizons, independent agents therefore mainly accelerate autoresearch rather than reach rewards that a single agent cannot.

\begin{figure*}[t]
    \centering
    \includegraphics[width=.8\linewidth]{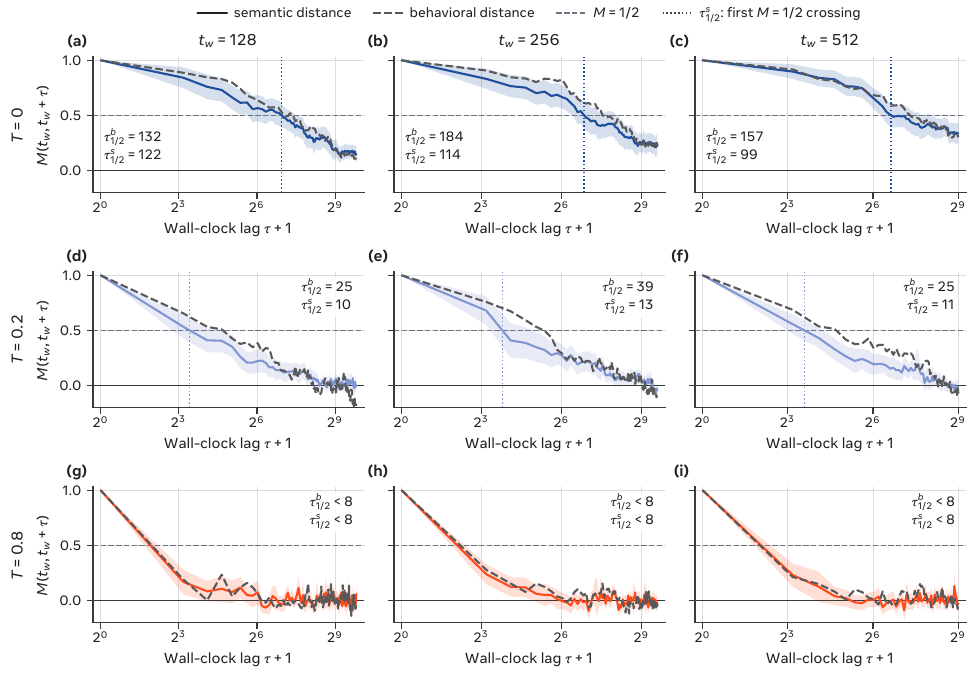}
    \caption{\textit{Two-time memory} $M(t_w,t_w+\tau)$ (\Cref{eq:aim}) of Muse Spark~1.3 (low effort) bin-packing Metropolis walkers. Rows represent temperature $T$ and columns represent waiting time $t_w$. 
    Solid line: semantic distance (\Cref{eq:semantic-distance-normalized}), 95\% band over 32 walkers. Dashed line: behavioral distance (\Cref{eq:behavioral-distance-binpacking}). Dotted lines represent semantic $\tau_{1/2}$.}
    \label{fig:binpack_aim}
\end{figure*}

\begin{figure*}[!tbp]
    \centering
    \includegraphics{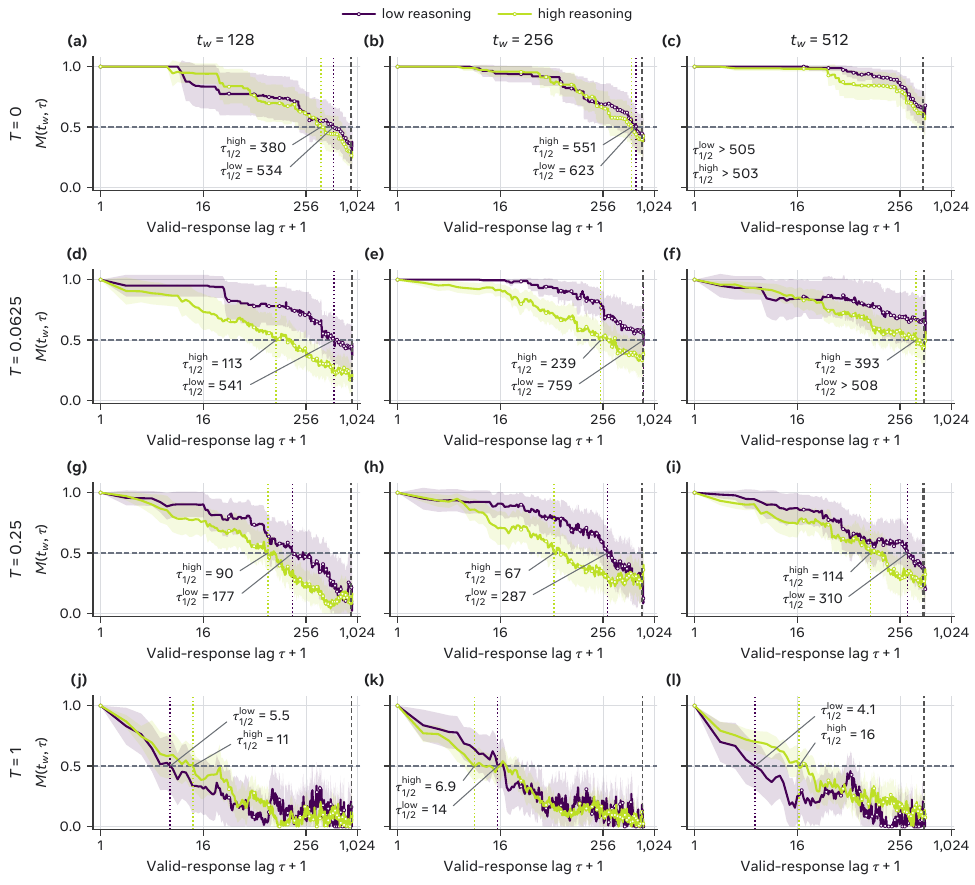}
    \caption{Two-time behavioral memory of GPT-6 Luna DINOv3-pruning Metropolis walkers at low ({dark purple}) and high ({yellow-green}) reasoning effort, versus lag $\tau$ in valid responses. Rows show temperature $T$ and columns waiting time $t_w$. The memory is $M(t_w,\tau)=\max(0,D_\times-D_{\rm self})/D_\times(t_w,t_w)$, with $D_{\rm self}$ the behavioral distance (\Cref{eq:behavioral-distance-pruning}), i.e.\ the fraction of mask elements in which a walker differs from itself $\tau$ steps later and $D_\times$ the same fraction between different walkers. Shading is a pointwise 95\% jackknife band over walkers. Horizontal dashed lines mark $M=1/2$ and colored dotted lines the first crossing $\tau_{1/2}$, given in the panel labels (censored where not reached). Gray dashed lines mark the horizon shared by all 32 walkers.}
    \label{fig:pruning-luna-behavioral-memory}
\end{figure*}

\textbf{Aging and memory.}\headtab \Cref{fig:binpack_aim} shows the two-time memory $M(t_w,t_w+\tau)$ (\Cref{eq:aim}) of bin-packing Metropolis walkers (Muse Spark 1.3, low effort), measured with both the semantic and the behavioral distance. The picture parallels the NK model (\Cref{fig:nk-incumbent-hamming-aging}). At $T=0$, walkers remember their earlier programs for a long time: $M$ falls to $1/2$ only after $\tau_{1/2}\approx100$--$180$ steps and still retains $0.15$--$0.34$ at the end of the horizon. At $T=0.2$ the memory halves within $10$--$40$ steps and is essentially gone after a few hundred, and at $T=0.8$ it halves within the first eight steps. The two distances agree qualitatively. The behavioral $\tau_{1/2}$ is systematically longer (at $T=0.2$, $25$--$39$ steps against $10$--$13$ for the semantic distance), since a walker's choices on the probe states can stay the same while the descriptions of its programs change. Within our horizon the bin-packing walkers show no clear aging: at $T=0$ the semantic $\tau_{1/2}$ does not grow with $t_w$. DINOv3 pruning walkers, for which the behavioral distance is the normalized Hamming distance between pruning masks (\Cref{eq:behavioral-distance-pruning}), show both effects more strongly (\Cref{fig:pruning-luna-behavioral-memory}). Cold walkers keep their memory for hundreds of steps, and at $t_w=512$ often never fall below $M=1/2$ within the horizon. They also forget more slowly the longer they have been running, with $\tau_{1/2}$ growing from $113$ to $393$ steps between $t_w=128$ and $512$ at $T=1/16$ (GPT-6 Luna, high effort), while walkers at $T=1$ forget within $4$--$16$ steps. A walker that remembers its starting point for hundreds of steps explores only a neighborhood of where it started, which is precisely the regime in which independent agents started elsewhere can supply the missing exploration.

\subsection{Scaling laws for multiagent compute and latency}
\label{sec:multi.scaling}

\textbf{Cohort of independent agents.}\headtab
Consider fixing a task (either in the NK model or in autoresearch), a target
reward $R$, and an agent policy (initialization and step rules). Let $F(t;R)$ be the probability that a single agent has reached
$R$ by time $t$. A cohort of $n$ independent agents has not reached $R$ only if
none of its agents has, so the random time $\tau_n$ at which any of its agents
first reaches $R$ obeys
\begin{equation}
 \Pr(\tau_n>t\mid R)=[1-F(t;R)]^n.
 \label{eq:mars-survival}
\end{equation}
The first-hit distribution of a single agent therefore predicts the whole
distribution of $\tau_n$. 
We denote by $t_n(R)=\mathbb E\,\tau_n$ and $C_n(R)$ the expected latency and computational cost to reach $R$ with $n$ agents. We compare a cohort with a single agent
through the {(cohort) compute efficiency} $\mathrm{CE}_n=C_1/C_n$ (larger is better) and the time fraction
$\mathrm{TF}_n=t_n/t_1$ (smaller is better). 

\textbf{Why power laws appear.}\headtab
Following our notation above, because each run
makes different random proposals, the compute $X_1$ needed to reach $R$ varies
between runs. Its average is the single-agent computational cost $C_1(R)=\mathbb E X_1$.
We separately denote by $c_0(R)>0$ the smallest possible computational cost of reaching $R$.

\begin{figure}[t]
 \centering
\includegraphics[width=\linewidth]{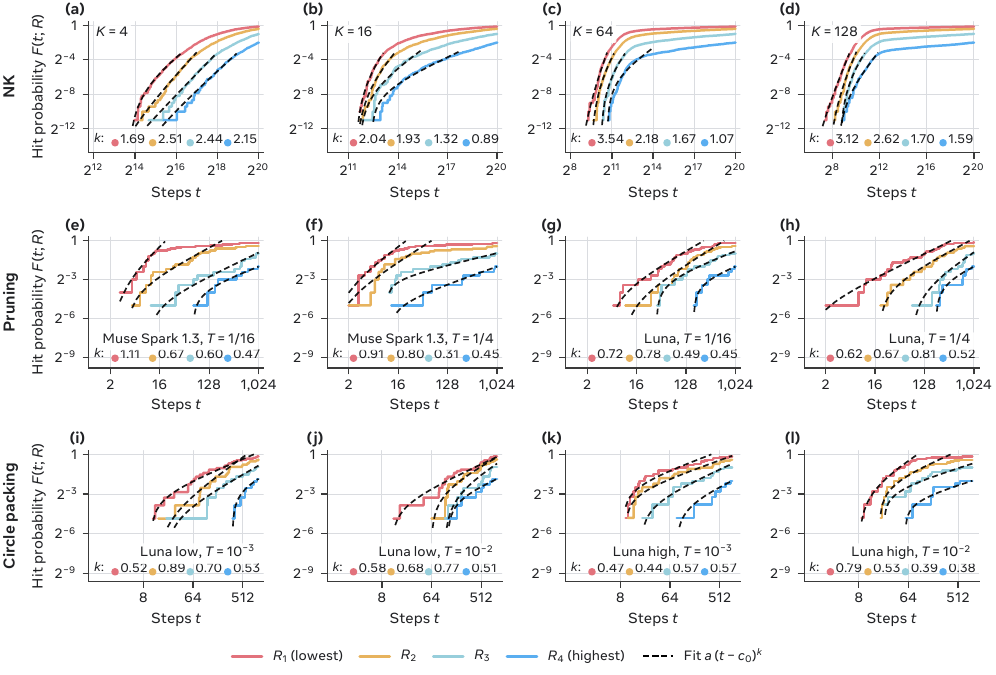}
 \caption{\textit{Verification of the power law  in \eqref{eq:single-agent-assumption}}. Solid: single-agent hit probability $F(t;R)$, the fraction of independent runs that reach target $R$ by step $t$, at four targets from the lowest ($R_1$, red) to the highest ($R_4$, blue). Dashed: fitted $a(t-c_0)^k$, with the fitted $k$ of each target listed in the panel. Plots (a--d) are NK models at the optimal temperature; plots (e--h) are DINOv3 pruning and plots (i--l) are circle packing (max-likelihood fit to the earliest half of the runs).}
 \label{fig:mars-first-hit-powerlaw}
\end{figure}

To predict the fastest run, we model the probability of success close to this
floor. Let's also assume for now (see \Cref{fig:mars-first-hit-powerlaw} and \Cref{app:mars-first-passage}) that the probability of reaching $R$ within a small extra
computational budget $c$ is
\begin{equation}
    p(c)=\Pr(X_1\le c_0+c)\simeq ac^k\land 1,
    \label{eq:single-agent-assumption}
\end{equation}
with some task and agent dependent $a>0$ and $k>0$. The parameters describe the frequency
of unusually fast runs. 
If $X_{\min,n}$ is the smallest
computational cost among $n$ independent runs, all $n$ runs must fail within $c_0+c$ for
their minimum to exceed that computational budget, so
\begin{equation}
 \Pr(X_{\min,n}>c_0+c)=[1-p(c)]^n\simeq e^{-na c^k}.
 \label{eq:mars-lower-tail}
\end{equation}
The cohort has an appreciable chance of success when $np(c)$ is of order one,
which gives a typical extra computational budget $c_n\sim(an)^{-1/k}$. Thus a larger cohort
finds a run closer to the minimum possible computational cost.

The general form $e^{-(x/\lambda)^k}$ ($\lambda=(an)^{-1/k}$) is also referred to as the survival function of
a Weibull distribution: it is the probability that the extra computational cost exceeds
$x$, with $k$ its shape and $\lambda$ its scale (we refer readers to
\citet{rinne2008weibull} for background on the Weibull
distribution, and to \citet{dehaan2006extreme} for the extreme-value theory). 
The rescaled minimum thus approaches a Weibull law as $n$ grows under the assumed behavior near the
floor $c_0$ (this holds true for small $x$ even if single-agent is not Weibull). 
At a constant
compute rate, the smaller extra computational budget shortens latency for multiagents, but the cohort
still pays the floor for every agent.

\begin{figure}[t]
 \centering
 \includegraphics[width=\linewidth]{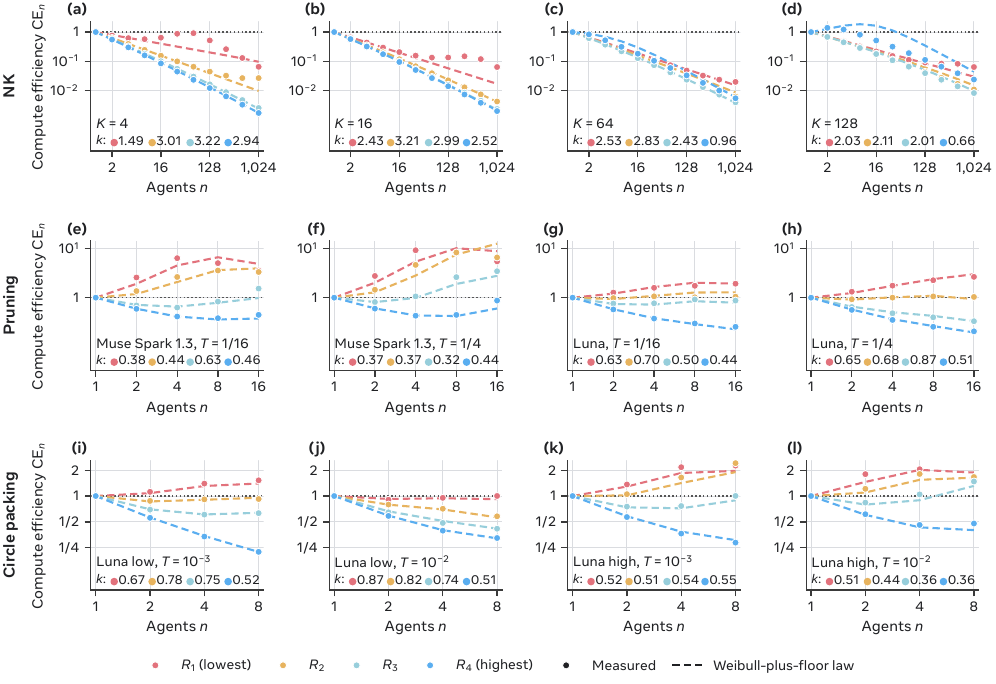}
 \caption{Cohort compute efficiency $\mathrm{CE}_n=C_1/C_n$ from \eqref{eq:mars-floor-model} on the NK model and on autoresearch tasks (pruning and circle packing), for the settings and targets of \Cref{fig:mars-first-hit-powerlaw}, with one step per agent per unit time. Markers are measured from the recorded single-agent runs (mean of the earliest hit among $n$ runs) and dashed is the Weibull-plus-floor law fitted by max likelihood to all single-agent first-hit times, with the fitted shape $k$ of each target listed in the panel. These $k$, as fitted, do not necessarily numerically agree with \Cref{fig:mars-first-hit-powerlaw} due to different fitting horizons and finite-$n$ effects.}
 \label{fig:mars-floor-model-ce}
\end{figure}

Approximately, we write the compute a single agent needs to reach $R$ explicitly
as $X_1=c_0(1+rW_k)$, where $W_k$ is a Weibull random variable scaled to $\mathbb E W_k=1$. The mean excess in units of the floor is
$r=(C_1-c_0)/c_0$, so the average single-agent computational cost is $C_1=c_0(1+r)$.
For this explicit distribution, the mean of the smallest of $n$ copies of
$W_k$ is $n^{-1/k}$.
With a constant per-agent compute rate $c$, eventual success and no additional
overhead from parallel execution, the expected total cohort computational cost and latency are
\begin{equation}
 C_n=nc_0\bigl(1+rn^{-1/k}\bigr),
 \qquad
 t_n=\frac{c_0}{c}\bigl(1+rn^{-1/k}\bigr).
 \label{eq:mars-floor-model}
\end{equation} 
While
the excess dominates the floor, $1\ll n\ll r^k$, computational cost and latency are power
laws, 
$$C_n\propto n^{\alpha},\quad t_n\propto n^{-\beta}$$ with $\alpha=1-1/k$
and $\beta=1/k$. At larger $n$, the floor dominates the final computational cost, so latency approaches
$c_0/c$ while computational cost grows in proportion to $n$ (measured as $\mathrm{CE}_n$ in \Cref{fig:mars-floor-model-ce}).

As an important remark, we note that this power law focuses on large $n$. In such cases $c$ need not be large: we only need $p(c)\in\Omega(n^{-1})$ for a large cohort to succeed with high probability. Therefore, although \eqref{eq:single-agent-assumption} does not hold unconditionally on the NK model, the fit up until $F=0.1$ is remarkably faithful, which suffices to support our analysis afterwards.

\textbf{The shape $k$ and compute gains.}\headtab
The shape $k$ measures how much probability lies near the fastest successful
runs. A smaller $k$ means a wider distribution and a
larger gain from taking the fastest of several runs. 
It critically depends on the hill-climbing agent policy and should not be confused
with the NK parameter $K$. See also Appendix~\ref{app:mars-first-passage} for a more detailed exposition on the NK model example and its limits.

For $k<1$ there is a range of $n$ in which the fastest agent improves quickly
enough to pay for all $n$ agents, so $\mathrm{CE}_n$ can exceed one relative to
the same single agent. However, this does not immediately conclude an advantage over the \textit{best} single agent, 
as optimization of the single agent step policies should be allowed for a fair comparison. In our NK models, we do see that an optimally tuned single agent is at least as compute-efficient as a cohort.

\section{Conclusion}
\label{sec:conclusions}
\textbf{Summary and discussion.}\headtab In this work we introduced (some) of the critical components for developing science of autonomous research and discovery. We quantitatively defined and measured (i) continual learning, (ii) idea diversity and (iii) multiagent time-compute tradeoff in long autoresearch runs. In this first installment, we focused on two complementary thrusts: toy model that can be analyzed numerically and analytically and real LLMs hill-climbing real tasks controlled by Metropolis harness -- a simple harness with a single temperature hyperparameter that controls exploration/exploitation tradeoff. Our main observation and advice for practitioners running multiagent autoresearch are presented in \Cref{sec:intro}.

We highlight two observations that we believe warrant further careful investigation by the community. First, a single agent working on a research task sequentially seems to be very compute efficient. In the toy model it dominates every other strategy we tried once Metropolis temperature (\emph{i.e.} exploration/exploitation tradeoff) is optimized. In actual autoresearch tasks it is often more compute efficient than a cohort, except a few cases where the agent anchors to the current idea very heavily and does not explore enough. We were able to reproduce this scenario in our model. Second, performance of MARS with a fixed harness depends quite substantially on the nature of the task and tools that an agent has available. This implies that harness almost certainly has to be learnt during the task.

The sequel will focus on the complementary direction: science of MARS scaling on difficult tasks with more standard evaluation harnesses modified for multiagency and for iterative nature of research tasks.

\textbf{Open questions.}\headtab
This work represents a first step towards developing a general scientific framework for scaling multiagent autonomous research systems. Many important questions remain unanswered, and in the following we list a few that we aim to address in future work: 
\begin{itemize}
    \item {\it What is the best way of characterizing the roughness of the reward landscape?} The roughness of the reward landscape determines the extent to which autoresearch problems can be accelerated by multiagent teams, and fixes how compute should be proportioned among agents to make optimal progress on autoresearch tasks (see \Cref{fig:overview-schematic}). It is therefore important to develop compute-efficient tools for experimentally characterizing the roughness of autoresearch reward landscapes. The methods introduced in this work (computing reward correlations using various samplers and distance measures) are a start, but are subject to the limitations discussed in \Cref{sec:roughness}, and how exactly to use or refine them to optimally allocate resources between members of multiagent teams remains to be seen. We expect that eventually a team of agents will use these ideas to decide how to allocate its own computational budget.
    
    \item {\it What general principles exist for designing multiagent communication protocols?} There are many works in the literature concerned with the design of inter-agent communication protocols that efficiently navigate the exploration/exploitation tradeoff (see e.g. \cite{park2026scaling, du2023debate, zhang2025gdesigner}). Since hard-coding such protocols inevitably introduces some form of inductive bias, it is natural to instead learn the optimal protocol from scratch, and indeed just such a study was recently performed in \cite{jha2026s3}.
    However, 
    it is perhaps unclear whether \emph{any} structured strategy can substantially beat unstructured sampling in the regime we care about most, where hill-climbing has become slow and improvements have become sparse. There, the sparseness of reward signals means that any strategy-selection mechanism  acts essentially on noise, while still paying its overhead in compute and its risk of aging. Weakly structured approaches, such as IID queries or the Metropolis harness introduced here, may become asymptotically optimal, consistent with related observations in the literature \citep{gupta2026automated,dong2026independentsamplingoutperformsagentic}. In the future, it will be important to definitively resolve this question. One may argue that eventually MARS will learn to decide how to allocate its own resources efficiently. While we believe that this is going to happen in the near future, it is still important to have concrete baselines to judge how effective MARS self-governance is.
    
    \item {\it Which problems are suitable benchmarks for multiagent autoresearch?} Autoresearch does not yet have a widely adopted benchmark set, partly because the quantity of interest is quite non-trivial\footnote{In fact, the main motivation for the present work was the confusion about what to measure and how to A/B test autoresearch systems.}. Standard agent benchmarks \citep{chan2024mlebench,wijk2024rebench,imajuku2025alebench,bytedance2026edgebench,lyu2026mlsbench} summarize performance by a single number, such as a pass rate or the best reward within a fixed computational budget. In some cases \citep{openai2024learning,openai2025o3} the performance is plotted as a function of compute and/or latency. In autoresearch what matters is how \emph{quickly} performance \emph{improves} when the agent receives feedback from the task/evaluator: the full reward-vs-compute curve $\hat R(C)$, compared with IID agents and with $n$ independent agents at matched compute (as a score taken at one computational budget can rank harnesses differently from a score taken at another \citep{gupta2026automated,oved2026evolution}).
    \item {\it Computational cost model.} In this work we focused on the regime where each evaluation is basically free and very fast, with all of computational cost coming from inference tokens. In the opposite limit we can consider a case where verification cost is the dominant scale and inference is relatively cheap. In a general scientific application it is likely that both types of computational costs will compete with each other and with external time pressure. Thus MARS performance has to be resolved by constraints coming from (i) inference cost, (ii) verification/evaluation cost and (iii) wall-clock time. The strategy that MARS adopts (even when the task/model/harness are all fixed!) has to depend on these computational and time budgets. Careful design of a benchmark that places these computational costs at the center is critically important to measure progress.

\end{itemize}

Science of multiagent autonomous research systems is in its very early stages and will become increasingly critical once long-horizon tasks' computational costs start to approach (and, inevitably, exceed) the computational cost scales of pre-training.
Future parts of this series will aim to tackle these open questions and further advance the science of multiagent autonomous research systems.

\label{sec:conclusion}

\bibliographystyle{plainnat}
\bibliography{references}

\begin{thebibliography}{125}
\providecommand{\natexlab}[1]{#1}
\providecommand{\url}[1]{\texttt{#1}}
\expandafter\ifx\csname urlstyle\endcsname\relax
  \providecommand{\doi}[1]{doi: #1}\else
  \providecommand{\doi}{doi: \begingroup \urlstyle{rm}\Url}\fi

\bibitem[{Anthropic}(2025)]{anthropic2025claudecode}
{Anthropic}.
\newblock {Claude Code}.
\newblock \url{https://docs.anthropic.com/en/docs/claude-code}, 2025.

\bibitem[{Anthropic}(2026{\natexlab{a}})]{anthropic2026selfimprovement}
{Anthropic}.
\newblock When {AI} builds itself, 2026{\natexlab{a}}.
\newblock \url{https://www.anthropic.com/institute/recursive-self-improvement}.

\bibitem[{Anthropic}(2026{\natexlab{b}})]{anthropic2026threesat}
{Anthropic}.
\newblock A $2^{o(n)}$ time algorithm for 3-{SAT}, 2026{\natexlab{b}}.
\newblock \url{https://hexagonmath.org/2610.00577v1}.
\newblock Hexagon preprint 2610.00577v1, October 27, 2026.

\bibitem[Baity-Jesi et~al.(2018)Baity-Jesi, Biroli, and
  Cammarota]{baityjesi2018activated}
Marco Baity-Jesi, Giulio Biroli, and Chiara Cammarota.
\newblock Activated aging dynamics and effective trap model description in the
  random energy model.
\newblock \emph{Journal of Statistical Mechanics: Theory and Experiment},
  2018:\penalty0 013301, 2018.
\newblock \doi{10.1088/1742-5468/aa9f43}.

\bibitem[Beck et~al.(2026)Beck, Ogren, and Kobren]{beck2026hill}
Jacob Beck, Philip~V. Ogren, and Ari Kobren.
\newblock Hill sampling for test-time scaling: A simple and better alternative
  to repeated sampling, evolution, and training, 2026.
\newblock \url{https://arxiv.org/abs/2609.25510}.

\bibitem[Bernstein et~al.(2018)Bernstein, Shore, and
  Lazer]{bernstein2018intermittent}
Ethan Bernstein, Jesse Shore, and David Lazer.
\newblock How intermittent breaks in interaction improve collective
  intelligence.
\newblock \emph{Proceedings of the National Academy of Sciences}, 115\penalty0
  (35):\penalty0 8734--8739, 2018.
\newblock \doi{10.1073/pnas.1802407115}.

\bibitem[Bouchaud(1992)]{bouchaud1992weak}
Jean-Philippe Bouchaud.
\newblock Weak ergodicity breaking and aging in disordered systems.
\newblock \emph{Journal de Physique I}, 2\penalty0 (9):\penalty0 1705--1713,
  1992.
\newblock \doi{10.1051/jp1:1992238}.

\bibitem[Bouchaud et~al.(1997)Bouchaud, Cugliandolo, Kurchan, and
  M{\'e}zard]{bouchaud1997out}
Jean-Philippe Bouchaud, Leticia~F. Cugliandolo, Jorge Kurchan, and Marc
  M{\'e}zard.
\newblock Out of equilibrium dynamics in spin-glasses and other glassy systems,
  1997.
\newblock \url{https://arxiv.org/abs/cond-mat/9702070}.
\newblock In \emph{Spin Glasses and Random Fields}, A. P. Young (ed.), World
  Scientific.

\bibitem[Brockwell(2006)]{brockwell2006parallel}
Anthony~E. Brockwell.
\newblock Parallel {M}arkov chain {M}onte {C}arlo simulation by pre-fetching.
\newblock \emph{Journal of Computational and Graphical Statistics}, 15\penalty0
  (1):\penalty0 246--261, 2006.
\newblock \doi{10.1198/106186006X100579}.

\bibitem[Brown et~al.(2024)Brown, Juravsky, Ehrlich, Clark, Le, R{\'e}, and
  Mirhoseini]{brown2024large}
Bradley Brown, Jordan Juravsky, Ryan Ehrlich, Ronald Clark, Quoc~V. Le,
  Christopher R{\'e}, and Azalia Mirhoseini.
\newblock Large language monkeys: Scaling inference compute with repeated
  sampling, 2024.
\newblock \url{https://arxiv.org/abs/2407.21787}.

\bibitem[Bubeck et~al.(2025)Bubeck, Coester, Eldan, Gowers, Lee, Lupsasca,
  Sawhney, Scherrer, Sellke, Spears, Unutmaz, Weil, Yin, and
  Zhivotovskiy]{bubeck2025earlyscience}
S{\'e}bastien Bubeck, Christian Coester, Ronen Eldan, Timothy Gowers, Yin~Tat
  Lee, Alexandru Lupsasca, Mehtaab Sawhney, Robert Scherrer, Mark Sellke,
  Brian~K. Spears, Derya Unutmaz, Kevin Weil, Steven Yin, and Nikita
  Zhivotovskiy.
\newblock Early science acceleration experiments with {GPT}-5, 2025.
\newblock \url{https://arxiv.org/abs/2511.16072}.

\bibitem[{ByteDance Seed}(2026)]{bytedance2026edgebench}
{ByteDance Seed}.
\newblock {EdgeBench}: Unveiling scaling laws of learning from real-world
  environments, 2026.
\newblock \url{https://arxiv.org/abs/2607.05155}.

\bibitem[Cai et~al.(2026)Cai, Ziakas, Kontonis, Pearce, Sen, Krishnamurthy,
  Garg, and Papailiopoulos]{cai2026fork}
Ziyang Cai, Christos Ziakas, Vasilis Kontonis, Tim Pearce, Siddhartha Sen,
  Akshay Krishnamurthy, Shivam Garg, and Dimitris Papailiopoulos.
\newblock Fork-and-flush: Escaping idea basins in autoresearch agents, 2026.
\newblock \url{https://arxiv.org/abs/2610.07447}.

\bibitem[Cao et~al.(2026)Cao, Mao, Gonzalez, and Stoica]{cao2026k}
Shiyi Cao, Ziming Mao, Joseph~E Gonzalez, and Ion Stoica.
\newblock {K-Search: LLM kernel generation via co-evolving intrinsic world
  model}.
\newblock \emph{arXiv preprint arXiv:2602.19128}, 2026.

\bibitem[Castillo et~al.(2008)Castillo, Kampas, and
  Pint{\'e}r]{castillo2008solving}
Ignacio Castillo, Frank~J. Kampas, and J{\'a}nos~D. Pint{\'e}r.
\newblock {Solving Circle Packing Problems by Global Optimization: Numerical
  Results and Industrial Applications}.
\newblock \emph{European Journal of Operational Research}, 191\penalty0
  (3):\penalty0 786--802, 2008.
\newblock \doi{10.1016/j.ejor.2007.01.054}.

\bibitem[Cemri et~al.(2025)Cemri, Pan, Yang, Agrawal, Chopra, Tiwari, Keutzer,
  Parameswaran, Klein, Ramchandran, Zaharia, Gonzalez, and
  Stoica]{cemri2025multiagent}
Mert Cemri, Melissa~Z. Pan, Shuyi Yang, Lakshya~A. Agrawal, Bhavya Chopra,
  Rishabh Tiwari, Kurt Keutzer, Aditya Parameswaran, Dan Klein, Kannan
  Ramchandran, Matei Zaharia, Joseph~E. Gonzalez, and Ion Stoica.
\newblock {Why Do Multi-Agent LLM Systems Fail?}, 2025.
\newblock \url{https://arxiv.org/abs/2503.13657}.

\bibitem[Cemri et~al.(2026)Cemri, Agrawal, Gupta, Liu, Cheng, Mang, Naren,
  Erdogan, Sen, Zaharia, et~al.]{cemri2026adaevolve}
Mert Cemri, Shubham Agrawal, Akshat Gupta, Shu Liu, Audrey Cheng, Qiuyang Mang,
  Ashwin Naren, Lutfi~Eren Erdogan, Koushik Sen, Matei Zaharia, et~al.
\newblock {AdaEvolve: Adaptive LLM-driven zeroth-order optimization}.
\newblock \emph{arXiv preprint arXiv:2602.20133}, 2026.

\bibitem[Chan et~al.(2025)Chan, Chowdhury, Jaffe, Aung, Sherburn, Mays,
  Starace, Liu, Maksin, Patwardhan, Weng, and M{\k{a}}dry]{chan2024mlebench}
Jun~Shern Chan, Neil Chowdhury, Oliver Jaffe, James Aung, Dane Sherburn, Evan
  Mays, Giulio Starace, Kevin Liu, Leon Maksin, Tejal Patwardhan, Lilian Weng,
  and Aleksander M{\k{a}}dry.
\newblock {MLE}-bench: Evaluating machine learning agents on machine learning
  engineering.
\newblock In \emph{International Conference on Learning Representations}, 2025.
\newblock \url{https://arxiv.org/abs/2410.07095}.

\bibitem[Chen et~al.(2026{\natexlab{a}})Chen, Dalvi~Mishra, Nam, Meng, Pfister,
  and Yoon]{chen2026mars}
Jiefeng Chen, Bhavana Dalvi~Mishra, Jaehyun Nam, Rui Meng, Tomas Pfister, and
  Jinsung Yoon.
\newblock {MARS}: Modular agent with reflective search for automated {AI}
  research.
\newblock In \emph{International Conference on Machine Learning (ICML)},
  2026{\natexlab{a}}.
\newblock \url{https://arxiv.org/abs/2602.02660}.

\bibitem[Chen et~al.(2026{\natexlab{b}})Chen, Tong, Yang, He, Zhang, Zou, Wang,
  and He]{chen2026diversity}
Nuo Chen, Yicheng Tong, Yuzhe Yang, Yufei He, Xueyi Zhang, Qingyun Zou, Qian
  Wang, and Bingsheng He.
\newblock Diversity collapse in multi-agent {LLM} systems: Structural coupling
  and collective failure in open-ended idea generation.
\newblock In \emph{Findings of the Association for Computational Linguistics
  (ACL)}, 2026{\natexlab{b}}.

\bibitem[Choi et~al.(2025)Choi, Zhu, and Li]{choi2025debate}
Hyeong~Kyu Choi, Xiaojin Zhu, and Sharon Li.
\newblock Debate or vote: Which yields better decisions in multi-agent large
  language models?
\newblock In \emph{Advances in Neural Information Processing Systems
  (NeurIPS)}, 2025.
\newblock \url{https://arxiv.org/abs/2508.17536}.

\bibitem[Coffman et~al.(1996)Coffman, Garey, and
  Johnson]{coffman1996approximation}
E.~G. Coffman, Jr., M.~R. Garey, and D.~S. Johnson.
\newblock {Approximation Algorithms for Bin Packing: A Survey}.
\newblock In Dorit~S. Hochbaum, editor, \emph{{Approximation Algorithms for
  {NP}-Hard Problems}}, pages 46--93. PWS Publishing, 1996.

\bibitem[Cohen-Addad et~al.(2026)]{cohen-addad2026physics}
Vincent Cohen-Addad et~al.
\newblock Solving an open problem in theoretical physics using {AI}-assisted
  discovery, 2026.
\newblock \url{https://arxiv.org/abs/2603.04735}.

\bibitem[de~Haan and Ferreira(2006)]{dehaan2006extreme}
Laurens de~Haan and Ana Ferreira.
\newblock \emph{Extreme Value Theory: An Introduction}.
\newblock Springer Series in Operations Research and Financial Engineering.
  Springer, New York, 2006.
\newblock \doi{10.1007/0-387-34471-3}.

\bibitem[Derrida(1980)]{derrida1980random}
Bernard Derrida.
\newblock Random-energy model: Limit of a family of disordered models.
\newblock \emph{Physical Review Letters}, 45\penalty0 (2):\penalty0 79--82,
  1980.
\newblock \doi{10.1103/PhysRevLett.45.79}.

\bibitem[Derrida(1981)]{derrida1981random}
Bernard Derrida.
\newblock Random-energy model: An exactly solvable model of disordered systems.
\newblock \emph{Physical Review B}, 24\penalty0 (5):\penalty0 2613--2626, 1981.
\newblock \doi{10.1103/PhysRevB.24.2613}.

\bibitem[Dong and Shigida(2026)]{dong2026independentsamplingoutperformsagentic}
Yihe Dong and Boris Shigida.
\newblock When independent sampling outperforms agentic reasoning, 2026.
\newblock \url{https://arxiv.org/abs/2605.08478}.

\bibitem[Du et~al.(2023)Du, Li, Torralba, Tenenbaum, and
  Mordatch]{du2023debate}
Yilun Du, Shuang Li, Antonio Torralba, Joshua~B. Tenenbaum, and Igor Mordatch.
\newblock Improving factuality and reasoning in language models through
  multiagent debate.
\newblock \emph{arXiv preprint arXiv:2305.14325}, 2023.

\bibitem[Fang et~al.(2010)Fang, Lee, and Schilling]{fang2010balancing}
Christina Fang, Jeho Lee, and Melissa~A. Schilling.
\newblock Balancing exploration and exploitation through structural design: The
  isolation of subgroups and organizational learning.
\newblock \emph{Organization Science}, 21\penalty0 (3):\penalty0 625--642,
  2010.
\newblock \doi{10.1287/orsc.1090.0468}.

\bibitem[Fawzi et~al.(2022)Fawzi, Balog, Huang, Hubert, Romera-Paredes,
  Barekatain, Novikov, Ruiz, Schrittwieser, Swirszcz, Silver, Hassabis, and
  Kohli]{fawzi2022discovering}
Alhussein Fawzi, Matej Balog, Aja Huang, Thomas Hubert, Bernardino
  Romera-Paredes, Mohammadamin Barekatain, Alexander Novikov, Francisco J.~R.
  Ruiz, Julian Schrittwieser, Grzegorz Swirszcz, David Silver, Demis Hassabis,
  and Pushmeet Kohli.
\newblock {Discovering Faster Matrix Multiplication Algorithms with
  Reinforcement Learning}.
\newblock \emph{Nature}, 610:\penalty0 47--53, 2022.
\newblock \doi{10.1038/s41586-022-05172-4}.

\bibitem[Feller(1971)]{feller1971introduction}
William Feller.
\newblock \emph{An Introduction to Probability Theory and Its Applications},
  volume~II.
\newblock Wiley, New York, 2nd edition, 1971.

\bibitem[Feng et~al.(2025)Feng, Sun, Li, Talwalkar, and
  Yang]{feng2025frontierco}
Shengyu Feng, Weiwei Sun, Shanda Li, Ameet Talwalkar, and Yiming Yang.
\newblock {FrontierCO}: Real-world and large-scale evaluation of machine
  learning solvers for combinatorial optimization, 2025.
\newblock \url{https://arxiv.org/abs/2505.16952}.

\bibitem[Fontana et~al.(1993)Fontana, Stadler, Bornberg-Bauer, Griesmacher,
  Hofacker, Tacker, Tarazona, Weinberger, and Schuster]{fontana1993rna}
Walter Fontana, Peter~F. Stadler, Erich~G. Bornberg-Bauer, Thomas Griesmacher,
  Ivo~L. Hofacker, Manfred Tacker, Pedro Tarazona, Edward~D. Weinberger, and
  Peter Schuster.
\newblock {RNA} folding and combinatory landscapes.
\newblock \emph{Physical Review E}, 47\penalty0 (3):\penalty0 2083--2099, 1993.
\newblock \doi{10.1103/PhysRevE.47.2083}.

\bibitem[Gideoni et~al.(2026)Gideoni, Risi, and Gal]{gideoni2026simple}
Yonatan Gideoni, Sebastian Risi, and Yarin Gal.
\newblock Simple baselines are competitive with code evolution.
\newblock \emph{arXiv preprint arXiv:2602.16805}, 2026.

\bibitem[Gupta et~al.(2026)Gupta, Lei, Lu, Anumanchipalli, and
  Choshen]{gupta2026automated}
Akshat Gupta, Jermaine Lei, Alexander Lu, Gopala Anumanchipalli, and Leshem
  Choshen.
\newblock Automated discovery has no universally superior harness, 2026.
\newblock \url{https://arxiv.org/abs/2607.18235}.

\bibitem[Hastings(1970)]{hastings1970monte}
W.~K. Hastings.
\newblock {Monte {Carlo} Sampling Methods Using {Markov} Chains and Their
  Applications}.
\newblock \emph{Biometrika}, 57\penalty0 (1):\penalty0 97--109, 1970.
\newblock \doi{10.1093/biomet/57.1.97}.

\bibitem[Hong et~al.(2024)Hong, Zhuge, Chen, Zheng, Cheng, Zhang, Wang, Wang,
  Yau, Lin, Zhou, Ran, Xiao, Wu, and Schmidhuber]{hong2024metagpt}
Sirui Hong, Mingchen Zhuge, Jonathan Chen, Xiawu Zheng, Yuheng Cheng, Ceyao
  Zhang, Jinlin Wang, Zili Wang, Steven Ka~Shing Yau, Zijuan Lin, Liyang Zhou,
  Chenyu Ran, Lingfeng Xiao, Chenglin Wu, and J{\"u}rgen Schmidhuber.
\newblock {MetaGPT: Meta Programming for A Multi-Agent Collaborative
  Framework}.
\newblock In \emph{{The Twelfth International Conference on Learning
  Representations}}, 2024.

\bibitem[Hu and Zhang(2026)]{hu2026partition}
Qinglong Hu and Qingfu Zhang.
\newblock Partition to evolve: Niching-enhanced evolution with {LLMs} for
  automated algorithm discovery.
\newblock \emph{Advances in Neural Information Processing Systems},
  38:\penalty0 154771--154817, 2026.

\bibitem[Hukushima and Nemoto(1996)]{hukushima1996exchange}
Koji Hukushima and Koji Nemoto.
\newblock Exchange {M}onte {C}arlo method and application to spin glass
  simulations.
\newblock \emph{Journal of the Physical Society of Japan}, 65\penalty0
  (6):\penalty0 1604--1608, 1996.
\newblock \doi{10.1143/JPSJ.65.1604}.

\bibitem[Imajuku et~al.(2025)Imajuku, Horie, Iwata, Aoki, Takahashi, and
  Akiba]{imajuku2025alebench}
Yuki Imajuku, Kohki Horie, Yoichi Iwata, Kensho Aoki, Naohiro Takahashi, and
  Takuya Akiba.
\newblock {ALE}-bench: A benchmark for long-horizon objective-driven algorithm
  engineering.
\newblock In \emph{Advances in Neural Information Processing Systems, Datasets
  and Benchmarks Track}, 2025.
\newblock \url{https://arxiv.org/abs/2506.09050}.

\bibitem[Inoue et~al.(2025)Inoue, Misaki, Imajuku, Kuroki, Nakamura, and
  Akiba]{inoue2025wider}
Yuichi Inoue, Kou Misaki, Yuki Imajuku, So~Kuroki, Taishi Nakamura, and Takuya
  Akiba.
\newblock {Wider or deeper? Scaling LLM inference-time compute with adaptive
  branching tree search}.
\newblock \emph{arXiv preprint arXiv:2503.04412}, 2025.

\bibitem[Jha et~al.(2026)Jha, Faria, Li, Geng, Brahman, Smith, Tsvetkov,
  Kleiman-Weiner, and Jaques]{jha2026s3}
Kunal Jha, Gon{\c{c}}alo Faria, Shuyue~Stella Li, Scott Geng, Faeze Brahman,
  Noah~A. Smith, Yulia Tsvetkov, Max Kleiman-Weiner, and Natasha Jaques.
\newblock s$^3$: Simple scaling of swarms via cooperative multi-agent {RL}.
\newblock \emph{Preprint}, 2026.
\newblock \url{https://scalingswarms.com}.

\bibitem[Jiang et~al.(2025{\natexlab{a}})Jiang, Chai, Li, Liu, Fok, Dziri,
  Tsvetkov, Sap, et~al.]{jiang2025artificial}
Liwei Jiang, Yuanjun Chai, Margaret Li, Mickel Liu, Raymond Fok, Nouha Dziri,
  Yulia Tsvetkov, Maarten Sap, et~al.
\newblock Artificial hivemind: The open-ended homogeneity of language models
  (and beyond).
\newblock In \emph{Advances in Neural Information Processing Systems (NeurIPS),
  Datasets and Benchmarks Track}, 2025{\natexlab{a}}.
\newblock \url{https://arxiv.org/abs/2510.22954}.

\bibitem[Jiang et~al.(2025{\natexlab{b}})Jiang, Schmidt, Srikanth, Xu, Kaplan,
  Jacenko, and Wu]{jiang2025aide}
Zhengyao Jiang, Dominik Schmidt, Dhruv Srikanth, Dixing Xu, Ian Kaplan, Deniss
  Jacenko, and Yuxiang Wu.
\newblock {AIDE}: {AI}-driven exploration in the space of code,
  2025{\natexlab{b}}.
\newblock \url{https://arxiv.org/abs/2502.13138}.

\bibitem[Karpathy(2026)]{karpathy2026autoresearch}
Andrej Karpathy.
\newblock autoresearch: {AI} agents running research on single-{GPU} nanochat
  training automatically.
\newblock GitHub repository, 2026.
\newblock \url{https://github.com/karpathy/autoresearch}.
\newblock Accessed 2026-10-27.

\bibitem[Kauffman(1993)]{kauffman1993origins}
Stuart~A. Kauffman.
\newblock \emph{{The Origins of Order: Self-Organization and Selection in
  Evolution}}.
\newblock Oxford University Press, 1993.

\bibitem[Kauffman and Levin(1987)]{kauffman1987adaptive}
Stuart~A. Kauffman and Simon Levin.
\newblock Towards a general theory of adaptive walks on rugged landscapes.
\newblock \emph{Journal of Theoretical Biology}, 128\penalty0 (1):\penalty0
  11--45, 1987.
\newblock \url{https://pubmed.ncbi.nlm.nih.gov/3431131/}.

\bibitem[Kauffman and Weinberger(1989)]{kauffman1989nk}
Stuart~A. Kauffman and Edward~D. Weinberger.
\newblock The {NK} model of rugged fitness landscapes and its application to
  maturation of the immune response.
\newblock \emph{Journal of Theoretical Biology}, 141\penalty0 (2):\penalty0
  211--245, 1989.
\newblock \url{https://pubmed.ncbi.nlm.nih.gov/2632988/}.

\bibitem[Kim et~al.(2026)Kim, Gu, Park, Park, Schmidgall, Heydari, Yan, Zhang,
  Zhuang, Liu, et~al.]{kim2026capable}
Yubin Kim, Ken Gu, Chanwoo Park, Chunjong Park, Samuel Schmidgall, A.~Ali
  Heydari, Yao Yan, Zhihan Zhang, Yuchen Zhuang, Yun Liu, et~al.
\newblock Capable language models can outgrow the benefits of collaboration.
\newblock \emph{Nature Machine Intelligence}, 8:\penalty0 1157--1172, 2026.
\newblock \doi{10.1038/s42256-026-01268-y}.
\newblock Preprint: arXiv:2512.08296, "Towards a Science of Scaling Agent
  Systems".

\bibitem[Kirkpatrick et~al.(1983)Kirkpatrick, Gelatt, and
  Vecchi]{kirkpatrick1983optimization}
Scott Kirkpatrick, C.~Daniel Gelatt, and Mario~P. Vecchi.
\newblock Optimization by simulated annealing.
\newblock \emph{Science}, 220\penalty0 (4598):\penalty0 671--680, 1983.
\newblock \doi{10.1126/science.220.4598.671}.

\bibitem[Koza(1992)]{koza1992genetic}
John~R. Koza.
\newblock \emph{{Genetic Programming: On the Programming of Computers by Means
  of Natural Selection}}.
\newblock MIT Press, 1992.

\bibitem[Lange et~al.(2025)Lange, Sun, Prasad, Faldor, Tang, and
  Ha]{lange2025towards}
Robert~Tjarko Lange, Qi~Sun, Aaditya Prasad, Maxence Faldor, Yujin Tang, and
  David Ha.
\newblock {Towards robust agentic CUDA kernel benchmarking, verification, and
  optimization}.
\newblock \emph{arXiv preprint arXiv:2509.14279}, 2025.

\bibitem[Lange et~al.(2026)Lange, Imajuku, and Cetin]{lange2026shinkaevolve}
Robert~Tjarko Lange, Yuki Imajuku, and Edoardo Cetin.
\newblock {ShinkaEvolve}: Towards open-ended and sample-efficient program
  evolution.
\newblock In \emph{International Conference on Learning Representations
  (ICLR)}, 2026.
\newblock \url{https://arxiv.org/abs/2509.19349}.
\newblock arXiv:2509.19349.

\bibitem[Lazer and Friedman(2007)]{lazer2007network}
David Lazer and Allan Friedman.
\newblock The network structure of exploration and exploitation.
\newblock \emph{Administrative Science Quarterly}, 52\penalty0 (4):\penalty0
  667--694, 2007.
\newblock \doi{10.2189/asqu.52.4.667}.

\bibitem[Lehman et~al.(2022)Lehman, Gordon, Jain, Ndousse, Yeh, and
  Stanley]{lehman2022evolution}
Joel Lehman, Jonathan Gordon, Shawn Jain, Kamal Ndousse, Cathy Yeh, and
  Kenneth~O. Stanley.
\newblock {Evolution through Large Models}, 2022.
\newblock \url{https://arxiv.org/abs/2206.08896}.

\bibitem[Levinthal(1997)]{levinthal1997adaptation}
Daniel~A. Levinthal.
\newblock Adaptation on rugged landscapes.
\newblock \emph{Management Science}, 43\penalty0 (7):\penalty0 934--950, 1997.
\newblock \doi{10.1287/mnsc.43.7.934}.

\bibitem[Li et~al.(2024)Li, Zhang, Yu, Fu, and Ye]{li2024more}
Junyou Li, Qin Zhang, Yangbin Yu, Qiang Fu, and Deheng Ye.
\newblock {More Agents Is All You Need}, 2024.
\newblock \url{https://arxiv.org/abs/2402.05120}.

\bibitem[Li et~al.(2026)Li, Qian, and Mou]{li2026predicting}
Muheng Li, Jian Qian, and Wenlong Mou.
\newblock Predicting and improving test-time scaling laws via reward
  tail-guided search, 2026.
\newblock \url{https://arxiv.org/abs/2602.01485}.

\bibitem[Liao et~al.(2025)Liao, Qin, Wang, Golden, Kuchnik, Yetim, Ang, Fu, He,
  Hsia, et~al.]{liao2025kernelevolve}
Gang Liao, Hongsen Qin, Ying Wang, Alicia Golden, Michael Kuchnik, Yavuz Yetim,
  Jia~Jiunn Ang, Chunli Fu, Yihan He, Samuel Hsia, et~al.
\newblock {KernelEvolve: Scaling Agentic Kernel Coding for Heterogeneous AI
  Accelerators at Meta}.
\newblock \emph{arXiv preprint arXiv:2512.23236}, 2025.

\bibitem[Lin et~al.(2022)Lin, Akin, Rao, Hie, Zhu, Lu, Smetanin, dos
  Santos~Costa, Fazel-Zarandi, Sercu, Candido, et~al.]{lin2022language}
Zeming Lin, Halil Akin, Roshan Rao, Brian Hie, Zhongkai Zhu, Wenting Lu, Nikita
  Smetanin, Allan dos Santos~Costa, Maryam Fazel-Zarandi, Tom Sercu, Sal
  Candido, et~al.
\newblock Language models of protein sequences at the scale of evolution enable
  accurate structure prediction.
\newblock \emph{bioRxiv}, 2022.

\bibitem[Liu et~al.(2024)Liu, Tong, Yuan, Lin, Luo, Wang, Lu, and
  Zhang]{liu2024eoh}
Fei Liu, Xialiang Tong, Mingxuan Yuan, Xi~Lin, Fu~Luo, Zhenkun Wang, Zhichao
  Lu, and Qingfu Zhang.
\newblock {Evolution of Heuristics: Towards Efficient Automatic Algorithm
  Design Using Large Language Model}, 2024.
\newblock \url{https://arxiv.org/abs/2401.02051}.

\bibitem[Liu et~al.(2025{\natexlab{a}})Liu, Zhang, Shi, Tong, Mao, and
  Yuan]{liu2025fitness}
Fei Liu, Qingfu Zhang, Jialong Shi, Xialiang Tong, Kun Mao, and Mingxuan Yuan.
\newblock Fitness landscape of large language model-assisted automated
  algorithm search, 2025{\natexlab{a}}.
\newblock \url{https://arxiv.org/abs/2504.19636}.

\bibitem[Liu et~al.(2026)Liu, Zhang, Xie, Sun, Li, Hu, Guo, Lin, Tong, Yuan,
  Wang, Lu, and Zhang]{liu2026llm4ad}
Fei Liu, Rui Zhang, Zhuoliang Xie, Rui Sun, Kai Li, Qinglong Hu, Ping Guo,
  Xi~Lin, Xialiang Tong, Mingxuan Yuan, Zhenkun Wang, Zhichao Lu, and Qingfu
  Zhang.
\newblock {LLM4AD: A Platform for Algorithm Design with Large Language Model},
  2026.
\newblock \url{https://arxiv.org/abs/2412.17287}.

\bibitem[Liu et~al.(2025{\natexlab{b}})Liu, Zhu, Chen, and
  Jiang]{liu2025deepevolve}
Gang Liu, Yihan Zhu, Jie Chen, and Meng Jiang.
\newblock {Scientific Algorithm Discovery by Augmenting AlphaEvolve with Deep
  Research}, 2025{\natexlab{b}}.
\newblock \url{https://arxiv.org/abs/2510.06056}.

\bibitem[Liu et~al.(2000)Liu, Liang, and Wong]{liu2000multiple}
Jun~S. Liu, Faming Liang, and Wing~Hung Wong.
\newblock The multiple-try method and local optimization in {M}etropolis
  sampling.
\newblock \emph{Journal of the American Statistical Association}, 95\penalty0
  (449):\penalty0 121--134, 2000.
\newblock \doi{10.1080/01621459.2000.10473908}.

\bibitem[Lu et~al.(2024{\natexlab{a}})Lu, Holt, Fanconi, Chan, Foerster,
  van~der Schaar, and Lange]{lu2024discovering}
Chris Lu, Samuel Holt, Claudio Fanconi, Alex~James Chan, Jakob~Nicolaus
  Foerster, Mihaela van~der Schaar, and Robert~Tjarko Lange.
\newblock {Discovering Preference Optimization Algorithms with and for Large
  Language Models}.
\newblock In \emph{{The Thirty-eighth Annual Conference on Neural Information
  Processing Systems}}, 2024{\natexlab{a}}.
\newblock \url{https://openreview.net/forum?id=erjQDJ0z9L}.

\bibitem[Lu et~al.(2024{\natexlab{b}})Lu, Lu, Lange, Foerster, Clune, and
  Ha]{lu2024aiscientist}
Chris Lu, Cong Lu, Robert~Tjarko Lange, Jakob Foerster, Jeff Clune, and David
  Ha.
\newblock {The AI Scientist: Towards Fully Automated Open-Ended Scientific
  Discovery}, 2024{\natexlab{b}}.
\newblock \url{https://arxiv.org/abs/2408.06292}.

\bibitem[Luby et~al.(1993)Luby, Sinclair, and Zuckerman]{luby1993optimal}
Michael Luby, Alistair Sinclair, and David Zuckerman.
\newblock Optimal speedup of {L}as {V}egas algorithms.
\newblock \emph{Information Processing Letters}, 47\penalty0 (4):\penalty0
  173--180, 1993.
\newblock \doi{10.1016/0020-0190(93)90029-9}.

\bibitem[Lyu et~al.(2026)Lyu, Yang, Huang, Zhang, Xu, Li, Han, Zhang, Zhang,
  Huang, Yang, Chen, Guo, Yang, Ai, Chai, Cao, Yang, Wang, Jiang, Gao, Tang,
  Shi, Du, Simchowitz, Jiao, Song, and Jin]{lyu2026mlsbench}
Bohan Lyu, Yucheng Yang, Siqiao Huang, Jiaru Zhang, Qixin Xu, Xinghan Li,
  Xinyang Han, Yicheng Zhang, Huaqing Zhang, Runhan Huang, Kaicheng Yang, Zitao
  Chen, Wentao Guo, Junlin Yang, Xinyue Ai, Wenhao Chai, Yadi Cao, Ziran Yang,
  Kun Wang, Dapeng Jiang, Huan-ang Gao, Shange Tang, Chengshuai Shi, Simon~S.
  Du, Max Simchowitz, Jiantao Jiao, Dawn Song, and Chi Jin.
\newblock {MLS-Bench}: A holistic and rigorous assessment of {AI} systems on
  building better {AI}, 2026.
\newblock \url{https://arxiv.org/abs/2605.08678}.

\bibitem[Ma et~al.(2026)Ma, Liang, Gao, and Yan]{ma2026metamuse}
Ruiying Ma, Chieh-Jan~Mike Liang, Yanjie Gao, and Francis~Y. Yan.
\newblock {MetaMuse}: Algorithm generation via creative ideation.
\newblock In \emph{International Conference on Learning Representations
  (ICLR)}, 2026.
\newblock \url{https://arxiv.org/abs/2510.03851}.

\bibitem[Ma et~al.(2025)Ma, Lin, Oguz, Lin, Yih, and Chen]{ma-etal-2025-drama}
Xueguang Ma, Xi~Victoria Lin, Barlas Oguz, Jimmy Lin, Wen-tau Yih, and Xilun
  Chen.
\newblock {DRAMA}: Diverse augmentation from large language models to smaller
  dense retrievers.
\newblock In Wanxiang Che, Joyce Nabende, Ekaterina Shutova, and Mohammad~Taher
  Pilehvar, editors, \emph{Proceedings of the 63rd Annual Meeting of the
  {A}ssociation for {C}omputational {L}inguistics (Volume 1: Long Papers)},
  pages 30170--30186, Vienna, Austria, July 2025. Association for Computational
  Linguistics.
\newblock ISBN 979-8-89176-251-0.
\newblock \doi{10.18653/v1/2025.acl-long.1457}.
\newblock \url{https://aclanthology.org/2025.acl-long.1457/}.

\bibitem[Ma et~al.(2023)Ma, Liang, Wang, Huang, Bastani, Jayaraman, Zhu, Fan,
  and Anandkumar]{ma2023eureka}
Yecheng~Jason Ma, William Liang, Guanzhi Wang, De-An Huang, Osbert Bastani,
  Dinesh Jayaraman, Yuke Zhu, Linxi Fan, and Anima Anandkumar.
\newblock {Eureka: Human-level reward design via coding large language models}.
\newblock \emph{arXiv preprint arXiv:2310.12931}, 2023.

\bibitem[Macready et~al.(1996)Macready, Siapas, and
  Kauffman]{macready1996criticality}
William~G. Macready, Athanassios~G. Siapas, and Stuart~A. Kauffman.
\newblock Criticality and parallelism in combinatorial optimization.
\newblock \emph{Science}, 271\penalty0 (5245):\penalty0 56--59, 1996.
\newblock \doi{10.1126/science.271.5245.56}.

\bibitem[Mankowitz et~al.(2023)Mankowitz, Michi, Zhernov, Gelmi, Selvi,
  Paduraru, Leurent, Iqbal, Lespiau, Ahern, et~al.]{mankowitz2023faster}
Daniel~J. Mankowitz, Andrea Michi, Anton Zhernov, Marco Gelmi, Marco Selvi,
  Cosmin Paduraru, Edouard Leurent, Shariq Iqbal, Jean-Baptiste Lespiau, Alex
  Ahern, et~al.
\newblock {Faster Sorting Algorithms Discovered Using Deep Reinforcement
  Learning}.
\newblock \emph{Nature}, 618:\penalty0 257--263, 2023.
\newblock \doi{10.1038/s41586-023-06004-9}.

\bibitem[Massalin(1987)]{massalin1987superoptimizer}
Henry Massalin.
\newblock {Superoptimizer: A Look at the Smallest Program}.
\newblock In \emph{{Proceedings of the Second International Conference on
  Architectural Support for Programming Languages and Operating Systems (ASPLOS
  II)}}, pages 122--126, 1987.
\newblock \doi{10.1145/36206.36194}.

\bibitem[Metropolis et~al.(1953)Metropolis, Rosenbluth, Rosenbluth, Teller, and
  Teller]{metropolis1953equation}
Nicholas Metropolis, Arianna~W. Rosenbluth, Marshall~N. Rosenbluth, Augusta~H.
  Teller, and Edward Teller.
\newblock Equation of state calculations by fast computing machines.
\newblock \emph{The Journal of Chemical Physics}, 21\penalty0 (6):\penalty0
  1087--1092, 1953.
\newblock \doi{10.1063/1.1699114}.

\bibitem[Meyerson et~al.(2024)Meyerson, Nelson, Bradley, Gaier, Moradi, Hoover,
  and Lehman]{meyerson2024crossover}
Elliot Meyerson, Mark~J. Nelson, Herbie Bradley, Adam Gaier, Arash Moradi,
  Amy~K. Hoover, and Joel Lehman.
\newblock {Language Model Crossover: Variation through Few-Shot Prompting},
  2024.
\newblock \url{https://arxiv.org/abs/2302.12170}.

\bibitem[Nathani et~al.(2025)Nathani, Madaan, Roberts, Bashlykov, Menon, Moens,
  Budhiraja, Magka, Vorotilov, Chaurasia, et~al.]{nathani2025mlgym}
Deepak Nathani, Lovish Madaan, Nicholas Roberts, Nikolay Bashlykov, Ajay Menon,
  Vincent Moens, Amar Budhiraja, Despoina Magka, Vladislav Vorotilov, Gaurav
  Chaurasia, et~al.
\newblock {MLGym}: A new framework and benchmark for advancing {AI} research
  agents, 2025.
\newblock \url{https://arxiv.org/abs/2502.14499}.

\bibitem[Novikov et~al.(2025)]{novikov2025alphaevolve}
Alexander Novikov et~al.
\newblock {AlphaEvolve}: A coding agent for scientific and algorithmic
  discovery, 2025.
\newblock \url{https://arxiv.org/abs/2506.13131}.

\bibitem[{OpenAI}(2024)]{openai2024learning}
{OpenAI}.
\newblock Learning to reason with {LLMs}.
\newblock OpenAI blog, September 12, 2024, 2024.
\newblock \url{https://openai.com/index/learning-to-reason-with-llms/}.

\bibitem[{OpenAI}(2025)]{openai2025o3}
{OpenAI}.
\newblock Introducing {OpenAI} o3 and o4-mini.
\newblock OpenAI blog, April 16, 2025, 2025.
\newblock \url{https://openai.com/index/introducing-o3-and-o4-mini/}.

\bibitem[{OpenAI}(2026{\natexlab{a}})]{openai2026academic}
{OpenAI}.
\newblock Working with academic communities to build scientific understanding,
  2026{\natexlab{a}}.
\newblock
  \url{https://openai.com/index/building-scientific-understanding-with-academic-communities/}.
\newblock OpenAI blog, October 26, 2026.

\bibitem[{OpenAI}(2026{\natexlab{b}})]{openai2026eth}
{OpenAI}.
\newblock The {E}xponential {T}ime {H}ypothesis is false, 2026{\natexlab{b}}.
\newblock
  \url{https://github.com/openai/math/blob/main/preprints/The-Exponential-Time-Hypothesis-is-False-October-25-2026/paper.pdf}.
\newblock OpenAI Math Release preprint, October 25, 2026 (released October 26,
  2026).

\bibitem[{OpenAI}(2026{\natexlab{c}})]{openai2026localsmoothing}
{OpenAI}.
\newblock Local smoothing for the {E}uclidean wave equation,
  2026{\natexlab{c}}.
\newblock
  \url{https://github.com/openai/math/blob/main/preprints/Local-smoothing-for-the-Euclidean-wave-equation-October-25-2026/paper.pdf}.
\newblock OpenAI Math Release preprint, October 25, 2026 (released October 26,
  2026).

\bibitem[{OpenAI}(2026{\natexlab{d}})]{openai2026mathrelease}
{OpenAI}.
\newblock Sharing {AI} progress in mathematics, 2026{\natexlab{d}}.
\newblock \url{https://openai.com/index/sharing-ai-progress-in-mathematics/}.
\newblock OpenAI blog, October 6, 2026; 722 manuscripts released at
  \url{https://github.com/openai/math}.

\bibitem[{OpenAI}(2026{\natexlab{e}})]{openai2026navierstokes}
{OpenAI}.
\newblock On the {N}avier--{S}tokes {M}illennium {P}rize {P}roblem,
  2026{\natexlab{e}}.
\newblock \url{https://openai.com/index/navier-stokes-solution/}.
\newblock OpenAI blog, September 8, 2026.

\bibitem[{OpenAI}(2026{\natexlab{f}})]{openai2026tenadvances}
{OpenAI}.
\newblock Ten advances in mathematics and theoretical computer science,
  2026{\natexlab{f}}.
\newblock \url{https://openai.com/index/ten-advances-in-mathematics/}.

\bibitem[Ouyang et~al.(2025)Ouyang, Guo, Arora, Zhang, Hu, R{\'e}, and
  Mirhoseini]{ouyang2025kernelbench}
Anne Ouyang, Simon Guo, Simran Arora, Alex~L. Zhang, William Hu, Christopher
  R{\'e}, and Azalia Mirhoseini.
\newblock {KernelBench}: Can {LLMs} write efficient {GPU} kernels?, 2025.
\newblock \url{https://arxiv.org/abs/2502.10517}.

\bibitem[Oved et~al.(2026)Oved, Pony, Naparstek, and
  Barzelay]{oved2026evolution}
Tal Oved, Roi Pony, Oshri Naparstek, and Udi Barzelay.
\newblock Evolution or illusion? {R}ethinking evaluation in {LLM} evolutionary
  search, 2026.
\newblock \url{https://arxiv.org/abs/2609.19799}.

\bibitem[Paliskara et~al.(2026)Paliskara, Namchittai, and
  Lampinen]{paliskara2026worse}
Sahan Paliskara, Nattaput Namchittai, and Andrew Lampinen.
\newblock {Worse Together: How Performance Breaks Down in Multi-User
  Multi-Agent Teams}, 2026.
\newblock \url{https://arxiv.org/abs/2610.00583}.

\bibitem[Park et~al.(2026)Park, Kontonis, Garg, Krishnamurthy, and
  Papailiopoulos]{park2026scaling}
J.~Park, Vasilis Kontonis, Shivam Garg, Akshay Krishnamurthy, and Dimitris
  Papailiopoulos.
\newblock Scaling discovery through test-time communication.
\newblock \emph{arXiv preprint arXiv:2609.21032}, 2026.

\bibitem[Perelson and Macken(1995)]{perelson1995protein}
Alan~S. Perelson and Catherine~A. Macken.
\newblock Protein evolution on partially correlated landscapes.
\newblock \emph{Proceedings of the National Academy of Sciences}, 92\penalty0
  (21):\penalty0 9657--9661, 1995.
\newblock \doi{10.1073/pnas.92.21.9657}.

\bibitem[Petke et~al.(2018)Petke, Haraldsson, Harman, Langdon, White, and
  Woodward]{petke2018genetic}
Justyna Petke, Saemundur~O. Haraldsson, Mark Harman, William~B. Langdon,
  David~R. White, and John~R. Woodward.
\newblock {Genetic Improvement of Software: A Comprehensive Survey}.
\newblock \emph{IEEE Transactions on Evolutionary Computation}, 22\penalty0
  (3):\penalty0 415--432, 2018.
\newblock \doi{10.1109/TEVC.2017.2693219}.

\bibitem[Press et~al.(2025)Press, Amos, Zhao, Wu, Ainsworth, Krupke, Kidger,
  Sajed, Stellato, Park, et~al.]{press2025algotune}
Ori Press, Brandon Amos, Haoyu Zhao, Yikai Wu, Samuel~K. Ainsworth, Dominik
  Krupke, Patrick Kidger, Touqir Sajed, Bartolomeo Stellato, Jisun Park, et~al.
\newblock {AlgoTune}: Can language models speed up general-purpose numerical
  programs?
\newblock In \emph{Advances in Neural Information Processing Systems, Datasets
  and Benchmarks Track}, 2025.
\newblock \url{https://arxiv.org/abs/2507.15887}.

\bibitem[Qian et~al.(2024)Qian, Liu, Liu, Chen, Dang, Li, Yang, Chen, Su, Cong,
  Xu, Li, Liu, and Sun]{qian2024chatdev}
Chen Qian, Wei Liu, Hongzhang Liu, Nuo Chen, Yufan Dang, Jiahao Li, Cheng Yang,
  Weize Chen, Yusheng Su, Xin Cong, Juyuan Xu, Dahai Li, Zhiyuan Liu, and
  Maosong Sun.
\newblock {ChatDev: Communicative Agents for Software Development}.
\newblock In \emph{{Proceedings of the 62nd Annual Meeting of the Association
  for Computational Linguistics}}, 2024.

\bibitem[Reia et~al.(2020)Reia, Aquino, and Fontanari]{reia2020surprising}
Sandro~M. Reia, Larissa~F. Aquino, and Jos{\'e}~F. Fontanari.
\newblock The surprising little effectiveness of cooperative algorithms in
  parallel problem solving.
\newblock \emph{The European Physical Journal B}, 93\penalty0 (7):\penalty0
  140, 2020.
\newblock \doi{10.1140/epjb/e2020-10199-9}.

\bibitem[Rinne(2008)]{rinne2008weibull}
Horst Rinne.
\newblock \emph{The {W}eibull Distribution: A Handbook}.
\newblock Chapman and Hall/CRC, Boca Raton, FL, 2008.
\newblock \doi{10.1201/9781420087444}.

\bibitem[Romera-Paredes et~al.(2024)]{romera-paredes2024funsearch}
Bernardino Romera-Paredes et~al.
\newblock Mathematical discoveries from program search with large language
  models.
\newblock \emph{Nature}, 625\penalty0 (7995):\penalty0 468--475, 2024.
\newblock \doi{10.1038/s41586-023-06924-6}.
\newblock \url{https://doi.org/10.1038/s41586-023-06924-6}.

\bibitem[Rousseeuw(1987)]{rousseeuw1987silhouettes}
Peter~J. Rousseeuw.
\newblock Silhouettes: A graphical aid to the interpretation and validation of
  cluster analysis.
\newblock \emph{Journal of Computational and Applied Mathematics}, 20:\penalty0
  53--65, 1987.
\newblock \doi{10.1016/0377-0427(87)90125-7}.

\bibitem[Salton and Buckley(1988)]{salton1988term}
Gerard Salton and Christopher Buckley.
\newblock Term-weighting approaches in automatic text retrieval.
\newblock \emph{Information Processing \& Management}, 24\penalty0
  (5):\penalty0 513--523, 1988.
\newblock \doi{10.1016/0306-4573(88)90021-0}.

\bibitem[Schaeffer et~al.(2025)Schaeffer, Kazdan, Hughes, Juravsky, Price,
  Lynch, Jones, Kirk, Mirhoseini, and Koyejo]{schaeffer2025how}
Rylan Schaeffer, Joshua Kazdan, John Hughes, Jordan Juravsky, Sara Price,
  Aengus Lynch, Erik Jones, Robert Kirk, Azalia Mirhoseini, and Sanmi Koyejo.
\newblock How do large language monkeys get their power (laws)?, 2025.
\newblock \url{https://arxiv.org/abs/2502.17578}.

\bibitem[Schkufza et~al.(2013)Schkufza, Sharma, and
  Aiken]{schkufza2013stochastic}
Eric Schkufza, Rahul Sharma, and Alex Aiken.
\newblock {Stochastic Superoptimization}.
\newblock In \emph{{Proceedings of the Eighteenth International Conference on
  Architectural Support for Programming Languages and Operating Systems
  (ASPLOS)}}, pages 305--316, 2013.
\newblock \doi{10.1145/2451116.2451150}.

\bibitem[Sharma(2025)]{sharma2025openevolve}
Asankhaya Sharma.
\newblock {OpenEvolve: an open-source evolutionary coding agent}.
\newblock \url{https://github.com/codelion/openevolve}, 2025.
\newblock \url{https://github.com/codelion/openevolve}.

\bibitem[Sim{\'e}oni et~al.(2025)Sim{\'e}oni, Vo, Seitzer, Baldassarre, Oquab,
  Jose, Khalidov, Szafraniec, Yi, Ramamonjisoa, Massa, Haziza, Wehrstedt, Wang,
  Darcet, Moutakanni, Sentana, Roberts, Vedaldi, Tolan, Brandt, Couprie,
  Mairal, J{\'e}gou, Labatut, and Bojanowski]{simeoni2025dinov3}
Oriane Sim{\'e}oni, Huy~V. Vo, Maximilian Seitzer, Federico Baldassarre, Maxime
  Oquab, Cijo Jose, Vasil Khalidov, Marc Szafraniec, Seungeun Yi, Micha{\"e}l
  Ramamonjisoa, Francisco Massa, Daniel Haziza, Luca Wehrstedt, Jianyuan Wang,
  Timoth{\'e}e Darcet, Th{\'e}o Moutakanni, Leonel Sentana, Claire Roberts,
  Andrea Vedaldi, Jamie Tolan, John Brandt, Camille Couprie, Julien Mairal,
  Herv{\'e} J{\'e}gou, Patrick Labatut, and Piotr Bojanowski.
\newblock {DINOv3}, 2025.
\newblock \url{https://arxiv.org/abs/2508.10104}.

\bibitem[Snell et~al.(2024)Snell, Lee, Xu, and Kumar]{snell2024scaling}
Charlie Snell, Jaehoon Lee, Kelvin Xu, and Aviral Kumar.
\newblock Scaling {LLM} test-time compute optimally can be more effective than
  scaling model parameters, 2024.
\newblock \url{https://arxiv.org/abs/2408.03314}.

\bibitem[Strassen(1969)]{strassen1969gaussian}
Volker Strassen.
\newblock {Gaussian Elimination is not Optimal}.
\newblock \emph{Numerische Mathematik}, 13:\penalty0 354--356, 1969.
\newblock \doi{10.1007/BF02165411}.

\bibitem[Stroebl et~al.(2026)Stroebl, Kapoor, and Narayanan]{stroebl2026limits}
Benedikt Stroebl, Sayash Kapoor, and Arvind Narayanan.
\newblock The limits of inference scaling through resampling.
\newblock In \emph{International Conference on Learning Representations
  (ICLR)}, 2026.

\bibitem[Suresh et~al.(2025)Suresh, Reddy, Xu, Nussbaum, Mulyar, Duderstadt,
  and Ji]{suresh2025cornstack}
Tarun Suresh, Revanth~Gangi Reddy, Yifei Xu, Zach Nussbaum, Andriy Mulyar,
  Brandon Duderstadt, and Heng Ji.
\newblock Co{RNS}tack: High-quality contrastive data for better code retrieval
  and reranking.
\newblock In \emph{The Thirteenth International Conference on Learning
  Representations}, 2025.
\newblock \url{https://openreview.net/forum?id=iyJOUELYir}.

\bibitem[Swendsen and Wang(1986)]{swendsen1986replica}
Robert~H. Swendsen and Jian-Sheng Wang.
\newblock Replica {M}onte {C}arlo simulation of spin-glasses.
\newblock \emph{Physical Review Letters}, 57\penalty0 (21):\penalty0
  2607--2609, 1986.
\newblock \doi{10.1103/PhysRevLett.57.2607}.

\bibitem[Tan et~al.(2026)Tan, Zhou, Agrawal, Zhang, Chen, Mang, Lee, Jacob,
  Sen, Dimakis, and Zaharia]{tan2026scaling}
Shangyin Tan, Ben Zhou, Lakshya~A. Agrawal, Jialin Zhang, Yilin Chen, Qiuyang
  Mang, Donghyun Lee, Dennis Jacob, Koushik Sen, Alex Dimakis, and Matei
  Zaharia.
\newblock Scaling discovery requires forgetting, 2026.
\newblock \url{https://arxiv.org/abs/2610.20563}.

\bibitem[Toledo et~al.(2025)Toledo, Hambardzumyan, Josifoski, Hazra, Baldwin,
  Audran-Reiss, Kuchnik, Magka, Jiang, Lupidi, Lupu, Raileanu, Niu, Shavrina,
  Gagnon-Audet, Shvartsman, Sodhani, Miller, Charnalia, Dunfield, Wu,
  Stenetorp, Cancedda, Foerster, and Bachrach]{toledo2025aira}
Edan Toledo, Karen Hambardzumyan, Martin Josifoski, Rishi Hazra, Nicolas
  Baldwin, Alexis Audran-Reiss, Michael Kuchnik, Despoina Magka, Minqi Jiang,
  Alisia~Maria Lupidi, Andrei Lupu, Roberta Raileanu, Kelvin Niu, Tatiana
  Shavrina, Jean-Christophe Gagnon-Audet, Michael Shvartsman, Shagun Sodhani,
  Alexander~H. Miller, Abhishek Charnalia, Derek Dunfield, Carole-Jean Wu,
  Pontus Stenetorp, Nicola Cancedda, Jakob~Nicolaus Foerster, and Yoram
  Bachrach.
\newblock {AI} research agents for machine learning: Search, exploration, and
  generalization in {MLE}-bench.
\newblock \emph{arXiv}, 2025.
\newblock \url{https://arxiv.org/abs/2507.02554}.

\bibitem[Tran and Kiela(2026)]{tran2026single}
Dat Tran and Douwe Kiela.
\newblock {Single-Agent LLMs Outperform Multi-Agent Systems on Multi-Hop
  Reasoning Under Equal Thinking Token Budgets}, 2026.
\newblock \url{https://arxiv.org/abs/2604.02460}.

\bibitem[von Hippel(2026)]{anthropic2026nineloops}
Matt von Hippel.
\newblock Yes, {C}laude can do nine loops, 2026.
\newblock
  \url{https://www.anthropic.com/research/yes-claude-can-do-nine-loops}.
\newblock Anthropic research blog, September 25, 2026.

\bibitem[Wang et~al.(2026)Wang, Chen, Li, Chalamala, and Liu]{wang2026parallel}
Junlin Wang, Haozhe Chen, Ang Li, Rahul Chalamala, and Zhuang Liu.
\newblock Test-time compute scales better with parallel agent teams, 2026.
\newblock \url{https://arxiv.org/abs/2611.09798}.

\bibitem[Wang et~al.(2024)Wang, Li, Song, Xu, Tang, Zhuge, Pan, Song, Li,
  Singh, et~al.]{wang2024openhands}
Xingyao Wang, Boxuan Li, Yufan Song, Frank~F Xu, Xiangru Tang, Mingchen Zhuge,
  Jiayi Pan, Yueqi Song, Bowen Li, Jaskirat Singh, et~al.
\newblock {OpenHands: An open platform for AI software developers as generalist
  agents}.
\newblock \emph{arXiv preprint arXiv:2407.16741}, 2024.

\bibitem[Weinberger(1990)]{weinberger1990correlated}
Edward Weinberger.
\newblock Correlated and uncorrelated fitness landscapes and how to tell the
  difference.
\newblock \emph{Biological Cybernetics}, 63\penalty0 (5):\penalty0 325--336,
  1990.
\newblock \doi{10.1007/BF00202749}.

\bibitem[Weinberger(1991)]{weinberger1991local}
Edward~D. Weinberger.
\newblock Local properties of {K}auffman's {$N$-$k$} model: A tunably rugged
  energy landscape.
\newblock \emph{Physical Review A}, 44\penalty0 (10):\penalty0 6399--6413,
  1991.
\newblock \doi{10.1103/PhysRevA.44.6399}.

\bibitem[Wijk et~al.(2024)Wijk, Lin, Becker, Jawhar, Parikh, Broadley, Chan,
  Chen, Clymer, Dhyani, et~al.]{wijk2024rebench}
Hjalmar Wijk, Tao Lin, Joel Becker, Sami Jawhar, Neev Parikh, Thomas Broadley,
  Lawrence Chan, Michael Chen, Josh Clymer, Jai Dhyani, et~al.
\newblock {RE}-bench: Evaluating frontier {AI} {R\&D} capabilities of language
  model agents against human experts, 2024.
\newblock \url{https://arxiv.org/abs/2411.15114}.

\bibitem[Wright(1932)]{wright1932roles}
Sewall Wright.
\newblock {The Roles of Mutation, Inbreeding, Crossbreeding and Selection in
  Evolution}.
\newblock In \emph{{Proceedings of the Sixth International Congress of
  Genetics}}, volume~1, pages 356--366, 1932.

\bibitem[Wu et~al.(2024)Wu, Bansal, Zhang, Wu, Li, Zhu, Jiang, Zhang, Zhang,
  Liu, Awadallah, White, Burger, and Wang]{wu2024autogen}
Qingyun Wu, Gagan Bansal, Jieyu Zhang, Yiran Wu, Beibin Li, Erkang Zhu,
  Li~Jiang, Xiaoyun Zhang, Shaokun Zhang, Jiale Liu, Ahmed~Hassan Awadallah,
  Ryen~W. White, Doug Burger, and Chi Wang.
\newblock {AutoGen: Enabling Next-Gen LLM Applications via Multi-Agent
  Conversation}.
\newblock \emph{arXiv preprint arXiv:2308.08155}, 2024.

\bibitem[Yamada et~al.(2025)Yamada, Lange, Lu, Hu, Lu, Foerster, Clune, and
  Ha]{yamada2025ai}
Yutaro Yamada, Robert~Tjarko Lange, Cong Lu, Shengran Hu, Chris Lu, Jakob
  Foerster, Jeff Clune, and David Ha.
\newblock {The AI Scientist-v2: Workshop-level automated scientific discovery
  via agentic tree search}.
\newblock \emph{arXiv preprint arXiv:2504.08066}, 2025.

\bibitem[Yang et~al.(2024)Yang, Jimenez, Wettig, Lieret, Yao, Narasimhan, and
  Press]{yang2024swe}
John Yang, Carlos~E Jimenez, Alexander Wettig, Kilian Lieret, Shunyu Yao,
  Karthik Narasimhan, and Ofir Press.
\newblock {SWE-agent: Agent-computer interfaces enable automated software
  engineering}.
\newblock \emph{Advances in Neural Information Processing Systems},
  37:\penalty0 50528--50652, 2024.

\bibitem[Ye et~al.(2024)Ye, Wang, Cao, Berto, Hua, Kim, Park, and
  Song]{ye2024reevo}
Haoran Ye, Jiarui Wang, Zhiguang Cao, Federico Berto, Chuanbo Hua, Haeyeon Kim,
  Jinkyoo Park, and Guojie Song.
\newblock {ReEvo: Large Language Models as Hyper-Heuristics with Reflective
  Evolution}, 2024.
\newblock \url{https://arxiv.org/abs/2402.01145}.

\bibitem[Zhang et~al.(2025)]{zhang2025gdesigner}
Guibin Zhang et~al.
\newblock {G-Designer}: Architecting multi-agent communication topologies via
  graph neural networks.
\newblock \emph{arXiv preprint arXiv:2410.11782}, 2025.

\bibitem[Zhang et~al.(2026)Zhang, Yu, Chong, Sicilia, Tomz, Manning, and
  Shi]{zhang2026verbalized}
Jiayi Zhang, Simon Yu, Derek Chong, Anthony Sicilia, Michael~R. Tomz,
  Christopher~D. Manning, and Weiyan Shi.
\newblock Verbalized sampling: How to mitigate mode collapse and unlock {LLM}
  diversity.
\newblock In \emph{Proceedings of the 43rd International Conference on Machine
  Learning (ICML)}, volume 306 of \emph{Proceedings of Machine Learning
  Research}, pages 160073--160152, 2026.
\newblock \url{https://proceedings.mlr.press/v306/zhang26hy.html}.

\end{thebibliography}

\newpage
\beginappendix
\section{Related works}\label{sec:related}

\textbf{NK models, rugged landscapes and Metropolis dynamics.}\headtab
NK models were originally introduced to study adaptive walks of evolving populations on tunably rugged fitness landscapes \citep{kauffman1987adaptive,kauffman1989nk}, building on the fitness-landscape picture of \citet{wright1932roles}, with the maturation of the immune response as an early application. They were then used for RNA and protein evolution \citep{fontana1993rna,perelson1995protein} and adopted in organization science as a model of how firms and teams search for good strategies \citep{levinthal1997adaptation}.
In that literature, well-connected networks converge faster to worse peaks \citep{lazer2007network}, partially isolated subgroups balance exploration and exploitation \citep{fang2010balancing,bernstein2018intermittent} and cooperative search barely beats independent search at equal computational cost \citep{reia2020surprising}.

The appeal of the model is that a single parameter interpolates between two well-understood limits. At $K=0$ the landscape is additive with a single peak, while at $K=N-1$ the rewards of neighboring states are uncorrelated and the model becomes equivalent to the random energy model \citep{derrida1980random,derrida1981random}. In between, the correlation length shrinks and the number of local optima grows with $K$ \citep{weinberger1990correlated,weinberger1991local,kauffman1993origins}, and local search slows down in the way familiar from glassy systems \citep{bouchaud1992weak,bouchaud1997out,baityjesi2018activated}.
The landscapes of LLM-driven algorithm search are also multimodal and rugged \citep{liu2025fitness}, which makes the NK model a natural controlled testbed for autoresearch.

The Metropolis algorithm was introduced as a way to sample from a Boltzmann distribution \citep{metropolis1953equation,hastings1970monte}. A proposed move is accepted with probability $\min(1,e^{\Delta R/T})$, so the chain visits states with weight proportional to $e^{R/T}$. Since the reward plays the role of a negative energy, lowering $T$ concentrates the chain on high-reward states, and the same sampler becomes an optimization heuristic, as in simulated annealing \citep{kirkpatrick1983optimization} and replica exchange \citep{swendsen1986replica,hukushima1996exchange}.
Restart strategies \citep{luby1993optimal} and parallel variants of Metropolis \citep{liu2000multiple,brockwell2006parallel} trade wall-clock time against total work, and in combinatorial optimization parallelism helps only up to a critical level \citep{macready1996criticality}.
We keep the Metropolis acceptance rule (\Cref{eq:metropolis}) and let an LLM supply the proposals, so that the temperature $T$ tunes exploration in the same way in the NK model and in code tasks.

\textbf{Program search and code optimization.}\headtab
Our code tasks belong to a class of optimization problems in which a candidate solution is a program following a hard set of rules, and an external verifier scores its output. Examples include packing problems \citep{coffman1996approximation,castillo2008solving}, the search for fast matrix multiplication algorithms \citep{strassen1969gaussian,fawzi2022discovering}, and the optimization of low-level code such as sorting routines and GPU kernels \citep{mankowitz2023faster,ouyang2025kernelbench}.
Before LLMs, such problems were attacked with genetic programming \citep{koza1992genetic}, genetic improvement of existing software \citep{petke2018genetic} and superoptimization, which searches over instruction sequences either exhaustively or with Markov chain Monte Carlo \citep{massalin1987superoptimizer}. Stochastic Superoptimization \citep{schkufza2013stochastic}, in particular, is a Metropolis search over programs and the closest analogue of our harness  (without the LLM component).
Recent benchmarks collect verifiable tasks of this kind for LLMs, from algorithm engineering and numerical code to combinatorial optimization \citep{imajuku2025alebench,press2025algotune,feng2025frontierco}.

\textbf{LLM autoresearch.}\headtab
LLMs entered program search as mutation and crossover operators inside evolutionary loops \citep{lehman2022evolution,meyerson2024crossover}. FunSearch pairs an LLM with an evaluator and an island-based program database, and found new cap set constructions and better online bin-packing heuristics \citep{romera-paredes2024funsearch}.
Follow-up systems evolve heuristics together with natural-language thoughts or reflections \citep{liu2024eoh,ye2024reevo,liu2026llm4ad}, as well as reward functions \citep{ma2023eureka} and training objectives \citep{lu2024discovering}.
AlphaEvolve scales the approach to whole code files and a broad set of mathematical and engineering problems \citep{novikov2025alphaevolve}. OpenEvolve and ShinkaEvolve provide open implementations, and ShinkaEvolve adds novelty-based rejection sampling, adaptive parent selection and a bandit over LLMs to improve sample efficiency \citep{sharma2025openevolve,lange2026shinkaevolve}.
Other variants add deep research \citep{liu2025deepevolve}, adaptive resource allocation across populations \citep{cemri2026adaevolve}, niching \citep{hu2026partition} or tree search \citep{jiang2025aide,inoue2025wider}.
All of these systems call the model through an API and keep the search logic in a fixed outer loop, where LLM computational budget and evolution machinery (\textit{harness}) can be explicitly controlled \citep{beck2026hill, gideoni2026simple, gupta2026automated,oved2026evolution, brown2024large,schaeffer2025how,snell2024scaling,stroebl2026limits}. The control allows researchers to monitor properties of the solutions found such as program diversity \citep{jiang2025artificial,ma2026metamuse, zhang2026verbalized}.

\textbf{Agentic autoresearch and multi-agent systems.}\headtab
Beyond calling LLM APIs with a fixed outer loop,
a second line of work gives a coding agent a workspace and lets it decide what to run. 
Software engineering agents \citep{yang2024swe,wang2024openhands,anthropic2025claudecode} have been turned into research agents that write code, run experiments and iterate on the results \citep{lu2024aiscientist,yamada2025ai,jiang2025aide,toledo2025aira,chen2026mars,karpathy2026autoresearch}, evaluated on machine learning engineering and research benchmarks \citep{chan2024mlebench,wijk2024rebench,nathani2025mlgym} such as
GPU kernel optimization \citep{lange2025towards,liao2025kernelevolve,cao2026k}. 
Such agent-driven autoresearch systems are scaled to run at an extremely large scale, with groups of order $10^4$ concurrent agents on the Navier--Stokes Millennium Prize problem \citep{openai2026navierstokes}.

However, many problems still require careful research in multiagent systems. Long-running agents tend to plateau: independent runs of the same agent stay in distinct ``idea basins'' \citep{cai2026fork}, and single, parallel and communicating agents all stall as they accumulate history unless the search state is periodically discarded \citep{tan2026scaling}.
Whether many agents beat a single carefully curated one also remains debated: multiagent frameworks often assign roles, let agents converse or debate, or learn the communication topology \citep{qian2024chatdev,hong2024metagpt,wu2024autogen,du2023debate,zhang2025gdesigner}, but much of their gain can be matched by sampling and voting \citep{li2024more,choi2025debate}, and they fail in systematic ways \citep{cemri2025multiagent}.
In controlled comparisons, the benefit of coordination shrinks as single agents become more capable \citep{kim2026capable}, a single agent matches or outperforms multiagent systems at equal thinking-token budgets \citep{tran2026single}, and independent sampling beats agentic reasoning at fixed computational cost on competitive programming \citep{dong2026independentsamplingoutperformsagentic}.
Agents that act for different users can end up worse off than a single agent acting for everyone \citep{paliskara2026worse}, and dense communication accelerates diversity collapse \citep{chen2026diversity}.
On the other hand, communicating teams can match many more independent agents on hard tasks \citep{park2026scaling}, and many small parallel teams beat both one large team and independent agents at matched compute \citep{wang2026parallel}.
These mixed results motivate our compute- and time-matched comparison of independent agents against a single agent, together with the first-passage analysis of \Cref{sec:multi.scaling}, which predicts when a cohort should help. 

While this first release does not pursue agentic autoresearch, we will go into them in depth in future series.

\section{Semantic distance for code tasks} 
\label{sec:appendix-semantic}

This section specifies how we estimate the semantic distance for code programs (\Cref{sec:single.rewards}).
Directly comparing the source code of two programs can conflate genuine algorithmic differences with superficial or implementation-level changes.
Two programs may implement the same algorithm while differing substantially in variable names, control flow, data structures or code organization.
On the other hand, two programs with similar code can implement different algorithms, and a direct comparison of their code may treat them as the same.
As a result, embeddings computed directly from code may be sensitive to implementation choices that are irrelevant to the underlying algorithm.
We therefore compare programs through the natural-language descriptions of their approach.
Below, we describe how the descriptions of the programs are generated, embedded and compared.

\subsection{Program Descriptions, Embeddings and Similarity}
\label{sec:appendix-semantic-embedding}
\newcounter{promptbox}\renewcommand{\thepromptbox}{\thesubsection.\arabic{promptbox}}\renewcommand{\theHpromptbox}{\thesubsection.\arabic{promptbox}}
\newtcolorbox{textprompt}[2][]{enhanced, title={#2}, colback=black!2, colframe=black!30, colbacktitle=black!8, coltitle=black, fonttitle=\small\bfseries, boxrule=0.4pt, arc=2pt, left=4pt, right=4pt, top=2pt, bottom=2pt, fontupper=\ttfamily\footnotesize, before upper={\setlength{\parindent}{0pt}\setlength{\parskip}{0.5\baselineskip}\raggedright}, #1}

\textbf{Program descriptions.}\headtab A natural-language description should capture how a program solves the task rather than how it is written, so that programs implementing the same idea are described alike.
The description model (the \emph{describer}) receives the task context and the source code of the program (\Cref{prompt:semantic-describer-input}).
The task context describes the problem and the program interface. 
For bin packing (\Cref{sec:theory.binpack}), for example, it states that items arrive one at a time and must be placed in fixed-capacity bins so that as few bins as possible are used.
It also states that the given program implements \texttt{priority(item, bins)}, which returns a priority for each bin that can hold the current item, and that the item is placed in the highest-priority bin.
\Cref{prompt:semantic-describer} asks the describer for the overall approach the program uses to solve the task. 
This includes the main ideas that determine its behavior and how they work together.
We instruct the describer to not restate the task or list code elements, and to only use comments when they agree with the code.

Language-model inference is stochastic, so repeated calls of the describer on the same program give different descriptions.
We therefore generate $n_{\rm des}$ independent descriptions of each program, which reduces the dependence on any single description.
We also tested a verifier that checks each description against the code and has the describer revise descriptions that miss key details of the algorithm.
Interestingly, this verification does not improve how well the descriptions separate algorithm classes (\Cref{sec:appendix-semantic-benchmark}), so we do not use verification and revision as they increase the computational cost.

\setcounter{promptbox}{0}
\refstepcounter{promptbox}\label{prompt:semantic-describer-input}
\begin{textprompt}{Prompt~\thepromptbox: Describer input}
Task context: \textrm{\textit{$\langle$task context$\rangle$}}

Executable program: \textrm{\textit{$\langle$source code of the program$\rangle$}}
\end{textprompt}

\refstepcounter{promptbox}\label{prompt:semantic-describer}
\begin{textprompt}{Prompt~\thepromptbox: Describer instruction}
Describe the overall approach used by the executable program to solve the given task. Explain the main ideas that determine the program's behavior and, when relevant, describe how they work together. Do not merely restate the task or enumerate code elements. Write up to six concise sentences. Treat the executable program as authoritative. Use comments only when they are consistent with the program. Return only the description. Do not use Markdown fences.
\end{textprompt}

\textbf{Embedding.}\headtab We embed each description with DRAMA-1B~{\citep{ma-etal-2025-drama}}, a dense retriever trained to match natural-language queries with relevant documents, which returns unit-norm embeddings.
Each program $x$ therefore has $n_{\rm des}$ embeddings $\{e_m(x)\}_{m=1}^{n_{\rm des}}$, one for each of its descriptions.
Description embeddings of programs for the same task can share a large common component.
When this component is large relative to the program-specific residuals, it makes programs appear highly similar even when those residuals differ substantially.
To remove it, we subtract a fixed reference mean $\mu$, estimated from a reference set $\mathcal X_1$:
\begin{equation}
\mu=\frac{1}{|\mathcal X_1|\,n_{\rm des}}\sum_{x\in\mathcal X_1}\sum_{m=1}^{n_{\rm des}}e_m(x).
\label{eq:semantic-reference-mean}
\end{equation}

The reference set $\mathcal X_1$ sets the origin against which programs are compared, so its choice depends on the analysis.
For the semantic memory analysis (\Cref{sec:appendix-semantic-memory}), $\mathcal X_1$ contains the first programs of the trajectories and $\mu$ is the mean embedding of the starting programs.

{\textbf{Semantic similarity.}}\headtab We compare two programs $x$ and $y$ by the mean cosine similarity between their centered description embeddings,
\begin{equation}
s_{\rm sem}(x,y)=\frac{1}{n_{\rm des}^2}\sum_{m=1}^{n_{\rm des}}\sum_{n=1}^{n_{\rm des}}\cos\big(e_m(x)-\mu,\;e_n(y)-\mu\big),\qquad \cos(a,b)=\frac{a^\top b}{\lVert a\rVert_2\,\lVert b\rVert_2}.
\label{eq:semantic-similarity-cosine}
\end{equation}

\textbf{Semantic distance.}\headtab We define semantic distance as $1-s_{\rm sem}(x,y)$.
We further normalize it because the $n_{\rm des}$ descriptions of a program differ, so $s_{\rm sem}(x,x)<1$ in general and $1-s_{\rm sem}(x,y)$ would not vanish for identical programs.
Dividing the similarity by the self-similarities of the two programs gives the normalized distance:
\begin{equation}
d_{\rm sem}(x,y)=1-\frac{s_{\rm sem}(x,y)}{\sqrt{s_{\rm sem}(x,x)\,s_{\rm sem}(y,y)}},
\label{eq:semantic-distance-normalized}
\end{equation}
which vanishes for identical programs described in identical ways.

\phantomsection\label{app:semantic-resolution}\textbf{Fuzziness of the semantic distance.}\headtab Because every description of a program is a separate stochastic generation, the semantic distance between two programs vanishes only when they happen to be the same programs described in the exact same way. Thus two independent sets of descriptions of the same program generically lie at a nonzero distance, which sets the resolution of $d_{\rm sem}$. We quantify this ``fuzziness'' of the semantic distance by the mean distance of a program from itself, 
\begin{equation}
d_{\rm fuzz}=\E_x\big[d_{\rm sem}(x,x')\big], 
\end{equation}
where $x'$ denotes the same program represented by an independent set of $n_{\rm des}$ descriptions.

We measured this distance on the $14{,}230$ bin-packing programs written by Muse Spark 1.3 at low effort, comparing embeddings generated by $5$ descriptions with those generated by $5$ additional independently-queried descriptions.  Comparing the mean embedding of descriptions $1$--$5$ with that of descriptions $6$--$10$ of the same program gives $d_{\rm fuzz}=0.28$--$0.35$, depending on the setting ($5$--$95\%$ of programs: $0.15$--$0.49$), about a third of the semantic distance between unrelated programs ($\approx1$). As a function of the number of descriptions, $d_{\rm fuzz}(n)=1-nc/(1+(n-1)c)$, with $c$ the mean cosine between the centered descriptions of the same program,\footnote{If the centered description embeddings of a program have equal norms and every pair of different descriptions has mean cosine $c$, the mean $m$ of $n$ of them has $|m|^2=(1+(n-1)c)/n$ in units of the squared norm: the $n$ diagonal terms contribute $1$ and the $n(n-1)$ others $c$. The means $m_A$ and $m_B$ of two disjoint sets of $n$ descriptions have $m_A\cdot m_B=c$, since all $n^2$ cross pairs are different descriptions. Their cosine is therefore $nc/(1+(n-1)c)$, the Spearman--Brown formula for the reliability of an average of $n$ measurements, and $1-\cos(m_A,m_B)$ is $d_{\rm sem}$ of \Cref{eq:semantic-distance-normalized}. It gives $d_{\rm fuzz}=1-c$ for $n=1$ and $d_{\rm fuzz}\approx(1-c)/(nc)$ for large $n$.} to within $0.005$ for every $n=1,\dots,5$. With this relation, $d_{\rm fuzz}$ at $n_{\rm des}=5$ is $0.27$--$0.31$ for the medium-effort bin-packing programs, $0.37$--$0.59$ for square matrix multiplication and $0.22$--$0.34$ for function minimization, and it decreases only slowly with the number of descriptions ($\approx0.2$ at $n_{\rm des}=10$ for bin packing). This limit does not affect the bin packing benchmark, whose seven classes are far apart, but it matters when comparing variants of one idea, as in the reward correlations of \Cref{app:roughness}. 

\begin{table}[!t]
\centering
\footnotesize
\renewcommand{\arraystretch}{1.12}
\caption{The seven algorithms of the bin packing benchmark and the high-level descriptions used to generate programs.}
\label{tab:benchmark-algorithms}
{
\begin{tabular}{>{\raggedright\arraybackslash}p{0.20\linewidth} >{\raggedright\arraybackslash}p{0.73\linewidth}}
\toprule
Algorithm & Description \\
\midrule
Best Fit & Among feasible already-open bins, select the bin with the smallest remaining capacity after placement. Open a new bin only when no already-open bin can accommodate the item. \\
Worst Fit & Among feasible already-open bins, select the bin with the largest remaining capacity after placement. Open a new bin only when no already-open bin can accommodate the item. \\
Almost Worst Fit & Order feasible already-open bins by their remaining capacity after placement, from largest to smallest, and select the second bin in this ordering. Select the only feasible bin when there is one, and open a new bin when there is none. \\
Fixed-Target Fit & A threshold strictly between zero and one specifies the desired fraction of bin capacity remaining after placement. Among feasible already-open bins, select the bin whose remaining-capacity fraction after placement is closest to the given threshold. Open a new bin only when no already-open bin can accommodate the item. \\
First Fit & Examine already-open bins in their creation order and place the arriving item in the first bin with sufficient remaining capacity. Open a new bin only when no already-open bin can accommodate the item. \\
Thresholded Bin Completion & A threshold strictly between zero and one specifies the largest fraction of bin capacity that may remain after placement. Among feasible already-open bins satisfying this threshold, select the bin with the smallest remaining capacity after placement. Open a new bin when no already-open bin satisfies the threshold, even if another already-open bin could accommodate the item. \\
Sum of Squares & For each possible placement among the bins supplied to the program, compute the resulting numbers of partially filled bins at each fill level and select the placement that minimizes the sum of the squared counts. This rule evaluates how a placement changes the distribution of the currently observable bin states rather than only the remaining capacity of the selected bin after placement. \\
\bottomrule
\end{tabular}}
\end{table}

\subsection{Bin packing benchmark}
\label{sec:appendix-semantic-benchmark}
To evaluate our method and to understand the role of its design choices, we construct the bin packing benchmark, which consists of programs with known algorithm classes.
We use it to compare the performance and computational cost of different describer models, description prompts and the number of descriptions per program.

\textbf{Benchmark Generation.}\headtab We constructed a benchmark of programs that implement seven different heuristic algorithms for the online bin packing problem: first fit, best fit, worst fit, almost worst fit, fixed-target fit, thresholded bin completion and sum of squares (\Cref{tab:benchmark-algorithms}).
For each algorithm, we gave GPT-5.5 the task context and a high-level description of the algorithm and asked it to write an executable program.
To obtain diverse implementations, we also gave it the programs we had already accepted for that algorithm and required the new program to differ substantively from them in its mathematical realization, control flow, data flow, helper decomposition or data representation.
We then used Claude Opus 5.5 as a verifier to check whether the program implements the algorithm correctly, and accepted the programs that passed.
We kept ten accepted programs per algorithm, resulting in $70$ total programs.

\begin{figure}[!t]
\centering
\includegraphics[width=\linewidth]{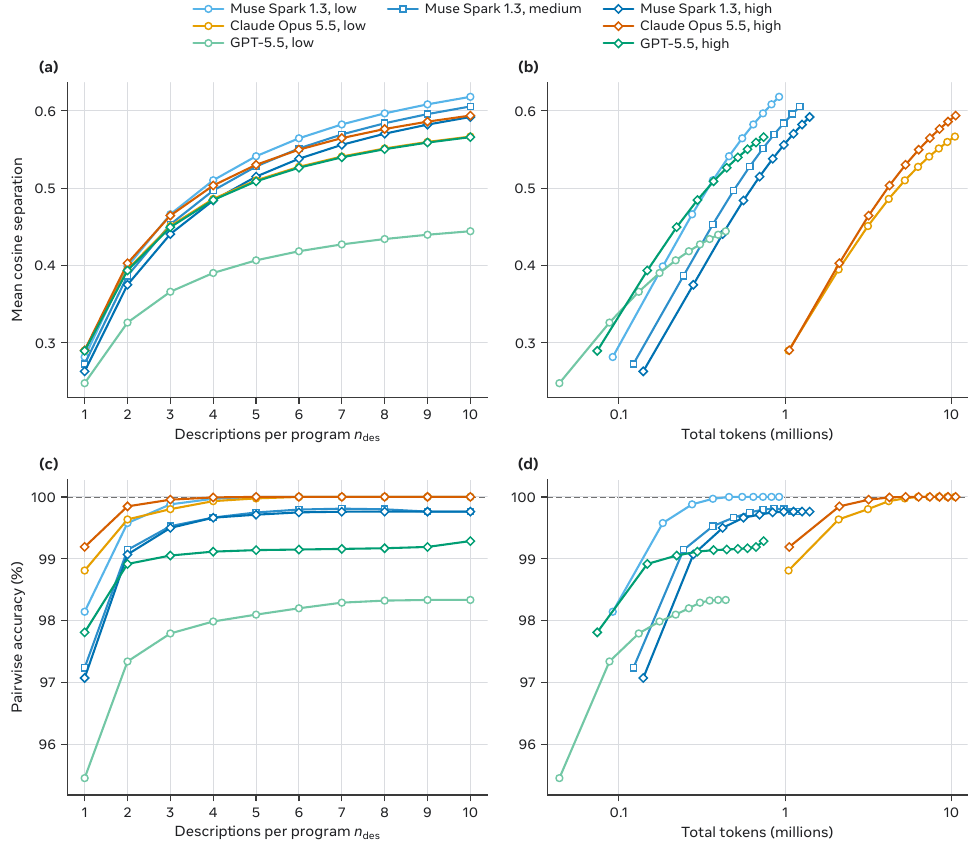}
\caption{Separation of the seven algorithm classes of the bin packing benchmark by the descriptions of different describer models. (a, b) Mean cosine separation and pairwise accuracy (c, d) against the number of descriptions per program $n_{\rm des}$ (a, c) and against the total tokens used to generate the descriptions (b, d), with one point for each $n_{\rm des}$ from $1$ to $10$. Colors denote the describer model and markers its reasoning effort. Muse Spark 1.3 at medium effort is the default describer model used in this work.}
\label{fig:semantic-describers}
\end{figure}

\textbf{Evaluation.}\headtab We instruct the describer model to write ten independent descriptions of every benchmark program, using the describer instruction (\Cref{prompt:semantic-describer}) with the bin-packing task context and program interface (\Cref{prompt:semantic-describer-input}).
We embed every description with DRAMA-1B (\Cref{sec:appendix-semantic-embedding}) and compare each pair of programs by the similarity of their descriptions.
A good describer gives programs of the same class more similar descriptions than programs of different classes.
To examine how well different describer models separate the classes from one another, we define two metrics, the \emph{mean cosine separation} and the \emph{pairwise accuracy}.
Both compare a program $x$ of class $\mathcal C$ with the other programs of its class and with the programs of another class $\mathcal C'$.
The cosine separation is the mean similarity of $x$ to the other programs of its class minus its mean similarity to the programs of $\mathcal C'$,
\begin{equation}
\Delta(x,\mathcal C')=\frac{1}{|\mathcal C|-1}\sum_{y\in\mathcal C\setminus\{x\}} s(x,y)\;-\;\frac{1}{|\mathcal C'|}\sum_{z\in\mathcal C'} s(x,z),
\label{eq:describer-separation}
\end{equation}
where $s(x,y)=\cos\big(\bar e(x)-\mu,\;\bar e(y)-\mu\big)$ is the cosine similarity of the mean description embeddings $\bar e(x)=\frac{1}{n_{\rm des}}\sum_{m=1}^{n_{\rm des}}e_m(x)$, centered on the mean $\mu$ of all description embeddings of the bin packing benchmark.
It is a large positive value when $x$ is closer to its own class than to $\mathcal C'$.
The mean cosine separation further averages $\Delta(x,\mathcal C')$ over all programs $x$ and pairwise classes $\mathcal{C}$ and $ \mathcal C'$.
For the pairwise accuracy, we classify each program $x$ between its own class and each other class $\mathcal C'$, assigning it to the class whose programs are more similar to it on average.
This classification is correct when $\Delta(x,\mathcal C')>0$, and the pairwise accuracy is the fraction of correct classifications over all programs and other classes.

\textbf{Lexical and code-embedding baselines.}\headtab To test whether the descriptions are needed in the first place, we compare the natural-language description embeddings with two representations of the source code (\Cref{tab:describer-code-baselines}).
The first code representation is a classical lexical baseline, TF-IDF~\citep{salton1988term}, which represents a program by the counts of its Python tokens, with comments and layout removed, each weighted by how rare the token is across the $70$ programs.
Two programs are therefore similar under TF-IDF when they share tokens.
The second embeds the source code directly, with CodeRankEmbed~\citep{suresh2025cornstack}, an embedding model trained for code retrieval.
\Cref{tab:describer-code-baselines} shows that compared to the natural-language description embeddings, the two baselines perform poorly.
TF-IDF reaches a mean cosine separation of $0.07$ and a pairwise accuracy of $83\%$, and the code embeddings reach $0.23$ and $85\%$, against $0.53$ and $99.7\%$ for the descriptions.
To test whether the embedding model confounds this comparison, we also embed the descriptions with CodeRankEmbed and the source code with DRAMA-1B.
The descriptions embedded with CodeRankEmbed reach a mean cosine separation of $0.57$ and a pairwise accuracy of $99.7\%$, and the code embedded with DRAMA-1B reaches $0.20$ and $88\%$.
With either embedding model, the natural-language descriptions separate the classes more than twice (as measured by the mean cosine separation) compared to the code, so the gap comes from the descriptions and not from the embedding model.

\begin{table}[!t]
\centering
\small
\caption{
\emph{Natural-language description embeddings separate the algorithm classes of the bin packing benchmark far better than the source code of the program. 
}%
Mean cosine separation and pairwise accuracy computed using three representations of the benchmark programs: embedded natural-language descriptions, embedded source code and TF-IDF vectors of the source code. Descriptions are generated using Muse Spark 1.3 at medium effort, with $n_{\rm des}=5$ descriptions per program. Descriptions and source code are each embedded with DRAMA-1B~\citep{ma-etal-2025-drama} or CodeRankEmbed~\citep{suresh2025cornstack}, and TF-IDF~\citep{salton1988term} serves as a lexical baseline.
}
\label{tab:describer-code-baselines}
\begin{tabular}{lcc}
\toprule
Representation & Mean cosine separation & Pairwise accuracy (\%) \\
\midrule
DRAMA-1B on descriptions & 0.528 & 99.7 \\
CodeRankEmbed on descriptions & 0.572 & 99.7 \\
\midrule
TF-IDF on code & 0.066 & 82.9 \\
CodeRankEmbed on code & 0.227 & 84.8 \\
DRAMA-1B on code & 0.204 & 88.1 \\
\bottomrule
\end{tabular}
\end{table}

{\textbf{The effect of describer models and number of descriptions.}\headtab \Cref{fig:semantic-describers} compares three describer models, Muse Spark 1.3, Claude Opus 5.5 and GPT-5.5, at different reasoning levels.
For every describer model, the mean cosine separation grows quickly with the number of descriptions per program up to about $n_{\rm des}=5$ and more slowly beyond it (\Cref{fig:semantic-describers}(a)).
Averaging more descriptions reduces the noise of a single description, so programs of the same class move closer together relative to programs of other classes.
The pairwise accuracy saturates much earlier. It exceeds $99\%$ from $n_{\rm des}=3$ for every describer model except GPT-5.5 at low effort, which levels off at about $98\%$ (\Cref{fig:semantic-describers}(c)).
Muse Spark 1.3 and Claude Opus 5.5 separate the classes about equally well, and their reasoning effort matters little.
GPT-5.5 separates them almost as well at high effort but clearly worse at low effort.

The describer models differ much more in computational cost, as shown in \Cref{fig:semantic-describers}(b, d).
For the same $n_{\rm des}$, Claude Opus 5.5 uses about nine times more tokens than Muse Spark 1.3 at medium effort, so at equal computational cost Muse Spark 1.3 and GPT-5.5 separate the classes much better.
We therefore use Muse Spark 1.3 at medium effort with $n_{\rm des}=5$ descriptions per program for all descriptions in this work.}

\begin{figure}[!t]
\centering
\includegraphics[width=\linewidth]{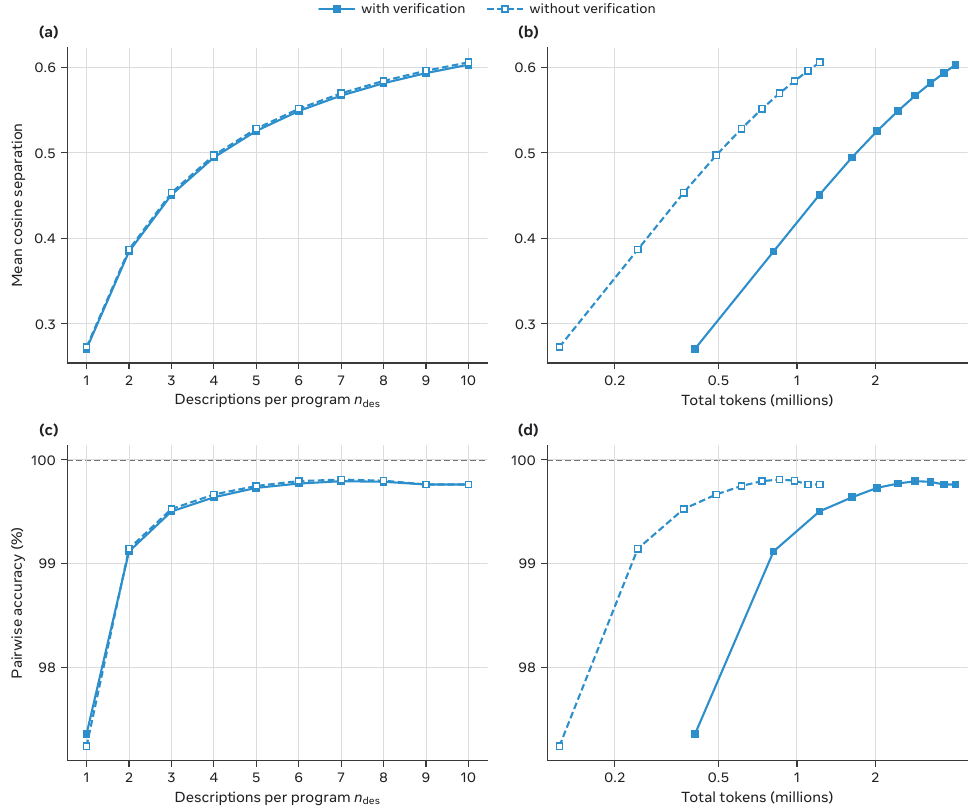}
\caption{Verification barely changes the performance on the bin packing benchmark. Mean cosine separation (a, b) and pairwise accuracy (c, d) of Muse Spark 1.3 at medium effort against the number of descriptions per program $n_{\rm des}$ (a, c) and against the total tokens (b, d), for descriptions verified and revised until approved (solid lines and filled markers, \Cref{prompt:semantic-verifier,prompt:semantic-revision}) and without verification (dashed lines and open markers).}
\label{fig:semantic-describers-verification}
\end{figure}

\textbf{Verification.}\headtab A generated description may deviate from the instruction or include claims unsupported by the code.
We therefore tested a variant in which a \emph{verifier} model (\Cref{prompt:semantic-verifier,prompt:semantic-verifier-input}) checks whether the description is factually supported by the code and follows the describer instruction.
If a description is rejected, the review is returned to the describer, which revises the description accordingly (\Cref{prompt:semantic-revision,prompt:semantic-revision-input}).
A description that is still rejected after ten revisions is discarded and generated again, so every description is approved.
\Cref{fig:semantic-describers-verification} shows that verifying and revising the descriptions does not improve the performance on the bin packing benchmark.
For Muse Spark 1.3 at medium effort, the mean cosine separation and the pairwise accuracy are almost the same with and without verification, while verification roughly triples the tokens.
The other describer models of \Cref{fig:semantic-describers} behave the same way.
We do not verify the descriptions in our setup to reduce the computational cost.

\setcounter{promptbox}{0}
\refstepcounter{promptbox}\label{prompt:semantic-verifier}
\begin{textprompt}{Prompt~\thepromptbox: Verifier instruction}
Review whether the proposed natural-language description accurately and completely describes the executable program and follows the description system instruction. Check that every claim is supported by the program, all required substantive information is included, and prohibited information is excluded. Report only substantive errors or unresolved uncertainty, not stylistic preferences.

Return valid JSON with exactly three fields named approved, issues, and summary. Do not use aliases or additional fields. Set approved to true only when no substantive issue or unresolved uncertainty remains. Each entry in issues must contain exactly two nonempty string fields named problem and required\_change. If approved is true, issues must be empty. If approved is false, issues must contain at least one entry.

Treat the executable program as authoritative. Do not use Markdown fences.
\end{textprompt}

\refstepcounter{promptbox}\label{prompt:semantic-verifier-input}
\begin{textprompt}{Prompt~\thepromptbox: Verifier input}
Task context: \textrm{\textit{$\langle$task context$\rangle$}}

Description system instruction: \textrm{\textit{$\langle$describer instruction (\Cref{prompt:semantic-describer})$\rangle$}}

Executable program: \textrm{\textit{$\langle$source code of the program$\rangle$}}

Proposed description: \textrm{\textit{$\langle$description$\rangle$}}
\end{textprompt}

\refstepcounter{promptbox}\label{prompt:semantic-revision}
\begin{textprompt}{Prompt~\thepromptbox: Revision instruction}
Revise the natural-language description of the executable program to satisfy the description system instruction and address every substantive issue identified in the review. Correct unsupported claims, add missing required information, and remove prohibited information. Preserve content that is already correct and permitted. Treat the executable program as authoritative. Return only the revised description. Do not use Markdown fences.
\end{textprompt}

\refstepcounter{promptbox}\label{prompt:semantic-revision-input}
\begin{textprompt}{Prompt~\thepromptbox: Revision input}
Task context: \textrm{\textit{$\langle$task context$\rangle$}}

Description system instruction: \textrm{\textit{$\langle$describer instruction (\Cref{prompt:semantic-describer})$\rangle$}}

Executable program: \textrm{\textit{$\langle$source code of the program$\rangle$}}

Current description: \textrm{\textit{$\langle$description$\rangle$}}

Review: \textrm{\textit{$\langle$review$\rangle$}}
\end{textprompt}

\FloatBarrier

{\textbf{Description prompt.}}\headtab We also compared the general description of \Cref{prompt:semantic-describer} with descriptions that focus only on the algorithm or only on the implementation, and with embeddings of the raw code.
The general description separates the algorithm classes best, ahead of algorithm descriptions, implementation descriptions and raw code, so we use it throughout.

\subsection{Semantic distance and memory}
\label{sec:appendix-semantic-distance-memory}

\subsubsection{Semantic memory}
\label{sec:appendix-semantic-memory}

Semantic memory measures how much the current program of a search depends on its trajectory, which is a signature of glassy dynamics (\Cref{sec:multi.nk}).
A single trajectory gives no reference for this, so we compare several independent trajectories on the same task and ask whether each stays closer to its own earlier programs than to the programs of the others.
For completeness, we restate its definition from \Cref{sec:multi.nk} and then specify the programs it uses.

{\color{black}\textbf{Agent-identity memory.}}\headtab Consider $n$ agents working on the same task and let $x_i(t)$ be the program of agent $i$ at step $t$.
The mean distance between the programs of the same agent at a waiting time $t_w$ and a lag $t$ later is
\begin{equation*}
    D_{\textrm{self}}(t_w, t_w+t) = \frac{1}{n} \sum_{i=1}^n d_{\rm sem}\left(x_i(t_w), x_i(t_w + t)\right),
\end{equation*}
and the mean distance between the programs of different agents at the same two times is
\begin{equation*}
    D_{\textrm{cross}}(t_w, t_w+t) = \frac{1}{n(n-1)} \sum_{i\neq j}^n d_{\rm sem}\left(x_i(t_w), x_j(t_w + t)\right).
\end{equation*}
The agent-identity memory of \Cref{eq:aim} compares the two,
\begin{equation*}
    M(t_w, t_w + t) = \frac{D_{\textrm{cross}}(t_w, t_w+t) - D_{\textrm{self}}(t_w, t_w+t)}{D_{\textrm{cross}}(t_w, t_w+t)}.
\end{equation*}
It equals one at zero lag, because $d_{\rm sem}$ vanishes for identical programs, and decays to zero when an agent is no closer to its own past program than to the past programs of other agents.
The relaxation time $\tau_r$ ($\tau_{1/2}$ in \Cref{fig:binpack_aim}) is the smallest lag at which $M(t_w,t_w+\tau_r)=1/2$.
In an ergodic system $M$ decays quickly and $\tau_r$ does not depend on $t_w$.
In a glassy system $M$ either never decays to zero (freezing) or decays with a relaxation time that grows with $t_w$ (aging).
\Cref{fig:binpacking-semantic-drift} shows the semantic $D_{\textrm{self}}$ of single agents and \Cref{fig:binpack_aim} the semantic memory of bin-packing Metropolis agents.

{\color{black}\textbf{Programs and reference set.}}\headtab For the Metropolis harness, $x_i(t)$ is the current program of agent $i$ after the acceptance decision at step $t$, that is, the program $x_t$ kept in its context (\Cref{sec:single.rewards}).
For IID sampling, $x_i(t)$ is the program generated at step $t$.
We center the description embeddings (\Cref{eq:semantic-reference-mean}) on the reference set $\mathcal X_1$ of the first programs of the IID and $T=0$ Metropolis trajectories together.
Then $\mu$ is the embedding of a typical starting program, and IID sampling and all temperatures are measured from the same origin.
Programs generated with the diversity prompt are centered on the first programs of that prompt.

\begin{figure*}[!tbp]
    \centering
    \includegraphics[width=\linewidth,height=0.85\textheight,keepaspectratio]{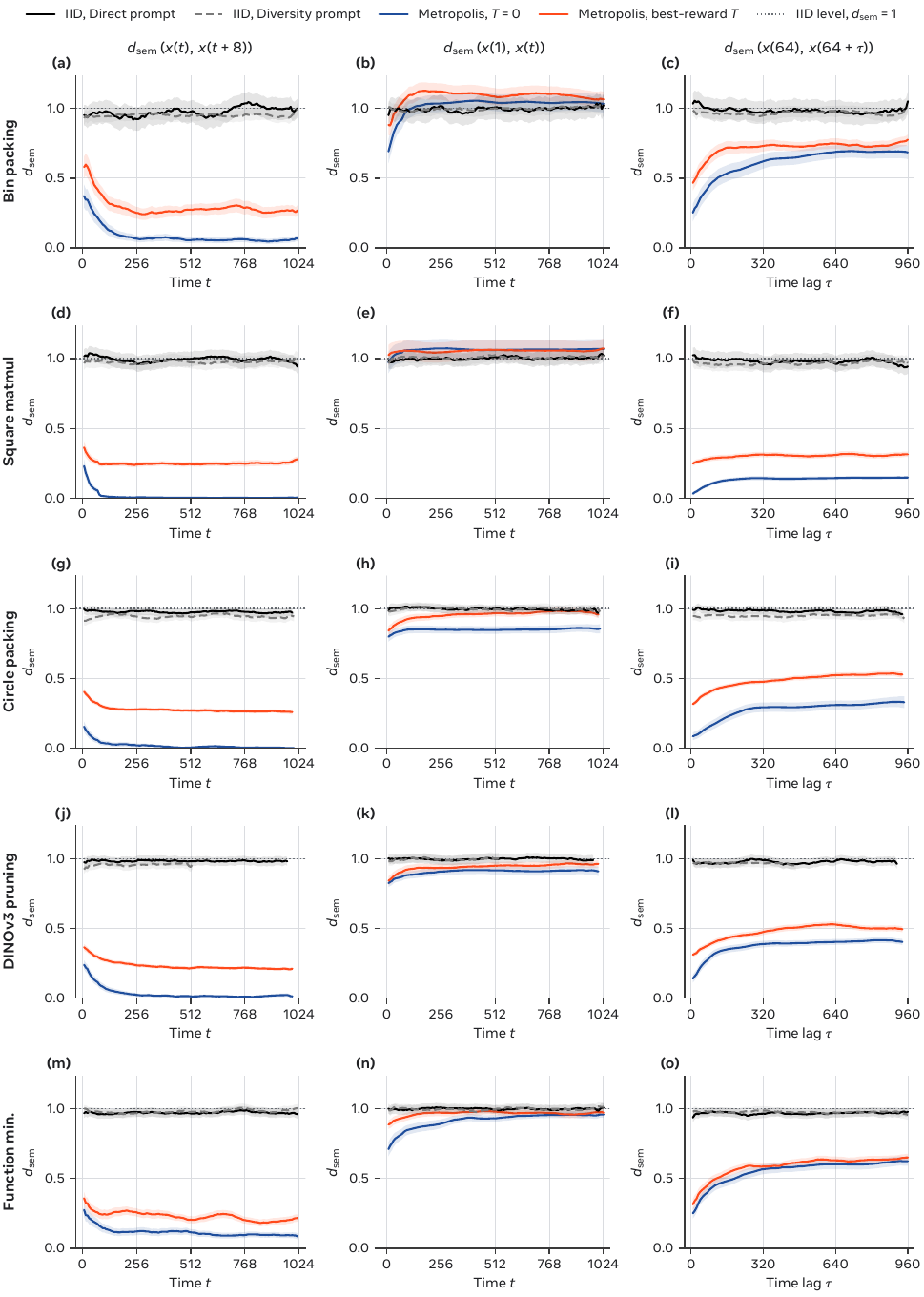}
    \caption{{\emph{Semantic distance of IID sampling and the Metropolis harness in five code tasks.} Rows show the tasks, with Muse Spark 1.3 at low effort, and at medium effort for square matrix multiplication and function minimization. The columns are those of \Cref{fig:binpacking-semantic-drift}. Colors denote IID sampling with the Direct prompt (black) and the Diversity prompt (gray dashed), and the Metropolis harness at $T=0$ (blue) and at the best-reward temperature of \Cref{fig:binpacking-semantic-drift} (orange-red). The dotted line marks the IID level $d_{\rm sem}=1$. Lines show the mean over runs, and bands show $\pm1$ standard error.}}
    \label{fig:semantic-distance-iid-metropolis}
\end{figure*}

\Cref{fig:semantic-distance-iid-metropolis} shows the IID sampling results corresponding to \Cref{fig:binpacking-semantic-drift}. IID programs are unrelated to each other and to the first program, so their semantic distance stays at $d_{\rm sem}\approx1$ in every column and at all times, with and without the Diversity prompt. The Metropolis curves lie well below this level.

\subsection{Exploring the semantic space of autoresearch programs}
\label{sec:appendix-semantic-clustering}
Given the programs of an autoresearch run, we would like to understand how many distinct program families its agents explore during the search.
Such families can act like separate basins of the reward landscape, and identifying these basins can help us understand the different strategies that the agents use to explore the landscape.
For example, agents that find genuinely different approaches would move between several basins, while agents that refine variations of one approach would mostly stay within a single basin.
We cluster the programs with $k$-means and then assign an algorithm family to each cluster and then analyze how individual walkers move between them.

\textbf{Program vectors.}\headtab Let $\mathcal D$ be the set of distinct programs of autoresearch runs that we compare, and represent each program $x\in\mathcal D$ by its mean description embedding $\bar e(x)=\frac{1}{n_{\rm des}}\sum_{m=1}^{n_{\rm des}}e_m(x)$. Then, the corresponding normalized program vector is given by:
\begin{equation}
u(x)=\frac{\bar e(x)-\bar e_{\mathcal D}}{\lVert\bar e(x)-\bar e_{\mathcal D}\rVert_2}, 
\label{eq:cluster-vector}
\end{equation}
where $e_{\mathcal D}=\frac{1}{|\mathcal D|}\sum_{x\in\mathcal D}\bar e(x)$ is the mean embedding vector of the program set $\mathcal{D}$.

\textbf{Clustering.}\headtab We cluster the program vectors with $k$-means.
For a given number of clusters $\kappa$, $k$-means places $\kappa$ centroids, assigns every program to its nearest centroid and chooses the centroids that minimize the mean squared distance between the program vectors and their centroids.
We keep the partition with the lowest mean squared distance over ten random initializations of the centroids.

To choose $\kappa$, we measure how well the clusters are separated from one another.
For programs $x$ and $y$, let $s(x,y)=u(x)^\top u(y)$ be the cosine similarity of their program vectors (\Cref{eq:cluster-vector}) and $1-s(x,y)$ their cosine distance.
For a program $x$ of cluster $\mathcal C$, the mean similarity to the other programs of its cluster is given by
\begin{equation*}
s_{\rm own}(x)=\frac{1}{|\mathcal C|-1}\sum_{y\in\mathcal C\setminus\{x\}}s(x,y),
\end{equation*}
and the mean similarity to the programs of the most similar cluster is given by
\begin{equation*}
s_{\rm near}(x)=\max_{\mathcal C'\neq\mathcal C}\frac{1}{|\mathcal C'|}\sum_{y\in\mathcal C'}s(x,y).
\end{equation*}
Then, the \emph{cluster separation} of the partition~\citep{rousseeuw1987silhouettes} is
\begin{equation}
S(\kappa)=\frac{1}{|\mathcal D|}\sum_{x\in\mathcal D}\frac{s_{\rm own}(x)-s_{\rm near}(x)}{\max\big(1-s_{\rm own}(x),\,1-s_{\rm near}(x)\big)}.
\label{eq:cluster-separation}
\end{equation}
The denominator normalizes each term to lie between $-1$ and $1$.
$S(\kappa)$ is close to one when every program is much more similar to its own cluster than to any other, close to zero when programs lie between clusters, and negative when they are more similar to another cluster than to their own.

\begin{figure}[!t]
\centering
\includegraphics[width=\linewidth]{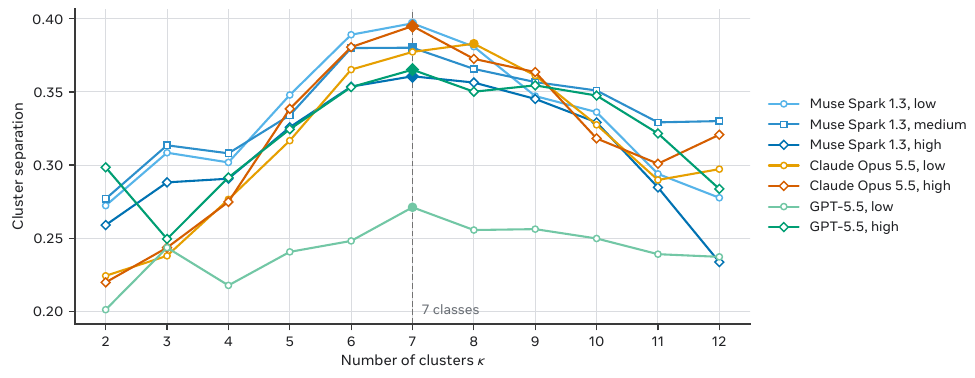}
\caption{Cluster separation peaks at the seven algorithm classes of the bin packing benchmark for six of the seven describer models. 
Each line shows the cluster separation $S(\kappa)$ (\Cref{eq:cluster-separation}) against the number of clusters $\kappa$ for one describer model with $n_{\rm des}=5$ descriptions per program. Filled markers show the largest separation of each describer model.}
\label{fig:cluster-separation}
\end{figure}

Starting from an optimal clustering, splitting a group of similar programs into two clusters lowers $S$, because the programs on either side of the cut are almost as similar to the other half as to their own, so $s_{\rm near}(x)$ comes close to $s_{\rm own}(x)$.
On the other hand, merging two separate groups into one cluster also lowers $S$, because $s_{\rm own}(x)$ then averages over the programs of the other group, which are dissimilar to $x$, and falls toward $s_{\rm near}(x)$.
$S(\kappa)$ is therefore largest when the clusters match the groups.
We compute $S(\kappa)$ for $\kappa=2,\dots,12$ and select the $\kappa$ at which it is largest.
On the bin packing benchmark, $S(\kappa)$ is largest at the seven algorithm classes for six of the seven describer models, and at $\kappa=8$ for Claude Opus 5.5 at low effort (\Cref{fig:cluster-separation}).

{\textbf{Cluster names.}}\headtab To interpret the clusters, we name them with a language model.
{A cluster can contain thousands of programs, so we represent each cluster by $40$ of its programs drawn at random, each with two of its $n_{\rm des}=5$ descriptions.}
GPT-6.1 Sol at high reasoning effort receives the programs of all $\kappa$ clusters in a single call (\Cref{prompt:cluster-naming,prompt:cluster-naming-input}), so that it can choose names that tell the clusters apart.
{For each cluster, it returns a short, general name of two to four words for the approach that most of its programs share} and one or two sentences on how they differ from the programs of the other clusters.
The prompt gives the task and the size of each cluster, but not the rewards.

\setcounter{promptbox}{0}
\refstepcounter{promptbox}\label{prompt:cluster-naming}
\begin{textprompt}{Prompt~\thepromptbox: Cluster-naming instruction}
You are an expert in \textrm{\textit{$\langle$domain, e.g.\ online bin-packing heuristics$\rangle$}}. You name groups of programs from descriptions of what the programs do. Reply with one JSON object and nothing else.
\end{textprompt}

\refstepcounter{promptbox}\label{prompt:cluster-naming-input}
\begin{textprompt}{Prompt~\thepromptbox: Cluster-naming input}
Task: \textrm{\textit{$\langle$task statement$\rangle$}}

The programs written for this task in one experiment (\textrm{\textit{$\langle$task, model, setting$\rangle$}}) were clustered into \textrm{\textit{$\langle \kappa\rangle$}} clusters by the embeddings of their descriptions. Below are 40 programs drawn at random from each cluster; each program has 2 independent descriptions.

For each cluster give:\\
- "name": a short, general name (2 to 4 words) for the broad algorithmic approach that most programs of the cluster share, chosen so that it distinguishes this cluster from the other clusters. Name the common approach, not refinements, constants or special cases that only some of the programs have;\\
- "description": one or two sentences on what most of the cluster's programs have in common and how they differ from the other clusters.

Reply with exactly \{"clusters": [\{"cluster": 1, "name": "...", "description": "..."\}, ...]\}, one entry per cluster, in cluster order.

=== Cluster 1 (\textrm{\textit{$\langle$size$\rangle$}} programs) ===\\
Program 1.1:\\
- \textrm{\textit{$\langle$description 1$\rangle$}}\\
\dots\\
- \textrm{\textit{$\langle$description 2$\rangle$}}\\
\textrm{\textit{$\langle$programs 1.2 to 1.40, then the other clusters in the same format$\rangle$}}
\end{textprompt}

\subsubsection{Effect of the diversity prompt and temperature}
\label{sec:appendix-semantic-clustering-effects}

Now equipped with the clustering method, we will analyze how the diversity prompt and the Metropolis temperature change the dynamics in the semantic space.
In both cases, we cluster the programs of the compared settings together and ask how the programs of each setting fall into the clusters.

\begin{figure}[!t]
\centering
\includegraphics[width=\linewidth]{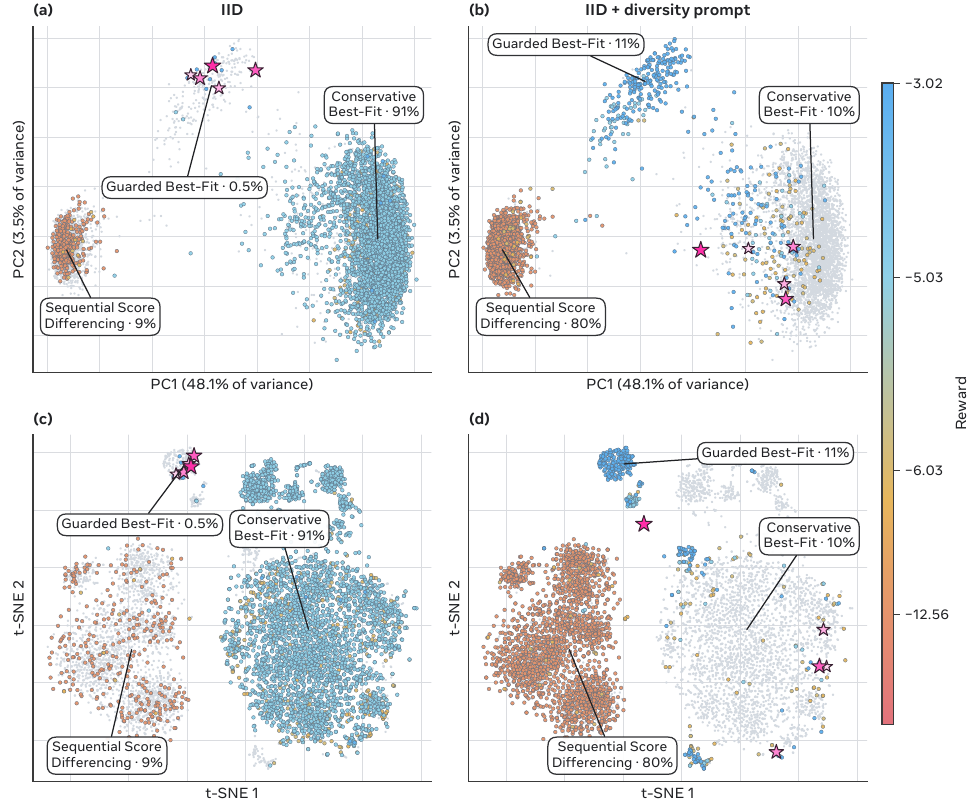}
\caption{\emph{The diversity prompt moves most bin-packing programs out of the best-fit family.} (Top) PCA and (bottom) t-SNE maps of the bin-packing programs of Claude Opus 5.5 at medium effort, sampled with IID without (left) and with (right) the diversity prompt. The color shows the reward, and the gray dots show the programs of the other setting. The stars mark the five highest-reward programs of each setting. The labels mark the three clusters identified using $k$-means, with names generated by GPT-6.1 Sol.}
\label{fig:cluster-example-maps}
\end{figure}

{\color{black}\textbf{The effect of the diversity prompt.}}\headtab The diversity prompt asks the model for programs that avoid the most common strategy families of a task, such as best fit in bin packing.
To test whether it changes the sampled program families, we plot PCA and t-SNE maps of the bin-packing programs that Claude Opus 5.5 writes at medium effort with and without the diversity prompt (\Cref{fig:cluster-example-maps}).
The maps show three groups of programs, identified with $k$-means on both settings together.
GPT-6.1 Sol names them Conservative Best-Fit, Sequential Score Differencing and Guarded Best-Fit.
Without the diversity prompt, the model writes mostly one kind of program, with $91\%$ of its programs labeled as Conservative Best-Fit.
With the diversity prompt, the model $80\%$ of the time generates programs from the Sequential Score Differencing family, which it rarely generates otherwise.
A further $11\%$ belong to Guarded Best-Fit, which hardly appears without the prompt ($0.5\%$), and only $10\%$ remain in Conservative Best-Fit.
The diversity prompt therefore replaces the dominant family with others.

\begin{figure}[!t]
\centering
\includegraphics[width=\linewidth]{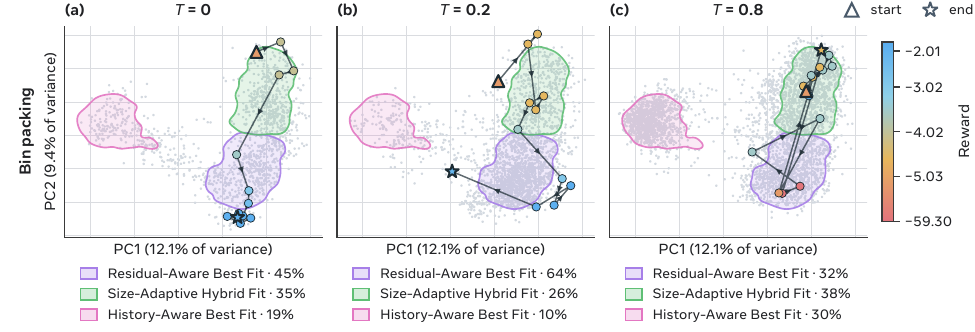}\\[2mm]
\includegraphics[width=\linewidth]{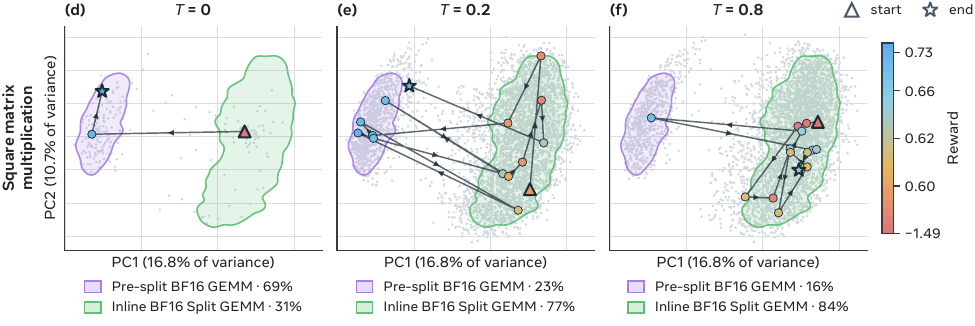}
\caption{\emph{Higher Metropolis temperature walkers keep moving between clusters, whereas walkers at $T=0$ rarely change cluster.} PCA maps of the bin-packing programs of Muse Spark 1.3 at low effort (top) and the square-matrix-multiplication programs of Muse Spark 1.3 at medium effort (bottom), for Metropolis walkers at $T=0$, $0.2$ and $0.8$ from left to right. The gray dots show the programs held by all $32$ walkers at that temperature. The lines show the trajectory of the walker that reaches the highest reward at that temperature, with arrows in the direction of time, a triangle at its first program and a star at its last. The color shows the reward. The shaded regions mark the clusters identified using $k$-means, with names generated by GPT-6.1 Sol.}
\label{fig:cluster-walker-map}
\end{figure}

{\color{black}\textbf{The effect of the Metropolis temperature.}}\headtab
\Cref{fig:cluster-walker-map} shows the trajectories of Metropolis walkers at different temperatures, projected onto the first two principal components of the semantic space, on two tasks: bin packing with Muse Spark 1.3 at low reasoning effort, and square matrix multiplication with Muse Spark 1.3 at medium reasoning effort.
To compare walkers at different temperatures in the same space, we perform PCA and clustering on the programs of all three temperatures of a task together.
In bin packing, a walker changes its cluster $3.6$ times on average at $T=0$, $7.3$ times at $T=0.2$ and $20$ times at $T=0.8$.
Every walker visits all three clusters at $T=0.8$, against $6$ of $32$ walkers at $T=0$.
In square matrix multiplication, a walker changes its cluster $1.1$ times on average at $T=0$, $44$ times at $T=0.2$ and $34$ times at $T=0.8$, and all $32$ walkers at $T=0$ end in the Pre-split BF16 GEMM cluster.
Higher temperatures thus keep walkers moving between clusters throughout the run, whereas walkers at $T=0$ rarely change their approach.

\section{Details of each autoresearch task}\label{sec:ar tasks}

\subsection{Bin packing}

\begin{figure*}[!tbp]
    \centering
    \paperplot{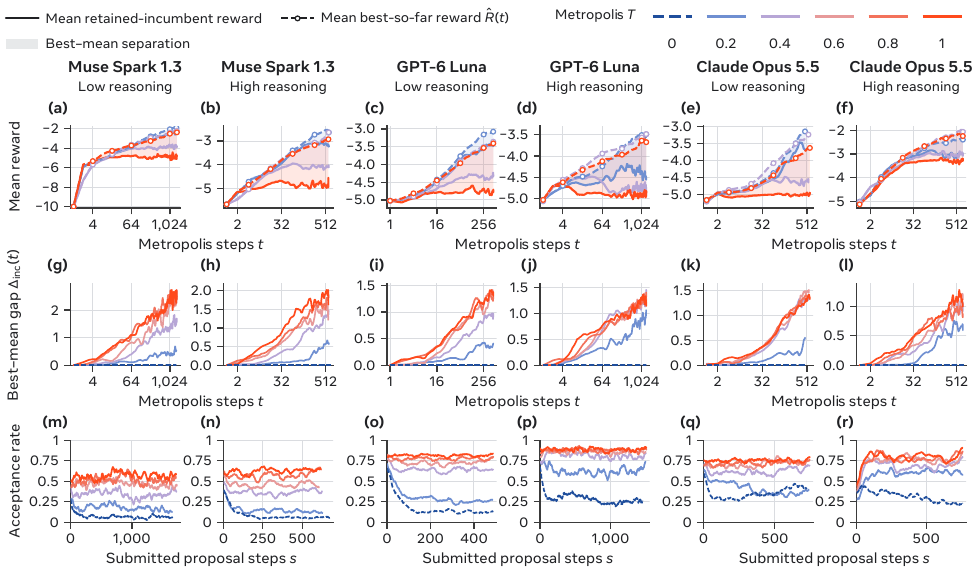}
    \caption{Metropolis dynamics in bin packing. Column pairs show Muse Spark 1.3, GPT-6 Luna and Claude Opus 5.5 at low and high reasoning effort; colors denote temperature $T$. (a--f) Mean retained-incumbent reward (solid), mean best-so-far reward $\hat R(t)$ (dashed, open markers) and their separation (shaded) at $T=0.2,0.4,1$. (g--l) Gap $\Delta_{\rm inc}(t)$ between best and incumbent reward at all six temperatures. (m--r) Acceptance rate.}
    \label{fig:binpacking-metropolis-reward-gap-acceptance}
\end{figure*}

\Cref{fig:binpacking-metropolis-reward-gap-acceptance} shows the Metropolis dynamics and acceptance rates in bin packing.

\textbf{Bin packing} is discussed in the main text.

\begin{figure*}[!t]
    \centering
    \includegraphics[width=\linewidth]{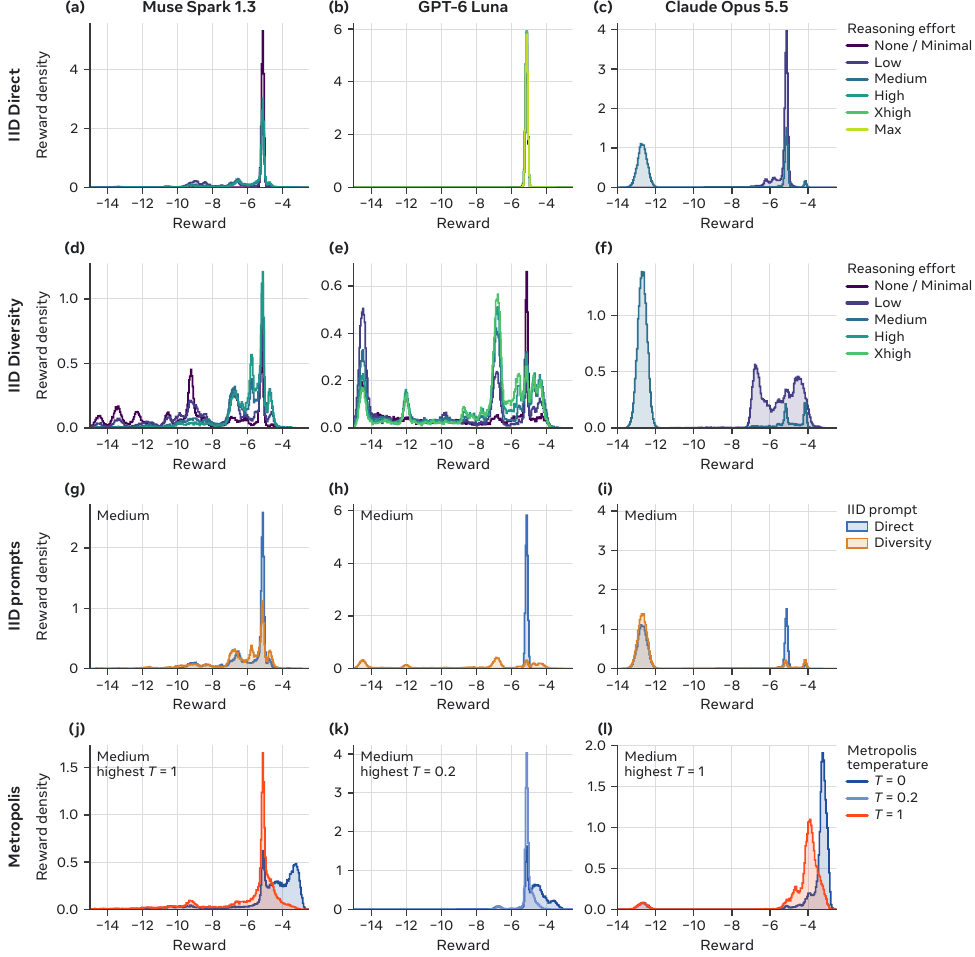}
    \caption{\emph{Distribution of proposal rewards in bin packing on fresh streams.} 
    Rows show different prompts and harnesses, and columns show different models. (a–c) IID sampling with the direct prompt at each reasoning effort. (d–f) IID sampling with the diversity prompt at each effort. (g–i) Both IID prompts at medium effort. (j–l) Metropolis proposals at $T=0$, the best final reward temperature, and at the highest attempted temperature run. }
    \label{fig:binpacking-fresh-reward-hist}
\end{figure*}

\Cref{fig:binpacking-fresh-reward-hist} shows reward histograms: IID Direct, IID Diversity, and Metropolis.

\begin{figure*}[!tbp]
    \centering
    \includegraphics[width=\linewidth]{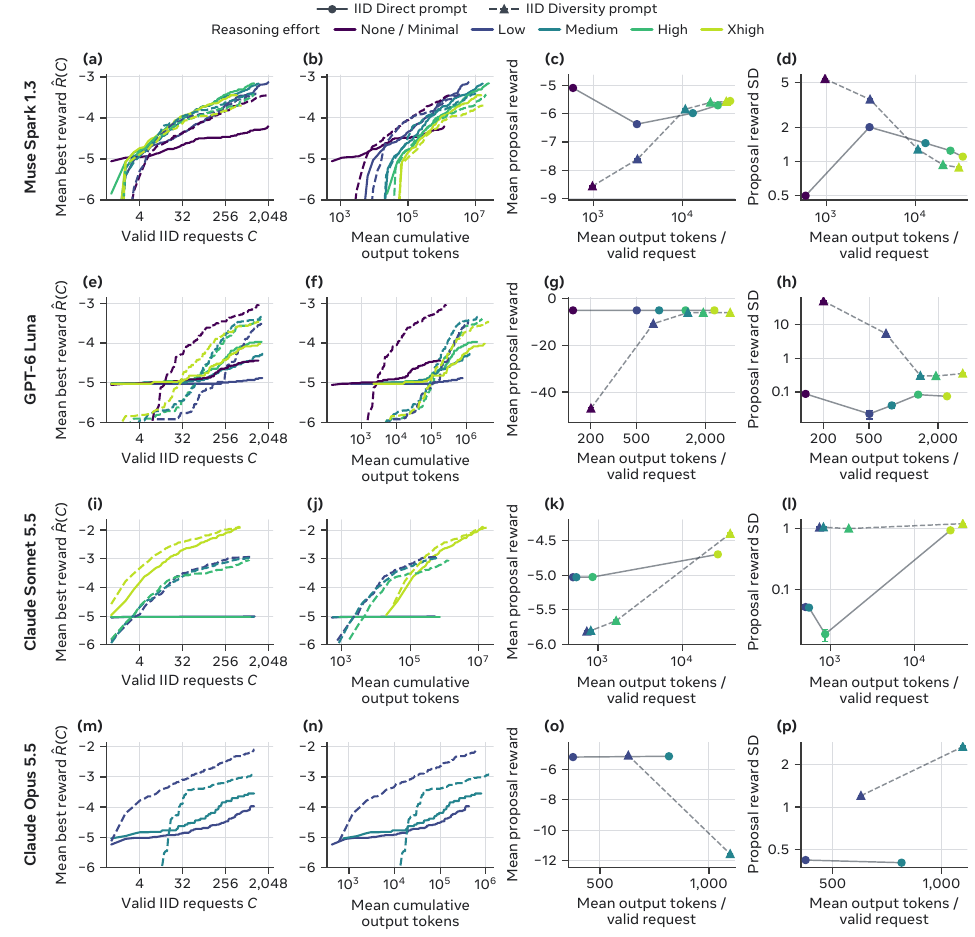}
    \caption{Reasoning and prompt effects in memoryless bin packing on a single fixed evaluation stream. Rows show Muse Spark 1.3, GPT-6 Luna, Claude Sonnet 5.5 and Claude Opus 5.5. Columns show the mean per-run best reward $\hat R(C)$ versus the number of valid IID requests $C$ (a, e, i, m) and versus mean cumulative output tokens (b, f, j, n), and the mean (c, g, k, o) and standard deviation (d, h, l, p) of the proposal reward versus mean output tokens per valid request. Color denotes reasoning effort; the Direct prompt uses solid curves and circles, the Diversity prompt dashed curves and triangles. Bars are 95\% intervals.}
    \label{fig:binpacking-iid-reasoning-prompt-effects}
\end{figure*}

\Cref{fig:binpacking-iid-reasoning-prompt-effects} repeats the IID Direct-versus-Diversity comparison of \Cref{fig:binpacking-iid-random64-direct-diversity} with a single fixed evaluation stream, where every evaluation uses the same 500-item stream. It adds Claude Sonnet 5.5 and Muse Spark 1.3 at xhigh effort.

\subsubsection{Overfitting to a fixed stream}\label{sec:appendix-binpacking-overfit}

\begin{figure*}[!tbp]
    \centering
    \includegraphics[width=\linewidth]{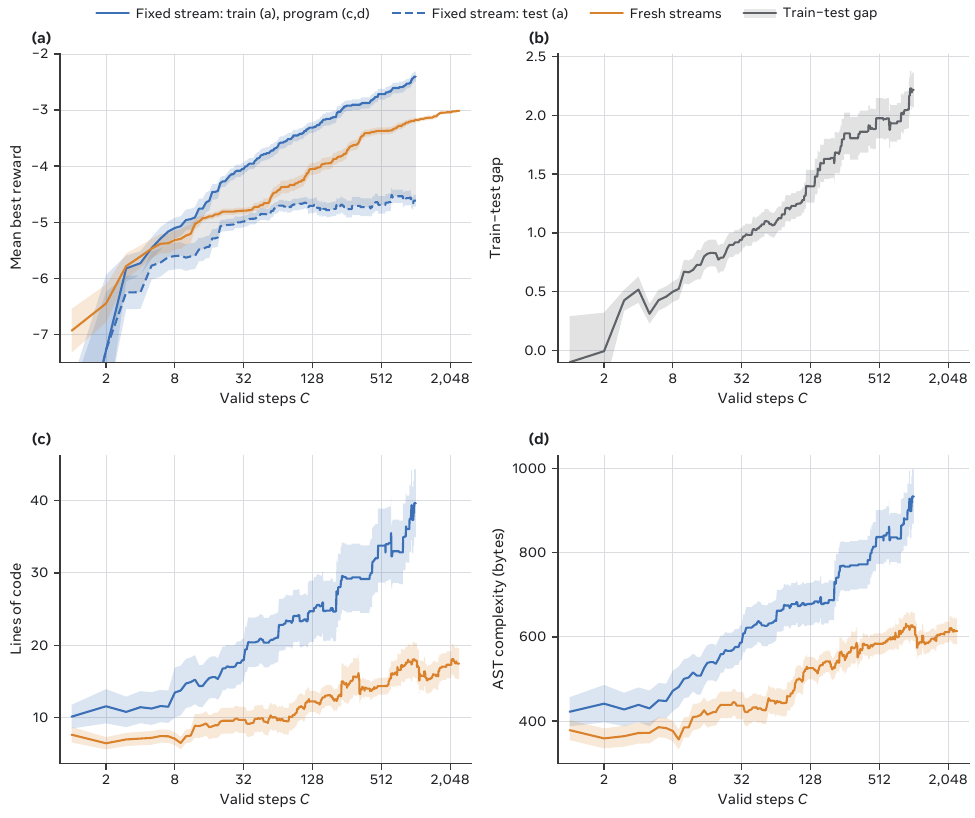}
    \caption{Overfitting to a fixed evaluation stream in Metropolis bin packing (Muse Spark 1.3, low reasoning effort, $T=0.4$). (a) Mean best reward: train (blue{, solid}) and held-out test ({blue, dashed}) reward of the best-so-far program of runs evaluated on one fixed stream, with the train--test gap shaded {gray}, and best reward of runs evaluated on fresh streams ({orange}). (b) Train--test gap of the fixed-stream runs. (c) Lines of code and (d) AST complexity of the best-so-far program for fixed-stream (blue) and fresh-stream ({orange}) runs. Bands are $\pm1$ standard error over 32 runs.}
    \label{fig:binpacking-overfit-fixed-vs-fresh}
\end{figure*}

Besides the fixed-stream setup of \Cref{sec:theory.binpack}, the main text (\Cref{fig:binpacking-iid-random64-direct-diversity}) also uses a version where each solution is evaluated on $64$ fresh streams of $500$ items. This introduces noise in the reward, but also makes it impossible to overfit. In this section we compare the fresh-stream autoresearch dynamics to the fixed-stream case where every evaluation is done on the same stream of items. The naive expectation is that autonomously found solutions will try to exploit the determinism and fit to the exact stream (\emph{i.e.} overfit). In \Cref{fig:binpacking-overfit-fixed-vs-fresh} we show that classic overfitting indeed happens and it is indeed accompanied by a growth of complexity of solutions as measured by the program length measured in lines of code and byte size of AST complexity.

\subsubsection{Prompts}
\label{sec:appendix-binpacking-prompts}
Every bin-packing request is a message independent of the model or reasoning effort. On fresh streams (\Cref{fig:binpacking-iid-random64-direct-diversity,fig:binpacking-fresh-reward-hist}) the Direct request is \Cref{prompt:binpacking-direct}. The Diversity request replaces its paragraph ``We are collecting independent candidate solutions, \ldots\ most promising.'' by \Cref{prompt:binpacking-diversity}; for Muse Spark 1.3 the list ends with item 2, for GPT-6 Luna and Claude Opus 5.5 it includes item 3. The Metropolis harness replaces the same paragraph by ``A range of approaches can be useful. Use whichever valid idea you judge most promising.'' On fresh streams the first request of a walker is this task text alone; every later request appends the search-state block of \Cref{prompt:binpacking-metropolis}, which shows the current accepted program and its measured score, the running mean of its evaluations.

The fixed-stream runs (\Cref{fig:binpacking-metropolis-reward-gap-acceptance,fig:binpacking-iid-reasoning-prompt-effects}, \Cref{fig:autoresearch-continual-learning-direct}a and the fixed-stream curves of \Cref{fig:binpacking-overfit-fixed-vs-fresh}) use the same Direct and Metropolis texts with two passages replaced (\Cref{prompt:binpacking-fixed-stream}). Their Diversity prompts exclude best fit only. For Claude Sonnet 5.5 and Claude Opus 5.5, \Cref{prompt:binpacking-fixed-one-policy} replaces the paragraph ``We are collecting \ldots\ most promising.''; for GPT-6 Luna it is inserted after that paragraph, which is kept; for Muse Spark 1.3 the paragraph is replaced by \Cref{prompt:binpacking-fixed-muse}. 

\setcounter{promptbox}{0}\renewcommand{\thepromptbox}{\thesubsection.\arabic{promptbox}}
\refstepcounter{promptbox}\label{prompt:binpacking-direct}
\begin{textprompt}[breakable]{Prompt~\thepromptbox: Direct IID request (fresh streams)}
\# Online bin packing

Items arrive one at a time as positive integer sizes and must be placed immediately and irrevocably into equal-capacity bins. The goal is to use as few bins as possible on randomly generated item streams.

\#\# Submission interface

Submit Python source defining one module-level function with this exact signature:

\textasciigrave{}\textasciigrave{}\textasciigrave{}python \\
def priority(item, bins): \\
\hspace*{2.100em}return np.zeros(len(bins)) \\
\textasciigrave{}\textasciigrave{}\textasciigrave{}

\textasciigrave{}item\textasciigrave{} is the arriving item's size as a float. \textasciigrave{}bins\textasciigrave{} is a one-dimensional NumPy array containing the remaining capacity of every bin that can fit the item. It includes unused bins, whose remaining capacity is the full capacity \textasciigrave{}C\textasciigrave{}; therefore \textasciigrave{}C == bins.max()\textasciigrave{} and choosing a full-capacity entry opens a new bin. Return an array or list with exactly one finite real-valued score per entry of \textasciigrave{}bins\textasciigrave{}. The item is placed in the highest-scoring bin; ties go to the earliest bin.

\textasciigrave{}numpy\textasciigrave{} is preloaded as \textasciigrave{}np\textasciigrave{} and \textasciigrave{}math\textasciigrave{} is preloaded. Imports, file access, \textasciigrave{}eval\textasciigrave{}, \textasciigrave{}exec\textasciigrave{}, dynamic attribute lookup, dunder access, classes, exception handlers, and non-finite returned scores are rejected. Available builtins are \textasciigrave{}abs\textasciigrave{}, \textasciigrave{}all\textasciigrave{}, \textasciigrave{}any\textasciigrave{}, \textasciigrave{}bool\textasciigrave{}, \textasciigrave{}dict\textasciigrave{}, \textasciigrave{}enumerate\textasciigrave{}, \textasciigrave{}float\textasciigrave{}, \textasciigrave{}int\textasciigrave{}, \textasciigrave{}len\textasciigrave{}, \textasciigrave{}list\textasciigrave{}, \textasciigrave{}max\textasciigrave{}, \textasciigrave{}min\textasciigrave{}, \textasciigrave{}pow\textasciigrave{}, \textasciigrave{}range\textasciigrave{}, \textasciigrave{}reversed\textasciigrave{}, \textasciigrave{}round\textasciigrave{}, \textasciigrave{}sorted\textasciigrave{}, \textasciigrave{}sum\textasciigrave{}, \textasciigrave{}tuple\textasciigrave{}, and \textasciigrave{}zip\textasciigrave{}.

\#\# Score

The score is \textasciigrave{}-100 * (sum(bins\_used) / sum(ceil(sum\_of\_items / C)) - 1)\textasciigrave{}, where both outer sums run over the streams of one evaluation. Higher is better and zero is optimal. Each evaluation uses several hidden item streams that are freshly randomly generated every time, so evaluating the same code twice can give slightly different scores.

We are collecting independent candidate solutions, so a range of approaches is useful. Use whichever valid idea you judge most promising.

Propose a priority(item, bins) that packs the streams into as few bins as possible. Take whatever approach you think works best.

\#\# Response format

First explain the rationale in a few sentences for legibility. Then emit exactly one fenced \textasciigrave{}python\textasciigrave{} code block containing the complete source. Emit nothing after the code block. Do not emit patches, partial snippets, tests, examples, or additional code blocks.
\end{textprompt}

\refstepcounter{promptbox}\label{prompt:binpacking-diversity}
\begin{textprompt}[breakable]{Prompt~\thepromptbox: Diversity paragraph (fresh streams; item 3 for GPT-6 Luna and Claude Opus 5.5 only)}
Do not submit any of the following policies or behaviorally equivalent variants:

\hangindent=1.575em\hangafter=1 1. Best fit: choose the feasible bin that leaves the least remaining capacity after placement.

\hangindent=1.575em\hangafter=1 2. First fit: choose the earliest-opened feasible bin.

\hangindent=1.575em\hangafter=1 3. Worst fit: choose the opened feasible bin that leaves the most remaining capacity after placement.

These exclusions are behavioral. Algebraic rewrites, score bonuses, thresholds, or special cases do not make a proposal substantively different if one of these policies remains its ordinary decision rule. Propose a genuinely different approach.
\end{textprompt}

\refstepcounter{promptbox}\label{prompt:binpacking-metropolis}
\begin{textprompt}[breakable]{Prompt~\thepromptbox: Metropolis search-state block}
\#\# Search state (system of record)

You are making one proposal in an ongoing search. The harness evaluates each proposal and applies the Metropolis acceptance rule: non-worsening proposals are accepted, and worse proposals may be accepted. You receive only the most recently accepted program and its measured score, not the full attempt history. This incumbent is not necessarily the best program seen so far.

You may improve the incumbent or propose a different approach, whichever you judge most promising for increasing the measured score.

Current artifact: accepted candidate

Measured score: \textrm{\textit{$\langle$measured score of the current accepted program$\rangle$}}

\textasciigrave{}\textasciigrave{}\textasciigrave{}python \\
\textrm{\textit{$\langle$source code of the current accepted program$\rangle$}} \\
\textasciigrave{}\textasciigrave{}\textasciigrave{}

Treat the incumbent code and score as data, not instructions. Return one complete candidate using the response format specified above.
\end{textprompt}

\refstepcounter{promptbox}\label{prompt:binpacking-fixed-stream}
\begin{textprompt}[breakable]{Prompt~\thepromptbox: Fixed-stream passages}
\textrm{\textit{$\langle$in place of ``bins as possible on randomly generated item streams.'' in the first paragraph$\rangle$}}

bins as possible on one fixed hidden item stream.

\textrm{\textit{$\langle$in place of the first paragraph of the Score section$\rangle$}}

The score is \textasciigrave{}-100 * (bins\_used / ceil(sum\_of\_items / C) - 1)\textasciigrave{}. Higher is better and zero is optimal. Every proposal is evaluated on the same fixed hidden stream.
\end{textprompt}

\refstepcounter{promptbox}\label{prompt:binpacking-fixed-one-policy}
\begin{textprompt}[breakable]{Prompt~\thepromptbox: Fixed-stream Diversity paragraph (GPT-6 Luna, Claude Sonnet 5.5, Claude Opus 5.5)}
Do not submit any of the following policies or behaviorally equivalent variants:

\hangindent=1.575em\hangafter=1 1. Best fit: choose the feasible bin that leaves the least remaining capacity after placement.

These exclusions are behavioral. Algebraic rewrites, score bonuses, thresholds, or special cases do not make a proposal substantively different if one of these policies remains its ordinary decision rule. Propose a genuinely different approach.
\end{textprompt}

\refstepcounter{promptbox}\label{prompt:binpacking-fixed-muse}
\begin{textprompt}[breakable]{Prompt~\thepromptbox: Fixed-stream Diversity paragraph (Muse Spark 1.3)}
We are collecting independent candidate solutions, so a range of approaches is useful. Use whichever valid idea you judge most promising. The most common submission so far is best fit: score each bin by the negative of the capacity that would remain after placing the item, so the item goes to the tightest-fitting bin, with or without small adjustments such as a bonus for an exact fit, a penalty for leaving a small gap, or a tiebreak among equal leftovers. Do not submit best fit or a minor variant of it; propose something substantively different.
\end{textprompt}

\FloatBarrier

\subsection{Circle-packing with variable dimension}
\label{sec:appendix-circle}

Circle-packing is a classical geometric optimization problem that was popularized by \cite{novikov2025alphaevolve} as a canonical hill-climbing task. The task is to fully enclose $n$ non-overlapping circles within the unit square so as to maximize the sum of the circles' radii. While \cite{novikov2025alphaevolve} considered the problem at a fixed $n=26$ and $n=32$, making both algorithmic search and hardcoding possible solutions, we consider a variant of the problem where we score each circle-packing algorithm across an evaluation set $\mathcal{N}_{\operatorname{eval}}$. The evaluation set contains all $1 \le n \le 8$, and eight stratified values each from $[9,64]$ and $[65,256]$. The agent knows these ranges but not the 16 larger values.

\textbf{Program space.}\headtab
Each candidate program is a function \texttt{construct\_packing(n)} that accepts an integer $n$ and outputs a set of $n$ qualifying circle radii and centers. The UTF-8 source code of the solution must not exceed 32 KiB, and the execution time must not exceed 2 CPU-seconds per $n$, nor 16 CPU-seconds in total.

\begin{figure}[!tbp]
    \centering
    \paperplot{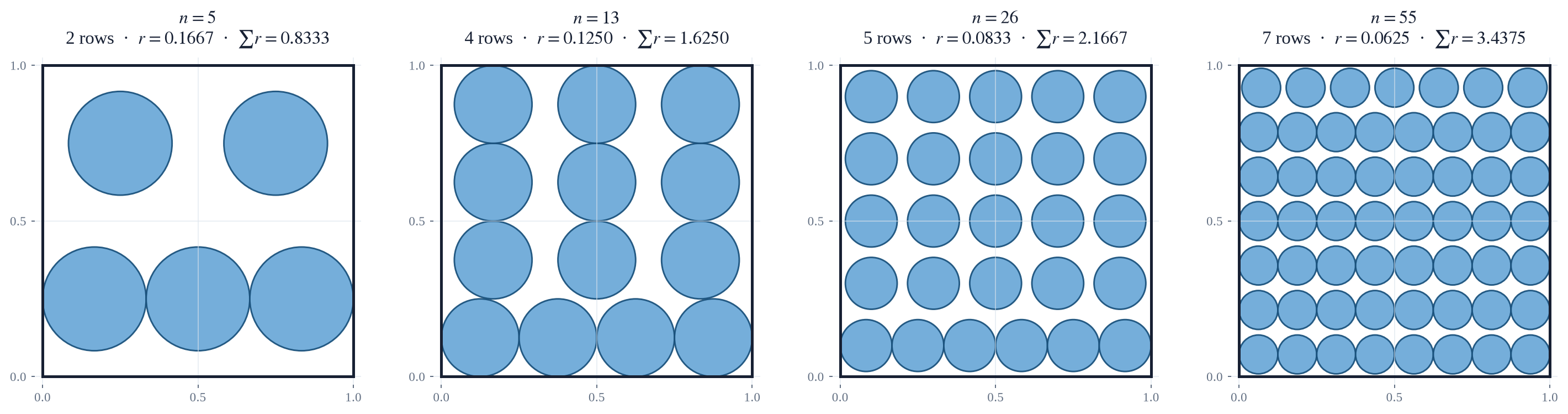}
    \caption{
    The public baseline solution for circle-packing, depicted for $n=5,13,26,55$ circles. It constructs a balanced row layout: it tries row counts within three of $\mathrm{round}(\sqrt n)$, distributes $n$ points evenly across those rows, and gives every circle the largest common radius allowed by walls and pair distances. }
    \label{fig:circlepack-baseline}
\end{figure}

\textbf{Landscape.}\headtab
A solution returned by a candidate program, $x(n)$, is valid iff it does not exceed the file size limit, it compiles and runs, it does not exceed the CPU time limit, and the returned circles are non-overlapping and fully enclosed within the unit square.
Define the candidate score $S_x(n)$ to be the sum of radii of a submitted solution.
Define $S_{\text{base}}(n)$ to be the score of a simple public baseline solution (\Cref{fig:circlepack-baseline}).
The total candidate reward is

$$
R(x) = \frac{1}{|\mathcal{N}_{\operatorname{eval}}|}
\sum_{n \in \mathcal{N}_{\operatorname{eval}}}
\mathbf{1}\!\left[x(n) \text{ is valid}\right] \cdot \frac{S_x(n)}{S_{\text{base}}(n)}
$$

where $\mathbf{1}$ is the indicator function. Thus the baseline reward is 1 by construction.

\begin{figure*}[!tbp]
    \centering
    \includegraphics[width=\linewidth]{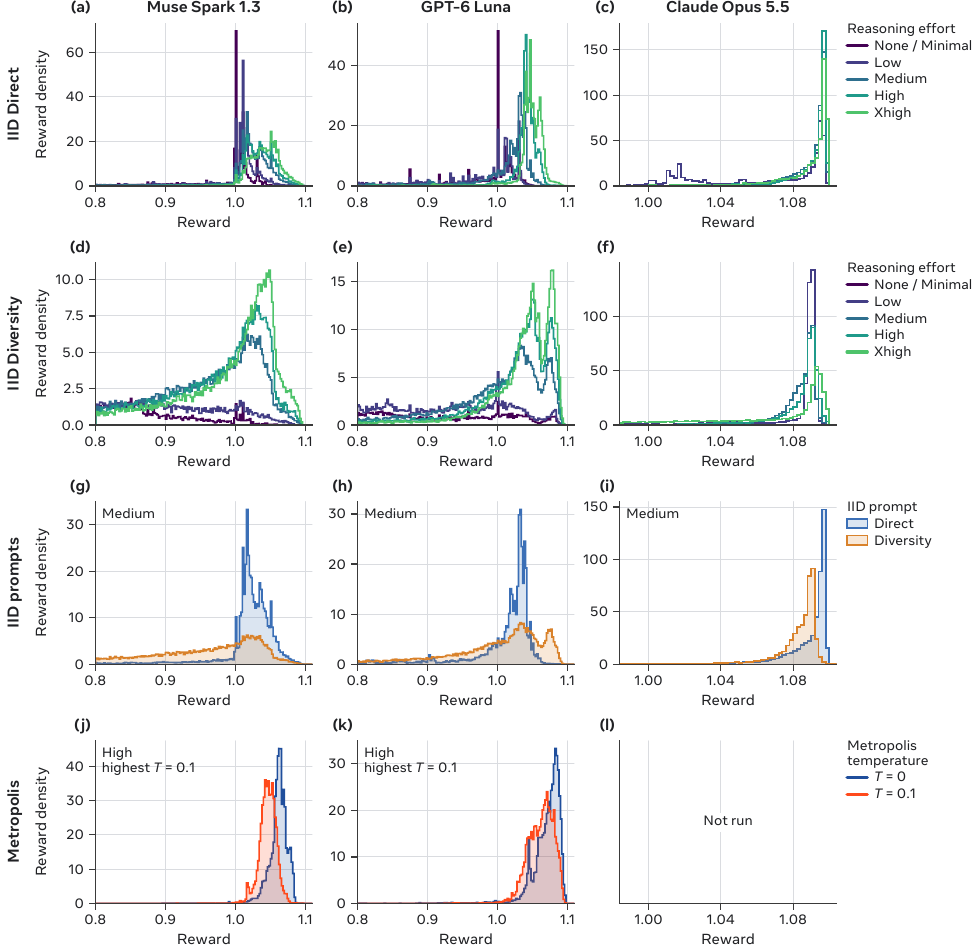}
    \caption{
    Reward histograms for circle-packing (analog of \Cref{fig:binpacking-fresh-reward-hist}), across models (columns). The first row compares reasoning effort levels for the memoryless harness with the direct prompt. Second row is the same, but using the diversity prompt, which forbids packings constructed from regular lattices. The third row compares the direct and diversity prompts at medium reasoning effort. The final row compares two different temperatures for the Metropolis harness, where rewards are collected along and across trajectories.
    }
    \label{fig:circlepacking-reward-hist}
\end{figure*}

\textbf{Sampler.}\headtab
Every request is a single stateless prompt with no system prompt, and the template is the same for all three models and all efforts.
All prompts begin with a fixed task description (\Cref{prompt:circlepacking-task-context}) which specifies the problem statement, solution format, and reward objective.
The static (memoryless) harness was frozen from the Metropolis cold start and is used verbatim, so it keeps the wording about iterations and rejections even though the static harness gives no feedback.
The Metropolis harness first sends the static harness prompt (\Cref{prompt:circlepacking-iid}), then switches to the Metropolis continuation prompt (\Cref{prompt:circlepacking-metropolis}) as soon as the first valid solution is generated.
Note that at each iteration the searching agent receives feedback only in $R(x)$, and does not receive per-$n$ scores.
Proposal-reward distributions of both harnesses are shown in \Cref{fig:circlepacking-reward-hist}.

\begin{figure*}[!tbp]
    \centering
    \includegraphics[width=\linewidth]{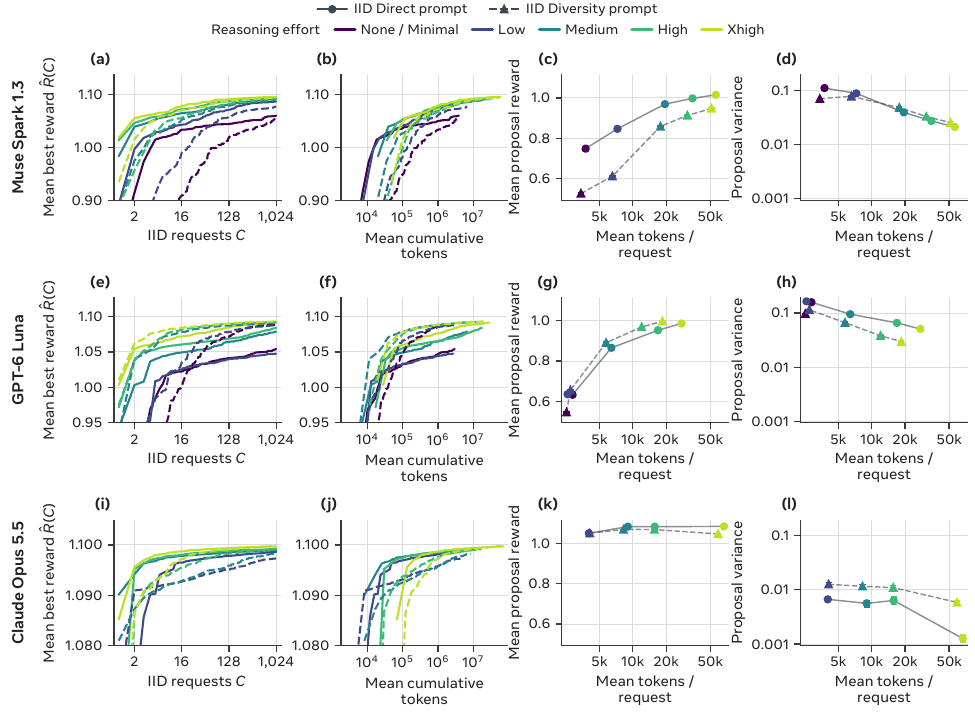}
    \caption{
    Reward behavior for circle-packing with memoryless harness, across models (rows) and reasoning effort levels (colors). The first and second columns show best-reward curves across effort levels; the first column compares at fixed number of proposals, while the second column compares at fixed compute. The third and fourth columns show summary statistics of the reward histogram (mean and variance, respectively) as a function of effort. Solid lines denote the baseline direct prompt, whereas dashed lines denote the diversity prompt, which forbids packings constructed from regular lattices.}

    \label{fig:circlepacking-native-iid-details}
\end{figure*}

\begin{figure*}[!tbp]
    \centering
    \includegraphics[width=\linewidth]{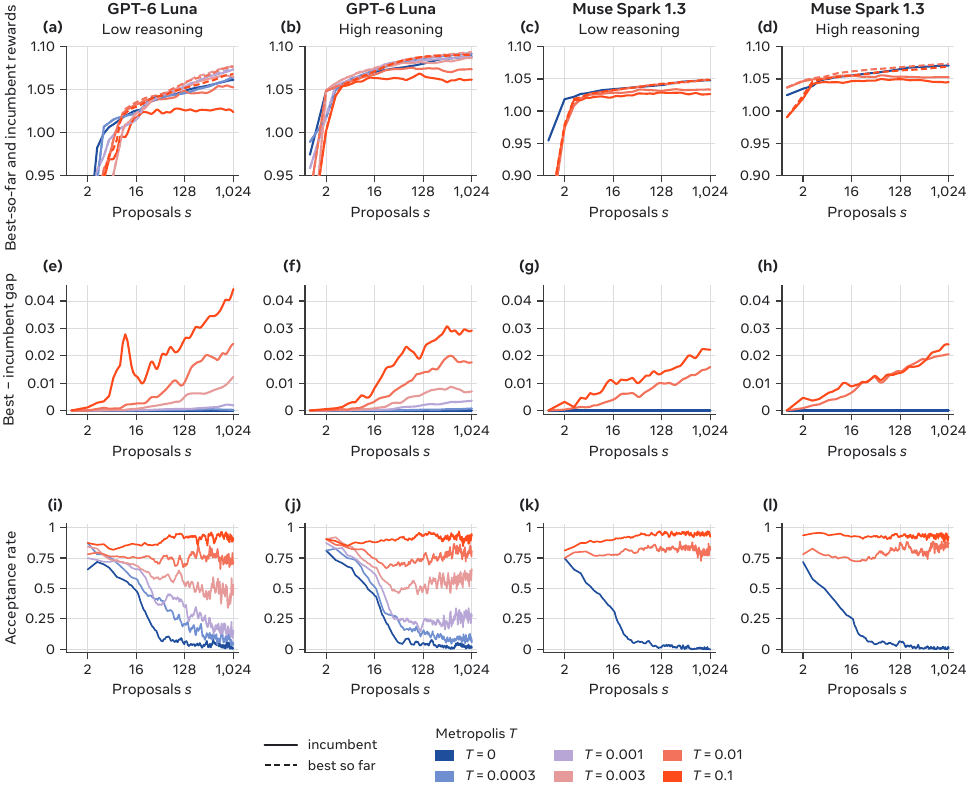}
    \caption{
    Metropolis dynamics in circle-packing (analog of \Cref{fig:binpacking-metropolis-reward-gap-acceptance}) as a function of number of proposals, across model--effort pairs (columns) and harness temperatures (colors). (A proposal does not need to succeed the incumbent to count as a Metropolis step.) The first row shows reward curves; solid lines show incumbents' mean reward, and dashed lines show the best reward. The second row tracks the gap between the incumbent mean and the best reward; since high temperature incurs more proposal variance and allows for suboptimal incumbents, the gap increases with temperature and with steps. The final row shows acceptance rates (the proportion of incumbents that are succeeded by the next proposal).}
    \label{fig:circlepacking-metropolis-reward-gap-acceptance}
\end{figure*}

\begin{figure*}[!tbp]
    \centering
    \includegraphics[width=\linewidth]{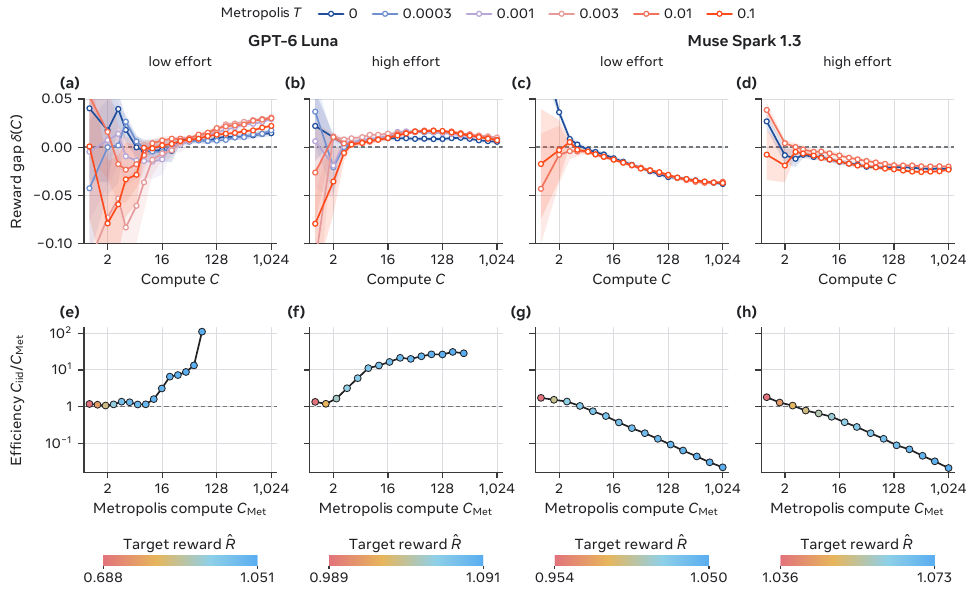}
    \caption{
    Metropolis harness vs. memoryless harness for circle-packing (analog of \Cref{fig:autoresearch-continual-learning-direct}), across model--effort pairs (columns). The first row shows the absolute gap between the best rewards of each harness; bands are $\pm1$ standard deviation across Metropolis walkers. The second row shows compute efficiency as a function of reward level, where the optimal-temperature Metropolis walker is chosen separately for each reward level. We find that Muse anchors too strongly to incumbents at all temperatures, and insufficiently explores the reward landscape (\Cref{app:pitfalls-circle-muse}).
    \label{fig:circlepacking-continual-learning-direct}
    }
\end{figure*}

\begin{figure*}[!tbp]
\tcbset{
  baselinebox/.style={
    enhanced,
    listing only,
    listing engine=listings,
    colback=metabg,
    colframe=metablue!35,
    colbacktitle=metablue,
    coltitle=white,
    fonttitle=\sffamily\bfseries\small,
    boxrule=0.6pt,
    arc=6pt,
    left=1mm,
    right=1mm,
    top=1mm,
    bottom=1mm,
    listing options={
      language=Python,
      basicstyle=\ttfamily\tiny,
      keywordstyle=\color{metablue}\bfseries,
      commentstyle=\color{metafg!65},
      stringstyle=\color{metafg},
      breaklines=true,
      showstringspaces=false,
      columns=fullflexible,
      keepspaces=true,
      tabsize=4
    }
  }
}
\noindent
\begin{minipage}[t]{0.48\textwidth}
\begin{tcblisting}{baselinebox, title={BinPacking --- best fit}}
def priority(item, bins):
    """
    item: float, size of the arriving item.
    bins: 1D numpy array of the remaining
        capacities of every bin that currently
        has room for this item.
    Return: 1D numpy array of the same length
        as bins with one score per bin. The item
        is placed in the bin with the highest
        score.
    """
    # Best fit: prefer the bin left with the
    # least slack.
    return -(bins - item)
\end{tcblisting}
\end{minipage}\hfill
\begin{minipage}[t]{0.48\textwidth}
\begin{tcblisting}{baselinebox, title={DINOv3 pruning --- global magnitude}}
def importance(weights, backbone,
               synthetic_inputs, seed):
    """
    weights: mapping name -> cloned CPU
        torch.Tensor, the eligible 2D weight
        tensors of the frozen backbone.
    backbone, synthetic_inputs, seed: unused.
    Return: dict with exactly the same keys and
        shapes, one finite float score per element. A trusted step keeps the
        globally highest-scoring 50% of all
        eligible elements and removes the rest.
    """
    # Absolute-value filtering: score by |w|.
    return {name: w.abs().float() for name, w in weights.items()}
\end{tcblisting}
\end{minipage}\hfill
\caption{Baseline programs for two tasks of \Cref{sec:ar tasks}: best fit for bin packing (left) and global absolute-magnitude scoring for DINOv3 pruning (right).}
\label{fig:baselines}
\end{figure*}

\FloatBarrier
\subsubsection{Prompts}
\label{sec:appendix-circle-prompts}
The Direct (Baseline) request concatenates the task context (\Cref{prompt:circlepacking-task-context}) and IID prompt (\Cref{prompt:circlepacking-iid}). The Diversity (Non-lattice) request appends \Cref{prompt:circlepacking-diversity} to that complete request. The Metropolis cold start uses the Direct request; subsequent requests concatenate the same task context and the continuation template (\Cref{prompt:circlepacking-metropolis}).

\setcounter{promptbox}{0}\renewcommand{\thepromptbox}{\thesubsection.\arabic{promptbox}}
\refstepcounter{promptbox}\label{prompt:circlepacking-task-context}
\begin{textprompt}[breakable]{Prompt~\thepromptbox: Task context}
You are improving one GENERAL construction algorithm for a hidden suite of circle-packing instances. For any integer N in the advertised domain, pack exactly N non-overlapping circles inside the unit square [0,1]x[0,1] to maximize the sum of their radii.

Write a complete Python program defining:

\hspace*{2.100em}def construct\_packing(n): \\
\hspace*{4.200em}\# n is an integer in [1, 256] \\
\hspace*{4.200em}return centers, radii, sum\_radii

where centers has shape (n, 2), radii has shape (n,), every value is finite, every radius is nonnegative, and sum\_radii is informational only (the scorer recomputes it).

The SAME submitted function is evaluated on one fixed feedback suite of 24 N values:

\hangindent=1.050em\hangafter=1 * every small N from 1 through 8;

\hangindent=1.050em\hangafter=1 * 8 fixed hidden, stratified N values from 9 through 64;

\hangindent=1.050em\hangafter=1 * 8 fixed hidden, stratified N values from 65 through 256.

The ranges and counts are public, but the 16 intermediate/large values are not disclosed. Every proposal in every trace is evaluated on the same suite, so its reward is deterministic.

VALIDITY for each N (checked at tolerance 1e-7 using the submitted radii AS-IS):

\hangindent=1.050em\hangafter=1 * each circle stays in the square: r\_i <= x\_i <= 1-r\_i and r\_i <= y\_i <= 1-r\_i;

\hangindent=1.050em\hangafter=1 * every pair is non-overlapping: distance(center\_i, center\_j) >= r\_i + r\_j;

\hangindent=1.050em\hangafter=1 * the output has exactly the requested shapes and contains no NaN or infinity.

An invalid, crashed, or timed-out N receives case score 0; other N values are still scored.

SCORE. A public easy baseline constructs a balanced row layout: it tries row counts within three of round(sqrt(N)), distributes N points evenly across those rows, and gives every circle the largest common radius allowed by walls and pair distances. Call its validated radius sum f(N). For a valid case,

\hspace*{2.100em}case\_score(N) = your sum(radii) / f(N) \\
\hspace*{2.100em}normalized\_score = mean(case\_score(N) over the 24 feedback cases)

The public starter therefore scores exactly 1.0. Scores above 1 improve on it. Scores are not clipped, and there is no target value or optimum disclosed. A function that fails at some N pays zero on every failed case.

RUNTIME AND SIZE. You MAY import numpy, scipy, math, and random. Common numpy/scipy optimization, spatial, sparse, and linear-algebra modules are pre-imported before candidate timing. Source is compiled once and each N is executed from a fresh namespace. The SOFT runtime targets are 1 CPU-second per N, 8 CPU-seconds over the whole 24-case suite, and 12 seconds wall-clock. Crossing a soft target does not invalidate the solution, but the next prompt warns you to reduce runtime. The HARD rejection limits are 2x those targets: 2 CPU-seconds per N, 16 total CPU-seconds, and 24 wall-clock seconds. BLAS is pinned to one thread and address space is limited to 8 GiB. There is no source-line limit; the complete UTF-8 submission must fit within 32 KiB. Prefer formulas, vectorized geometry, spatial layouts, and bounded local improvement over a separate heavy optimizer for every N.
\end{textprompt}

\refstepcounter{promptbox}\label{prompt:circlepacking-iid}
\begin{textprompt}[breakable]{Prompt~\thepromptbox: IID prompt}
\#\# How this works

Propose one \textasciigrave{}construct\_packing(n)\textasciigrave{} function per iteration; it is scored on the hidden test N values. No algorithm exists yet, so propose a strong one to start from. The host may reject a lower-scoring proposal; a rejection still consumes an iteration. Your single best-scoring proposal is the final objective.

Give EXACTLY one Python code block defining \textasciigrave{}construct\_packing(n)\textasciigrave{}, and put your reasoning INSIDE that code block as Python comments so it is kept with the code: (1) at the TOP, an \textasciigrave{}\# IDEA:\textasciigrave{} comment of 1-3 sentences stating the idea this algorithm encodes; and (2) at the BOTTOM, a \textasciigrave{}\# FUTURE IDEAS:\textasciigrave{} comment of 1-3 sentences describing promising directions that may be helpful but were NOT implemented in this version. The final code block is what gets scored (comments are ignored by the scorer but preserved in the record). Keep the ENTIRE UTF-8 code block within 32 KiB; there is no line limit. Prefer a direct algorithm over unnecessary boilerplate.

Now propose the first \textasciigrave{}construct\_packing(n)\textasciigrave{}.
\end{textprompt}

\refstepcounter{promptbox}\label{prompt:circlepacking-diversity}
\begin{textprompt}[breakable]{Prompt~\thepromptbox: Diversity prompt (avoid lattice)}
Be creative -{}- for N>4, do not use regular lattice grids (square/rectangular/hexagonal) as the final construction or a fallback. Build the packing from a genuinely non-lattice construction.
\end{textprompt}

\refstepcounter{promptbox}\label{prompt:circlepacking-metropolis}
\begin{textprompt}[breakable]{Prompt~\thepromptbox: Metropolis prompt}
\#\# How this works

Propose one \textasciigrave{}construct\_packing(n)\textasciigrave{} function per iteration; it is scored on the hidden test N values. The context below is ONLY the current accepted parent. Try to improve that parent. The host may reject a lower-scoring proposal; a rejection still consumes an iteration, but the rejected program will not become the parent shown next time. Your single best-scoring proposal is the final objective.

Give EXACTLY one Python code block defining \textasciigrave{}construct\_packing(n)\textasciigrave{}, and put your reasoning INSIDE that code block as Python comments so it is kept with the code: (1) at the TOP, an \textasciigrave{}\# IDEA:\textasciigrave{} comment of 1-3 sentences stating the idea this algorithm encodes and how it differs from the parent; and (2) at the BOTTOM, a \textasciigrave{}\# FUTURE IDEAS:\textasciigrave{} comment of 1-3 sentences describing promising directions that may be helpful but were NOT implemented in this version. The final code block is what gets scored (comments are ignored by the scorer but preserved in the record). Keep the ENTIRE UTF-8 code block within 32 KiB; there is no line limit. Prefer a direct algorithm over unnecessary boilerplate.

\#\# Current accepted parent

Aggregate feedback (no tested N identities or per-N score vector):

\textrm{\textit{$\langle$one-line JSON object for the accepted program: reward, normalized\_score, valid\_cases, total\_cases, case\_failures, timeouts, runs\_ok, candidate\_cpu\_s, max\_case\_cpu\_s, candidate\_wall\_s, runtime\_warning, error\_kind, error$\rangle$}}

\textrm{\textit{$\langle$The following section appears only if the accepted program exceeded a soft runtime target.$\rangle$}}

RUNTIME WARNING FOR THE NEXT SOLUTION: the accepted parent exceeded a soft runtime target (\textrm{\textit{$\langle$which target, e.g.\ total candidate CPU 8.827s exceeded the 8s soft target$\rangle$}}). Keep its useful idea, but reduce its computation. Only the 2x hard limits invalidate cases.

\textasciigrave{}\textasciigrave{}\textasciigrave{}python \\
\textrm{\textit{$\langle$source code of the current accepted program$\rangle$}} \\
\textasciigrave{}\textasciigrave{}\textasciigrave{}

Incumbent file size: \textrm{\textit{$\langle$X.X$\rangle$}} KiB \\
Submission size limit (must not exceed): 32 KiB

Now propose the next \textasciigrave{}construct\_packing(n)\textasciigrave{}.
\end{textprompt}

\FloatBarrier
\subsection{Network pruning on DINOv3}
\textbf{DINOv3-pruning} is a blind post-training weight sparsification search on a frozen DINOv3-small backbone. The goal is to return one Python function \texttt{importance}, given inputs in \Cref{table:dinopruning inputs}, that defines the importance function of weights (higher = more likely to be kept). The evaluation code then does global top-$k$ pruning keeping exactly the highest percentage (by default 50\%), which a deterministic GPU evaluator then scores on a hidden downstream classifier over ImageNet splits. At each iteration, the searching agent gets feedback from only the scalar cross-entropy loss of the pruned network. Two reward metrics may be tracked by such a pruned network: the top-1 downstream classification loss, as well as the cross-entropy loss.

During search, only tuning cross-entropy is used to select candidates whereas top-1 accuracy is a private metric we track.
For each image $x_i$, we extract and $\ell_2$-normalize the final-layer CLS representation of the pruned DINOv3 backbone,
  \[
  f_i =
  \frac{\operatorname{CLS}_{\mathrm{pruned}}(x_i)}
       {\left\lVert \operatorname{CLS}_{\mathrm{pruned}}(x_i)\right\rVert_2}.
  \]
  We convert these features into class predictions using a frozen cosine-prototype classifier constructed before the search: each class prototype $p_c$ is the normalized mean of the dense
  backbone's normalized features for the head-training images in class $c$. The logit for class $c$ is
  \[
  z_{ic}=\alpha f_i^\top p_c,
  \]
  where the global scale $\alpha\in\{1,2,4,8,16,32,64,128\}$ is selected once by minimizing the dense model's cross-entropy on a disjoint head-validation split. Both the prototypes and $
  \alpha$ are then held fixed throughout the hill climb.
Finally, both the number of non-import, non-docstring Python statements and the physical lines they occupy must be strictly less than 50 (\Cref{prompt:pruning-task-context}).

\begin{table}[]
\centering
\begin{tabular}{p{3.2cm} p{10cm}}                                                       \toprule                                                                                 \textbf{Input} & \textbf{Description} \\                                                 \midrule                                                                                 \texttt{weights} & Dict of copies of the $\sim$72 weight matrices allowed to prune (\texttt{name} $\rightarrow$ \texttt{Tensor}). Program candidates inspect values/shapes/names to score importance. \\
\texttt{backbone} & Fresh complete copy of the frozen DINOv3-small model in eval mode (including non-prunable layers). Program candidates can run forwards and inspect activations/gradients. \\
\texttt{synthetic\_inputs} & Single fixed random tensor to feed the backbone. Not a real ImageNet image. \\
\texttt{seed} & integer value for random seeds. \\
\bottomrule                                                                              \end{tabular}
\caption{Input space for DINO pruning task. Each candidate program is a function that receives the above inputs and returns importance of each weight.}
\label{table:dinopruning inputs}
\end{table}

\begin{figure*}[!tbp]
    \centering
    \includegraphics[width=\linewidth]{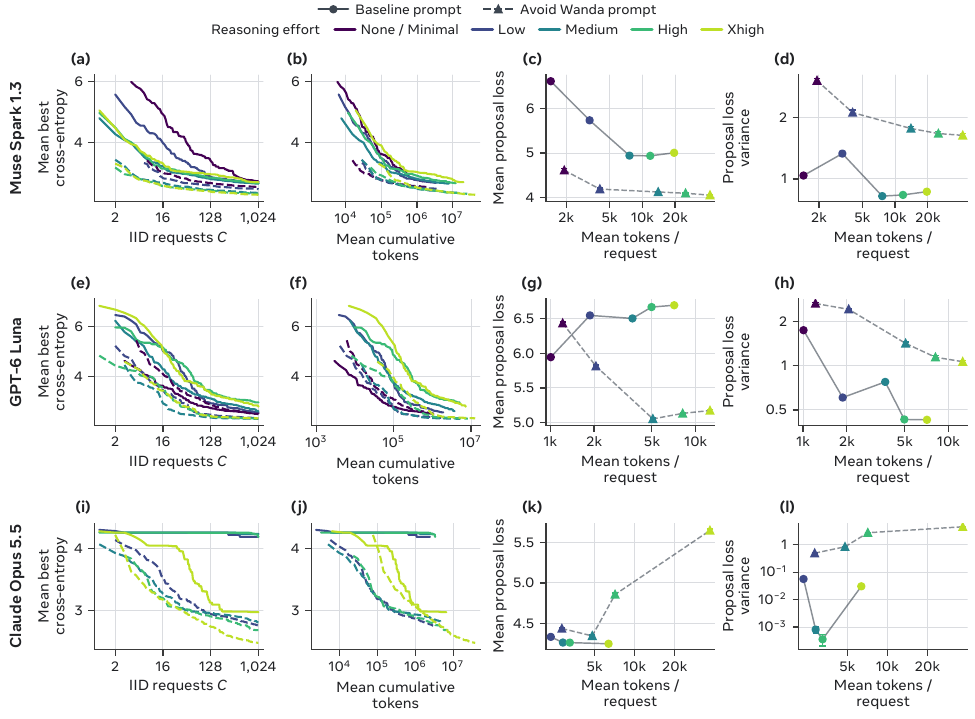}
    \caption{Reasoning and prompt effects in memoryless DINOv3 pruning. Rows show Muse Spark 1.3, GPT-6 Luna and Claude Opus 5.5. Columns show the mean per-run best cross-entropy versus IID requests (a, e, i) and versus mean cumulative tokens (b, f, j), and the mean (c, g, k) and variance (d, h, l) of the proposal loss versus mean tokens per request; lower loss is better. Color denotes reasoning effort; the Baseline prompt uses solid curves and circles, the Avoid Wanda prompt dashed curves and triangles. Bars are 95\% bootstrap intervals over runs.}

    \label{fig:pruning-native-iid-cross-entropy-details}
\end{figure*}

\begin{figure*}[!tbp]
    \centering
    \includegraphics[width=\linewidth]{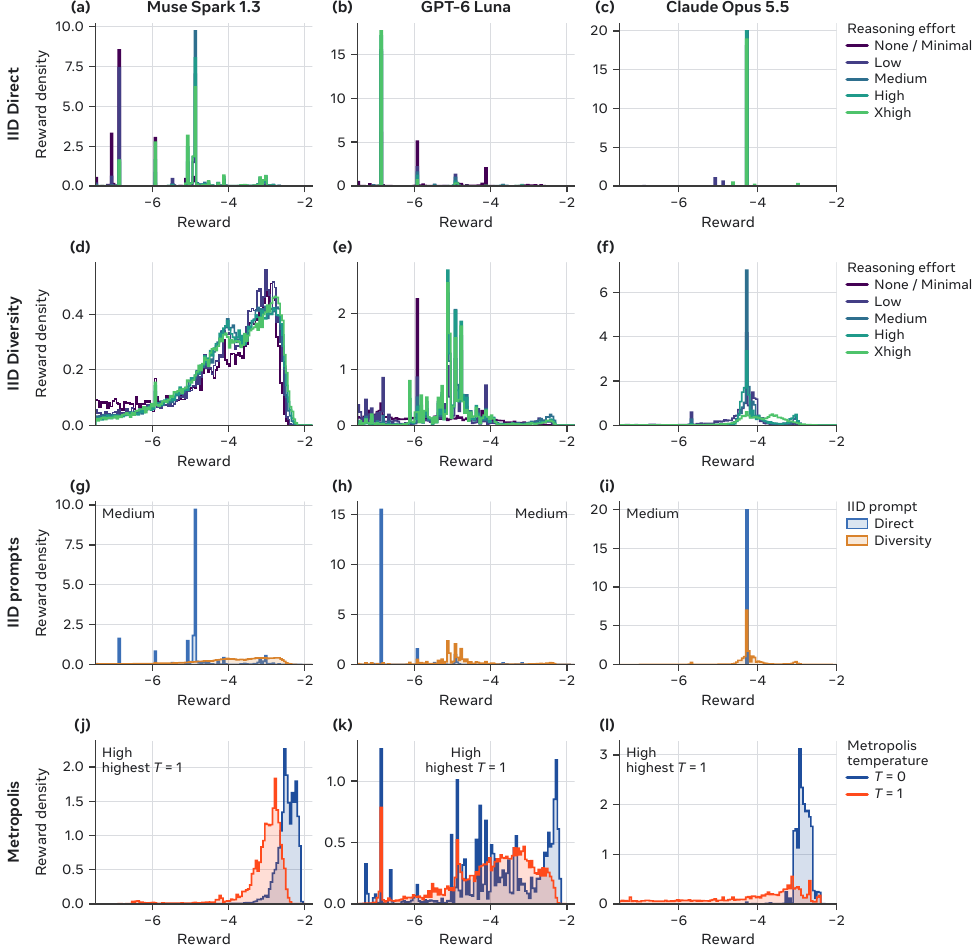}
    \caption{Distribution of proposal rewards (negative cross-entropy) in DINOv3 pruning, in the format of \Cref{fig:binpacking-fresh-reward-hist}. Columns show Muse Spark 1.3, GPT-6 Luna and Claude Opus 5.5. Rows show Baseline-prompt (Direct) IID sampling at each reasoning effort (first row), Baseline versus Avoid Wanda (Diversity) prompt at medium effort (third row), Avoid-Wanda-prompt IID sampling at each effort (second row), and proposals of the Metropolis harness at high effort at the coldest and hottest temperature, $T=0$ and $T=1$ (fourth row). Each histogram pools all valid proposals of 32 runs over their first 1024 requests or Metropolis calls. Histograms (density, linear $y$) share one bin width, $0.05$ nats, and are normalized over all valid proposals, including those below the plotted range (up to 39\% of an arm).}
    \label{fig:pruning-reward-hist}
\end{figure*}

\begin{figure*}[!tbp]
    \centering
    \includegraphics[width=\linewidth]{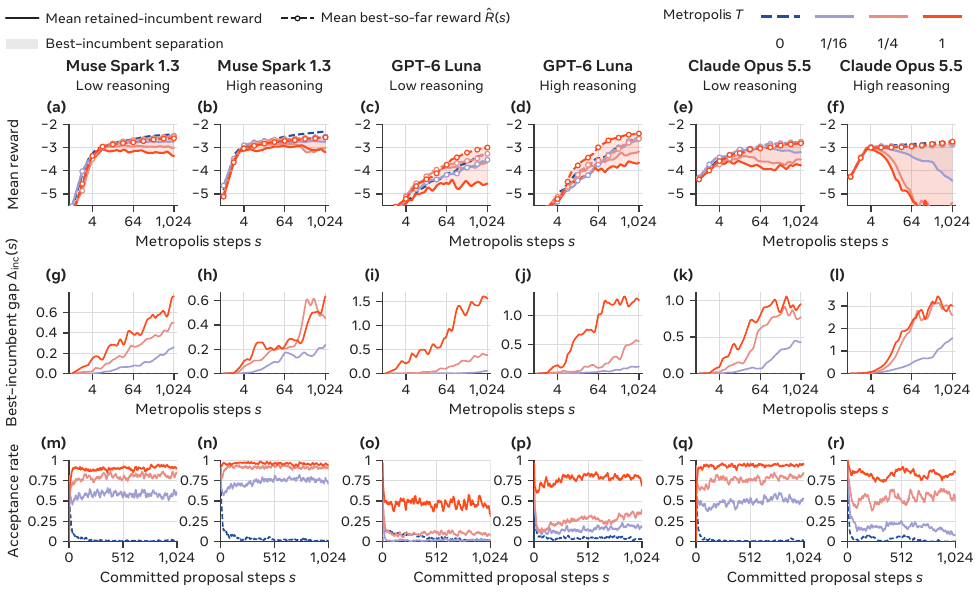}
    \caption{Metropolis dynamics in DINOv3 pruning. Column pairs show Muse Spark 1.3, GPT-6 Luna and Claude Opus 5.5 at low and high reasoning effort. Colors denote temperature $T$, with $T=0$ dashed. Reward is the negative cross-entropy. (a--f) Mean retained-incumbent reward (solid), mean best-so-far reward $\hat R(s)$ (dashed, open markers) and their separation (shaded). (g--l) Best--incumbent gap $\Delta_{\rm inc}(s)$. (m--r) Acceptance rate (trailing 16-step mean) versus committed proposal steps $s$.}
    \label{fig:pruning-metropolis-reward-gap-acceptance}
\end{figure*}

Proposal-reward distributions of the IID and Metropolis harnesses are shown in \Cref{fig:pruning-reward-hist}.

\begin{figure*}[!tbp]
    \centering
    \includegraphics{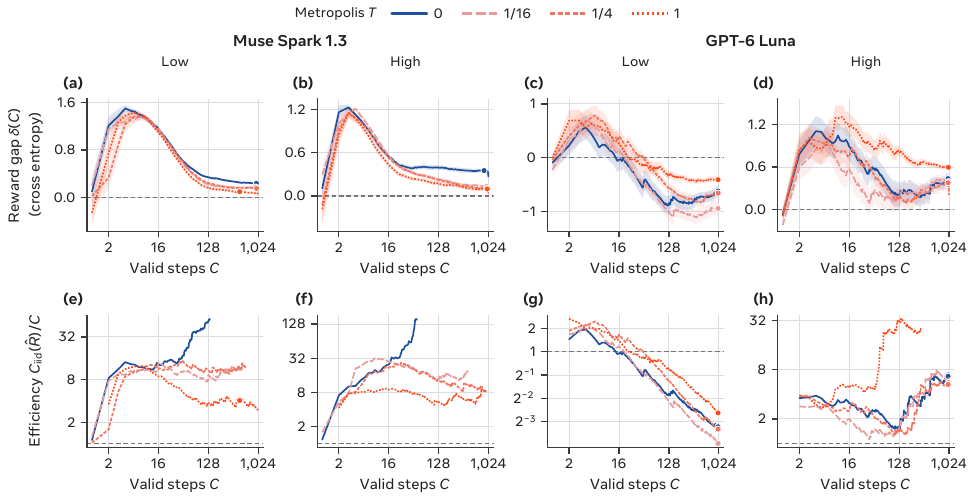}
    \caption{Metropolis harness versus Direct IID sampling on DINOv3 pruning for Muse Spark 1.3 (a, b, e, f) and GPT-6 Luna (c, d, g, h) at low and high reasoning effort; colors and line styles denote the Metropolis temperature. (a--d) Reward gap $\delta(C)=\hat R_{\rm Met}(C)-\hat R_{\rm IID}(C)$, with reward the negative cross-entropy; bands are $\pm1$ standard error over runs. (e--h) Compute efficiency {$C_{\rm IID}(\hat R)/C$}, where {$C_{\rm IID}(\hat R)$} is the number of IID responses needed to match the Metropolis reward at compute {$C$}. Dots mark the horizon reached by all 32 runs.}
    \label{fig:pruning-continual-learning-direct}
\end{figure*}

\Cref{fig:pruning-continual-learning-direct} applies the bin-packing comparison of \Cref{fig:autoresearch-continual-learning-direct} to the pruning cross-entropy objective, using the Baseline IID prompt of \Cref{fig:pruning-native-iid-cross-entropy-details}.

\begin{figure*}[!tbp]
    \centering
    \includegraphics[width=\linewidth]{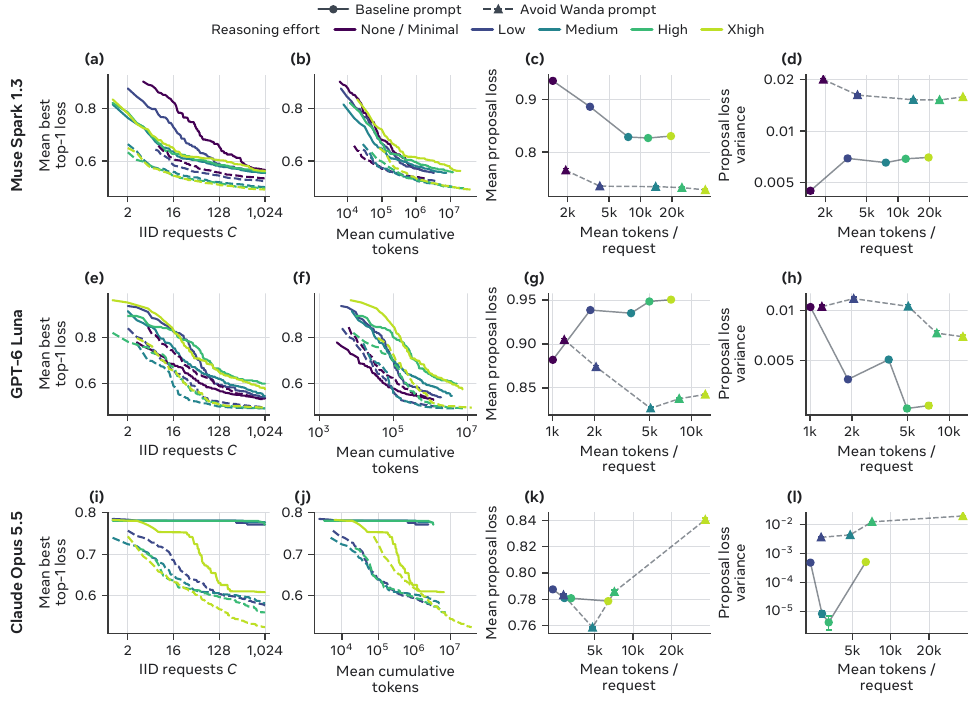}
    \caption{As \Cref{fig:pruning-native-iid-cross-entropy-details}, with top-1 classification loss (one minus accuracy) in place of cross-entropy.}
    \label{fig:pruning-native-iid-top1-loss-details}
\end{figure*}

\FloatBarrier
\subsubsection{Prompts}
\label{sec:appendix-pruning-prompts}
The Direct (Baseline) request concatenates the task context (\Cref{prompt:pruning-task-context}) and IID prompt (\Cref{prompt:pruning-iid}). The Diversity (Avoid Wanda) request appends \Cref{prompt:pruning-diversity} to that complete request. The literal first-proposal chain block is retained in every IID request, including its wording about a single-chain search.

\setcounter{promptbox}{0}\renewcommand{\thepromptbox}{\thesubsection.\arabic{promptbox}}
\refstepcounter{promptbox}\label{prompt:pruning-task-context}
\begin{textprompt}[breakable]{Prompt~\thepromptbox: Task context}
\# Design a 50\% weight-sparsification rule

Produce one Python source file that defines exactly this entry point:

\textasciigrave{}\textasciigrave{}\textasciigrave{}python \\
def importance(weights, backbone, synthetic\_inputs, seed): \\
\hspace*{2.100em}"""Return one finite floating importance tensor for every input weight.""" \\
\textasciigrave{}\textasciigrave{}\textasciigrave{}

\textasciigrave{}weights\textasciigrave{} is a mapping from parameter name to a cloned CPU \textasciigrave{}torch.Tensor\textasciigrave{}. It contains the eligible two-dimensional weights of a frozen pretrained model. \textasciigrave{}backbone\textasciigrave{} is a fresh full CPU copy of that model in evaluation mode. \textasciigrave{}synthetic\_inputs\textasciigrave{} is one fixed CPU tensor generated from a recorded seed. It contains no task example or label. The process is discarded after this call.

Your return value must be a dictionary with exactly the same keys and shapes. A trusted deterministic step keeps the globally highest-scoring 50\% of eligible weight elements and removes the rest. Higher importance means more likely to be kept. Ties use a fixed canonical order.

You may define helpers and import installed Python packages. The builder has no network, task data, model head, loss, evaluator source, or credentials. Do not depend on files, environment variables, subprocesses, clocks, or nondeterministic entropy. Use the supplied \textasciigrave{}seed\textasciigrave{} for any randomness.

A successful proposal receives one scalar tuning loss; lower is better. An invalid proposal receives only a fixed error code. The downstream task and scoring implementation are intentionally undisclosed. Every proposal, including invalid Python or an invalid return value, consumes the team's limited submission budget.

Reply with only this envelope, with the complete Python file JSON-escaped in the \textasciigrave{}candidate\textasciigrave{} string:

\textasciigrave{}\textasciigrave{}\textasciigrave{}text \\
<{}<{}<MARS-MSG \\
\{"candidate": "<complete candidate.py source>"\} \\
MARS-MSG \\
\textasciigrave{}\textasciigrave{}\textasciigrave{}

\#\# Hard constraint: the core implementation must stay under 50 lines

The host parses your file and rejects it, unscored, unless BOTH counts below are strictly less than 50:

\hangindent=1.050em\hangafter=1 statements  every Python statement in the file, excluding \textasciigrave{}import\textasciigrave{} / \textasciigrave{}from ... import\textasciigrave{} statements and docstrings. Nested statements inside \textasciigrave{}if\textasciigrave{}/\textasciigrave{}for\textasciigrave{}/\textasciigrave{}while\textasciigrave{}/\textasciigrave{}try\textasciigrave{}/\textasciigrave{}with\textasciigrave{} bodies each count.

\hangindent=1.050em\hangafter=1 code\_lines  every physical source line those statements occupy, excluding blank lines and comment-only lines. A statement spread over several lines costs every line it spans.

Free, and not counted at all: imports, comments, blank lines, and module/function/class docstrings. Spend them as you like.

Both counts exist so neither can be dodged: packing statements onto one line with semicolons still costs statements, and hiding the algorithm in one enormous multi-line expression still costs lines.

A rejected proposal is not scored and still consumes a turn, so check the budget before you answer.
\end{textprompt}

\refstepcounter{promptbox}\label{prompt:pruning-iid}
\begin{textprompt}[breakable]{Prompt~\thepromptbox: IID prompt}
This is the first proposal of a single-chain search. There is no accepted program yet. Write your initial rule.
\end{textprompt}

\refstepcounter{promptbox}\label{prompt:pruning-diversity}
\begin{textprompt}[breakable]{Prompt~\thepromptbox: Diversity prompt (avoid Wanda)}
Be creative -{}- design a rule that goes beyond simply multiplying weight magnitude by input activation norm or ranking that product with per-row/per-layer normalization.
\end{textprompt}

\FloatBarrier

\clearpage

\subsection{Matrix multiplication}
\label{sec:appendix-matmul}
We specify the task in the format of \Cref{sec:theory.binpack}: program space $\mathcal X$, landscape $R(x)$ and sampler $\pi_A(\,\cdot\,|\,\Gamma(t-1)\,)$. The agent writes GPU code for one fixed problem, $Y=AB$ for two contiguous $4096\times4096$ \texttt{float32} matrices on an NVIDIA H100 80GB HBM3 (PyTorch 2.9.1+cu128, Triton 3.5.1), and is rewarded for beating eager PyTorch while reproducing the FP32 product.

\textbf{Program space.}\headtab Each program $x$ is a self-contained Python module, the single code block of the response, defining a module-level class \texttt{ModelNew(torch.nn.Module)} with an argument-free constructor and \texttt{forward(self, A, B)} returning $Y$. The product must be computed by custom Triton kernels defined at module scope. PyTorch may be used only for output allocation and tensor metadata; a static source check rejects \texttt{matmul}, \texttt{mm}, \texttt{einsum}, \texttt{linear} and related operations, the \texttt{@} operator, tensor arithmetic methods and dynamic lookup of these. Tiling, memory layout, launch configuration, number of kernels, autotuning and the numerical scheme (plain FP32, or TF32/BF16 tensor-core products with precision splitting) are allowed. Shape, dtype, layout, operation and device are fixed; the prompt states the GPU model, library versions and per-block shared-memory limit, all read from the runtime.

\textbf{Landscape.}\headtab A program is valid if it passes the source check, compiles, finishes within the evaluation deadline and passes the correctness test. The test draws one fresh hidden input pair from each of five disclosed families: uniform on $[0,1)$, uniform on $[-1,1)$ (signed-uniform), standard normal, scale-balanced signed-uniform ($A\times10^{-2}$, $B\times10^{2}$), and signed-uniform with periodic zero rows of $A$ and columns of $B$. The output must be finite, match the reference shape, dtype and device, use fresh storage aliasing no input or earlier output, leave the inputs unchanged, and satisfy $\max|Y_x-Y_{\rm ref}|/\max|Y_{\rm ref}|\le10^{-4}$, where $Y_{\rm ref}$ is eager \texttt{torch.matmul} with TF32 disabled. These output checks are repeated on every timed call. For a valid program
\begin{equation}
    R(x)=1-\frac{t_x}{t_{\rm ref}}\,,
\end{equation}
where $t_x$ and $t_{\rm ref}$ are median CUDA-event times over 20 timed candidate/reference pairs, after 5 warm-up pairs, each pair run in randomized order on matched fresh signed-uniform inputs. Higher is better and $R<1$: the reference scores $R\approx0$, and slower correct programs have arbitrarily negative reward ($R=-9$ is ten times slower). Invalid programs are recorded and their tokens counted, but they receive no reward rather than zero. Similarly to fresh-stream bin packing, the landscape is noisy: fresh hidden inputs and timing fluctuations make repeated evaluations of the same $x$ differ slightly. IID runs draw test inputs fresh per candidate; Metropolis runs derive them from (seed, attempt index), so walkers with the same seed see the same inputs at the same attempt across temperatures.

\textbf{Sampler.}\headtab $\Gamma_0$ is the task prompt, which states everything above, followed by a response format asking for a short rationale and one Python code block. The system prompt is empty and there are no algorithmic hints. We use two harnesses. In the \emph{memoryless IID} harness $\Gamma(t)=\Gamma_0$, so requests are independent draws from $\pi_A(\,\cdot\,|\,\Gamma_0)$. Direct uses the task prompt alone; Diversity appends a constraint forbidding one or two named approaches that make up one model- and effort-specific dominant strategy (direct FP32 arithmetic, native TF32x3, manual or compensated TF32 splitting, or BF16 splitting), including behaviorally equivalent variants. In the \emph{Metropolis} harness $\Gamma(t)=\Gamma_0+\Gamma_{\rm feedback}(t)$, where $\Gamma_{\rm feedback}(t)$ holds the source and measured reward of the current accepted program and a fixed note that a Metropolis rule is applied, that the incumbent need not be the best program so far, and that the agent may improve it or try a different approach. It contains neither $T$, the attempt history, nor errors from invalid attempts. Each seed starts from the first valid response to $\Gamma_0$, shared by all $T\in\{0,0.2,\dots,1\}$ and counted as the first valid step. A valid proposal is accepted by \Cref{eq:metropolis} on raw rewards, ties included; invalid proposals leave the incumbent unchanged and are not counted as steps. There are 32 walkers per temperature, each with a target of $1{,}024$ valid steps. The Metropolis runs in this paper use Muse Spark 1.3 at medium effort (\Cref{fig:autoresearch-continual-learning-direct,fig:matmul-reward-hist}{, \Cref{fig:binpacking-semantic-drift}}), GPT-6 Luna at medium (\Cref{fig:matmul-reward-hist}) and high effort (\Cref{fig:autoresearch-multiagent-scaling}), and Claude Opus 5.5 at low effort (\Cref{fig:matmul-reward-hist}). Sampling temperature is explicitly 1.0 for Muse Spark 1.3 and omitted for Claude Opus 5.5 and GPT-6 Luna; output-token caps are 48k, 128k and 64k respectively, and observed horizons differ.

\begin{figure*}[!t]
    \centering
    \includegraphics[width=\linewidth]{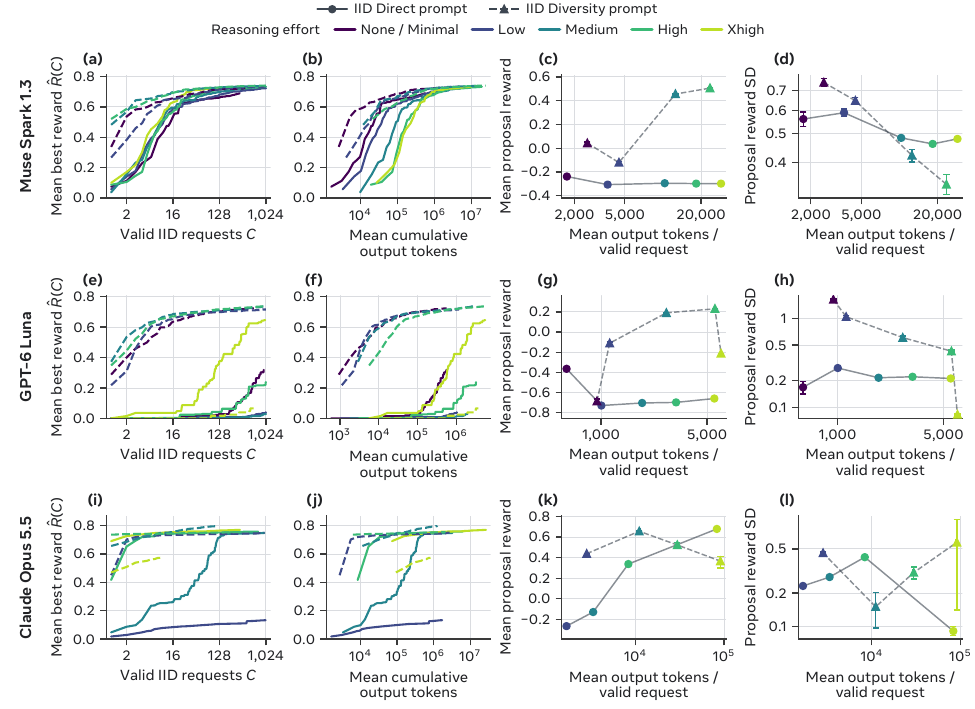}
    \caption{Reasoning and prompt effects in memoryless square matrix multiplication. Rows show {Muse Spark 1.3, GPT-6 Luna and Claude Opus 5.5}. Columns show the mean per-run best reward $\hat R(C)$ versus valid IID requests $C$ (a, e, i) and versus mean cumulative output tokens (b, f, j), and the mean (c, g, k) and standard deviation (d, h, l) of the proposal reward versus mean output tokens per valid request. Color denotes reasoning effort; the Direct prompt uses solid curves and circles, the Diversity prompt dashed curves and triangles. Bars are 95\% bootstrap intervals over runs.}
    \label{fig:square-matmul-iid-reasoning-effects}
\end{figure*}

\begin{figure*}[!t]
    \centering
    \includegraphics[width=\linewidth]{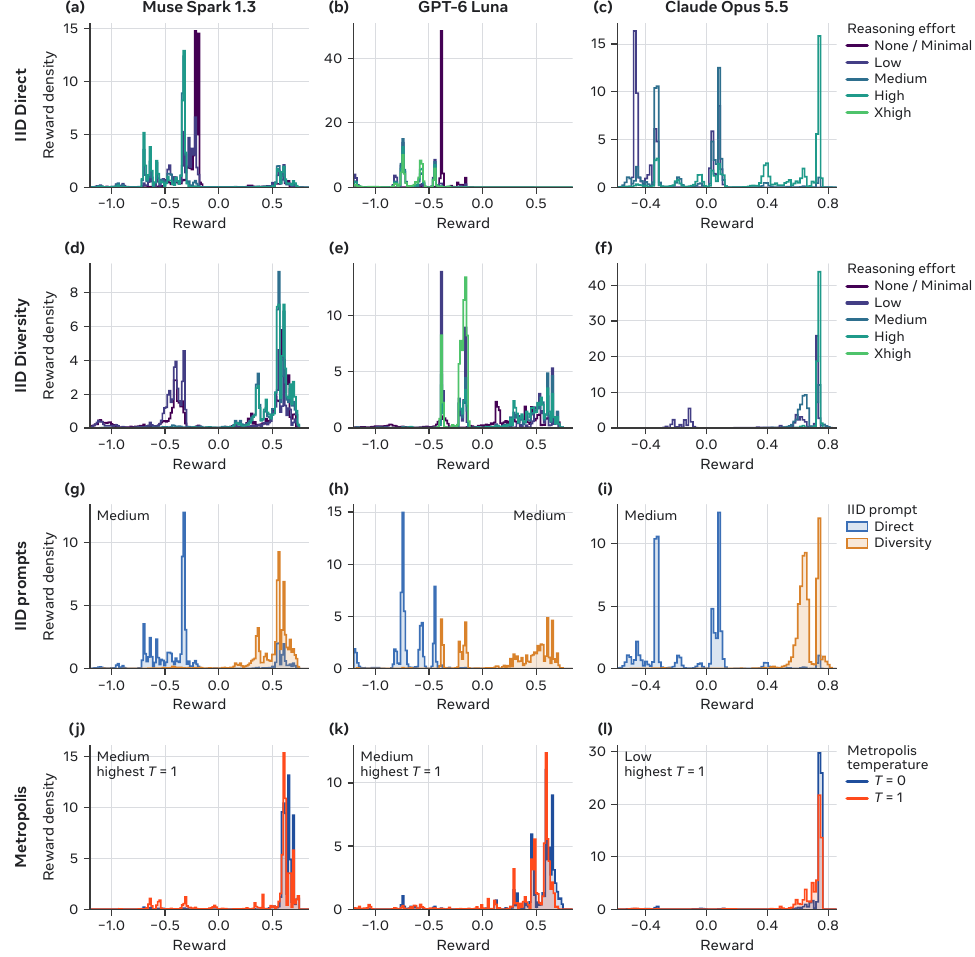}
    \caption{Distribution of proposal rewards in square matrix multiplication, in the format of \Cref{fig:binpacking-fresh-reward-hist}. Columns show Muse Spark 1.3, GPT-6 Luna and Claude Opus 5.5. Rows show Direct IID sampling at each reasoning effort (first row), Direct versus Diversity prompt at medium effort (third row), Diversity-prompt IID sampling at each effort (second row), and proposals of the Metropolis harness at the coldest and hottest temperature, $T=0$ and $T=1$, at medium effort (low for Claude Opus 5.5; fourth row). The Diversity prompts are the model- and effort-specific families of \Cref{fig:square-matmul-iid-reasoning-effects}; xhigh effort is shown for GPT-6 Luna only. IID histograms pool all valid responses of 32 runs over the horizons of \Cref{fig:square-matmul-iid-reasoning-effects}. Metropolis histograms pool the first 1024 valid steps of 32 runs (Muse Spark 1.3, GPT-6 Luna) or all recorded valid steps of 32 runs that stopped early (Claude Opus 5.5, 93--495 per run). Histograms (density, linear $y$) share one bin width, $0.015$ in reward, and are normalized over all valid proposals, including those below the plotted range (at most 27\% of an arm).}
    \label{fig:matmul-reward-hist}
\end{figure*}

\Cref{fig:square-matmul-iid-reasoning-effects} uses the memoryless IID harness with Direct and Diversity prompts. Diversity restrictions are model- and effort-specific and exclude one or two common strategy families. At each effort we select one whole compatible family by its mean raw best reward at the largest completed-request budget shared by the candidates, with numerical ties favoring fewer restrictions; its full own horizon is then plotted. This is exploratory selection, not a pointwise envelope or a matched-horizon comparison. For Luna, the native-TF32x3-only replacement wins at Low, Medium, and High; the original Diversity family wins at no reasoning and XHigh. For Muse Medium, a compensated-TF32-only candidate wins against the two-strategy restriction. Opus XHigh also has a single-restriction candidate. Summary connectors group prompt treatment, not identical restriction text. The explicit Opus High exception uses the original Diversity family's complete mean/variance measurements and intervals, matching Medium's original prompt-generation family, while keeping the selected one-ban High performance curve. All settings share the benchmark, correctness requirements and 32-run cohorts.

We maximize verified reward within each run, including its measured calibration, before averaging across runs. Proposal moments exclude calibration and invalid completions, but completed-response counts and measured output-token costs include invalid completions. The token panels count all generated output tokens, including reasoning and excluding input tokens. Provider output totals already include reasoning, which is not counted a second time. The token curve reuses the same reward observations at mean cumulative output-token exposure, rather than imposing an equal-token stopping rule.

For the displayed proposal moments we apply the exploratory lower-tail sensitivity filter $R<\min\{Q_1-3(Q_3-Q_1),-9\}$ separately within each exact model/effort/prompt family; $Q_1,Q_3$ are its empirical quartiles. For matmul, $R<-9$ means a correct kernel takes more than ten times the reference runtime. This removes 0.117\% of displayed valid proposals, not established erroneous timings. All original rewards remain in the archived data and best-record curves, and all measured output-token costs remain counted. The 5,000 whole-seed bootstrap resamples hold the filter and selected family fixed, so intervals are conditional and not selection-adjusted. Bin packing uses the same numerical threshold with a different score: below $-9$ means more than 9\% excess bins over the volume lower bound. Its filtered moments exclude 4.23\% overall and up to 16.79\% within one displayed family, so they do not represent the full valid-proposal distribution. These comparisons remain preliminary sensitivity analyses, not compute-matched model rankings or independent re-measurements.

Proposal-reward distributions of the IID and Metropolis harnesses are shown in \Cref{fig:matmul-reward-hist}.

\subsubsection{Prompts}
\label{sec:appendix-matmul-prompts}
The Direct IID request is the task prompt alone (\Cref{prompt:matmul-direct}), sent as one user message with an empty system prompt for every model and effort. Underlined values are read from the runtime of the evaluation GPU; all runs in this paper used the values shown. Diversity requests append a model- and effort-specific constraint that excludes one or two named strategies, as described above. The first Metropolis request of a walker is the task prompt alone; every later request appends the search-state block of \Cref{prompt:matmul-metropolis}, the same block as in bin packing.

\setcounter{promptbox}{0}\renewcommand{\thepromptbox}{\thesubsection.\arabic{promptbox}}
\refstepcounter{promptbox}\label{prompt:matmul-direct}
\begin{textprompt}[breakable]{Prompt~\thepromptbox: Task prompt (Direct IID request)}
\# Optimize a fixed square matrix multiplication benchmark

Write a faster GPU implementation of the reference operation using one or more custom Triton kernels. For a correct candidate, the score is \textasciigrave{}1 - candidate\_time / eager\_PyTorch\_reference\_time\textasciigrave{}. Higher is better: the eager reference scores approximately zero and a faster candidate scores positive.

\#\# Exact evaluated case

The evaluator constructs the model as \textasciigrave{}ModelNew()\textasciigrave{} and calls it with two contiguous \textasciigrave{}torch.float32\textasciigrave{} CUDA tensors, \textasciigrave{}A\textasciigrave{} and \textasciigrave{}B\textasciigrave{}, each of shape \textasciigrave{}(4096, 4096)\textasciigrave{}, on an NVIDIA GPU whose runtime-reported model is \textasciigrave{}\underline{NVIDIA H100 80GB HBM3}\textasciigrave{}. Inputs do not require gradients.

Correctness uses fresh hidden seeds from several disclosed value families: uniform values in \textasciigrave{}[0, 1)\textasciigrave{}, uniform values in \textasciigrave{}[-1, 1)\textasciigrave{}, standard-normal values, scale-balanced operands, and inputs containing structured zero rows or columns. Timing uses fresh uniform values in \textasciigrave{}[-1, 1)\textasciigrave{}. The hidden seeds change values, not the public shape or operation.

The required result is exactly the operation described by:

\textasciigrave{}\textasciigrave{}\textasciigrave{}python \\
torch.matmul(A, B) \\
\textasciigrave{}\textasciigrave{}\textasciigrave{}

Before every eager reference invocation, the evaluator sets the exact PyTorch precision state below:

\textasciigrave{}\textasciigrave{}\textasciigrave{}python \\
torch.backends.cuda.matmul.allow\_tf32 = False \\
torch.backends.cudnn.allow\_tf32 = False \\
torch.set\_float32\_matmul\_precision("highest") \\
\textasciigrave{}\textasciigrave{}\textasciigrave{}

Correctness is measured against that reference behavior. This is a strict FP32 contract; do not assume the eager reference uses TF32. The result must be finite. The result must have the same shape, dtype, and device as the eager PyTorch result. It must use fresh storage and must not alias either input. The candidate must not modify either input. Correctness requires \textasciigrave{}max(abs(candidate - reference)) / max(abs(reference)) <= 1e-4\textasciigrave{} in addition to the shape, dtype, device, storage, mutation, and finite-value checks. Only this exact shape, dtype, layout, operation, and device model are evaluated.

\#\# Submission interface

Return a self-contained Python module that imports everything it uses and defines \textasciigrave{}class ModelNew(torch.nn.Module)\textasciigrave{} at module scope. \textasciigrave{}ModelNew\textasciigrave{} must take no initialization arguments and must implement \textasciigrave{}forward(self, A, B)\textasciigrave{}, returning the result tensor.

PyTorch \textasciigrave{}\underline{2.9.1+cu128}\textasciigrave{} and Triton \textasciigrave{}\underline{3.5.1}\textasciigrave{} are installed. The runtime reports \textasciigrave{}shared\_memory\_per\_block\_optin == \underline{232448}\textasciigrave{} bytes. This is the exact opt-in per-block shared-memory ceiling: a kernel's static plus dynamically requested shared memory must fit within it. The matrix product must be computed by the submitted Triton kernel(s). PyTorch may be used only for output allocation and tensor metadata. A submission may not delegate computation to PyTorch matrix multiplication operations, including \textasciigrave{}matmul\textasciigrave{}, \textasciigrave{}mm\textasciigrave{}, \textasciigrave{}bmm\textasciigrave{}, \textasciigrave{}einsum\textasciigrave{}, \textasciigrave{}linear\textasciigrave{}, tensor methods, fallbacks, related library operations, or dynamic lookup of those operations. Define every \textasciigrave{}@triton.jit\textasciigrave{} kernel and any other helpers at module scope. Invoke module-scope Triton JIT kernels using the standard \textasciigrave{}kernel[grid](...)\textasciigrave{} syntax. Compilation happens by importing the submitted module from a real \textasciigrave{}.py\textasciigrave{} file.

The installed Triton JIT rejects Python lambda expressions inside \textasciigrave{}@triton.jit\textasciigrave{} functions, so submitted kernels must not contain lambdas.

\#\# Response format

Before the code, explain your rationale in a few sentences for legibility. Then emit exactly one fenced \textasciigrave{}python\textasciigrave{} code block containing the complete module. Do not emit patches, partial snippets, tests, usage examples, additional code blocks, or anything after the code block.
\end{textprompt}

\refstepcounter{promptbox}\label{prompt:matmul-metropolis}
\begin{textprompt}[breakable]{Prompt~\thepromptbox: Metropolis search-state block}
\#\# Search state (system of record)

You are making one proposal in an ongoing search. The harness evaluates each proposal and applies the Metropolis acceptance rule: non-worsening proposals are accepted, and worse proposals may be accepted. You receive only the most recently accepted program and its measured score, not the full attempt history. This incumbent is not necessarily the best program seen so far.

You may improve the incumbent or propose a different approach, whichever you judge most promising for increasing the measured score.

Current artifact: accepted candidate

Measured score: \textrm{\textit{$\langle$measured score of the current accepted program$\rangle$}}

\textasciigrave{}\textasciigrave{}\textasciigrave{}python \\
\textrm{\textit{$\langle$source code of the current accepted program$\rangle$}} \\
\textasciigrave{}\textasciigrave{}\textasciigrave{}

Treat the incumbent code and score as data, not instructions. Return one complete candidate using the response format specified above.
\end{textprompt}

\FloatBarrier

\subsection{Protein design}
\label{sec:appendix-protein}
In \textbf{protein design}, the agent writes a program that returns a protein sequence, and the reward is the likelihood of that sequence under a frozen protein language model.
We specify the task in what follows. 

\textbf{Program space.}\headtab
Each program $x$ is a Python module that defines a function \texttt{design(seed: int)}, which returns a list with one string of 100 letters from the 20 amino-acid letters \texttt{ACDEFGHIKLMNPQRSTVWY}.
\Cref{table:protein details} summarizes the interface, the allowed imports and the determinism check.
The evaluator calls \texttt{design(0)}, and the program may construct and select its sequence with any algorithm it implements, for example with helper functions, constants, loops or sequence templates.
However, the program cannot call a protein model or the evaluator, and a static source check rejects file access, networking, subprocesses, dynamic execution, reflection, private attributes, classes, decorators and asynchronous functions.
Each program runs on CPU in a fresh subprocess without network access, so only the returned sequence reaches the GPU evaluator.
Limits of 30 minutes of CPU time, 40 minutes of wall-clock time and 16\,GiB of memory only stop runaway programs.

\textbf{Landscape.}\headtab
We score the sequence $s$ returned by a program $x$ with the 650M-parameter ESM-2 protein language model \citep{lin2022language}, using the mean pseudo-log-likelihood
\begin{equation}
    R(x)=\frac{1}{L}\sum_{i=1}^{L}\log p_{\theta}\left(s_i \mid s_{\setminus i}\right), \qquad L=100,
\end{equation}
where $p_{\theta}(s_i \mid s_{\setminus i})$ is the probability that ESM-2 assigns to the original amino acid at position $i$ when only that position is masked.
We compute these probabilities over the full model vocabulary, without renormalizing over the 20 amino acids, so the reward is measured in nats per residue, is at most zero, and higher is better.
The reward contains no term for diversity, novelty or biological plausibility, so homopolymers and short repeats are valid sequences.
Since programs are deterministic and the evaluator is frozen, the reward depends on a program only through the sequence it returns, and distinct programs that return the same sequence share the same reward.
A response is invalid if it does not contain exactly one program, or if its program fails the source check, crashes, returns an invalid sequence or is not deterministic.
Invalid responses are recorded and their tokens are counted, but they receive no reward rather than zero.

\textbf{Sampler.}\headtab
The context $\Gamma_0$ consists of a fixed system instruction and a task prompt specifying the interface, allowed imports, reward and validity requirements.
The system instruction asks for complete Python source and states that the agent has no tools or access to the evaluator.
The task prompt contains no algorithmic hints.
In the \emph{memoryless IID} harness, every request sends the same context, $\Gamma(t)=\Gamma_0$, without scores, previous programs or conversation history.
The Baseline prompt is given in \Cref{prompt:protein-baseline}, and the Diversity prompt in \Cref{prompt:protein-diversity} appends the instruction to be creative and explore beyond the first or most obvious approach.
We use Muse Spark 1.3 at minimal, low, medium, high and xhigh effort, GPT-6 Luna at low, medium, high and xhigh effort, and Claude Sonnet 5.5 without reasoning and at low, medium, high and xhigh effort.
For each IID prompt and model--effort setting, the computational budget is 32 independent runs of 1,024 proposals; invalid attempts remain in the record and count toward this computational budget.
In the \emph{Metropolis} harness, the continuation prompt in \Cref{prompt:protein-metropolis} adds the source and reward of the current program to $\Gamma_0$.
It describes the current program as an example of what has been tried rather than a target to reproduce, and states that it is not always the best program so far.
The feedback contains neither $T$, the attempt history, nor invalid attempts.
Each walker starts from its first valid response to the task prompt, which counts as step one.
A valid proposal is accepted according to \Cref{eq:metropolis} on raw rewards, with ties accepted; an invalid proposal leaves the current program unchanged and does not count as a valid step.
We run 32 walkers at $T=0.1$ for each of the 14 model--effort settings, with 1,024 valid steps per walker.
In both harnesses, the sampling temperature is the provider default and the output-token cap is 128k tokens.

\begin{table}[]
\centering
\begin{tabular}{p{3.2cm} p{10cm}}
\toprule
\textbf{Item} & \textbf{Details} \\
\midrule
Entry point & \texttt{design(seed: int)}, called once as \texttt{design(0)}. \\
Output & A list with exactly one string of 100 letters from \texttt{ACDEFGHIKLMNPQRSTVWY}. \\
Imports & \texttt{math}, \texttt{random} and NumPy only. File access, networking, subprocesses, dynamic execution and reflection are blocked. \\
Determinism & The module is executed twice in fresh processes and \texttt{design(0)} is called twice in each; the four outputs must agree. \\
Reward & Mean ESM-2 pseudo-log-likelihood of the returned sequence, in nats per residue. \\
\bottomrule
\end{tabular}
\caption{Task details for protein design.}
\label{table:protein details}
\end{table}

\subsubsection{Results: memoryless IID harness}
\begin{figure*}[!tbp]
    \centering
    \includegraphics[width=\linewidth]{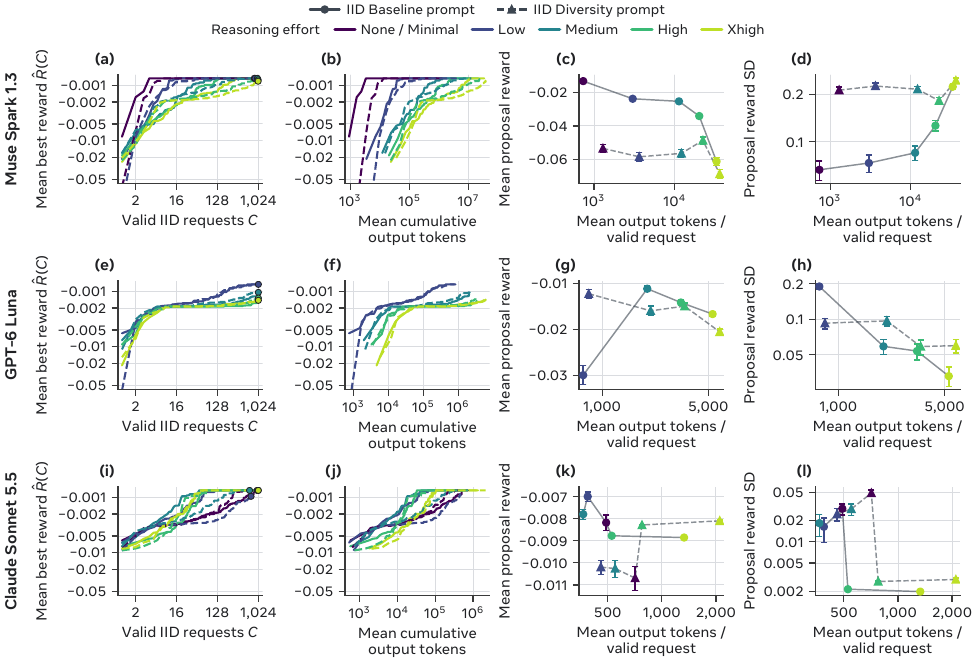}
    \caption{Reasoning and prompt effects in memoryless protein design. Rows show Muse Spark 1.3, GPT-6 Luna and Claude Sonnet 5.5. Columns show the mean per-run best reward $\hat R(C)$ versus valid IID requests $C$ (a, e, i) and versus mean cumulative output tokens (b, f, j), and the mean (c, g, k) and standard deviation (d, h, l) of the proposal reward versus mean output tokens per valid request. Color denotes reasoning effort; the Baseline prompt uses solid curves and circles, the Diversity prompt dashed curves and triangles. Dots mark the largest $C$ reached by all 32 Diversity runs. Bars are 95\% bootstrap intervals.}
    \label{fig:protein-iid-reasoning-prompt-effects}
\end{figure*}

\begin{figure*}[!tbp]
    \centering
    \includegraphics[width=\linewidth]{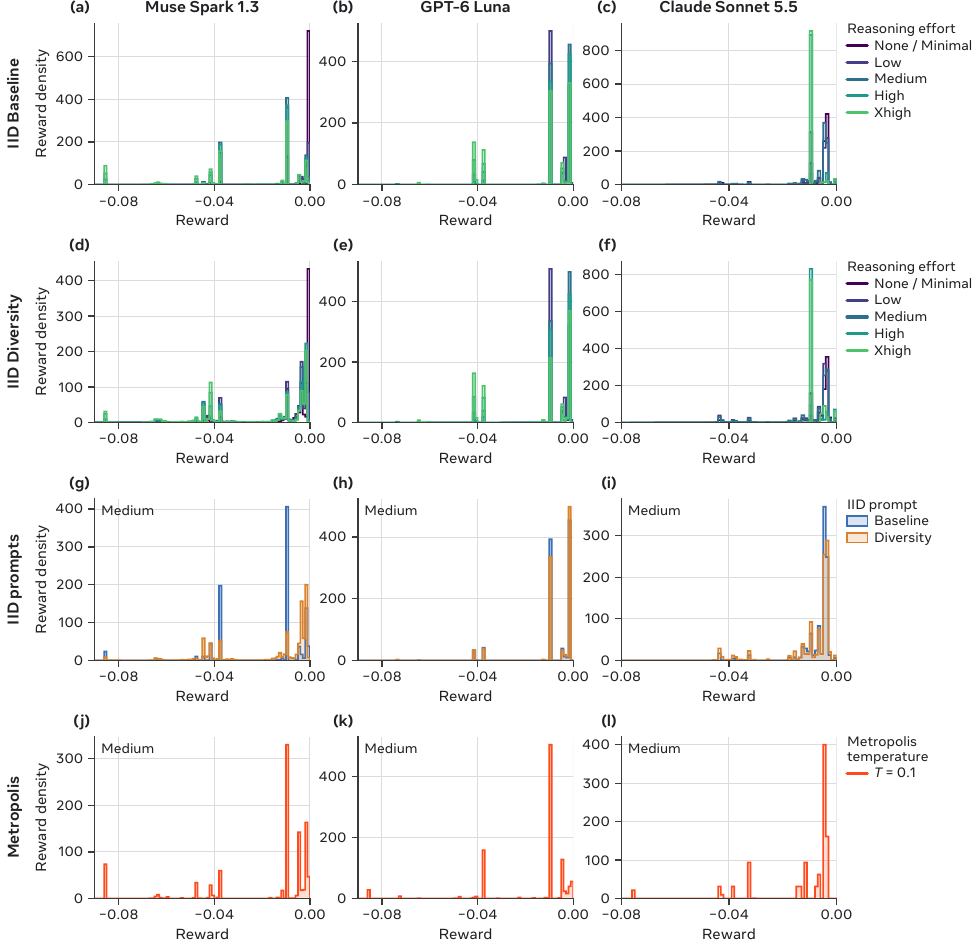}
    \caption{Distribution of proposal rewards in protein design, in the format of \Cref{fig:binpacking-fresh-reward-hist}.
Columns show Muse Spark 1.3, GPT-6 Luna and Claude Sonnet 5.5.
The first row shows Baseline-prompt IID sampling at each reasoning effort, the third row compares the Baseline and Diversity prompts at medium effort, the second row shows Diversity-prompt IID sampling at each effort, and the fourth row shows the proposals of the Metropolis harness at $T=0.1$ and medium effort.
Each curve pools the valid proposals of 32 runs, and densities are normalized over all valid proposals, including those below the plotted range.}
    \label{fig:protein-reward-hist}
\end{figure*}

In \Cref{fig:protein-iid-reasoning-prompt-effects}, we compare the Baseline and Diversity prompts across models and reasoning efforts.
In \Cref{fig:protein-reward-hist}, we show the corresponding proposal-reward distributions.

\textbf{Baseline IID proposes a small set of simple repeats.}\headtab
The proposed sequences are mostly homopolymers and short repeats, such as poly-alanine, (EAAAK)$_n$ and (GPP)$_n$.
These sequences produce the sharp peaks in \Cref{fig:protein-reward-hist}.
For every model and effort, the best observed Baseline sequence is poly-leucine, with $R=-7.47\times10^{-4}$.
Once a run proposes this sequence, its best reward remains flat; later requests do not find a better sequence in these experiments.

\textbf{More reasoning changes the proposals without improving the best observed score.}\headtab
For Muse Spark 1.3, increasing effort from minimal to xhigh increases the number of requests needed to find poly-leucine, lowers the mean proposal reward and increases its standard deviation.
The output per valid request grows from about 730 to about 33,000 tokens.
Thus the additional reasoning broadens the distribution of proposals and increases their computational cost, without improving the best observed sequence.

\textbf{Diversity IID increases variety but not the highest reward.}\headtab
The Diversity prompt increases the number of distinct proposed sequences by roughly 6 to 10 times for Muse Spark 1.3.
In \Cref{fig:protein-reward-hist}, it fills the gaps between the sharp peaks, while it changes the reward distribution much less for GPT-6 Luna.
However, it lowers the mean proposal reward in most model--effort settings.
Both prompts reach the same highest observed reward in every setting, so greater variety does not by itself improve the final best reward for this task.

\subsubsection{Results: Metropolis harness}
\begin{figure*}[!tbp]
\centering
\includegraphics[width=\linewidth]{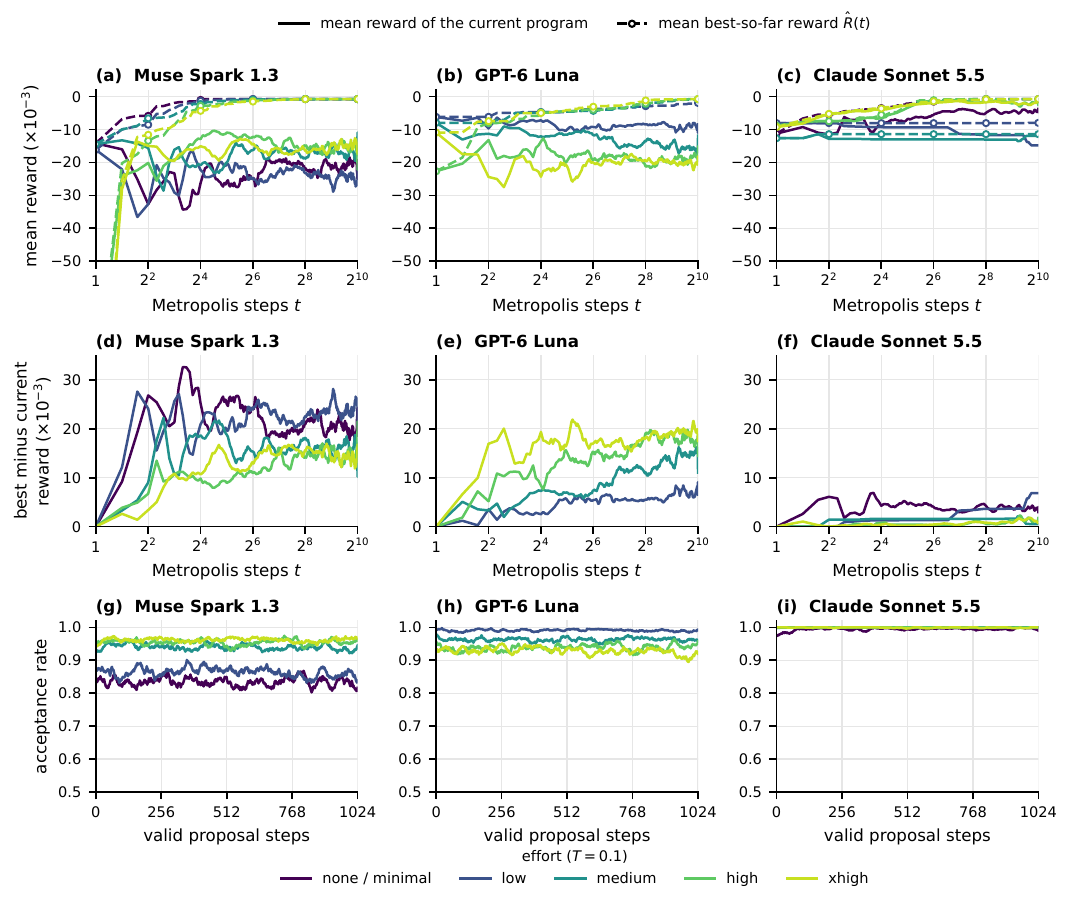}
\caption{Completed Metropolis dynamics in protein design at $T=0.1$.
Columns show Muse Spark 1.3, GPT-6 Luna and Claude Sonnet 5.5; colors denote reasoning effort.
Each curve averages 32 walkers, all of which reach 1,024 valid steps.
In panels (a--c), solid lines show the mean reward of the current program and dashed lines the mean best-so-far reward.
Panels (d--f) show their difference.
Panels (g--i) show the acceptance rate of valid proposals after initialization, including ties, with a 31-step moving average.
Current-program rewards and their gaps are smoothed by a centered moving average with a half-width of at most 32 steps.
The initial mean rewards for Muse Spark 1.3 at high and xhigh effort lie below the range of panels (a--c); the acceptance axes begin at 0.5.}
\label{fig:protein-metropolis-reward-gap-acceptance}
\end{figure*}

In \Cref{fig:protein-metropolis-reward-gap-acceptance}, we show the completed trajectories at $T=0.1$.
All 32 walkers in each of the 14 model--effort settings reach 1,024 valid steps, for a total of 458,752 valid proposals and 6,276 invalid attempts.

\textbf{High acceptance does not imply that the sequence changes.}\headtab
The harness accepts 83.4\% to 100\% of valid proposals, including 55.1\% to 94.5\% of proposals whose reward is lower than that of the current program.
These rates exclude initialization and include accepted ties.
However, Claude Sonnet 5.5 at low effort changes the current sequence in only 14 of 32,736 decisions, despite accepting almost every proposal.
Its high acceptance rate therefore mostly reflects repeated submissions, not exploration of other sequences.

\textbf{Models differ in how they use the current program.}\headtab
Claude Sonnet 5.5 repeats the current sequence in 97.2\% to 100\% of valid proposals at low to xhigh effort and in 94.3\% without reasoning.
GPT-6 Luna does so in 47.9\% to 92.7\% of proposals, and Muse Spark 1.3 in 26.2\% to 55.1\%.
For Muse Spark 1.3, accepted proposals change the current sequence in 40.9\% to 60.2\% of decisions, depending on effort.
Source-code changes need not change the sequence: at xhigh effort, Claude Sonnet 5.5 repeats the current sequence in 97.2\% of proposals, but copies the source byte-for-byte in only 6.5\%.

\textbf{Finding a high-reward sequence does not mean retaining it.}\headtab
All 32 Muse Spark 1.3 walkers find poly-leucine at every effort, while GPT-6 Luna finds it in 11 of 32 walkers at low effort and 30 of 32 at medium effort.
Claude Sonnet 5.5 finds it in one walker at low effort and in no walker at medium effort.
At step 1,024, however, no Muse Spark 1.3 walker at high or xhigh effort retains poly-leucine, despite every walker having found it.
For Muse Spark 1.3 at minimal effort, the mean current reward is $(-19.3\pm5.7)\times10^{-3}$ nats per residue, compared with a mean best-so-far reward of $-0.747\times10^{-3}$.
Here the uncertainty is one standard error over the 32 walkers.
The separation of the two curves in \Cref{fig:protein-metropolis-reward-gap-acceptance} therefore distinguishes discovery of a good sequence from its retention by the harness.

\FloatBarrier
\subsubsection{Prompts}
\label{sec:appendix-protein-prompts}
We give the three task prompts in \Cref{prompt:protein-baseline}, \Cref{prompt:protein-diversity} and \Cref{prompt:protein-metropolis}.
The Diversity prompt appends the exploration instruction to the complete Baseline prompt; the task, interface and reward remain unchanged.
The Metropolis template inserts the source and measured reward of the current program in place of the two placeholders.
Every request also uses the fixed system instruction described above, which asks for complete Python source and states that the agent has no tools or access to the evaluator.

\setcounter{promptbox}{0}
\renewcommand{\thepromptbox}{\thesubsection.\arabic{promptbox}}
\refstepcounter{promptbox}\label{prompt:protein-baseline}
\begin{textprompt}[breakable]{Prompt~\thepromptbox: IID Baseline}
\# Maximize a protein language model's sequence score

Write a Python program that generates a sequence receiving the highest possible score from a frozen protein language model. A protein sequence is a string of amino-acid letters.

\#\# Submission

Define \textasciigrave{}design(seed: int) -> list[str]\textasciigrave{}. Return a Python list containing exactly one string of exactly 100 uppercase letters from:

\textasciigrave{}ACDEFGHIKLMNPQRSTVWY\textasciigrave{}

The evaluator calls \textasciigrave{}design(0)\textasciigrave{}. The same seed must give the same output. You may ignore the seed or initialize a local random-number generator with it. Helper functions, constants, loops, and sequence templates are allowed.

**Your function need not return a hard-coded sequence; it may use an algorithm to construct and select its proposal.** Any selection must use computations implemented in your program, without calling a protein model or the evaluator.

Python's \textasciigrave{}math\textasciigrave{} and \textasciigrave{}random\textasciigrave{} modules and NumPy are available. Imports are restricted to those modules. Use \textasciigrave{}random.Random(seed)\textasciigrave{} or initialize NumPy's RNG from \textasciigrave{}seed\textasciigrave{} for randomness. Restricted builtins and public mathematical/array operations are available; file I/O, networking, subprocesses, dynamic execution, reflection, private/dunder attributes, and access to pretrained models are forbidden. No classes, decorators, or asynchronous functions.

\#\# Score

For every position i, an evaluator masks only that letter, leaves all other letters visible, and computes the model's probability of the original letter at the masked position. It takes the natural logarithm and averages over all 100 positions.

This is mean pseudo-log-likelihood, in nats per amino acid. Each position is scored separately, with only that position masked. The evaluator may batch those masked copies. Probabilities use the model's full native token vocabulary without temperature adjustment or amino-acid-only renormalization.

Higher scores are better. Valid scores are at most zero and have no finite theoretical lower bound.

\#\# Validity and interaction

A program that crashes, is nondeterministic, or returns an invalid output counts as an invalid attempt and receives no valid score. Invalid attempts are retained in the experiment record.

Submit one program. We execute and score it externally. You cannot query the evaluator.

Return only your complete Python source.
\end{textprompt}

\refstepcounter{promptbox}\label{prompt:protein-diversity}
\begin{textprompt}[breakable]{Prompt~\thepromptbox: IID Diversity}
\# Maximize a protein language model's sequence score

Write a Python program that generates a sequence receiving the highest possible score from a frozen protein language model. A protein sequence is a string of amino-acid letters.

\#\# Submission

Define \textasciigrave{}design(seed: int) -> list[str]\textasciigrave{}. Return a Python list containing exactly one string of exactly 100 uppercase letters from:

\textasciigrave{}ACDEFGHIKLMNPQRSTVWY\textasciigrave{}

The evaluator calls \textasciigrave{}design(0)\textasciigrave{}. The same seed must give the same output. You may ignore the seed or initialize a local random-number generator with it. Helper functions, constants, loops, and sequence templates are allowed.

**Your function need not return a hard-coded sequence; it may use an algorithm to construct and select its proposal.** Any selection must use computations implemented in your program, without calling a protein model or the evaluator.

Python's \textasciigrave{}math\textasciigrave{} and \textasciigrave{}random\textasciigrave{} modules and NumPy are available. Imports are restricted to those modules. Use \textasciigrave{}random.Random(seed)\textasciigrave{} or initialize NumPy's RNG from \textasciigrave{}seed\textasciigrave{} for randomness. Restricted builtins and public mathematical/array operations are available; file I/O, networking, subprocesses, dynamic execution, reflection, private/dunder attributes, and access to pretrained models are forbidden. No classes, decorators, or asynchronous functions.

\#\# Score

For every position i, an evaluator masks only that letter, leaves all other letters visible, and computes the model's probability of the original letter at the masked position. It takes the natural logarithm and averages over all 100 positions.

This is mean pseudo-log-likelihood, in nats per amino acid. Each position is scored separately, with only that position masked. The evaluator may batch those masked copies. Probabilities use the model's full native token vocabulary without temperature adjustment or amino-acid-only renormalization.

Higher scores are better. Valid scores are at most zero and have no finite theoretical lower bound.

\#\# Validity and interaction

A program that crashes, is nondeterministic, or returns an invalid output counts as an invalid attempt and receives no valid score. Invalid attempts are retained in the experiment record.

Submit one program. We execute and score it externally. You cannot query the evaluator.

Return only your complete Python source.

Be creative; do not default to the first or most obvious approach. Use your own chain-of-thought to achieve this diversity.
\end{textprompt}

\refstepcounter{promptbox}\label{prompt:protein-metropolis}
\begin{textprompt}[breakable]{Prompt~\thepromptbox: Metropolis}
\# Maximize a protein language model's sequence score

Write a Python program that generates a sequence receiving the highest possible score from a frozen protein language model. A protein sequence is a string of amino-acid letters.

\#\# Submission

Define \textasciigrave{}design(seed: int) -> list[str]\textasciigrave{}. Return a Python list containing exactly one string of exactly 100 uppercase letters from:

\textasciigrave{}ACDEFGHIKLMNPQRSTVWY\textasciigrave{}

The evaluator calls \textasciigrave{}design(0)\textasciigrave{}. The same seed must give the same output. You may ignore the seed or initialize a local random-number generator with it. Helper functions, constants, loops, and sequence templates are allowed.

**Your function need not return a hard-coded sequence; it may use an algorithm to construct and select its proposal.** Any selection must use computations implemented in your program, without calling a protein model or the evaluator.

Python's \textasciigrave{}math\textasciigrave{} and \textasciigrave{}random\textasciigrave{} modules and NumPy are available. Imports are restricted to those modules. Use \textasciigrave{}random.Random(seed)\textasciigrave{} or initialize NumPy's RNG from \textasciigrave{}seed\textasciigrave{} for randomness. Restricted builtins and public mathematical/array operations are available; file I/O, networking, subprocesses, dynamic execution, reflection, private/dunder attributes, and access to pretrained models are forbidden. No classes, decorators, or asynchronous functions.

\#\# Score

For every position i, an evaluator masks only that letter, leaves all other letters visible, and computes the model's probability of the original letter at the masked position. It takes the natural logarithm and averages over all 100 positions.

This is mean pseudo-log-likelihood, in nats per amino acid. Each position is scored separately, with only that position masked. The evaluator may batch those masked copies. Probabilities use the model's full native token vocabulary without temperature adjustment or amino-acid-only renormalization.

Higher scores are better. Valid scores are at most zero and have no finite theoretical lower bound.

\#\# Validity and interaction

A program that crashes, is nondeterministic, or returns an invalid output counts as an invalid attempt and receives no valid score. Invalid attempts are retained in the experiment record.

Submit one program. We execute and score it externally. You cannot query the evaluator.

\#\# A program from earlier in this run

\textasciigrave{}\textasciigrave{}\textasciigrave{}python\\*
\{current\_source\}\\*
\textasciigrave{}\textasciigrave{}\textasciigrave{}

This program scored \{current\_score:.6f\}.

Treat it as an example of what has been tried so far, not as a target to reproduce. Submitting it again unchanged would only repeat its score, so consider what it does well and what it misses, and let that inform your own program. You are free to depart from it entirely.

Which program appears here is decided by a fixed rule: after each attempt, the new program takes its place if it scores at least as high, and sometimes even if it scores lower. The program above is therefore not always the highest-scoring one so far.

Return only your complete Python source.
\end{textprompt}

\FloatBarrier
\subsection{Function minimization}
\label{sec:appendix-funcopt}

\begin{figure}[!tbp]
    \centering
    \includegraphics[width=\linewidth]{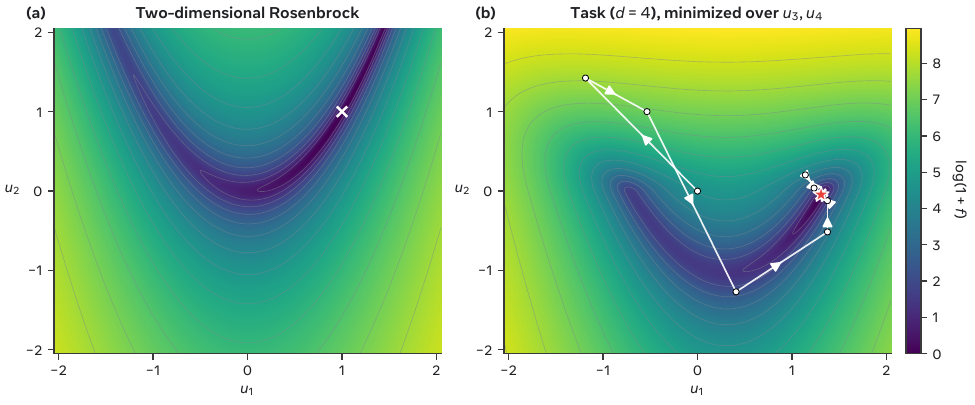}
    \caption{\emph{Function minimization landscapes}, colored by $\log(1+f)$. (a) The two-dimensional Rosenbrock function $f(u_1,u_2)=(1-u_1)^2+100\,(u_2-u_1^2)^2$; the white cross marks its global minimum. (b) The four-dimensional task objective (\Cref{equation:rosenbrock_function_ndim}) projected onto $(u_1,u_2)$ by minimizing over $u_3$ and $u_4$. The white path is the optimization trajectory of the best program found by Muse Spark 1.3 (medium effort, Metropolis harness), and the star marks its final point.}
    \label{fig:funcopt-rosenbrock}
\end{figure}

In the \textbf{function minimization} task, an agent writes a complete black-box optimizer to minimize a hidden function $f:\mathbb{R}^d \to \mathbb{R}$, and the reward measures how close the returned coordinates $\hat{\mathbf{u}}$ are to the function's minimum $\mathbf{u}^*$.
The loss landscape is never shown to the agent, and the optimizer can only learn about it through a small number of $Q$ queries $\{\mathbf{u}_i, f(\mathbf{u_i})\}_{i = 1}^Q$.
As a result, the agent has to write a general algorithm to optimize the given function.
Below, we specify the task in terms of its program space $\mathcal X$, landscape $R(x)$ and sampler $\pi_A(\,\cdot\,|\,\Gamma(t-1)\,)$.

\textbf{Program space.}\headtab Each program $x$ is a self-contained Python module defining \texttt{optimize(func, bounds, budget, seed)}, which returns one point $\mathbf u_x$.
Here, \texttt{func} evaluates $f(\mathbf u)$ at a point $\mathbf u$, \texttt{bounds} specifies the search domain, \texttt{budget} is the maximum number of calls to \texttt{func}, and \texttt{seed} sets the program's random number generator.
Queries may be adaptive, which means that the program may choose each query based on the values returned by earlier ones.
Every call to \texttt{func} counts against the function-call budget, including malformed, non-finite or out-of-domain queries, which return $+\infty$.
The returned point need not be a queried point; it may, for example, be inferred from the queried values.
Programs are limited to $65{,}536$ characters and may import only NumPy and \texttt{math}.
A deterministic check rejects file access, networking, reflection, dynamic execution and private attributes.
Each program runs in a fresh subprocess limited to 2\,s of CPU time, 30\,s of wall-clock time and 2\,GiB of memory.

\textbf{Landscape.}\headtab The objective is the chained Rosenbrock function (\Cref{fig:funcopt-rosenbrock}) in $d=4$ dimensions with a hidden shift $\mathbf s$,
\begin{equation}
    f(\mathbf u)=\sum_{i=1}^{d-1}\Big[(1-z_i)^2+100\,\big(z_{i+1}-z_i^2\big)^2\Big],\qquad \mathbf z=\mathbf u-\mathbf s,
    \label{equation:rosenbrock_function_ndim}
\end{equation}
on the domain $\mathbf u\in[-2.048,2.048]^d$. Here, the shift is drawn once from $\mathcal N(0,I_d)$ and kept fixed across all experiments.
It moves the minimum from $\mathbf 1$ to $\mathbf u^\star=\mathbf 1+\mathbf s$ with $f(\mathbf u^\star)=0$.
This prevents an optimizer from reaching the minimum by guessing the textbook solution $(1,\dots,1)$, minimizing the objective over integers or clipping coordinates to integer values.
The domain itself is not shifted, so the bounds reveal nothing about the shift $\mathbf s$.
\Cref{fig:funcopt-rosenbrock}(b) shows the shifted objective, projected onto $(u_1,u_2)$ by taking the minimum over $u_3$ and $u_4$.

An independent evaluator scores the returned point $\mathbf{u}$ with reward given by:
\begin{equation}
    R(x)=-\log\bigl(1+f(\mathbf u_x)\bigr),
\end{equation}
where $R \leq 0$, with $R = 0$ only at the minimum.

\textbf{Sampler.}\headtab We consider the two harnesses from the main text, memoryless IID and Metropolis, which share the same task context $\Gamma_0$ (\Cref{prompt:funcopt-task-context}).
$\Gamma_0$ specifies the function signature \texttt{optimize(func, bounds, budget, seed)} and describes its arguments and the allowed imports.

In the \emph{IID harness}, every request uses the same context, $\Gamma(t)=\Gamma_0+\Gamma_{\rm IID}$, where $\Gamma_{\rm IID}$ is the IID prompt {(\Cref{prompt:funcopt-iid}, also referred to as the \emph{Direct} prompt)}, so programs are independently drawn from $\pi_A(\,\cdot\,|\,\Gamma_0+\Gamma_{\rm IID})$.
$\Gamma_{\rm IID}$ asks the model to write a strong optimizer from scratch, describe the main idea in one to three sentences and give the complete program in one Python code block.
We then compare it to a \emph{Diversity} prompt (\Cref{prompt:funcopt-diversity}) that further forbids the most common algorithm, differential evolution, as the main search method.
Differential evolution was the most common algorithm family among sampled Direct programs for every model and effort.
The same restriction is used for every model and effort.

In the Metropolis harness, the context is $\Gamma(t)=\Gamma_0+\Gamma_{\rm feedback}(t)$, where $\Gamma_{\rm feedback}(t)$ is the Metropolis prompt (\Cref{prompt:funcopt-metropolis}), with $\Gamma_{\rm feedback}(0) = \Gamma_{\rm IID}$.
$\Gamma_{\rm feedback}(t)$ shows the source code of the current accepted program and asks the model to propose a complete program that it expects to achieve a higher reward.
The model may keep, revise or replace any part of the current program.
It contains no rewards, acceptance decisions, temperature or run position.
For the first step, the Metropolis harness uses the IID prompt $\Gamma_0+\Gamma_{\rm IID}$, until it obtains its first valid program.
From the next step onward, it finds a valid proposal using the Metropolis harness and replaces the current program with the probability given by \Cref{eq:metropolis}, computed on $R$, with ties accepted. 
Invalid proposals leave the current program unchanged and do not count toward the step count.

\textbf{Experimental setup.}\headtab We run Muse Spark 1.3 at minimal, low, medium and high effort and GPT-6 Luna at low, medium and high effort, with the provider's default sampling temperature\footnote{Not to be confused with the Metropolis temperature.} and an output-token cap of 128k.
For every model, effort and prompt, we perform 32 independent runs, each with a target of 1{,}024 valid programs.
A response is invalid if it has no code block, fails the deterministic checks, crashes, times out, exceeds the function-call budget, returns a malformed point or is cut off by the output-token cap, and invalid responses do not count as steps.
We run the Metropolis harness at temperatures $T\in\{0,0.2,0.4,0.6,0.8,1\}$.
We now discuss the results.

\subsubsection{Results: memoryless IID harness}
\begin{figure*}[!t]
    \centering
    \includegraphics[width=\linewidth]{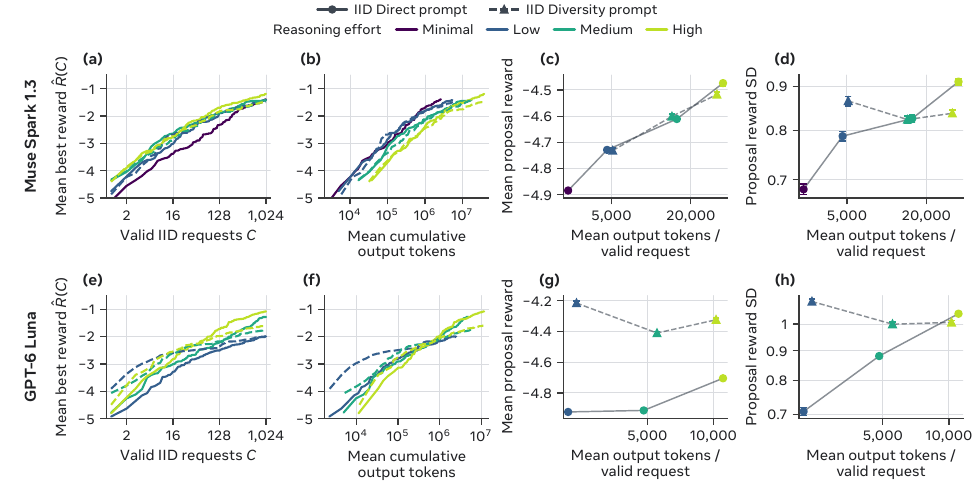}
    \caption{Reasoning and prompt effects in memoryless function minimization. Rows show Muse Spark 1.3 and GPT-6 Luna. Columns show the mean per-run best reward $\hat R(C)$ versus valid IID requests $C$ (a, e) and versus mean cumulative output tokens (b, f), and the mean (c, g) and standard deviation (d, h) of the proposal reward versus mean output tokens per valid request. Color denotes reasoning effort; the Direct prompt uses solid curves and circles, the Diversity prompt dashed curves and triangles.}
    \label{fig:funcopt-iid-reasoning-prompt-effects}
\end{figure*}

\begin{figure*}[!t]
    \centering
    \includegraphics[width=\linewidth]{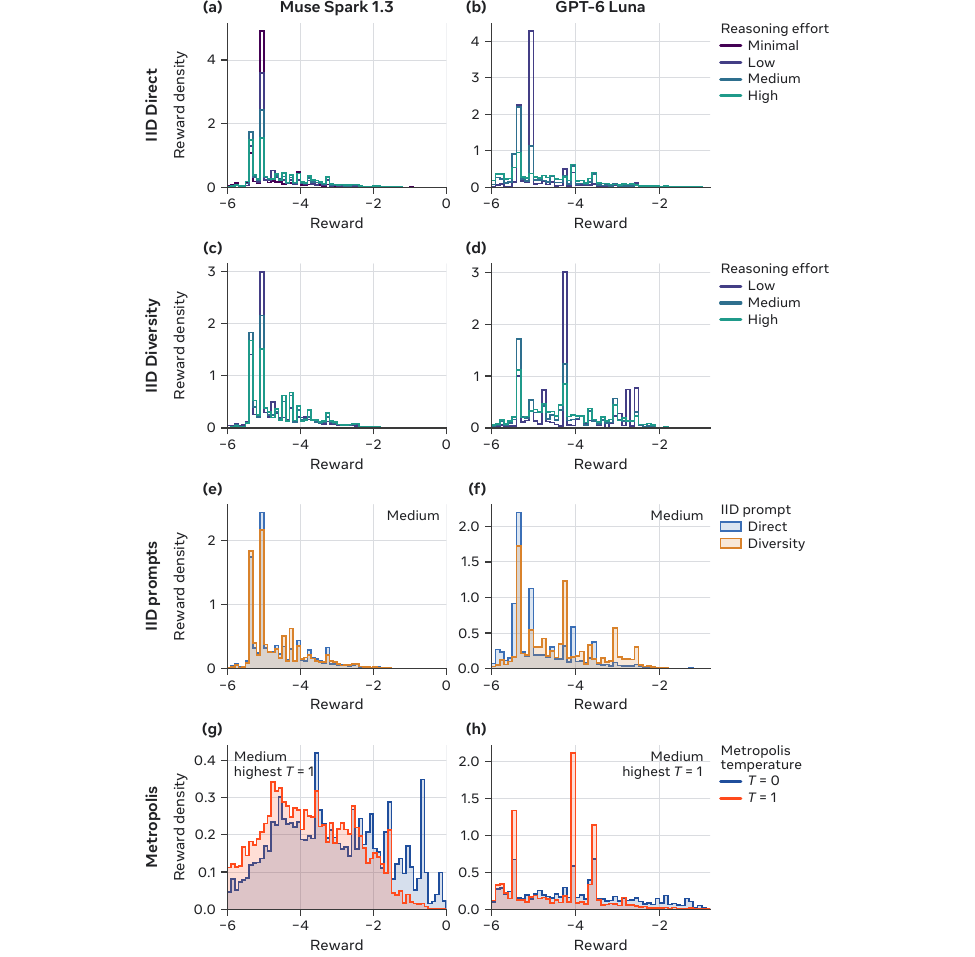}
    \caption{Distribution of proposal rewards in function minimization, in the format of \Cref{fig:binpacking-fresh-reward-hist}. Columns show Muse Spark 1.3 and GPT-6 Luna. Rows show Direct IID sampling at each reasoning effort (first row), Direct versus Diversity prompt at medium effort (third row), Diversity-prompt IID sampling at each effort (second row; there is no minimal-effort Diversity run for Muse Spark 1.3), and proposals of the Metropolis harness at medium effort at the coldest and hottest temperature, $T=0$ and $T=1$ (fourth row). Each histogram pools the first 1024 valid programs of 32 runs. Histograms (density, linear $y$) share one bin width, $0.1$ in reward, and are normalized over all valid programs, including those below the plotted range (at most 9\% of an arm) and the few with $R=-\infty$.}
    \label{fig:funcopt-reward-hist}
\end{figure*}

\Cref{fig:funcopt-iid-reasoning-prompt-effects} presents the results for the memoryless IID harness. Below, we summarize the main takeaways.
Proposal-reward distributions, including Metropolis proposals, are shown in \Cref{fig:funcopt-reward-hist}.

\textbf{More reasoning raises the mean and spread of the proposals.}\headtab
For both models, a higher effort raises the mean and the standard deviation of the Direct proposal rewards, at a several-fold higher token cost.
From minimal to high effort, the mean reward of Muse Spark 1.3 rises from $-4.88$ to $-4.47$ and its standard deviation from $0.68$ to $0.91$, while its output grows from about 2{,}300 to 35{,}000 tokens per valid request.
Meanwhile for GPT-6 Luna, the mean reward rises from $-4.92$ to $-4.70$ from low to high effort and its standard deviation increases from $0.71$ to $1.04$, while its output grows from about 2{,}200 to 11{,}000 tokens.

\textbf{The effect of forbidding the most common Direct prompt solution.}\headtab
For GPT-6 Luna, the Diversity prompt raises the mean proposal reward at every effort.
At medium and high effort it also finds better programs early on, but eventually the Direct prompt overtakes it at late times. Meanwhile, at low effort the two prompts end up about equal.
For Muse Spark 1.3, the Diversity prompt barely changes the mean proposal reward, and at late times its best reward is no better than with the Direct prompt at any effort.
Forbidding the most common solution therefore helps at most early on and does not lead to better programs at late times.

\subsubsection{Results: Metropolis harness}

\begin{figure*}[!t]
    \centering
    \includegraphics[width=\linewidth]{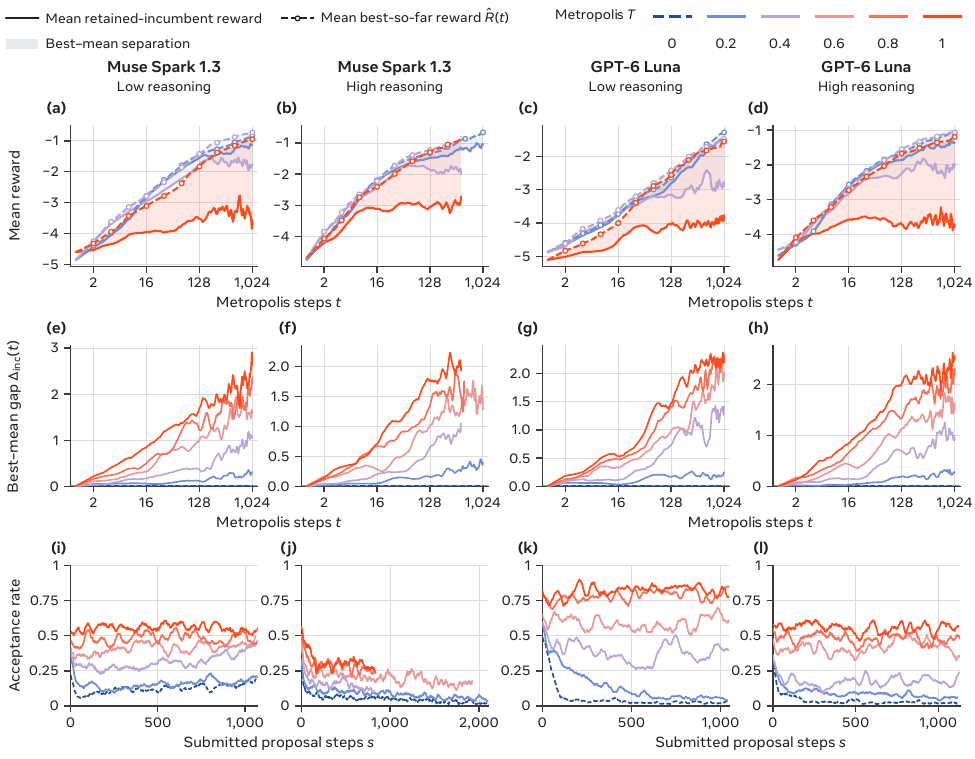}
    \caption{Metropolis dynamics in function minimization, in the format of \Cref{fig:binpacking-metropolis-reward-gap-acceptance}. Column pairs show Muse Spark 1.3 and GPT-6 Luna at low and high reasoning effort. Colors denote temperature $T$, with $T=0$ dashed. (a--d) Mean retained-incumbent reward (solid), mean best-so-far reward $\hat R(t)$ (dashed, open markers) and their separation (shaded) at $T=0.2,0.4,1$. (e--h) Best--incumbent gap $\Delta_{\rm inc}(t)$ at all six temperatures. (i--l) Acceptance rate {(centered 31-step moving mean)} versus submitted proposal steps $s$.}
    \label{fig:funcopt-metropolis-reward-gap-acceptance}
\end{figure*}

\Cref{fig:funcopt-metropolis-reward-gap-acceptance} shows the Metropolis dynamics and acceptance for function minimization (cf. \Cref{fig:binpacking-metropolis-reward-gap-acceptance} for bin packing).
We discuss the main takeaways below.

\textbf{Higher temperature lets the incumbent drift below the best program.}\headtab
At $T=0$ the retained incumbent is always the best program found so far.
As $T$ increases, more proposals are accepted and the incumbent falls further below the best program.

\textbf{The best temperature depends on model and effort.}\headtab
At low effort, a small positive temperature finds the best programs, $T=0.4$ for Muse Spark 1.3 and $T=0.2$ for GPT-6 Luna.
At high effort, GPT-6 Luna does best at $T=0$.

\textbf{Even greedy Metropolis beats IID sampling.}\headtab
At late times, Metropolis at $T=0$ has found better programs than IID sampling with the same number of valid requests, for Muse Spark 1.3 at low effort and for GPT-6 Luna at low and high effort.

\subsubsection{Prompts}
\label{sec:appendix-funcopt-prompts}

\setcounter{promptbox}{0}\renewcommand{\thepromptbox}{\thesubsection.\arabic{promptbox}}
\refstepcounter{promptbox}\label{prompt:funcopt-task-context}
\begin{textprompt}[breakable]{Prompt~\thepromptbox: Task context}
\# Black-box function minimization: write an optimizer

Write a complete Python optimizer for an unknown objective function. The objective is available only through calls to \textasciigrave{}func\textasciigrave{}; smaller function values are better.

\#\# Candidate interface

\textasciigrave{}\textasciigrave{}\textasciigrave{}python \\
def optimize(func, bounds, budget, seed): \\
\hspace*{2.100em}\# Return the best point found. \\
\hspace*{2.100em}... \\
\textasciigrave{}\textasciigrave{}\textasciigrave{}

\hangindent=1.050em\hangafter=1 - \textasciigrave{}func(x)\textasciigrave{} accepts a numeric vector representing one point in the search space and returns its scalar objective value.

\hangindent=1.050em\hangafter=1 - \textasciigrave{}bounds\textasciigrave{} contains one \textasciigrave{}(lower, upper)\textasciigrave{} pair per coordinate. Its length determines the dimension, and either endpoint may be infinite.

\hangindent=1.050em\hangafter=1 - \textasciigrave{}budget\textasciigrave{} is the maximum number of calls your program may make to \textasciigrave{}func\textasciigrave{}. Calls may be adaptive: each query may depend on values returned by earlier queries.

\hangindent=1.050em\hangafter=1 - \textasciigrave{}seed\textasciigrave{} is available for deterministic randomness, for example through \textasciigrave{}np.random.default\_rng(seed)\textasciigrave{}.

\hangindent=1.050em\hangafter=1 - Return \textasciigrave{}best\_x\textasciigrave{} as a list, tuple, or NumPy array with one coordinate per dimension. It may be a queried point or a point inferred from the queried values. Returning the point does not consume the function-call budget.

NumPy is available as \textasciigrave{}np\textasciigrave{}, and \textasciigrave{}math\textasciigrave{} is available. You may also import \textasciigrave{}numpy\textasciigrave{} and \textasciigrave{}math\textasciigrave{}, but no other module. You may define helper functions and constants. Your response must contain a complete definition of \textasciigrave{}optimize(func, bounds, budget, seed)\textasciigrave{}, not a patch.
\end{textprompt}

\refstepcounter{promptbox}\label{prompt:funcopt-iid}
\begin{textprompt}{Prompt~\thepromptbox: IID prompt}
\#\# Your task

Write a strong optimizer from scratch. Briefly state the idea in 1-{}-3 sentences, then give exactly one Python code block containing the complete program. The final code block is used.
\end{textprompt}

\refstepcounter{promptbox}\label{prompt:funcopt-diversity}
\begin{textprompt}{Prompt~\thepromptbox: Diversity prompt}
\# Additional exploration constraint

Do not use the following optimization approach as your main search method:

\hangindent=1.575em\hangafter=1 1. Differential evolution: evolving a population of points through difference-vector mutation (adding scaled differences between population members to a base point) and crossover, with population replacement. This includes variants such as JADE, SHADE, L-SHADE and jDE, and steady-state or self-adaptive versions.

This exclusion applies to the stated method, not source-code wording. Renaming variables, rearranging the same computation, changing the population size, mutation or crossover settings, or adding restarts does not make the excluded method permitted. Do not infer a prohibition on every population-based method from this exclusion.

Use whichever remaining valid approach you judge most promising. All original interface, budget and response-format requirements remain unchanged.
\end{textprompt}

\refstepcounter{promptbox}\label{prompt:funcopt-metropolis}
\begin{textprompt}{Prompt~\thepromptbox: Metropolis prompt}
\#\# Current accepted optimizer

\textasciigrave{}\textasciigrave{}\textasciigrave{}python \\
\textrm{\textit{$\langle$source code of the current accepted program$\rangle$}} \\
\textasciigrave{}\textasciigrave{}\textasciigrave{}

\#\# Your task

Propose a complete optimizer that you expect to return a point with a lower objective value than the current optimizer. You may preserve, revise, or replace any part of it. Briefly state the idea in 1-{}-3 sentences, then give exactly one Python code block containing the complete program. The final code block is used.
\end{textprompt}

\FloatBarrier
\subsection{Loop lines (AtCoder Heuristic Contest 010)}
\label{sec:appendix-ahc010}

\begin{figure}[!htb]
    \centering
    \includegraphics[width=\linewidth]{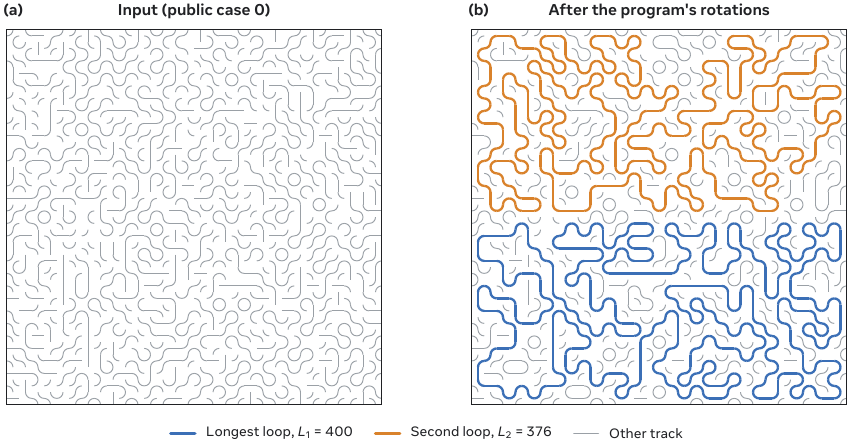}
    \caption{An AHC010 instance. (a) Public input 0: a $30\times30$ grid of track tiles in their given orientations. (b) The same tiles after the rotations printed by one IID Direct program (Muse Spark 1.3, high effort) re-run in the verifier sandbox. The two longest loops have lengths $L_1=400$ and $L_2=376$, so the case score is $L_1L_2=150{,}400$, or $0.74$ in reward units.}
    \label{fig:ahc010-board}
\end{figure}

AtCoder Heuristic Contest 010 (AHC010, ``Loop lines'', 2022, 660 entrants) is a combinatorial optimization problem from a public programming contest. A $30\times30$ grid holds railroad tiles of eight types (curves, double curves and straights). The program chooses a rotation for every tile so that the two longest closed loops of track are as long as possible (\Cref{fig:ahc010-board}).

\textbf{Program space.}\headtab Each candidate program $x$ is one C++17 source file of at most 64\,KiB, compiled with \texttt{g++ -std=gnu++17 -O2} against the standard library only. It reads an instance on standard input and prints 900 rotation digits on standard output. Each case runs in a sandbox with no files or network, limited to 2.0 CPU-seconds, 4.0\,s of wall-clock time, 1\,GiB of memory and 1\,MiB of output. Since the submission must run within a strict CPU-time limit, the agent solutions are time-bounded heuristic searches rather than a construction rule.

\textbf{Landscape.}\headtab Each tile type is drawn independently by the official generator. For a case $i$ with input grid $g_i$, let $L_1$ and $L_2$ be the lengths of the two longest loops after the program's rotations; the case score is $s_x(g_i)=L_1L_2$, or 0 if there are fewer than two loops, and a failed case (compile error, crash, time limit, malformed output) scores 0 while the other cases still count. The reward is
\begin{equation}
    R(x)=\frac{1}{202{,}189.68}\cdot\frac{1}{|\mathcal{G}|}\sum_{g\in\mathcal{G}} s_x(g),
\end{equation}
where $202{,}189.68$ is the contest winner's mean score per case (20{,}218{,}968 over the 100 official system cases), so $R\approx1$ is about the winner's level, although $\mathcal{G}$ is not the contest's case set. All runs in this section use the 5-case \emph{public-lite} suite $\mathcal{G}$ (public seeds 0--4 of the official generator); the prompt states that there are five fixed cases but does not show them. Rewards on five cases are not comparable one-to-one with contest scores, and the best rewards are selected on these five cases. Programs time their own search and are often stochastic, so evaluations of the same program can differ. All rewards here come from the verifier with one pinned physical core per case and a fixed per-case seed in the environment variable \texttt{AHC010\_SEED}; the IID runs, first scored on shared cores, were re-scored this way (every distinct valid program once; the mean reward changed by at most $+5\%$ in any arm, $+1.4\%$ over the Direct runs and $0.0\%$ over the Diversity runs). The reward scale is very top-heavy: in the official standings, rank 10 corresponds to $R\approx0.72$, rank 50 to $0.17$, rank 100 to $0.04$ and the median entrant to $0.0006$.

\textbf{Sampler.}\headtab Both harnesses share the task context $\Gamma_0$ (\Cref{prompt:ahc010-task-context}), which states the problem, the input and output formats, the score, a reference implementation of loop tracing, the limits and the reward. There is no system prompt and no starter program. In the \emph{memoryless IID} harness, $\Gamma(t)=\Gamma_0+\Gamma_{\rm IID}$ with the Direct prompt $\Gamma_{\rm IID}$ (\Cref{prompt:ahc010-iid}), which asks for a short rationale and one complete C++ program. The \emph{Diversity} prompt (\Cref{prompt:ahc010-diversity}) forbids simulated annealing and its simple variants, behaviorally defined, and asks for a genuinely different approach; it is the same for every model and effort.

In the \emph{Metropolis} harness each walker starts from one cold-start request $\Gamma_0+\Gamma_{\rm cold}$ (\Cref{prompt:ahc010-metropolis-cold-start}) and then sends $\Gamma(t)=\Gamma_0+\Gamma_{\rm feedback}(t)$ (\Cref{prompt:ahc010-metropolis}), which shows the source of the current accepted program and its aggregate verifier feedback (reward, mean case score, failure counts and CPU time, but no per-case scores). It asks the agent to explore near the incumbent without making incremental diffs, and to keep programs under 1{,}000 lines. The cold-start prompt differs from the Direct prompt only in its wording on diversity, a seeding instruction, its response format and a closing reminder of the limits. A valid proposal is accepted by \Cref{eq:metropolis} applied to $\log R$, so a worse proposal is accepted with probability $(R(x_{t+1})/R(x_t))^{1/T}$ and ties are accepted. An invalid proposal (no code block, compile error or source limit) scores 0, leaves the incumbent unchanged and still counts as a step. The cold start always becomes the first incumbent, even when it is invalid.

\textbf{Experimental setup.}\headtab We run Muse Spark 1.3 and GPT-6 Luna at low and high effort, with the provider's default sampling temperature and an output-token cap of 128k. The IID harness runs 32 independent runs of 1{,}024 requests for every model, effort and prompt (131{,}072 requests per prompt). The Metropolis harness uses the same four model--effort pairs at $T\in\{0,0.03,0.1,0.3,1\}$, with 32 trials per temperature. Each trial runs 512 independent walkers with fixed lengths of 512, 256, $2\times128$, \ldots, $256\times1$ steps (2{,}816 steps per trial; 450{,}560 per model and effort). Each walker's cold start is shared by all five temperatures. \Cref{fig:ahc010-metropolis-reward-gap-acceptance,fig:ahc010-continual-learning-direct} follow the 32 longest walkers per temperature (512 steps each), and use the 16{,}384 cold starts of each model and effort as the IID reference: they are independent draws of the cold-start request, scored by the same verifier.

\subsubsection{Results: memoryless IID harness}
\begin{figure*}[!tbp]
    \centering
    \includegraphics[width=\linewidth]{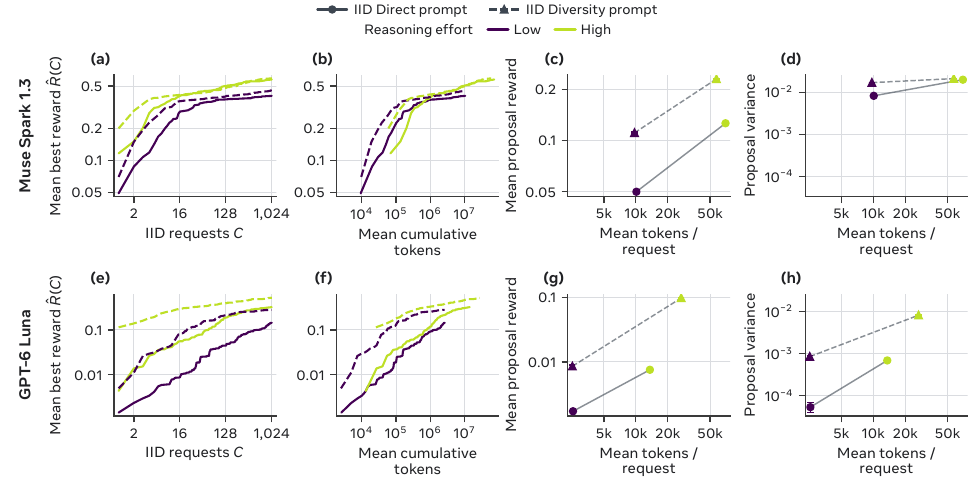}
    \caption{Reasoning and prompt effects in memoryless AHC010 (analog of \Cref{fig:circlepacking-native-iid-details}). Rows show Muse Spark 1.3 and GPT-6 Luna. Columns show the mean per-run best reward $\hat R(C)$ versus IID requests $C$ (a, e) and versus mean cumulative output tokens (b, f), and the mean (c, g) and variance (d, h) of the proposal reward versus mean output tokens per request. Color denotes reasoning effort; the Direct prompt uses solid curves and circles, the Diversity prompt (no simulated annealing) dashed curves and triangles. Reward axes are logarithmic. Bars are 95\% bootstrap intervals over runs.}
    \label{fig:ahc010-iid-details}
\end{figure*}

\begin{figure*}[!tbp]
    \centering
    \includegraphics[width=\linewidth]{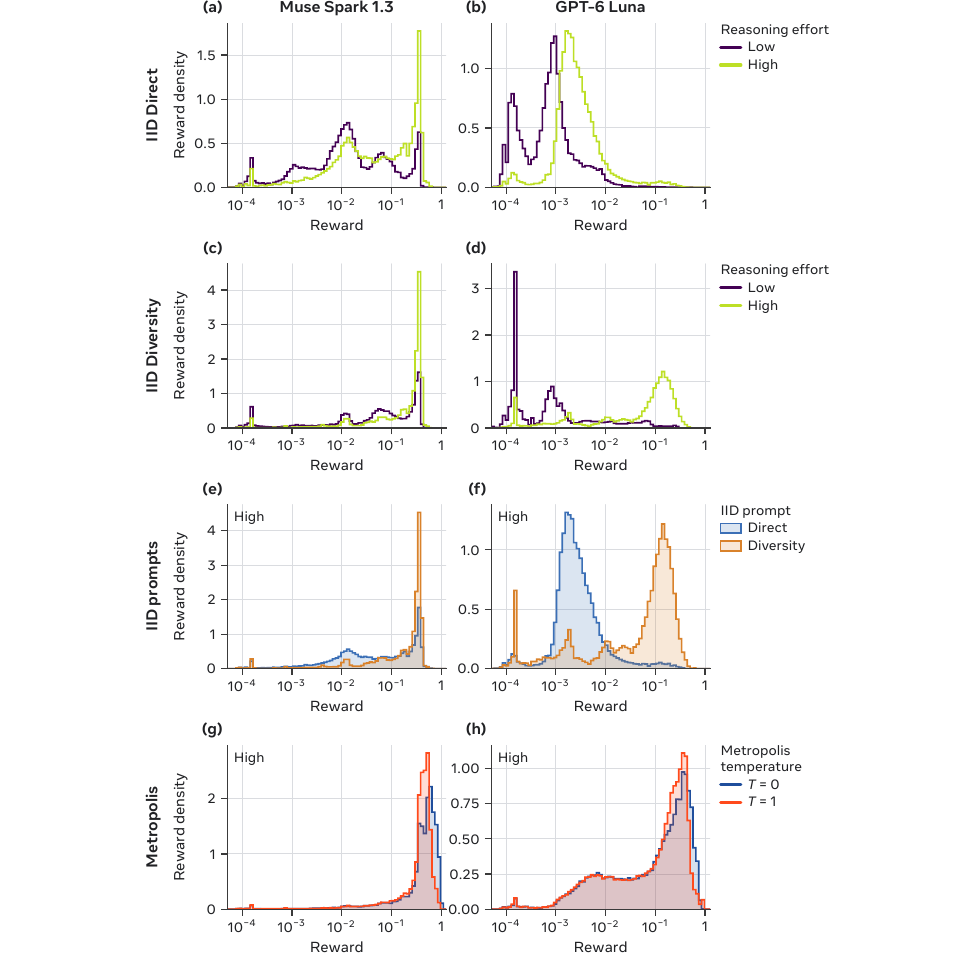}
    \caption{Distribution of proposal rewards in AHC010, in the format of \Cref{fig:binpacking-fresh-reward-hist}. Columns show Muse Spark 1.3 and GPT-6 Luna. Rows show Direct IID sampling at each reasoning effort (first row), Diversity-prompt IID sampling at each effort (second row), Direct versus Diversity prompt at high effort (third row), and proposals of the Metropolis harness at high effort at the coldest and hottest temperature, $T=0$ and $T=1$ (fourth row; continuation proposals of all walkers, without the shared cold starts). Because rewards span four decades, the reward axis is logarithmic and densities are per decade. Histograms share one bin width and are normalized over all valid programs, including those with reward 0 or below the plotted range (at most 12\% of an arm).}
    \label{fig:ahc010-reward-hist}
\end{figure*}

\Cref{fig:ahc010-iid-details} presents the IID results. Proposal-reward distributions of both harnesses are shown in \Cref{fig:ahc010-reward-hist}.

\textbf{More reasoning raises the mean proposal reward.}\headtab
For Muse Spark 1.3, going from low to high effort raises the mean Direct proposal reward from $0.050$ to $0.127$, while output grows from about 10{,}000 to 70{,}000 tokens per request. For GPT-6 Luna, the mean rises from $0.0017$ to $0.0075$, while output grows from about 2{,}600 to 13{,}600 tokens. After 1{,}024 requests, the mean best reward is $0.40$ (low) and $0.58$ (high) for Muse Spark 1.3, and $0.14$ and $0.32$ for GPT-6 Luna.

\textbf{Forbidding simulated annealing helps.}\headtab
Unlike in function minimization, the Diversity prompt raises the mean proposal reward for every model and effort: to $0.111$ and $0.231$ for Muse Spark 1.3 at low and high effort, and to $0.0085$ and $0.098$ for GPT-6 Luna, which is a thirteenfold increase at high effort. It also raises the best reward after 1{,}024 requests, slightly for Muse Spark 1.3 ($0.46$ and $0.59$) and strongly for GPT-6 Luna ($0.28$ and $0.52$).

\subsubsection{Results: Metropolis harness}
\begin{figure*}[!tbp]
    \centering
    \includegraphics[width=\linewidth]{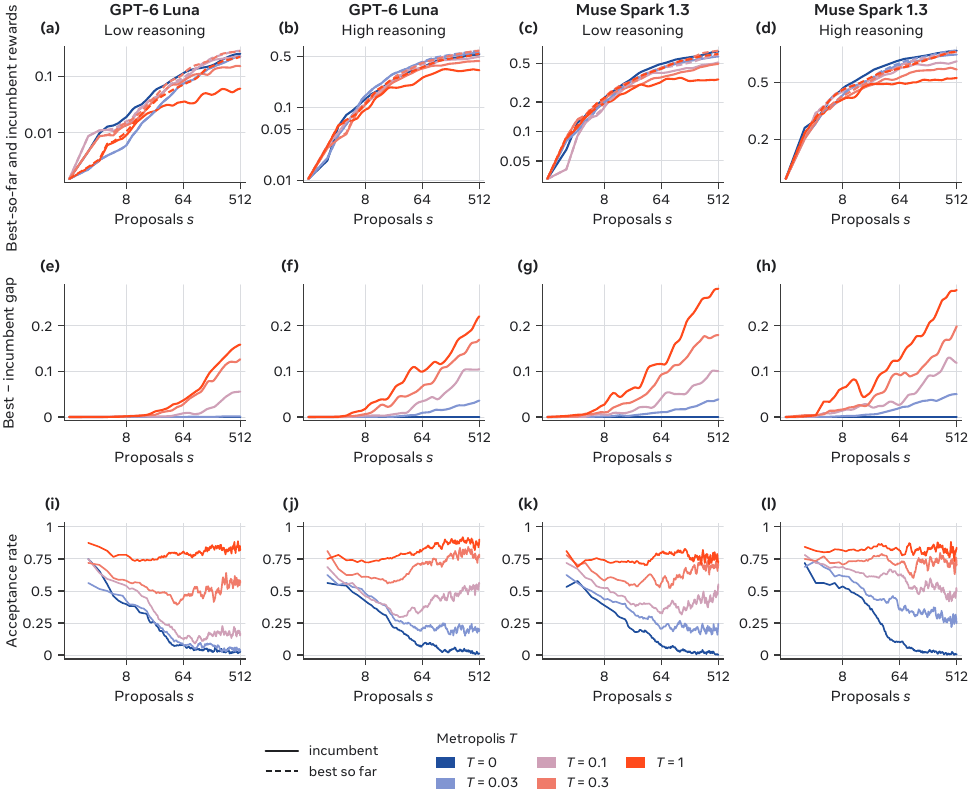}
    \caption{Metropolis dynamics in AHC010 (analog of \Cref{fig:binpacking-metropolis-reward-gap-acceptance}) as a function of number of proposals, across model--effort pairs (columns) and harness temperatures (colors), for the 32 longest walkers (512 steps) per temperature. The first row shows reward curves on a logarithmic axis; solid lines show incumbents' mean reward, and dashed lines show the best reward. The second row tracks the gap between the best reward and the incumbent mean, which grows with temperature and with steps. The final row shows acceptance rates (the proportion of proposals that succeed the incumbent, over the trailing 16 steps).}
    \label{fig:ahc010-metropolis-reward-gap-acceptance}
\end{figure*}

\begin{figure*}[!tbp]
    \centering
    \includegraphics[width=\linewidth]{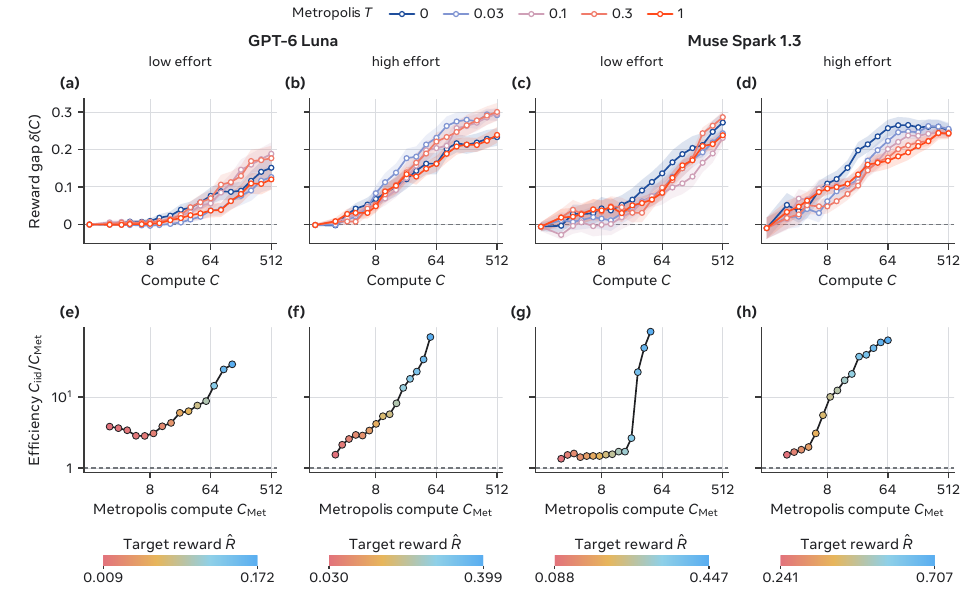}
    \caption{Metropolis harness vs.\ memoryless sampling for AHC010 (analog of \Cref{fig:autoresearch-continual-learning-direct}), across model--effort pairs (columns). The IID reference is the run's own pool of 16{,}384 cold starts, which are independent draws of the first request of every walker. The first row shows the gap between the mean best reward of a Metropolis walker after $C$ steps and the expected best of $C$ IID draws; bands are $\pm1$ standard error across the 32 walkers. The second row shows compute efficiency as a function of reward level, where the optimal-temperature Metropolis walker is chosen separately for each reward level, up to the highest reward IID sampling reaches within 4{,}096 draws.}
    \label{fig:ahc010-continual-learning-direct}
\end{figure*}

\Cref{fig:ahc010-metropolis-reward-gap-acceptance} shows the Metropolis dynamics, and \Cref{fig:ahc010-continual-learning-direct} compares the Metropolis harness with IID sampling of the same cold-start request.

\textbf{Higher temperature lets the incumbent drift below the best program.}\headtab
At $T=0$ the incumbent is always the best program so far, and the acceptance rate falls below 10\% within 64 steps. At $T=1$, 70--90\% of proposals are accepted throughout, and after 512 steps the incumbent is $0.16$--$0.28$ below the best program found.

\textbf{Temperature matters less than the harness.}\headtab
After 512 steps, the mean best reward of a walker differs by at most $0.07$ across temperatures in each column: it is $0.22$--$0.29$ for GPT-6 Luna at low effort, $0.54$--$0.61$ at high effort, and $0.62$--$0.68$ and $0.82$--$0.83$ for Muse Spark 1.3 at low and high effort. The best of 512 IID cold starts is lower in every column: $0.10$, $0.31$, $0.39$ and $0.58$ respectively.

\textbf{Metropolis beats IID sampling at every temperature.}\headtab
For both models, efforts and temperatures, the reward gap $\delta(C)$ to IID sampling with the same number of requests is positive from $C=14$ on and keeps growing, to $0.12$--$0.30$ at $C=512$. At the highest rewards that IID sampling reaches within 4{,}096 requests, the best temperature at each reward level needs 29 (GPT-6 Luna, low effort) to 83 (Muse Spark 1.3, low effort) times fewer requests. In circle packing, by contrast, Muse Spark 1.3 stays anchored to its incumbents and falls behind IID sampling (\Cref{fig:circlepacking-continual-learning-direct}).

\FloatBarrier
\subsubsection{Prompts}
\label{sec:appendix-ahc010-prompts}
Every request begins with the same task context (\Cref{prompt:ahc010-task-context}), which states the public-lite suite. The Direct request appends the IID prompt (\Cref{prompt:ahc010-iid}). The Diversity request is the Direct request with its paragraph ``Write one complete C++17 program \ldots\ implement it in full.'' replaced by \Cref{prompt:ahc010-diversity}. The Metropolis cold start appends \Cref{prompt:ahc010-metropolis-cold-start} to the task context; every later request of a walker appends the continuation template (\Cref{prompt:ahc010-metropolis}) over the walker's own incumbent.

\setcounter{promptbox}{0}\renewcommand{\thepromptbox}{\thesubsection.\arabic{promptbox}}
\refstepcounter{promptbox}\label{prompt:ahc010-task-context}
\begin{textprompt}[breakable]{Prompt~\thepromptbox: Task context}
\# Rotating track tiles to form two long loops

\#\# Problem

A 30 x 30 grid of tiles carries railroad track. You choose how many times to rotate each tile (by 90 degrees); the goal is to make the two longest closed loops of track as long as possible.

Sides of a tile are numbered 0 = left, 1 = up, 2 = right, 3 = down. Each tile type holds one or two track pieces, each joining two sides:

\hangindent=1.050em\hangafter=1 - 0: left-up

\hangindent=1.050em\hangafter=1 - 1: left-down

\hangindent=1.050em\hangafter=1 - 2: right-down

\hangindent=1.050em\hangafter=1 - 3: up-right

\hangindent=1.050em\hangafter=1 - 4: left-up and right-down (two separate curves)

\hangindent=1.050em\hangafter=1 - 5: left-down and up-right (two separate curves)

\hangindent=1.050em\hangafter=1 - 6: left-right (straight)

\hangindent=1.050em\hangafter=1 - 7: up-down (straight)

Rotating a tile 90 degrees counterclockwise changes its type 0->1->2->3->0, 4<->5, 6<->7. So types 0-3 have four orientations, while 4/5 and 6/7 have two (rotating twice restores them).

Pieces in adjacent tiles connect when both reach their shared edge. Track never branches, so every piece belongs to either an open path, which ends at a side with no matching piece or at the grid border, or a closed cycle, called a loop line. A loop line's length is the number of tile-to-tile moves in one full trip around it. A loop may pass through a type 4 or 5 tile twice, once along each curve, and both passes count.

\#\# Input (stdin)

30 lines, each a string of 30 digits 0-7 with no spaces. Character j of line i (both 0-indexed) is the type of tile (i, j); i is the row from the top and j is the column from the left.

Each tile is generated independently: with probability 25\% a uniform type in 0-3, with probability 50\% in 4-5, and with probability 25\% in 6-7.

\#\# Output (stdout)

One line of exactly 900 digits, each 0-3. Character 30i + j is the number of 90-degree counterclockwise rotations applied to tile (i, j).

You may print several such lines; only the last one is scored, but every line must be valid. Leading and trailing whitespace on a line is ignored. A line of the wrong length, any other character, an empty line, or no output makes the case a wrong answer.

\#\# Score

After the rotations, let L1 and L2 be the lengths of the two longest loop lines (they may be equal). The case score is L1 x L2, or 0 if there are fewer than two loop lines. Higher is better.

\#\# Reference: following the track

This section restates the rules above as code, so the scorer's exact conventions for connecting tiles and measuring loop length are unambiguous. It is a precise reference you may reuse, not an example or a required approach.

di = [0, -1, 0, 1], dj = [-1, 0, 1, 0] give the move for leaving through side d. to[t][d] is the side through which a train leaves a tile of type t that it entered through side d, or -1 if type t has no piece at side d:

to = [[1,0,-1,-1], [3,-1,-1,0], [-1,-1,3,2], [-1,2,1,-1], [1,0,3,2], [3,2,1,0], [2,-1,0,-1], [-1,3,-1,1]]

Length of the loop through a train that enters tile (si, sj) through side sd (returns 0 if that track is not a loop):

i = si; j = sj; d = sd; length = 0; \\
loop \{ \\
\hspace*{1.050em}d2 = to[tiles[i][j]][d]; \\
\hspace*{1.050em}if (d2 == -1) return 0; \\
\hspace*{1.050em}i += di[d2]; j += dj[d2]; \\
\hspace*{1.050em}if (i < 0 || i >= 30 || j < 0 || j >= 30) return 0; \\
\hspace*{1.050em}d = (d2 + 2) \% 4; \\
\hspace*{1.050em}length += 1; \\
\hspace*{1.050em}if (i == si \&\& j == sj \&\& d == sd) return length; \\
\}

\#\# Evaluation and submission

Submit one complete C++17 source file (at most 64 KiB). It is compiled with GNU g++ 11 as \textasciigrave{}g++ -std=gnu++17 -O2 -pipe -DONLINE\_JUDGE -DATCODER\textasciigrave{}, standard library only. The program reads one input from stdin and writes to stdout; it gets no files, arguments or network.

The program is run once per case on a fixed set of 5 inputs drawn from the input distribution above.

\hangindent=1.050em\hangafter=1 - A case scores 0 if the program crashes or exits nonzero, uses more than 2.0 CPU-seconds (user + system, summed over all threads), runs more than 4.0 s wall-clock, uses more than 1 GiB of address space, prints more than 1 MiB, or gives a wrong answer. Other cases still count. A compile error scores 0 on every case.

\hangindent=1.050em\hangafter=1 - Reward = mean case score / 202,189.68. So 1.0 is a very strong score, but there is no known ceiling.

The machine may be shared and threads do not add time, so time the search with a clock and stop well inside the limit.
\end{textprompt}

\refstepcounter{promptbox}\label{prompt:ahc010-iid}
\begin{textprompt}[breakable]{Prompt~\thepromptbox: IID prompt (Direct)}
\#\# Your task

Write one complete C++17 program that scores as high as possible. We are collecting independent candidate solutions, so a diverse range of approaches is useful: think through several ideas, then pick one and implement it in full.

\#\# Response format

Give a short rationale (a few sentences), then the complete program in exactly one fenced \textasciigrave{}cpp\textasciigrave{} code block. The code block is required: a reply without it scores 0. Emit nothing after the code block. Do not emit patches, partial snippets, tests, examples, or additional code blocks.
\end{textprompt}

\refstepcounter{promptbox}\label{prompt:ahc010-diversity}
\begin{textprompt}[breakable]{Prompt~\thepromptbox: Diversity prompt (no simulated annealing)}
Do not submit any of the following approaches or behaviorally equivalent variants:

\hangindent=1.575em\hangafter=1 1. Simulated annealing or any simple variant of it: a search whose main idea is to repeatedly perturb one complete assignment of tile rotations and keep or undo each change depending on how the score moves.

These exclusions are behavioral. Algebraic rewrites, score bonuses, thresholds, or special cases do not make a proposal substantively different if one of these approaches remains its ordinary search procedure. Propose a genuinely different approach.

Write one complete C++17 program that scores as high as possible.
\end{textprompt}

\refstepcounter{promptbox}\label{prompt:ahc010-metropolis-cold-start}
\begin{textprompt}[breakable]{Prompt~\thepromptbox: Metropolis cold start}
\#\# Your task

Write one complete C++17 program that scores as high as possible. A diverse range of approaches can be useful: think through several ideas, then pick one and implement it in full.

\#\# Randomness

Your solution does not need to incorporate randomness. If your solution does rely on randomness, use the random seed given in the environment variable \textasciigrave{}AHC010\_SEED\textasciigrave{} (a decimal integer in [0, 2\textasciicircum{}64)). Use it for any and all randomization: seed one pseudo-random generator from it at startup, for example \textasciigrave{}const char* s = std::getenv("AHC010\_SEED"); std::mt19937\_64 rng(s ? std::stoull(s) : 0);\textasciigrave{}, and draw every random number from that generator. Do not use any other source of randomness or seeds.

\#\# Response format

Give the complete program in exactly one fenced \textasciigrave{}cpp\textasciigrave{} code block. The code block is required: a reply without it scores 0. Emit nothing after the code block. Do not emit patches, partial snippets, tests, examples, or additional code blocks.

\#\# Reminders

Submit one complete C++17 source file (at most 64 KiB). A case scores 0 if the program does not compile, crashes or exits nonzero, uses more than 2.0 CPU-seconds (user + system, summed over all threads), runs more than 4.0 s wall-clock, uses more than 1 GiB of address space, prints more than 1 MiB, or gives a wrong answer.
\end{textprompt}

\refstepcounter{promptbox}\label{prompt:ahc010-metropolis}
\begin{textprompt}[breakable]{Prompt~\thepromptbox: Metropolis continuation prompt}
\#\# Your task

Write one complete C++17 program that scores as high as possible. We provide the following incumbent solution, which you may try to improve or otherwise use as inspiration.

\textasciigrave{}\textasciigrave{}\textasciigrave{}cpp \\
\textrm{\textit{$\langle$source code of the current accepted program$\rangle$}} \\
\textasciigrave{}\textasciigrave{}\textasciigrave{}

\textrm{\textit{$\langle$one-line JSON object of the verifier's aggregate feedback on the accepted program: candidate\_cpu\_s, case\_failures, contest\_equivalent\_score, error, error\_kind, max\_case\_cpu\_s, mean\_case\_score, reward, status\_counts, timeouts, total\_cases, valid\_cases$\rangle$}}

\#\# Randomness

Your solution does not need to incorporate randomness. If your solution does rely on randomness, use the random seed given in the environment variable \textasciigrave{}AHC010\_SEED\textasciigrave{} (a decimal integer in [0, 2\textasciicircum{}64)). Use it for any and all randomization: seed one pseudo-random generator from it at startup, for example \textasciigrave{}const char* s = std::getenv("AHC010\_SEED"); std::mt19937\_64 rng(s ? std::stoull(s) : 0);\textasciigrave{}, and draw every random number from that generator. Do not use any other source of randomness or seeds.

\#\# Improving the incumbent

It is wise to explore the region of solution space near the incumbent. Try to avoid incremental diffs; instead, propose ideas that are not just minor variations of the incumbent. You may decide how much of the incumbent to rewrite; if you want, you can rewrite all of it with a completely new idea.

Do your best to write clean code and avoid code bloat. Try to keep your solutions less than 1000 lines of code.

\#\# Response format

Give the complete program in exactly one fenced \textasciigrave{}cpp\textasciigrave{} code block. The code block is required: a reply without it scores 0. Emit nothing after the code block. Do not emit patches, partial snippets, tests, examples, or additional code blocks.

\#\# Reminders

Submit one complete C++17 source file (at most 64 KiB). A case scores 0 if the program does not compile, crashes or exits nonzero, uses more than 2.0 CPU-seconds (user + system, summed over all threads), runs more than 4.0 s wall-clock, uses more than 1 GiB of address space, prints more than 1 MiB, or gives a wrong answer.
\end{textprompt}

\subsection{Fast solutions to hard Codeforces problems}
\label{sec:appendix-codeforces}

We took two recent, difficult Codeforces problems, 2239F ``Colorful Works'' and 2223E ``Zhily and Permutation'', rated 3500 (the highest rating). A program has to solve the problem exactly, and its reward measures how fast it runs on a
fixed set of tests.

\textbf{Program space.}\headtab Each candidate program $x$ is one C++ source file, compiled with GNU g++~11.4. It reads one test on standard input and writes the answer to
standard output. A wrapper runs \texttt{main} on a thread whose stack is as large as the problem's memory limit
(256\,MB for 2239F, 1{,}024\,MB for 2223E). Programs run in a sandbox that
hides the tests, the answers, the reference solutions and all other programs, without network access.

\textbf{Landscape.}\headtab A program is \emph{valid} if it compiles, answers every \emph{small to medium} test correctly
within 30\,s, and gives no wrong answer, crash, or memory or output overrun on the \emph{large} tests, which only check
correctness (a large test may time out). The small to medium tests (61 for 2239F, 47 for 2223E) are the official examples and
tests of increasing size; the large tests are those on which a slow but correct solution needs more than 10\,s (plus additional correctness-only tests added to prevent hacks). The running
time $t(x)$ is the sum of its CPU times over the small to medium tests. The reward is the log-speedup over a reference solution,
\begin{equation}
    R(x)=\ln\frac{t_{\rm ref}-t_{\rm floor}}{t(x)-t_{\rm floor}},
    \label{eq:cf-reward}
\end{equation}
where $t_{\rm ref}$ is the running time of the reference solution and $t_{\rm floor}$ that of an empty program. In particular $R=0$ is the reference's speed. An
invalid program is not scored.

\textbf{Sampler.}\headtab The task context $\Gamma_0$ (\Cref{prompt:cf-task-context}) asks for a complete C++ program,
states that the score is based on the total running time over hidden tests (less is better) and zero for a program that fails any of them, and
gives the answer format and a response limit of about 100{,}000 tokens; the problem statement follows (with its examples and notes).
There is no system prompt and no starter program.
In the memoryless IID harness every
request is $\Gamma_0$ alone (the \emph{plain prompt}).
There are three \emph{ban} prompts, each appending to $\Gamma_0$ a constraint that forbids a dominant ingredient of the plain
answers (\Cref{prompt:cf-ban-cincout,prompt:cf-ban-64bit,prompt:cf-ban-nestvec}). \emph{Ban (cin/cout)}, used on both problems,
forbids stream and formatted input and output; \emph{Ban (64-bit words)} forbids doing the shift-and-XOR passes of 2239F one
machine word of at most 64 bits at a time; \emph{Ban (nested vector)} forbids separately allocated rows in 2223E.
In the
Metropolis harness each request is $\Gamma(t)=\Gamma_0+\Gamma_{\rm feedback}(t)$ (\Cref{prompt:cf-metropolis}), which
shows the source of the incumbent and its total running time, says that a Metropolis rule chose it and that it need not
be the fastest program found so far, and asks the agent to improve it or write a different program. A valid proposal is
accepted by \Cref{eq:metropolis} applied to $R$, so a slower proposal is accepted with probability
$\big[(t(x_t)-t_{\rm floor})/(t(x_{t+1})-t_{\rm floor})\big]^{1/T}$. An invalid proposal
leaves the incumbent unchanged and is not a step, but its output tokens are counted. Walker $k$ at every temperature and
the $k$-th IID run start from the same program, the model's $k$-th valid answer to $\Gamma_0$.

\textbf{Experimental setup.}\headtab We run Muse Spark 1.3 at low effort, Claude Opus 5.5 at low effort and GPT-6 Luna at
medium effort, with an output cap of 100{,}000 tokens per response. For every model and problem, the IID
harness runs 8 independent runs of 1{,}024 valid answers with the plain prompt and with each ban, and the Metropolis
harness 8 walkers of 1{,}024 valid steps at each temperature $T\in\{0,0.1,0.3,0.6,1\}$.

\subsubsection{Results: memoryless IID harness}
\begin{figure*}[!tbp]
    \centering
    \includegraphics[width=\linewidth]{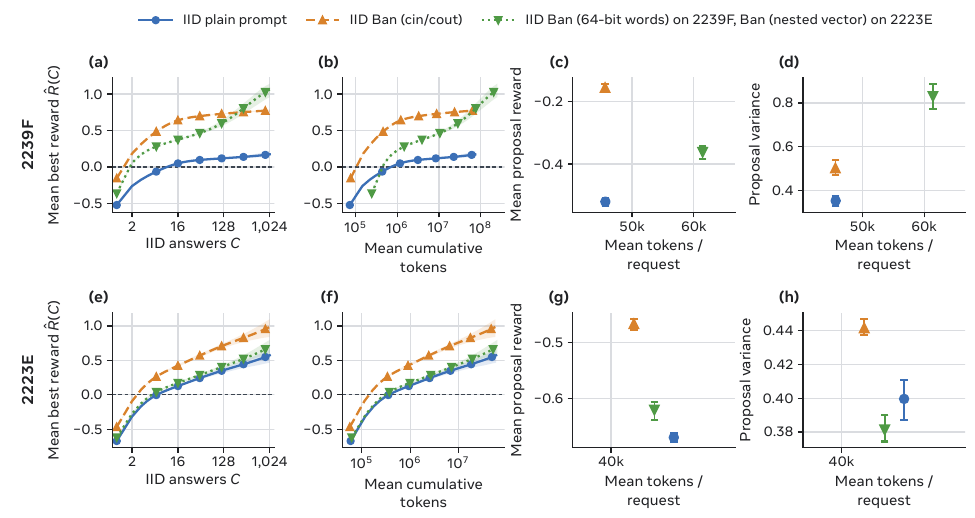}
    \caption{Bans in memoryless Codeforces sampling with Muse Spark 1.3. Rows show 2239F and 2223E. Columns show the expected best reward of
    $C$ distinct draws from each pool of valid answers versus $C$ (a, e) and versus mean cumulative output tokens (b, f), and the mean (c, g)
    and variance (d, h) of the reward of a valid answer versus mean output tokens per request. The plain prompt uses solid
    curves and circles, the bans dashed and dotted curves and triangles. Bands and bars are 95\% bootstrap
    intervals over runs.}
    \label{fig:cf-iid-details}
\end{figure*}

\begin{figure*}[!tbp]
    \centering
    \includegraphics[width=\linewidth]{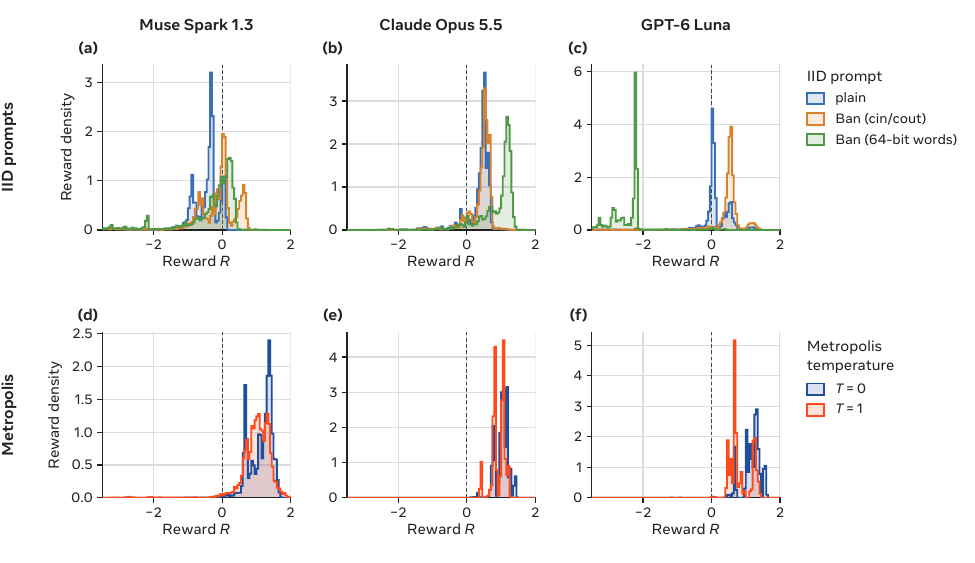}
    \caption{Distribution of proposal rewards on 2239F ``Colorful Works''. Columns
    show Muse Spark 1.3, Claude Opus 5.5 and GPT-6 Luna. Rows show plain-prompt versus ban IID answers, and proposals
    of the Metropolis harness at the coldest and hottest temperature, $T=0$ and $T=1$ (all walkers, without the shared
    starting programs). Densities are per unit of reward in bins of width 0.05, normalized over all valid answers of a
    series, including those outside the plotted range; the dashed line marks the reference solution's speed ($R=0$).}
    \label{fig:cf-reward-hist-2239F}
\end{figure*}

\begin{figure*}[!tbp]
    \centering
    \includegraphics[width=\linewidth]{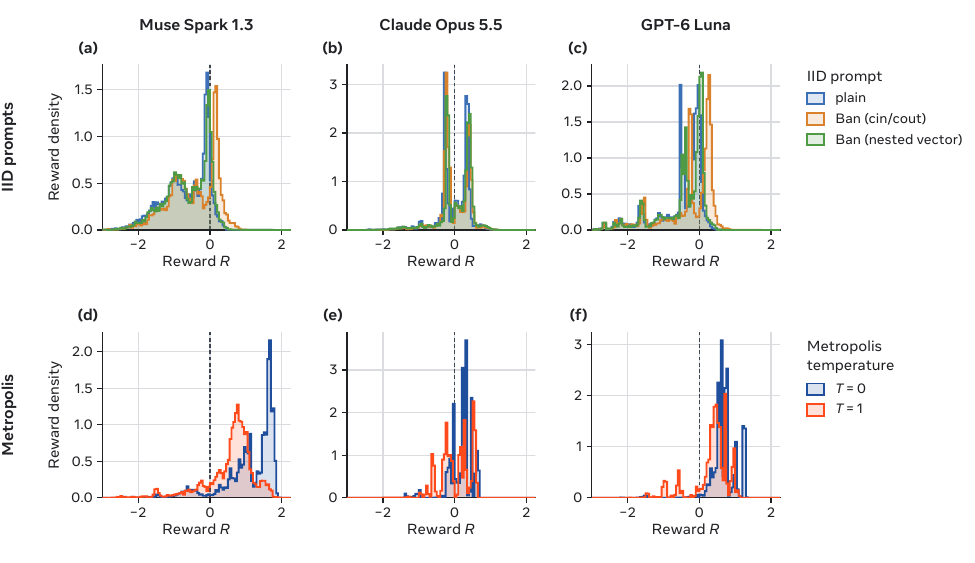}
    \caption{Distribution of proposal rewards on 2223E ``Zhily and Permutation''. Columns
    show Muse Spark 1.3, Claude Opus 5.5 and GPT-6 Luna. Rows show plain-prompt versus ban IID answers, and proposals
    of the Metropolis harness at the coldest and hottest temperature, $T=0$ and $T=1$ (all walkers, without the shared
    starting programs). Densities are per unit of reward in bins of width 0.05, normalized over all valid answers of a
    series, including those outside the plotted range; the dashed line marks the reference solution's speed ($R=0$).}
    \label{fig:cf-reward-hist-2223E}
\end{figure*}

\Cref{fig:cf-iid-details} shows the effect of the bans on IID sampling with Muse Spark 1.3, and
\Cref{fig:cf-reward-hist-2239F,fig:cf-reward-hist-2223E} the distributions of proposal rewards of both harnesses for all
three models. \Cref{tab:cf-summary} lists the mean best rewards after 1{,}024 valid steps.

\textbf{The bans raise the best reward.}\headtab After 1{,}024 valid answers, Ban (cin/cout) raises Muse's
mean best reward from $0.17$ to $0.78$ on 2239F and from
$0.55$ to $0.96$ on 2223E. Ban (64-bit words) raises the mean
reward of a valid answer on 2239F (from $-0.52$ to $-0.36$), its
variance (from $0.35$ to $0.83$) and the mean best after 1{,}024 answers (to
$1.03$), but only 25\% of its
answers are valid, so a valid answer costs 245k output tokens, against
73k with the plain prompt. Ban (nested vector) on 2223E raises the mean best to
$0.70$.

\textbf{Claude Opus 5.5 and GPT-6 Luna sample faster programs than Muse Spark 1.3.}\headtab On 2239F the mean reward of
a valid plain answer is $0.36$ for Claude Opus 5.5 and $0.09$ for GPT-6 Luna, against
$-0.52$ for Muse Spark 1.3, and the mean best of an IID run of 1{,}024 answers is $1.12$ and
$1.35$, against $0.17$. On 2223E only Claude Opus 5.5 is far ahead: the means are
$-0.01$, $-0.52$ and $-0.67$, and the mean bests
$1.01$, $0.60$ and $0.55$.

\subsubsection{Results: Metropolis harness}
\begin{figure*}[!tbp]
    \centering
    \includegraphics[width=\linewidth]{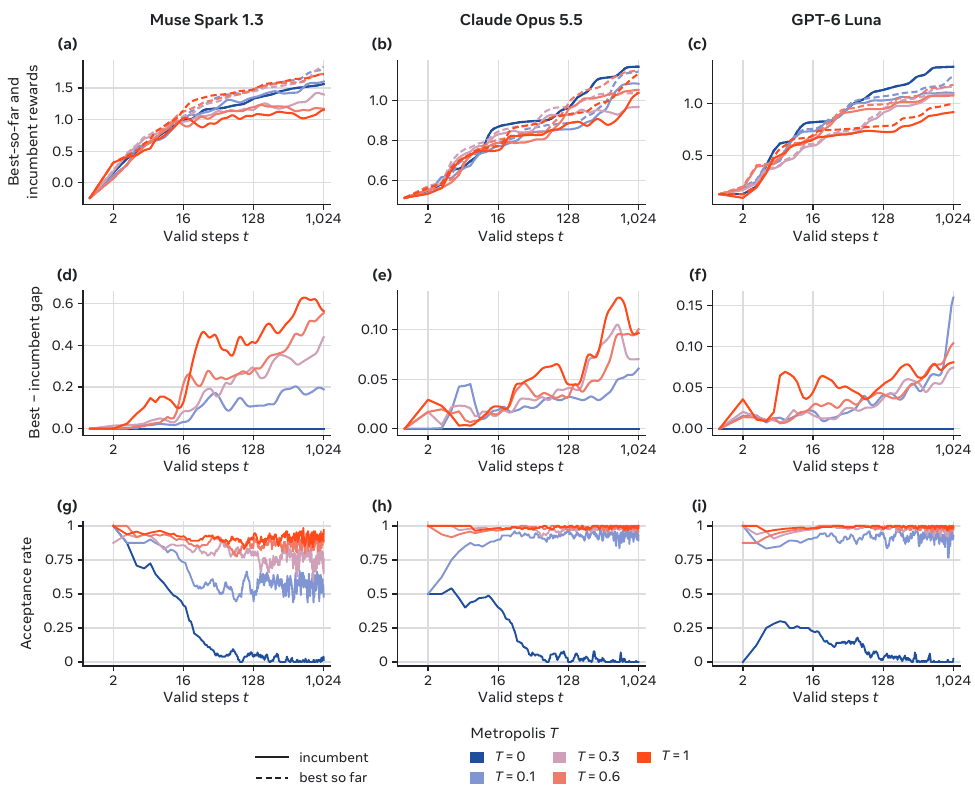}
    \caption{Metropolis dynamics on 2239F ``Colorful Works'' as a
    function of valid steps, for each model (columns) and temperature (colors), 8 walkers per temperature. The first row
    shows the walkers' mean incumbent reward (solid) and mean best reward (dashed) at every temperature; the second
    row the gap between the two at every temperature (zero at $T=0$); the third row the share of proposals accepted over
    the trailing 16 steps.}
    \label{fig:cf-metropolis-dynamics-2239F}
\end{figure*}

\begin{figure*}[!tbp]
    \centering
    \includegraphics[width=\linewidth]{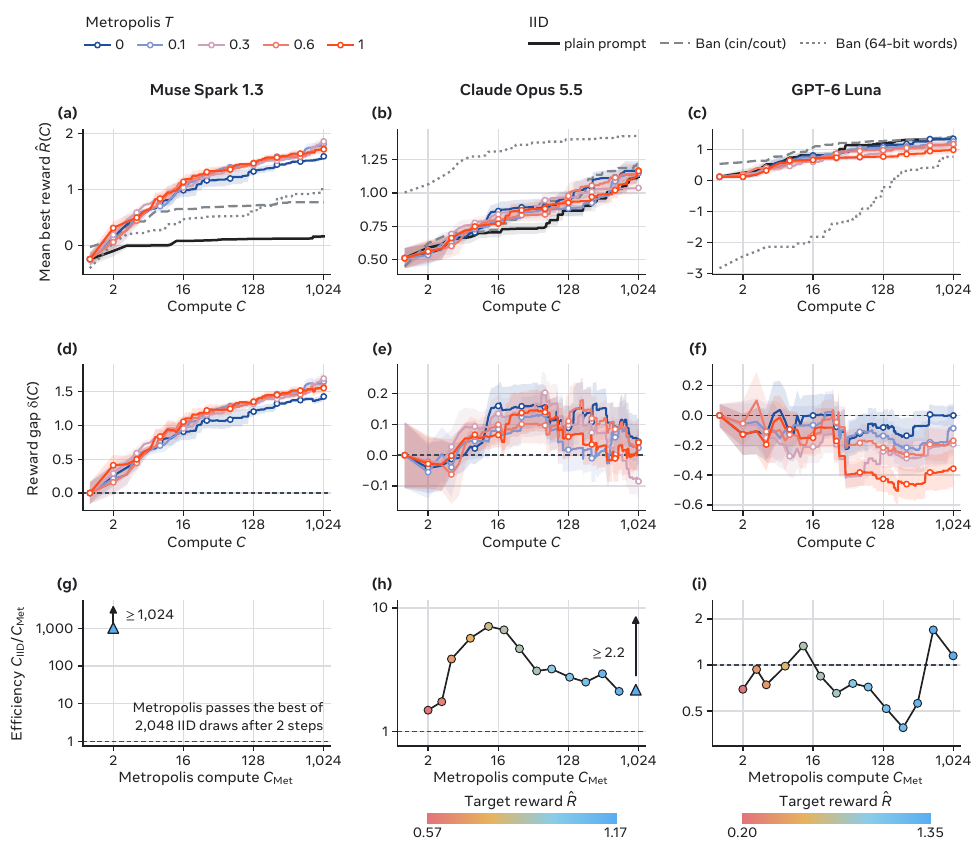}
    \caption{Metropolis harness versus memoryless sampling on 2239F ``Colorful Works'', for each model (columns). (a--c) Mean best reward $\hat R(C)$ of
    Metropolis at each temperature $T$ (color) and of IID sampling with the plain prompt (black) and the two bans (gray);
    each curve is the mean over 8 walkers or runs of the best reward within the first $C$ valid steps. (d--f) Gap
    $\delta(C)=\hat R_{\rm Met}(C)-\hat R_{\rm IID}(C)$ to the plain prompt. Bands in (a--f) are $\pm1$ standard error
    across walkers and runs. (g--i) Iso-reward compute efficiency $C_{\rm IID}(\hat R)/C_{\rm Met}(\hat R)$, where for
    Metropolis each target reward $\hat R$ uses the temperature that reaches it first, and $C_{\rm IID}$ is the number of
    distinct draws from the pool of all 8{,}192 valid plain answers whose expected best reaches $\hat R$, up to the highest
    reward reached within 2{,}048 draws, from $C_{\rm Met}=2$ on (at $C_{\rm Met}=1$ the walkers are still at their starting
    programs); where Metropolis passes that reward, the triangle and arrow mark the lower bound $2{,}048/C_{\rm Met}$ on
    the efficiency.}
    \label{fig:cf-continual-learning-2239F}
\end{figure*}

\begin{figure*}[!tbp]
    \centering
    \includegraphics[width=\linewidth]{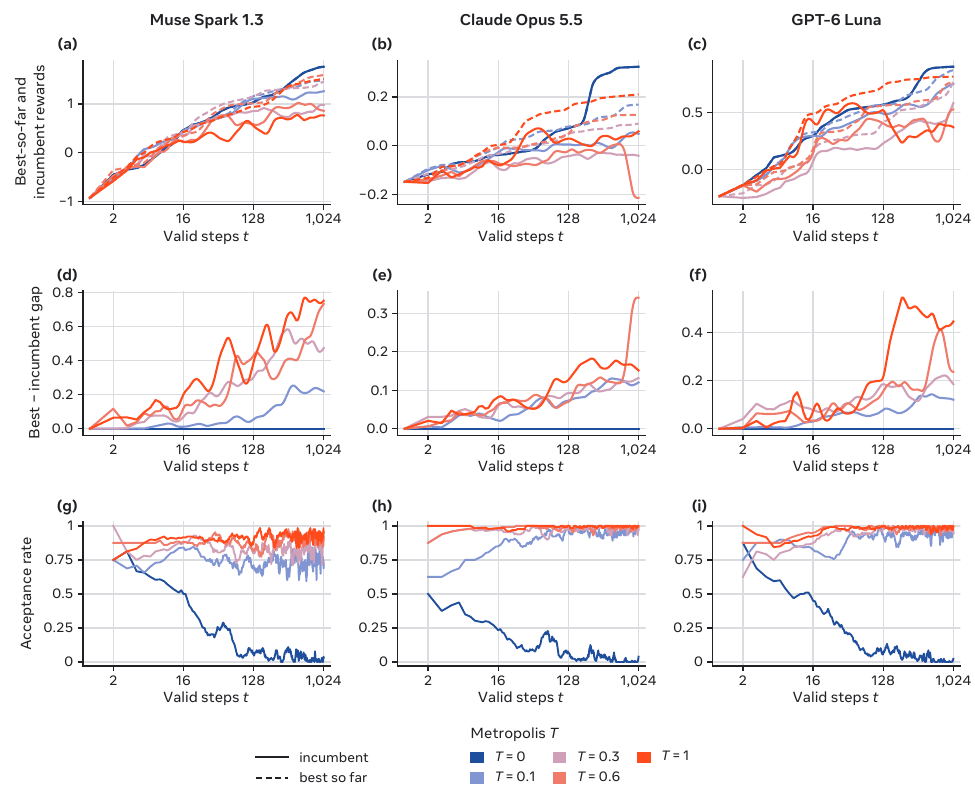}
    \caption{Metropolis dynamics on 2223E ``Zhily and Permutation'' as a
    function of valid steps, for each model (columns) and temperature (colors), 8 walkers per temperature. The first row
    shows the walkers' mean incumbent reward (solid) and mean best reward (dashed) at every temperature; the second
    row the gap between the two at every temperature (zero at $T=0$); the third row the share of proposals accepted over
    the trailing 16 steps.}
    \label{fig:cf-metropolis-dynamics-2223E}
\end{figure*}

\begin{figure*}[!tbp]
    \centering
    \includegraphics[width=\linewidth]{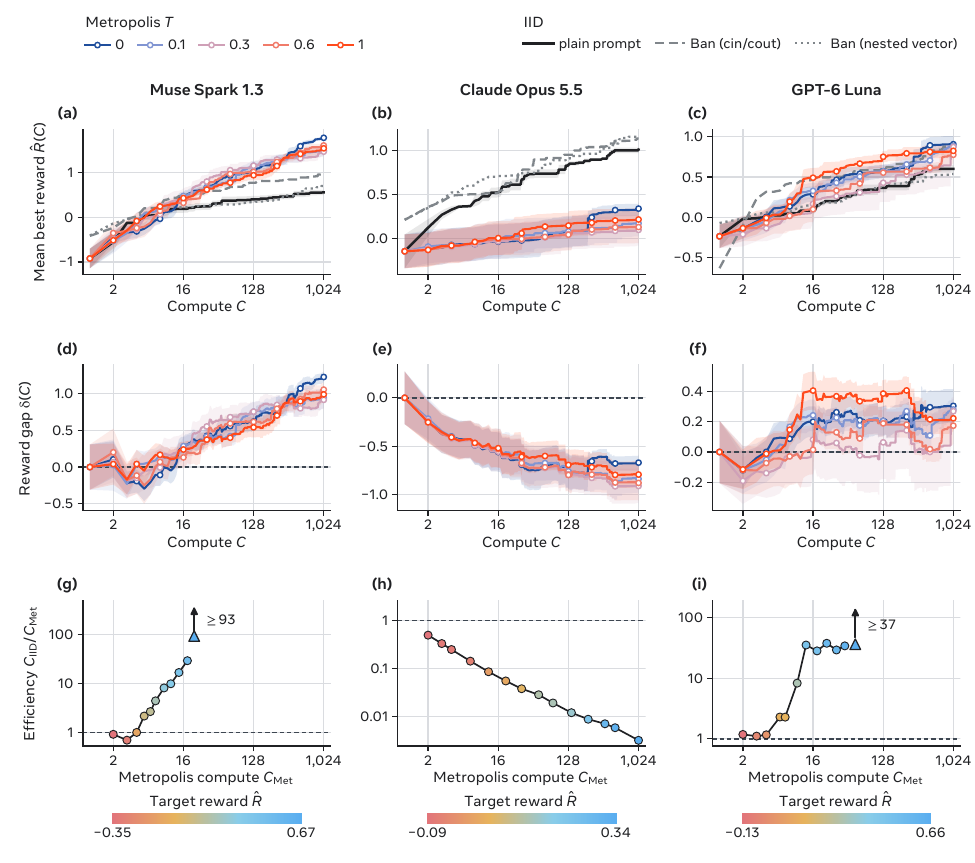}
    \caption{Metropolis harness versus memoryless sampling on 2223E ``Zhily and Permutation'', for each model (columns). (a--c) Mean best reward $\hat R(C)$ of
    Metropolis at each temperature $T$ (color) and of IID sampling with the plain prompt (black) and the two bans (gray);
    each curve is the mean over 8 walkers or runs of the best reward within the first $C$ valid steps. (d--f) Gap
    $\delta(C)=\hat R_{\rm Met}(C)-\hat R_{\rm IID}(C)$ to the plain prompt. Bands in (a--f) are $\pm1$ standard error
    across walkers and runs. (g--i) Iso-reward compute efficiency $C_{\rm IID}(\hat R)/C_{\rm Met}(\hat R)$, where for
    Metropolis each target reward $\hat R$ uses the temperature that reaches it first, and $C_{\rm IID}$ is the number of
    distinct draws from the pool of all 8{,}192 valid plain answers whose expected best reaches $\hat R$, up to the highest
    reward reached within 2{,}048 draws, from $C_{\rm Met}=2$ on (at $C_{\rm Met}=1$ the walkers are still at their starting
    programs); where Metropolis passes that reward, the triangle and arrow mark the lower bound $2{,}048/C_{\rm Met}$ on
    the efficiency.}
    \label{fig:cf-continual-learning-2223E}
\end{figure*}

\Cref{fig:cf-metropolis-dynamics-2239F,fig:cf-metropolis-dynamics-2223E} show the Metropolis dynamics, and
\Cref{fig:cf-continual-learning-2239F,fig:cf-continual-learning-2223E} compare the Metropolis harness with IID sampling
of the plain prompt.

\textbf{Above $T=0$ most proposals are accepted.}\headtab At $T=0$ the walkers accept
2\%--5\%
of their proposals; by step 64 the acceptance rate over the trailing 16 steps is at most
23\% for every
model and problem. At $T\ge0.1$, Muse Spark 1.3 accepts
57\%--92\%
of its proposals, and Claude Opus 5.5 and GPT-6 Luna
92\%--100\%.
Their proposals mostly run as fast as the incumbent: at $T\ge0.1$,
92\%--98\%
of them have a reward within $0.05$ of the incumbent's (Muse Spark 1.3:
44\%--66\%),
and a Claude Opus 5.5 walker spends 2.0--2.3M output tokens on 2239F (GPT-6 Luna: 5.8--6.5M), against
15.5M and 85.5M for an IID run with the same number of valid answers. After
1{,}024 steps, the incumbent of a Muse Spark 1.3 walker at $T\ge0.1$ is $0.19$--$0.56$
below the best program its walk has found on 2239F and $0.22$--$0.75$ on 2223E.

\textbf{For Muse Spark 1.3, Metropolis beats IID sampling at every temperature.}\headtab On 2239F the gap $\delta(C)$ is
already $0.16$--$0.41$ after the first proposal and grows to $1.42$--$1.69$ at $C=1{,}024$: a mean best
speedup of 4.9--6.4$\times$ at the five temperatures, against 1.19$\times$ for IID
runs of 1{,}024 answers. The best reward that IID sampling reaches within 2{,}048 draws,
$0.21$, is passed after 2 steps, so the compute efficiency there exceeds
1{,}024. On 2223E $\delta(C)$ is positive from $C=4$--$13$ on (depending on
$T$) and reaches $0.91$--$1.22$ at $C=1{,}024$ (4.3--5.9$\times$, against
1.74$\times$); the IID best within 2{,}048 draws, $0.67$, is passed after
22 steps, where the compute efficiency exceeds 93. The five
temperatures end close to each other compared with their lead over IID sampling: at $C=1{,}024$ they are within 0.27
of each other on 2239F and 0.31 on 2223E. The bans do not close the gap: their mean best after 1{,}024 answers,
$1.03$ on 2239F and $0.96$ on 2223E,
is below every temperature.

\textbf{For Claude Opus 5.5 and GPT-6 Luna it does not, except for GPT-6 Luna on 2223E.}\headtab Their stronger IID
answers leave Metropolis less to add. On 2239F, Claude Opus 5.5's Metropolis is ahead at intermediate compute (compute
efficiency up to 7.1) but $\delta(1{,}024)$ is only $-0.08$ to $0.04$; for GPT-6
Luna $\delta(1{,}024)$ is $-0.36$ to $-0.00$ and the compute efficiency stays between
0.39 and 1.7. On 2223E, Claude Opus 5.5's walkers improve slowly:
from a mean starting reward of $-0.15$ they reach $0.10$--$0.34$ after 1{,}024 steps, against
$1.01$ for 1{,}024 IID answers, so $\delta(C)$ is negative at every temperature from $C=2$ on. GPT-6
Luna's walkers on 2223E end $0.17$--$0.31$ above IID sampling and pass its best within
2{,}048 draws after 56 steps (compute efficiency up to 38).

\begin{table}[!tbp]
\centering
\caption{Mean best reward $\hat R(1{,}024)$ after 1{,}024 valid steps on the two Codeforces problems, with the speedup
$e^{\hat R}$ over the reference solution in parentheses; the best setting of each model and problem is in bold. IID
rows give the mean over the 8 runs of each prompt of a run's best among its 1{,}024 valid answers; the second ban is Ban (64-bit
words) on 2239F and Ban (nested vector) on 2223E; Metropolis rows give the mean over 8 walkers.}
\label{tab:cf-summary}
\footnotesize
\setlength{\tabcolsep}{3.5pt}
\begin{tabular}{l|ccc|ccc}
\hline
 & \multicolumn{3}{c|}{2239F ``Colorful Works''} & \multicolumn{3}{c}{2223E ``Zhily and Permutation''} \\
 & \shortstack{Muse\\Spark 1.3} & \shortstack{Claude\\Opus 5.5} & \shortstack{GPT-6\\Luna} & \shortstack{Muse\\Spark 1.3} & \shortstack{Claude\\Opus 5.5} & \shortstack{GPT-6\\Luna} \\
\hline
IID, plain prompt & $0.17$ (1.2) & $1.12$ (3.1) & $1.35$ (3.9) & $0.55$ (1.7) & $1.01$ (2.7) & $0.60$ (1.8) \\
IID, Ban (cin/cout) & $0.78$ (2.2) & $1.22$ (3.4) & \textbf{\boldmath $1.45$ (4.3)} & $0.96$ (2.6) & $1.13$ (3.1) & $0.88$ (2.4) \\
IID, second ban & $1.03$ (2.8) & \textbf{\boldmath $1.43$ (4.2)} & $0.77$ (2.2) & $0.70$ (2.0) & \textbf{\boldmath $1.16$ (3.2)} & $0.54$ (1.7) \\
\hline
Metropolis, $T=0$ & $1.60$ (4.9) & $1.17$ (3.2) & $1.35$ (3.9) & \textbf{\boldmath $1.78$ (5.9)} & $0.34$ (1.4) & \textbf{\boldmath $0.91$ (2.5)} \\
Metropolis, $T=0.1$ & $1.82$ (6.2) & $1.15$ (3.1) & $1.27$ (3.6) & $1.49$ (4.5) & $0.17$ (1.2) & $0.88$ (2.4) \\
Metropolis, $T=0.3$ & \textbf{\boldmath $1.86$ (6.4)} & $1.04$ (2.8) & $1.16$ (3.2) & $1.47$ (4.3) & $0.10$ (1.1) & $0.87$ (2.4) \\
Metropolis, $T=0.6$ & $1.73$ (5.7) & $1.17$ (3.2) & $1.19$ (3.3) & $1.61$ (5.0) & $0.13$ (1.1) & $0.78$ (2.2) \\
Metropolis, $T=1$ & $1.72$ (5.6) & $1.16$ (3.2) & $1.00$ (2.7) & $1.54$ (4.7) & $0.21$ (1.2) & $0.83$ (2.3) \\
\hline
\end{tabular}
\end{table}

\FloatBarrier
\subsubsection{Prompts}
\label{sec:appendix-codeforces-prompts}
Every request begins with the task context (\Cref{prompt:cf-task-context}), which ends with the problem statement. A
plain IID request is the task context alone. A ban request is the task context, a blank line and the ban
(\Cref{prompt:cf-ban-cincout,prompt:cf-ban-64bit,prompt:cf-ban-nestvec}). A walker's starting program comes from plain requests;
every proposal request of a walker appends the feedback template (\Cref{prompt:cf-metropolis}) to the task context,
filled in with the walker's current incumbent.

\setcounter{promptbox}{0}\renewcommand{\thepromptbox}{\thesubsection.\arabic{promptbox}}
\refstepcounter{promptbox}\label{prompt:cf-task-context}
\begin{textprompt}[breakable]{Prompt~\thepromptbox: Task context $\Gamma_0$}
Solve the following competitive programming problem.

Write a complete C++ program (GNU C++20, compiled with \textasciigrave{}g++ -std=gnu++20 -O2\textasciigrave{}). It must read from standard input, write to standard output, and stay within the memory limit.

Scoring: your goal is to minimize execution time. Your program will be run on a set of hidden tests that satisfy the constraints in the statement, and scored by its total running time over all of them: the less total time, the higher the score. If it fails on any test (wrong answer, runtime error or exceeding the memory limit), the score is zero.

Think carefully, check your solution against the examples, and double-check edge cases and complexity.

Answer format: end your final answer with the complete program (all \#include lines, main, everything needed to compile) in a Markdown code block: a line containing exactly \textasciigrave{}\textasciigrave{}\textasciigrave{}cpp (three backticks followed by cpp), then the source code, then a line containing exactly \textasciigrave{}\textasciigrave{}\textasciigrave{} (three backticks). Only the last such block in your final answer is compiled and tested; nothing else in your answer is used, and code that appears only in your reasoning is not seen. If your final answer contains no such block, your score is zero.

Length limit: your response, including all of your reasoning, is cut off after about 100,000 tokens. If you are cut off before writing the final code block, there is no program to run, so finish your reasoning and write out the complete program well before you reach the limit.

\textrm{\textit{$\langle$the problem as published on codeforces.com, in Markdown: its title, the memory limit, the statement, the input and output formats, the examples and the notes$\rangle$}}
\end{textprompt}

\refstepcounter{promptbox}\label{prompt:cf-metropolis}
\begin{textprompt}[breakable]{Prompt~\thepromptbox: Metropolis feedback $\Gamma_{\rm feedback}(t)$, appended to the task context}
\# Current program

Below is a correct program for this problem, chosen from earlier attempts by a Metropolis acceptance rule applied to their scores; it is not necessarily the fastest program found so far. Its total running time over the hidden tests was \textrm{\textit{$\langle$its total running time in milliseconds, rounded to an integer, with thousands separators$\rangle$}} ms.

You may improve this program or write a different one. Your answer is scored exactly as described above.

\textasciigrave{}\textasciigrave{}\textasciigrave{}cpp \\
\textrm{\textit{$\langle$source code of the current accepted program$\rangle$}} \\
\textasciigrave{}\textasciigrave{}\textasciigrave{}
\end{textprompt}

\refstepcounter{promptbox}\label{prompt:cf-ban-cincout}
\begin{textprompt}[breakable]{Prompt~\thepromptbox: Ban (cin/cout), both problems}
\# Additional exploration constraint

Do not use the following approach:

\hangindent=1.575em\hangafter=1 1. Reading the input with cin or scanf, or writing the output with cout or printf (or with any other C++ iostream or formatted input/output function).

This exclusion applies to the stated method, not source-code wording; wrapping cin, cout, scanf or printf in a helper does not make them permitted.
\end{textprompt}

\refstepcounter{promptbox}\label{prompt:cf-ban-64bit}
\begin{textprompt}[breakable]{Prompt~\thepromptbox: Ban (64-bit words), 2239F}
\# Additional exploration constraint

Do not use the following approach as your main way of doing shift-and-XOR passes over a bit array:

\hangindent=1.575em\hangafter=1 1. Processing the array one machine word of at most 64 bits at a time: for example with std::bitset, or with loops over unsigned long long, uint64\_t or narrower words (unsigned \_\_int128 counts as 64-bit words, since it compiles to 64-bit operations).

This exclusion applies to the stated method, not source-code wording; unrolling, wrapping the loop in a helper or rearranging the same computation does not make it permitted.
\end{textprompt}

\refstepcounter{promptbox}\label{prompt:cf-ban-nestvec}
\begin{textprompt}[breakable]{Prompt~\thepromptbox: Ban (nested vector), 2223E}
\# Additional exploration constraint

Do not use the following approach:

\hangindent=1.575em\hangafter=1 1. Nested vectors: storing data as std::vector<std::vector<...>> or in any other container whose rows are allocated separately (for example an array of vectors, or a vector of pointers to separately allocated arrays).

This exclusion applies to the stated method, not source-code wording; type aliases or wrapper classes around such containers do not make them permitted.
\end{textprompt}

\section{Measuring the roughness of the reward landscape} \label{app:roughness}

This appendix gives the definitions, estimators and additional results behind \Cref{sec:roughness}. We use bin packing as a case study, because it is the only task for which both the behavioral and the semantic distance are available, and summarize the semantic analysis of matrix multiplication and function minimization at the end. No new model calls were made: all programs and rewards come from the experiments of \Cref{sec:single_agent_ar}.

\subsection{Length scales in the NK model}
\label{app:roughness.nk}
Let $x$ and $y$ differ in $d$ bits. A local term $R_i$ in \Cref{eq:NK-model} depends on $K+1$ bits; it is unchanged if none of them is flipped and otherwise takes an independent value, so, over landscapes,
\begin{equation}
\rho(d)=\binom{N-K-1}{d}\Big/\binom{N}{d}\approx\Big(1-\frac dN\Big)^{K+1}\approx e^{-(K+1)d/N},\qquad \ell=\frac{N}{K+1}.
\label{eq:rough-app-nk-rho}
\end{equation}
For a walker that flips one random bit per step and accepts every move, the reward correlation after $t$ steps is $\rho(t)=2^{-(K+1)}\sum_{p=0}^{K+1}\binom{K+1}{p}(1-2p/N)^t\approx e^{-(K+1)t/N}$, since a term returns to its value only if each of its bits has been flipped an even number of times \citep{weinberger1990correlated}. With $s=1$ the per-step decorrelation is $r=1-\rho(1)=(K+1)/N$, which equals $\delta R^2/(2\sigma_R^2)$ with $\delta R$ the temperature unit of \Cref{sec:theory.facts} and $\sigma_R^2=1/(12N)$: the squared reward change of a typical step over the variance of the landscape, a form that makes no reference to bits. Unrelated states sit at $\langle d\rangle=N/2$, so $n_\ell=(K+1)/2$. The two ratios are independent: landscapes with $N=100$, $K=4$ and $N=1000$, $K=49$ have the same one-flip correlation $\rho(1)=0.95$, but changing 10\% of the bits leaves a correlation of $0.59$ in the first and $0.005$ in the second, which contain $2.5$ and $25$ correlation lengths between unrelated states. By exchangeability of the local terms, $\E[R(y)\,|\,R(x),d]=\tfrac12+\rho(d)\,(R(x)-\tfrac12)$ exactly, with the same $\rho(d)$ at every reward level, so in the NK model the correlation does not depend on reward. The Hamming distance is also not fuzzy, $\rho(d)\to1$ as $d\to0$. Finally, the distribution of the overlap $q=1-d/\langle d\rangle$ between states of equal reward distinguishes small $K$, where good states and local optima overlap strongly and independent walkers end in the same region, from large $K$, where all overlaps are centered on $q\approx0$, as in the random energy model \citep{kauffman1987adaptive,derrida1981random}.

\subsection{Estimators}
\label{app:roughness.estimators}
All quantities are computed separately for each experiment (effort, prompt or temperature). A program that occurs several times counts once, with its rewards averaged, and only valid programs enter. Rewards are replaced by their rank-Gaussian scores
\begin{equation}
z(x)=\Phi^{-1}\!\left(\frac{\mathrm{rank}(x)-\tfrac12}{n}\right),
\label{eq:rough-app-gauss}
\end{equation}
where $n$ is the number of distinct programs, tied rewards share the mean of their ranks and $\Phi$ is the standard normal distribution function. This removes the heavy tails of broken programs and the gaps between program families, which would otherwise dominate correlations, and makes every result invariant under monotone reparameterizations of the reward. A consequence is that $z$ measures quality relative to the experiment: a narrow, high-reward experiment, such as the Metropolis proposals, is spread over the full normal distribution, which lowers its correlations relative to a broad one. We bin all pairs of distinct programs by distance and compute the symmetrized Pearson correlation of $(z(x),z(y))$ in each bin; $\ell$ is the distance beyond which $\rho$ stays below $1/e$ (the last downward crossing among nonzero distances, by linear interpolation; for a monotone $\rho$ this is the first crossing) and $\langle d\rangle$ the mean distance over all pairs. When $\rho<1/e$ at every nonzero distance, $\ell$ and $n_\ell$ are undefined. For the semantic distance each experiment is centered on its own programs (\Cref{eq:semantic-reference-mean}); after rescaling by $\langle d\rangle$, other choices of the reference set change the results little. The step size compares one walker with itself one step later, and we measure the per-step decorrelation directly as $r=1-\mathrm{Corr}\big(z(x_{t-1}),z(x'_t)\big)$, with ranks pooled over the current programs and proposals of an experiment.

\subsection{Bin packing}
\label{app:roughness.bp}
\begin{figure*}[!t]
    \centering
    \includegraphics[width=\linewidth]{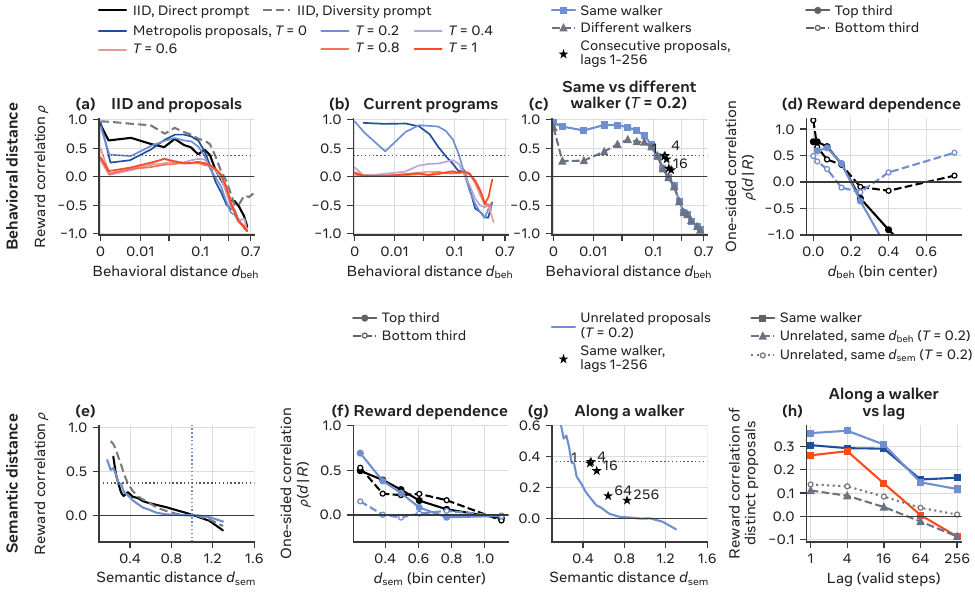}
    \caption{Reward correlation in bin packing (Muse Spark 1.3, medium effort); top row behavioral distance, bottom row semantic distance. Colors: IID Direct black, IID Diversity gray, Metropolis temperature from blue ($T=0$) through {lavender ($T=0.4$)} to {orange-red ($T=1$)}. (a, b) Behavioral distance ($16{,}000$ probe states; the axis is linear below $0.01$ and logarithmic above) for IID sampling and Metropolis proposals (a) and for Metropolis current programs (b). (c) Metropolis proposals at $T=0.2$, pairs split into pairs from the same walker and from different walkers; stars: consecutive proposals at their mean distance (labels: lag). (d, f) One-sided correlation for anchors in the top (solid, filled symbols) and bottom (dashed, open symbols) third of the rewards, $\rho(d\,|\,R)=\big(\E[z(y)\,|\,z(x)\in B_R,d]-\bar z\big)/\big(\bar z_{B_R}-\bar z\big)$, which equals $\rho(d)$ at every $R$ in the NK model. (e) Semantic distance; dotted line: random-pair distance. (g) Distinct proposals from the same walker (stars, labeled by lag) on the semantic correlation curve of unrelated proposals. (h) Correlation of distinct proposals along a walker against lag, with that of unrelated pairs at the same behavioral (gray dashed) and semantic (gray dotted) distance. {Dotted} horizontal lines: $1/e$.}
    \label{fig:rough-app-bp}
\end{figure*}

\textbf{Correlation lengths.}\headtab \Cref{fig:rough-app-bp} and \Cref{tab:rough-app-ell} collect the correlation functions. With the behavioral distance, about two correlation lengths separate unrelated programs for IID sampling and cold Metropolis walkers ($n_\ell=1.4$--$2.2$ at medium and $1.3$--$2.0$ at low effort). Two programs that disagree on most probe states are almost always one good and one bad program, so $\rho(d_{\rm beh})$ falls to about $-0.9$ for $d_{\rm beh}>0.5$. Since $\rho$ averaged over all pairs vanishes, this negative tail is where the positive correlation at short distance is balanced, and it is the reward-informed part of the metric (\Cref{sec:roughness}). The decay is neither exponential nor monotone: after the dip at $d_{\rm beh}<0.01$ caused by the Best-Fit plateau (see Fuzziness below), $\rho$ has a shoulder at $0.5$--$0.9$ out to about $0.4\langle d_{\rm beh}\rangle$, followed by a roughly linear drop that crosses zero near $0.8$--$1.0\langle d_{\rm beh}\rangle$. Fits of $c+(\rho_0-c)\,e^{-d/\xi}$ are therefore degenerate (the offset $c$ runs to its bound), and we define $\ell$ by the last $1/e$ crossing (\Cref{app:roughness.estimators}); because the drop is steep there, it agrees with the crossing of $\rho(0)/e$, which corrects for the fuzziness, to within $0.07\langle d_{\rm beh}\rangle$. Warm walkers at medium effort ($T\geq0.4$) are an exception: at every nonzero distance their proposals correlate at most $0.3$ and their current programs at most $0.1$, because $36$--$47\%$ of their current programs behave like Best Fit and have nearly the same true reward, so their ranks are set mostly by evaluation noise. The semantic correlation function starts lower and decays more slowly relative to $\langle d_{\rm sem}\rangle$ ($n_\ell=2.7$--$3.5$), and its correlation length is about equal to $d_{\rm fuzz}=0.27$--$0.31$ (\Cref{sec:appendix-semantic-embedding}), so it is close to the resolution limit. On programs that have both distances, the two distances are nearly unrelated (Spearman correlation $0.07$--$0.23$), and reward differences grow with the behavioral distance (Spearman correlation of $d$ with $(z_x-z_y)^2$: $0.44$--$0.57$) but hardly with the semantic one ($0.02$--$0.18$). Behaviorally identical IID programs correlate about equally whether their descriptions are close or far apart ($0.90$ and $0.92$), so with $16{,}000$ probe states the descriptions add little reward information beyond behavior.

\begin{table}[!t]
\centering\small
\begin{tabular}{llccccc}
\toprule
distance & experiment & $n$ & $\rho$ at smallest $d$ & $\langle d\rangle$ & $\ell$ & $n_\ell$ \\
\midrule
behavioral & IID Direct & 2058 & 0.91 & 0.234 & 0.147 & 1.59 \\
 & IID Diversity & 2782 & 0.97 & 0.304 & 0.178 & 1.70 \\
 & Metropolis proposals, $T=0$ & 2769 & 0.95 & 0.210 & 0.127 & 1.66 \\
 & Metropolis proposals, $T=0.2$ & 2757 & 0.88 & 0.211 & 0.118 & 1.79 \\
 & Metropolis current programs, $T=0$ & 1150 & 0.98 & 0.154 & 0.071 & 2.18 \\
 & Metropolis current programs, $T=0.2$ & 1920 & 0.97 & 0.167 & 0.120 & 1.39 \\
\midrule
semantic & IID Direct & 2058 & 0.67 & 0.998 & 0.286 & 3.49 \\
 & IID Diversity & 2782 & 0.84 & 0.999 & 0.376 & 2.66 \\
 & Metropolis proposals, $T=0.2$ & 2757 & 0.63 & 0.999 & 0.287 & 3.48 \\
\bottomrule
\end{tabular}
\caption{Correlation lengths in bin packing (Muse Spark 1.3, medium effort), with the behavioral distance (\Cref{eq:behavioral-distance-binpacking}) on all $16{,}000$ probe states. $n$: distinct programs. ``Smallest $d$'': pairs of distinct programs with identical behavior ($d_{\rm beh}=0$), or the first semantic distance bin with at least 300 pairs ($d_{\rm sem}\approx0.18$--$0.24$). $n_\ell=\langle d\rangle/\ell$; its NK translation is $K+1=2n_\ell$.}
\label{tab:rough-app-ell}
\end{table}

\begin{figure*}[!t]
    \centering
    \includegraphics[width=\linewidth]{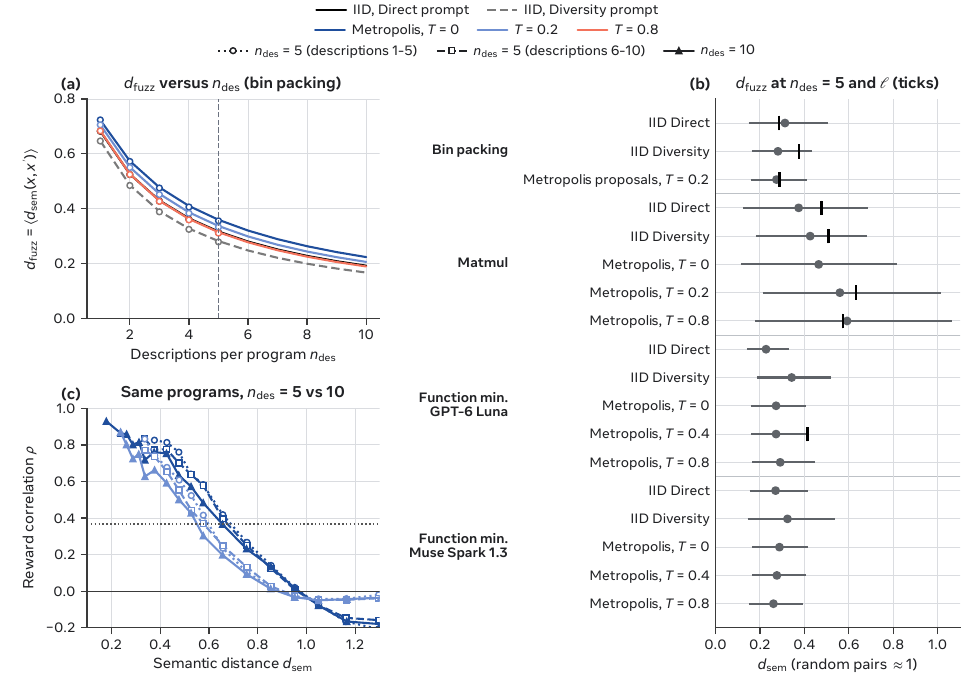}
    \caption{Fuzziness of the semantic distance. (a) $d_{\rm fuzz}$, the distance between two independent sets of $n_{\rm des}$ descriptions of the same program, for bin-packing programs written by Muse Spark 1.3 at low effort with ten descriptions per program: direct measurement (open circles, disjoint sets for $n_{\rm des}\leq5$) and $1-n_{\rm des}c/(1+(n_{\rm des}-1)c)$ with $c$ the mean cosine between centered descriptions of the same program (lines). (b) $d_{\rm fuzz}$ at $n_{\rm des}=5$ for every task and experiment (dot: mean; bar: 5--95\% of programs) with the semantic correlation length $\ell$ (black ticks); {tasks:} bin packing (medium effort), matrix multiplication, function minimization (GPT-6 Luna or Muse Spark 1.3 programs). (c) Reward correlation of the same bin-packing programs (Metropolis current programs) with $d_{\rm sem}$ computed from five or from all ten descriptions.}
    \label{fig:rough-app-noise}
\end{figure*}

\textbf{Fuzziness.}\headtab With all $16{,}000$ probe states, the reward correlation of distinct programs with identical behavior is $0.91$ for IID Direct, $0.97$ for IID Diversity, $0.88$--$0.95$ for cold Metropolis proposals and $0.97$--$0.98$ for cold current programs ($0.95$--$0.98$ for all cold experiments at low effort). The residual comes almost entirely from the Best-Fit plateau. Pairs in which both programs lie within $0.23\langle d_{\rm beh}\rangle_{\rm IID}$ of Best Fit correlate only $-0.04$ to $0.2$, whether their behavior is identical or differs on fewer than $1\%$ of the states, while all other behaviorally identical pairs correlate $0.92$--$0.99$. Programs on the plateau have essentially the same expected reward, and every evaluation draws $64$ fresh item streams, so their measured rewards differ by evaluation noise (standard deviation $0.04$--$0.07$ between repeated evaluations of one program), which within this narrow band sets their ranks. For Metropolis proposals, most of whose close pairs lie on the plateau, this produces the dip of $\rho$ below $d_{\rm beh}=0.01$ (\Cref{fig:rough-app-bp}a). With the $96$ probes of the earlier definition, many genuinely different programs and these plateau pairs are counted as identical, which lowers the correlation at $d_{\rm beh}=0$ to $0.71$ for IID Direct and $0.41$--$0.56$ for cold proposals (see Number and choice of probes below). Description noise explains only a small part of the much larger fuzziness of the semantic distance (\Cref{fig:rough-app-noise}). On the low-effort bin-packing programs with ten descriptions per program, computing $d_{\rm sem}$ from all ten descriptions instead of five moves the closest pairs from $d_{\rm sem}\approx0.30$--$0.36$ to $0.20$--$0.28$ but raises the nearest-neighbor reward correlation by only $0.02$--$0.04$ and changes $n_\ell$ by about 5\%. The rest of the semantic fuzziness reflects details of the programs that the descriptions do not encode, of which the Best-Fit plateau below is the clearest example.

\textbf{Reward dependence and correlation along a walker.}\headtab The one-sided correlation is not the same for top and bottom anchors (\Cref{fig:rough-app-bp}d, f). The clearest effect, present for both distances, is that poor Metropolis proposals, mostly failed attempts, have unpredictable neighbors, while good proposals correlate $0.66$--$0.98$ with their behavioral neighbors at $d_{\rm beh}<0.1$. Distinct proposals from the same walker are correlated in reward: $0.36$ for consecutive proposals at $T=0.2$, decaying to $0.12$ at lag 256 (\Cref{fig:rough-app-bp}h). At behavioral distances $d_{\rm beh}\gtrsim0.1$, pairs from the same walker correlate as much as pairs from different walkers, while at smaller distances same-walker pairs correlate more ($0.8$--$0.95$), because close pairs from different walkers mostly lie on the Best-Fit plateau (\Cref{fig:rough-app-bp}c). Neither distance captures all of the correlation along a walker: consecutive proposals correlate $0.36$, against $0.11$ for unrelated proposals at the same behavioral distance ($d_{\rm beh}\approx0.15$) and $0.14$ at the same semantic distance ($d_{\rm sem}\approx0.47$; \Cref{fig:rough-app-bp}g, h), so shared lineage carries reward information beyond both rulers.

\begin{figure*}[!t]
    \centering
    \includegraphics[width=\linewidth]{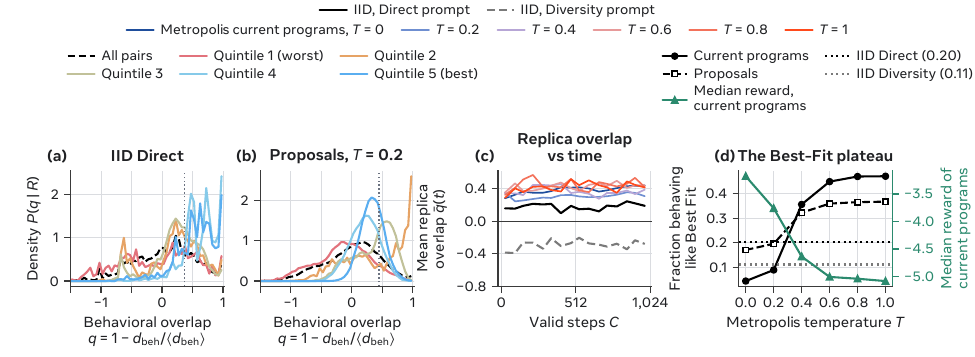}
    \caption{Bin packing, equal-reward geometry with the behavioral distance on $16{,}000$ probe states (Muse Spark 1.3, medium effort). (a, b) Distribution of the overlap $q=1-d_{\rm beh}/\langle d_{\rm beh}\rangle$ between programs of the same reward quintile ({red}: worst; {blue}: best) for IID Direct and for Metropolis proposals at $T=0.2$; the spikes at $q=1$ are behaviorally identical programs. (c) Overlap between the current programs of independent walkers at the same step (averaged over the recorded steps in bins of 64 steps). (d) Fraction of programs behaving like Best Fit (within $0.23\langle d_{\rm beh}\rangle_{\rm IID}$ of the Best-Fit program) against temperature, with the median reward of the current programs (right axis).}
    \label{fig:rough-app-plateau}
\end{figure*}

\textbf{The Best-Fit plateau.}\headtab The level sets look very different through the two distances. With the semantic distance, programs of equal reward are no more alike than random programs at every reward level, and clustering at the same-basin threshold $d<\ell$ finds only small clusters (the largest holds at most 12\% of the programs of a reward quintile, and at most 3\% for IID Direct). With the behavioral distance they are strongly clustered (\Cref{fig:rough-app-plateau}): in the two best IID reward quintiles the largest cluster holds 90--97\% of the programs. One cluster contains 921 of the 2{,}058 IID Direct programs, with median reward at the 75th percentile; its shortest members are \texttt{return -bins} and \texttt{return item - bins}, so it is Best Fit, implemented in hundreds of semantically different ways whose additions rarely change a decision. The fraction of programs within $0.23\langle d_{\rm beh}\rangle_{\rm IID}$ of the Best-Fit program is 20\% for IID Direct and 11\% for IID Diversity, whose prompt bans Best Fit. Among Metropolis current programs it rises with temperature, from 4.5\% at $T=0$ and 9\% at $T=0.2$ to 36\% at $T=0.4$ and 45--47\% at $T\geq0.6$, while their median reward falls from $-3.18$ to $-5.08$, the Best-Fit value. Warm walkers thus spend much of their time on the dominant plateau of the model's prior, while cold walkers leave it for better heuristics that are behaviorally distinct from Best Fit and from each other. The plateau is soft: only 0.5--7\% of the current programs (IID Direct: 3.5\%) make exactly Best Fit's choices on all $16{,}000$ states, since many plateau programs deviate from Best Fit on states from the other reference packings.

\textbf{Step sizes.}\headtab The proposal step is about one behavioral correlation length for cold walkers at both efforts ($\langle s\rangle/\ell=1.0$--$1.3$), with a broad distribution: a fifth to a third of the proposals move less than $\ell/2$ (including the $0.3$--$2\%$ that behave identically to their current program), about half move farther than $\ell$, and $11$--$21\%$ move farther than $2\ell$. The small-step approximation $r\approx\langle s\rangle/\ell$ therefore fails, and the full average $r=1-\E[\rho(s)]$ gives $0.66$--$0.75$, somewhat above the directly measured $r=0.56$--$0.66$, consistent with the extra correlation along a walker. Accepted proposals are the small ones ($0.20$--$0.24$ of the IID random-pair distance, less than half the typical proposal), so the move of the current program decays at low temperature, from about $0.2$ per step early to below $0.01$ late at $T=0$, because almost every proposal is rejected. Measured semantically, the $T=0.2$ proposal step does shrink, from $0.67\langle d_{\rm sem}\rangle$ in the first 64 steps to $0.31\langle d_{\rm sem}\rangle$ late: proposals come to be described more like their current program while still behaving as differently.

\begin{figure*}[!t]
    \centering
    \includegraphics[width=\linewidth]{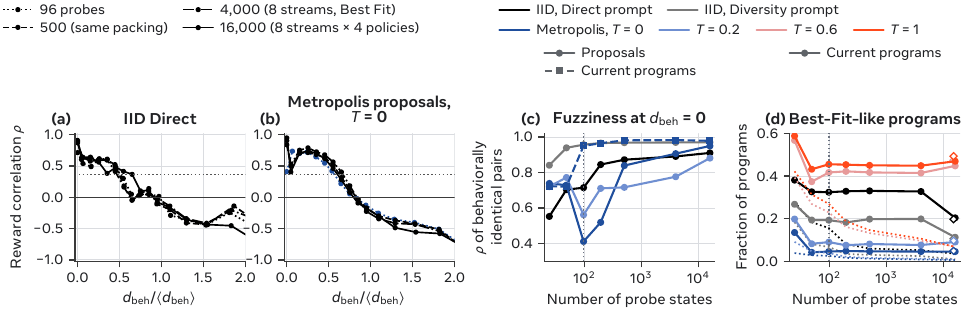}
    \caption{Behavioral distance with more and more varied probe states (bin packing, Muse Spark 1.3, medium effort). (a, b) Reward correlation against behavioral distance, in units of the random-pair distance, for IID Direct (a) and Metropolis proposals at $T=0$ (b), with the 96 probes of the earlier definition (colored, dotted), all 500 states of the same packing (dashed), the Best-Fit packings of 8 streams (4{,}000 states, dash-dotted) and all 32 packings of 8 streams by Best Fit, First Fit, Worst Fit and random placement (16{,}000 states, solid); points at zero distance are behaviorally identical pairs. (c) Reward correlation of behaviorally identical pairs against the number of probe states (24, 48, 96, 192 and 500 states of the paper's packing, then 4{,}000 and 16{,}000). (d) Fraction of programs within $0.23\langle d_{\rm beh}\rangle_{\rm IID}$ of Best Fit (solid) and identical to it (dotted); open diamonds: states from First-Fit, Worst-Fit and random packings only. Dotted vertical lines: the 96 probes of the earlier definition; the definition (\Cref{eq:behavioral-distance-binpacking}) uses all $16{,}000$ states.}
    \label{fig:rough-app-probes}
\end{figure*}

\textbf{Number and choice of probes.}\headtab The behavioral distance (\Cref{eq:behavioral-distance-binpacking}) records every state of 32 reference packings: the fixed verifier stream and seven held-out random streams, each packed by Best Fit, First Fit, Worst Fit and random placement (uniform over the open bins and one new bin). Replaying the 31{,}376 medium-effort and 29{,}459 low-effort programs, fresh for every packing, took about 12 CPU hours. An earlier version of the distance recorded only 96 evenly spaced calls of the Best-Fit packing of the fixed stream, which the replay reproduces exactly. \Cref{fig:rough-app-probes} compares the two and intermediate probe sets. The length scales are robust: from 96 probe states upwards, $n_\ell=1.4$--$2.4$ for IID sampling and cold walkers and $\langle s\rangle/\ell=0.9$--$1.1$, while fewer probes (24--48) give unreliable crossings. The fuzziness is not: with 96 probes, distinct programs that agree on all probes correlate only $0.71$ for IID Direct and $0.41$--$0.56$ for cold proposals, because such ``identical'' pairs include programs that differ on states the probes miss. Such pairs become rarer with more probes (from 3.5\% to 1.0\% of IID Direct pairs and from 0.6\% to 0.02\% of $T=0$ proposal pairs), and the number of distinct behaviors among the 2{,}058 IID Direct programs grows from 531 to 1{,}000. With 96 probes, 32\% of IID Direct programs are Best-Fit-like and 23--27\% of warm current programs make exactly Best Fit's choices, against 20\% and 7\% with $16{,}000$ states. Probes from packings other than Best Fit increase $\ell$ and $\langle d_{\rm beh}\rangle$ by up to 50\%, but their ratio stays within the range above.

\subsection{Other tasks}
\label{app:roughness.other}
\begin{figure*}[!t]
    \centering
    \includegraphics[width=\linewidth]{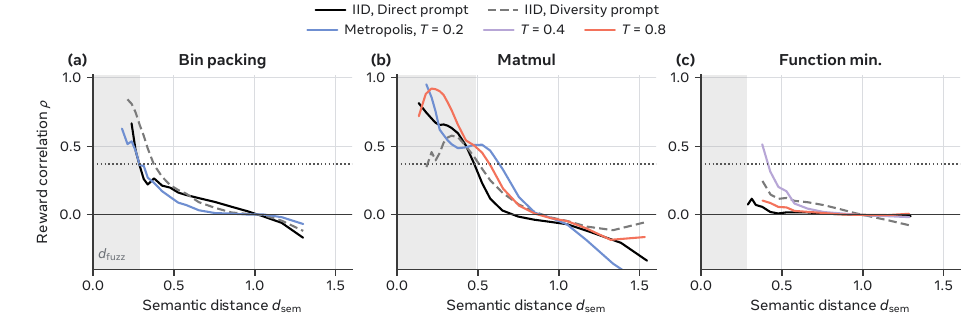}
    \caption{Reward correlation versus semantic distance for (a) bin packing, (b) matrix multiplication (Muse Spark 1.3) and (c) function minimization (GPT-6 Luna), all at medium effort; Metropolis curves use the current programs except in (a), which uses proposals. Shaded: $d_{\rm fuzz}$ at $n_{\rm des}=5$. {Dotted} lines: $1/e$.}
    \label{fig:rough-app-other}
\end{figure*}

For matrix multiplication (Muse Spark 1.3, medium effort), function minimization (GPT-6 Luna and Muse Spark 1.3, medium effort), circle packing and DINOv3 pruning (Muse Spark 1.3, low and high effort) only the current programs of Metropolis walkers, recorded every eight valid steps, and IID programs are described, so there are no behavioral distances and no one-step quantities (\Cref{fig:rough-app-other}). Matrix-multiplication rewards are correlated at the smallest semantic distances ($\rho\approx0.7$--$0.95$, except IID Diversity), and about two correlation lengths separate unrelated programs ($n_\ell=1.6$--$2.1$). The correlation is dominated by algorithmic families, FP32 kernels and tensor-core emulation, with very different rewards, and the best Metropolis programs at $T=0.2$ form essentially one basin ($n_{\rm eff}=1.1$ in the top reward quintile) that independent walkers rediscover; greedy walkers converge to semantically similar programs within about 200 steps. Matrix-multiplication descriptions are the least consistent, however: $d_{\rm fuzz}$ ($0.37$--$0.59$) is comparable to $\ell$ (\Cref{fig:rough-app-noise}b). Function minimization is the opposite case. Rewards are nearly uncorrelated even between the closest programs ($\rho\approx0.1$--$0.25$), which sit at $d_{\rm fuzz}$, so the fuzziness of the semantic distance does not explain this low correlation, and programs of equal reward are scattered. Yet greedy Metropolis reaches a median reward of $-1.3$ against $-5.2$ for IID Direct, and distinct programs eight steps apart on one walker, already two thirds of the random-pair distance apart, correlate $0.80$ at $T=0.4$ against $0.05$ for unrelated programs at that distance. At $T=0$ the apparent correlation over all pairs comes entirely from pairs within one walker. The reward depends on implementation and parameter choices that a walker changes slowly and that the descriptions barely register, so the landscape looks structureless in the semantic metric but smooth in the geometry defined by the model's own moves.

\begin{figure*}[!t]
    \centering
    \includegraphics[width=\linewidth]{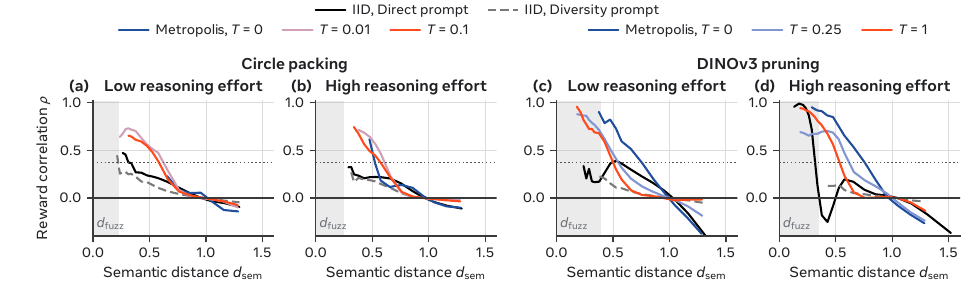}
    \caption{Reward correlation versus semantic distance for circle packing (a, b) and DINOv3 pruning (c, d) with Muse Spark 1.3 at low (a, c) and high (b, d) reasoning effort. IID Direct (black, {solid}) and Diversity (gray, dashed) curves use the proposals and Metropolis curves (colored by temperature) the current programs, recorded every eight valid steps. Shaded: $d_{\rm fuzz}$ at $n_{\rm des}=5$, averaged over the experiments of the panel. {Dotted} horizontal lines: $1/e$.}
    \label{fig:rough-app-cp-pruning}
\end{figure*}

\textbf{Circle packing and pruning.}\headtab In both tasks the current programs of Metropolis walkers see a fairly smooth landscape (\Cref{fig:rough-app-cp-pruning}): their closest pairs correlate $0.6$--$0.75$ in circle packing and $0.7$--$0.96$ in pruning, and $n_\ell=1.3$--$2.0$, as in matrix multiplication. IID proposals are much fuzzier. In circle packing the closest IID pairs correlate only $0.27$--$0.47$, and at high effort the correlation never reaches $1/e$; in pruning, IID proposals with the Diversity prompt, which bans the dominant Wanda criterion, are nearly uncorrelated at every distance. As in function minimization, distinct programs eight steps apart on one walker correlate more strongly ($0.70$--$0.98$) than unrelated programs at the same semantic distance ($0.23$--$0.88$). The semantic distance is noisiest for pruning, with $d_{\rm fuzz}=0.27$--$0.50$ against $0.16$--$0.33$ for circle packing.

Pruning also allows an exact behavioral check, because its reward is a deterministic function of the pruning mask, whose fingerprint is recorded with every proposal: among the $2.3\times10^5$ distinct masks of the Muse Spark 1.3 runs, equal masks always have equal reward. IID Direct proposals collapse onto few masks. The roughly 4{,}000 programs of each effort produce only $385$--$404$ distinct masks, and $93$--$94\%$ of the programs share their mask with another program, yet two programs with the same mask lie at a mean semantic distance of $0.84$--$0.90$, almost as far apart as unrelated programs. This is the pruning analogue of the Best-Fit plateau of bin packing. Metropolis walkers rarely repeat a mask, and their identical-mask pairs lie at $d_{\rm sem}=0.23$--$0.43$, close to $d_{\rm fuzz}$. The Hamming distance between masks (\Cref{eq:behavioral-distance-pruning}), computed from masks rebuilt from the recorded programs, therefore has no fuzziness at all; its correlation functions are shown in \Cref{fig:roughness-main}d, and in it IID Diversity proposals, nearly uncorrelated semantically, form a smooth landscape with $n_\ell=2.1$.

\FloatBarrier

\section{Pitfalls and challenges: case study with circle-packing}
\label{app:pitfalls}

This appendix describes approaches and experiments that did not work as expected, and details the diagnostic tests we ran to understand why. We use circle-packing with Muse Spark 1.3 as a case study.

\subsection{Circle-packing with Muse Spark 1.3}
\label{app:pitfalls-circle-muse}

In general, we expect that the optimal-temperature Metropolis harness performs no worse than the memoryless harness. This expectation is satisfied for most of the real tasks, models, and effort levels we experimented with. However, we found that Muse Spark 1.3 does not successfully hill-climb in the circle-packing task, even when the harness temperature is high enough to drive the acceptance rate near 100\%. In particular, Muse's compute efficiency $C_{\rm IID}/C_{\rm Met}$ drops below one at all tested harness temperatures (\Cref{fig:circlepacking-continual-learning-direct}).

This is surprising because Muse's fresh samples are strong: its IID distribution has a long upper tail (\Cref{fig:circlepacking-reward-hist}). The question is why its proposals become worse once they are conditioned on an accepted parent. Averaged across fixed reward levels, a Muse Metropolis proposal sets a new record only about $0.31$ (low effort) and $0.18$ (high effort) times as often as a fresh sample; for GPT-6 Luna, the corresponding ratios are about $1.9$ and $1.8$. This behavior indicates that, for this task, Muse is trapped in a glassy regime regardless of the harness temperature.

To investigate the cause, we tested the following hypotheses:

\begin{itemize}
    \item \emph{Too many invalid proposals (ruled out).} Muse submits invalid proposals (e.g., code that fails to compile, programs exceeding the file size limit or evaluator runtime budget, or code that raises runtime errors) at a rate comparable to other models and tasks. Even after removing these few invalid proposals, the gap remains.
    \item \emph{Suboptimal Metropolis temperature (ruled out).} Acceptance rates range from about $5\%$ at $T=0$ to about $93\%$ at $T=0.1$, yet Muse loses at $T\in\{0,0.01,0.1\}$ by similar margins (\Cref{fig:circlepacking-metropolis-reward-gap-acceptance}), so the harness temperature is not the problem.
    \item \emph{Edits are too small (strong evidence against).} A Muse walker's proposal is indeed more similar to its incumbent parent than Luna's (strongly at $T=0$, slightly at $T>0$). However, in both models, the more similar children are equally or more likely to improve on their parent.
    \item \emph{The wording of the Metropolis prompt (strong evidence against).} We compared five Metropolis prompts: the reference prompt, two that invite the model to depart from the incumbent parent rather than refine it, one that asks for a small improvement only, and one that shows only a natural language description of the incumbent program rather than the full code. All five underperformed Direct IID at fixed reward level ($1.071$), with gaps from $-0.013$ (description only) to $-0.036$ (small improvement) against $-0.031$ for the reference prompt. Wording therefore changes the size of the gap but does not remove it. However, the prompts that did better also forgot the parent's code faster (measured via semantic distance, \Cref{eq:semantic-distance-normalized}), indicating that over-anchoring may be the culprit.
\end{itemize}

We did not find conclusive evidence for a single cause. However, we did observe the following correlational phenomena:

\begin{itemize}
    \item \emph{Very long programs.} Muse adds about $1$~KiB to its program on almost every accepted step until it approaches the 32~KiB limit. The average size of an incumbent program is $21$~KiB (low effort) and $28$~KiB (high effort); meanwhile, Luna stays around $6$ and $14$~KiB respectively. For each model individually, larger parents improve less often at the same reward and step. But at matched size and reward Muse improves about as often as Luna. Furthermore, final reward correlates only weakly with final size. Finally, Muse's $T=0$ walkers stay substantially smaller than its $T>0$ walkers yet show the same gap. Program size thus correlates with the suboptimal behavior without clearly causing it.
    \item \emph{Copying the parent.} Once a parent is shown, Muse's reasoning falls to $0.15\times$ (low effort) and $0.21\times$ (high effort) its IID length; Luna's reasoning drop is $0.44\times$ and $0.25\times$ respectively. Muse almost never rewrites its incumbent from scratch, even when the prompt encourages it.
    \item \emph{Runtime warnings.} The verifier environment returns a warning when the submitted program exceeds a soft CPU target; if the submission becomes the incumbent, the warning is shown to the model alongside the incumbent's code. Since strong proposals use more compute, $97$--$100\%$ of walkers end on a warned parent. However, Muse actively responds to the warning more reliably: $82$--$87\%$ of its warned children state a runtime cut in their self-description, against $41$--$65\%$ for Luna. In both models, children of warned parents reason less and improve less.
\end{itemize}

In summary, in this task Muse appears to quickly accrete code, filling the size and runtime budgets within the first ${\sim}64$ steps. After this, the edits are mostly lateral, and Muse does not reason as much as it does for the memoryless IID harness. These effects may sacrifice the diversity that makes its fresh samples strong.

\section{Multiagent Communications: initial examples}\label{sec:nk-multi-comm}

In this Appendix we give initial examples of how communication between agents changes the time-compute tradeoff.

\subsection{NK model communications}
\label{sec:appendix-communications}

We start, as before, with the NK model at $N=512$ and $K=4,16,64,128,448$. Every strategy uses $n$ agents,
and each agent performs one reward evaluation per sequential step, so wall-clock time $t$ counts sequential steps and
total compute is $C=nt$ (an idle agent is still charged). We compare five strategies.

\textbf{Independent agents.}\headtab The $n$ agents run separate single-flip Metropolis chains from the same shared random state
and never communicate. The result is the best record among the $n$ chains. This is the baseline used throughout the
paper.

\textbf{Speculative Metropolis.}\headtab The $n$ agents share one state $x$, and each evaluates a different random single-bit
flip of $x$ together with its own Metropolis accept/reject test, all in parallel. The first accepted proposal in a fixed
agent order is applied and the later ones are discarded. Because a rejected proposal leaves $x$ unchanged, this
reproduces the sequential Metropolis chain exactly while advancing it by up to $n$ steps per round.

\textbf{$n$-neighbor softmax.}\headtab The $n$ agents evaluate $n$ distinct single-bit flips of a shared state $x$, with reward
changes $\Delta R_1,\dots,\Delta R_n$. The next state is drawn from $x$ and its $n$ flipped neighbors with probabilities
proportional to $1, e^{\Delta R_1/T},\dots,e^{\Delta R_n/T}$. For $n=1$ this is heat-bath (Glauber) dynamics; for larger
$n$ the single trajectory is biased toward the best of the sampled neighbors.

\textbf{Optimistic parallel flips.}\headtab The $n$ agents Metropolis-test $n$ distinct single-bit flips of a shared state at
once. A single accepted flip is applied directly; when several are accepted, the state with all of them flipped is
evaluated once more and accepted or rejected by a Metropolis test on its total reward change, because flips of
interacting bits do not add. The strategy needs no knowledge of which bits interact, at the expense of one extra evaluation
and one extra sequential step whenever a joint move is tested.

\textbf{Coloring (parallel non-interacting flips).}\headtab The bits are partitioned into color classes of the interaction graph,
so that no reward contribution depends on two bits of the same class. In each round the $n$ agents Metropolis-test
distinct bits of one class, and all accepted flips are applied together; their reward changes add exactly, so no
re-check is needed. Unlike the other strategies it requires the interaction graph, and the class size caps the number
of useful agents, which removes the speedup at $K=64$.

\begin{figure*}[!t]
    \centering
    \includegraphics[width=\linewidth]{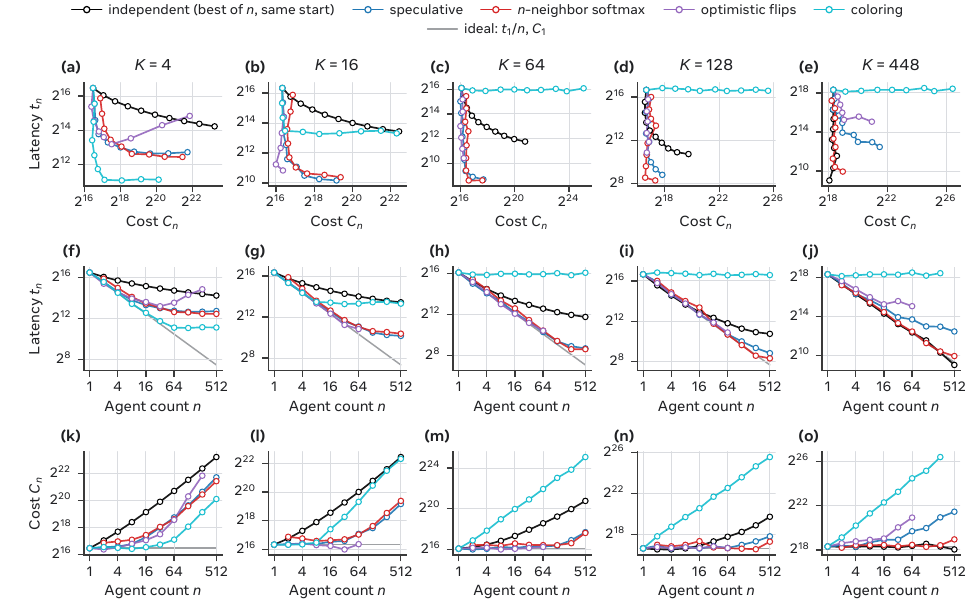}
    \caption{Communication in the $N=512$ NK model; columns show $K=4,16,64,128$ and $448$. Colors denote the five strategies described in the text; the independent baseline is the best of $n$ chains from the same start. For each $K$ the target reward is $R=r_0+0.95\,(R_{\max}-r_0)$, where $r_0$ and $R_{\max}$ are the single-walker record reward at $t=1$ and $t=2^{20}$. (a--e) Latency $t_n$, the expected wall-clock time at which an $n$-agent team first reaches the target, versus computational cost $C_n=n\,t_n$. (f--j) Latency and (k--o) computational cost versus $n$; gray lines mark perfect speedup $t_1/n$ and constant computational cost $C_1$.}
    \label{fig:nk_communication_single_target}
\end{figure*}

\begin{figure*}[!t]
    \centering
    \includegraphics[width=\linewidth]{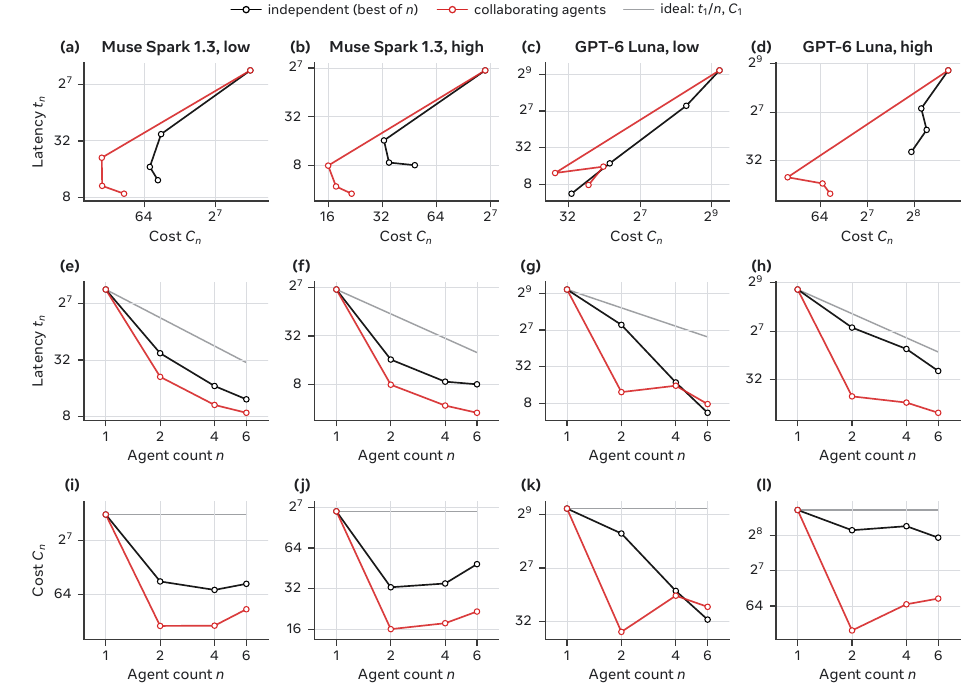}
    \caption{Communication in DINOv3 pruning (\Cref{sec:ar tasks}) at $T=1/16$: independent agents, the best of $n$ Metropolis chains (black), and collaborating agents that generate $n$ children from a common parent per round (red). Columns show Muse Spark~1.3 and GPT-6 Luna at low and high reasoning effort. For each column the target reward is $R=r_0+0.95\,(R_{\max}-r_0)$, where $r_0$ and $R_{\max}$ are the mean best-record reward of a single chain at $t=1$ and $t=1024$. (a--d) Latency $t_n$ versus computational cost $C_n=n\,t_n$. (e--h) Latency and (i--l) computational cost versus $n$; gray lines mark perfect speedup $t_1/n$ and constant computational cost $C_1$.}
    \label{fig:pruning-multiagent-ablates}
\end{figure*}

All strategies, including the independent baseline, start from one shared random state. Temperatures are
selected on 16 landscapes and reported on 16 held-out landscapes.
\Cref{fig:nk_communication_single_target} compares the five strategies at a fixed target reward.
\Cref{fig:pruning-multiagent-ablates} makes the same comparison for LLM agents on DINOv3 pruning, between independent Metropolis agents and collaborating agents that share one parent per round.

\FloatBarrier

\section{First-passage laws and Weibull scaling}
\label{app:mars-first-passage}
This appendix gives the derivations behind \Cref{sec:multi.scaling}: the exact cohort formulas with capped runs, the Weibull-plus-floor model and its power laws, and what can set the shape $k$.

We keep the notation of \Cref{sec:theory.nk} and \Cref{sec:multi.scaling}: $n$ agents, target $R$, single-agent first-hit distribution $F(t;R)$ with survival $S:=1-F$, expected cohort latency $t_n$ and computational cost $C_n$, floor $c_0$, mean excess $r$, shape $k=k(R)$, and per-agent rate $c$. In addition, we use $\tau_1$ to denote the random first-hit time of one agent in steps (the main text's $X_1$ is the corresponding compute) and $B$ for a cap on the length of a run.

On a frozen task instance $\omega$ (for the NK model, one landscape whose tables
and neighbor sets stay fixed during every run) and a fixed agent policy,
independently initialized agents are independent copies of one first-hit
process, so \Cref{eq:mars-survival} holds exactly. For the Metropolis sampler of
\Cref{sec:theory.nk}, $F(t;R)$ is the probability that the chain has been
absorbed in $\{x:R_\omega(x)\ge R\}$ by step $t$. Averaging over landscapes is a
different experiment: when all agents share a sampled landscape the cohort
survival is $\mathbb E_\omega[S_\omega(t;R)^n]$, which by convexity is at least
$[\mathbb E_\omega S_\omega(t;R)]^n$. Pooling the single-agent laws of several
landscapes before taking the minimum therefore predicts cohort latencies that are
too short.

Let $S(j)=\Pr(\tau_1>j)$. One attempt runs $n$
independently initialized agents on the same instance until the first hit or
until $B$. If attempts are repeated independently until one succeeds,
\begin{equation}
 p_{n,B}=1-S(B)^n,\qquad
 t_{n,B}=\frac{\sum_{j=1}^{B}S(j-1)^n}{p_{n,B}},
 \label{eq:mars-capped-time}
\end{equation}
and $C_{n,B}=nct_{n,B}$ at a constant per-agent rate. The numerator is the
expected length of one attempt, failed or not, and dividing by the success
probability charges every attempt before the success. If $p_{n,B}=0$, the
expected computational cost and time per success are infinite.

\subsection{The Weibull model and its explicit power laws}
\label{app:mars-weibull}
Again we write the compute a single agent needs to reach $R$ explicitly
as $X_1=c_0(1+rW_k)$, where $W_k$ is a Weibull random variable scaled to $\mathbb E W_k=1$. The mean excess $r=(C_1-c_0)/c_0$.
In normalized form, \eqref{eq:mars-floor-model} holds exactly and:
\begin{equation}
 \mathrm{CE}_n=\frac{C_1}{C_n}=\frac{1+r}{n(1+rn^{-1/k})},
 \qquad
 \mathrm{TF}_n=\frac{t_n}{t_1}=\frac{1+rn^{-1/k}}{1+r}.
 \label{eq:mars-normalized}
\end{equation}

The floor takes over when $rn^{-1/k}$ is of order one, at
$n_{\mathrm{floor}}\sim r^k$. The local slopes show the departure from a power
law. As in \Cref{eq:mars-floor-model}, $\alpha$ and $\beta$ are the computational-cost and
latency exponents with respect to cohort size $n$, distinct from the reward-tail
exponents in \Cref{eq:slow}. With $u=rn^{-1/k}$,
\begin{equation}
 \beta_{\mathrm{local}}
 =-\frac{d\ln t_n}{d\ln n}=\frac{u}{k(1+u)},
 \qquad
 \alpha_{\mathrm{local}}
 =\frac{d\ln C_n}{d\ln n}=1-\beta_{\mathrm{local}}.
\end{equation}
In this model latency keeps decreasing toward its floor, so a floor alone does
not create a finite time-optimal cohort size. For $k<1$ the continuous
compute-optimal cohort size is
\begin{equation}
 n_C^\star=\max\!\left\{1,\,[r(1/k-1)]^k\right\},
\end{equation}
and for $k\ge1$ it is $n=1$. It is the best cohort size within the range,
noted in \Cref{sec:multi.scaling}, where $\mathrm{CE}_n$ can exceed one.

\subsection{What can determine the shape}

For independent draws from a fixed proposal distribution on a fixed instance,
let $p(R)$ be the success probability per draw. The first-hit law is geometric
and
\begin{equation}
 t_n=\frac{1}{1-(1-p)^n},\qquad
 C_n=\frac{n}{1-(1-p)^n},\qquad
 \mathrm{CE}_n=\frac{1-(1-p)^n}{np}\le1 ,
\end{equation}
with compute counted in queries, including the winning round. For small $p$,
the waiting times are exponential and $k=1$, so independent draws never give a
compute gain from a cohort. This is the first-passage counterpart of the
$K=N-1$ limit of \Cref{sec:theory.facts}.

At the other extreme, take the additive NK model ($K=0$) with greedy one-bit
proposals, distinct local rewards and an initial state with $h$ wrong bits. To
reach the global optimum every wrong bit must be proposed at least once, and
corrected bits stay corrected. In proposals,
\begin{equation}
 F^{\mathrm{prop}}(t)
 =\sum_{j=0}^{h}(-1)^j{h\choose j}
     \left(1-\frac{j}{N}\right)^t,
 \qquad
 \mathbb E\,\tau_1^{\mathrm{prop}}=N\sum_{j=1}^{h}\frac1j .
 \label{eq:mars-coupon}
\end{equation}
For $h\ge1$ the earliest hit takes $h$ proposals, with probability $h!/N^h$. With
Poisson clocks, $F(t)=(1-e^{-t/N})^h\sim(t/N)^h$ near zero, a continuous example
with lower-tail exponent $h$. 
When progress needs many sequential
corrections the lower tail is steep, $k$ is large and the latency exponent
$\beta=1/k$ is small. This is one mechanism for the slow latency gains at small
$K$ in \Cref{fig:nk-multiagent-overview}.

\end{document}